\documentclass[11pt]{article}
\PassOptionsToPackage{table,dvipsnames}{xcolor}
\usepackage{v2style}

\usepackage{xspace}
\usepackage{tikz}
\usepackage[shortlabels,inline]{enumitem}
\usepackage[font=footnotesize,skip=3pt,subrefformat=parens]{subcaption}
\usepackage{currfile}

\makeatletter
\DeclareRobustCommand\onedot{\futurelet\@let@token\@onedot}
\def\@onedot{\ifx\@let@token.\else.\null\fi\xspace}
\makeatother
\def\eg{\emph{e.g}\onedot}

\newcommand{\todo}[1]{}
\newcommand{\TODO}[1]{}
\definecolor{pvPending}{HTML}{9A9A9A}
\newcommand{\ph}[1]{{\color{pvPending}#1}}

\newcommand{\ours}{PhysVideo\xspace}
\newcommand{\bench}{PhysSpec\xspace}
\newcommand{\suppTabTextCIReg}{S21}
\newcommand{\suppTabTextCI}{S20}

\usepackage{siunitx}
\usepackage{multirow}
\usepackage{pifont}
\usepackage{fontawesome5}
\usepackage{array}
\usetikzlibrary{arrows.meta,positioning,fit,calc}
\usepackage{pgfplots}
\pgfplotsset{compat=1.18}
\tikzset{phbox/.style={draw=pvPending,dashed,rounded corners=2pt,align=center,font=\scriptsize\itshape,text=pvPending}}
\pgfplotsset{phaxis/.style={font=\scriptsize,axis line style={pvPending},tick style={pvPending},
  every tick label/.append style={text=pvPending},label style={text=pvPending},
  legend style={font=\tiny,draw=none,fill=none},title style={text=pvPending}}}
\pgfplotsset{pvaxis/.style={font=\scriptsize,legend style={font=\scriptsize,draw=none,fill=none}}}

\usepackage{booktabs}
\usepackage{colortbl}
\definecolor{pvOurs}{HTML}{2E6FB7}
\definecolor{pvSim}{HTML}{3A9E6F}
\definecolor{pvVLM}{HTML}{E08A2E}
\definecolor{pvBase}{HTML}{8C8C8C}
\definecolor{pvBestBg}{HTML}{CFE2F7}
\definecolor{pvSecondBg}{HTML}{EAF2FB}
\definecolor{pvGroupBg}{HTML}{F3F3F3}
\newcommand{\best}[1]{\cellcolor{pvBestBg}\textbf{#1}}
\newcommand{\second}[1]{\cellcolor{pvSecondBg}\underline{#1}}
\newcommand{\grouprow}{\rowcolor{pvGroupBg}}
\newcommand{\ourrow}{\rowcolor{pvOurs!7}}
\newcolumntype{F}{>{\columncolor{white}[0pt][\tabcolsep]}l}
\newcolumntype{Z}{>{\columncolor{white}[\tabcolsep][0pt]}c}

\usepackage{listings}
\usepackage[pagebackref,breaklinks,colorlinks]{hyperref}
\usepackage[capitalize]{cleveref}

\title{Simulate, Render, Measure: A Video Generation\\ Agent That Measures Its Own Physics}
\runningtitle{Simulate, Render, Measure: A Video Generation Agent That Measures Its Own Physics}
\author{Xin Li$^{1}$, Yuchen Xie$^{1}$, Hao Jiang$^{1}$, Wei Chow$^{2}$, Jia-Wang Bian$^{1}$ and Chau Yuen$^{1}$}
\affiliations{$^{1}$Nanyang Technological University,\ $^{2}$National University of Singapore}
\projectpage{https://lixin.ai/PhysVideo}
\titlelogos{\vtwologo{32pt}{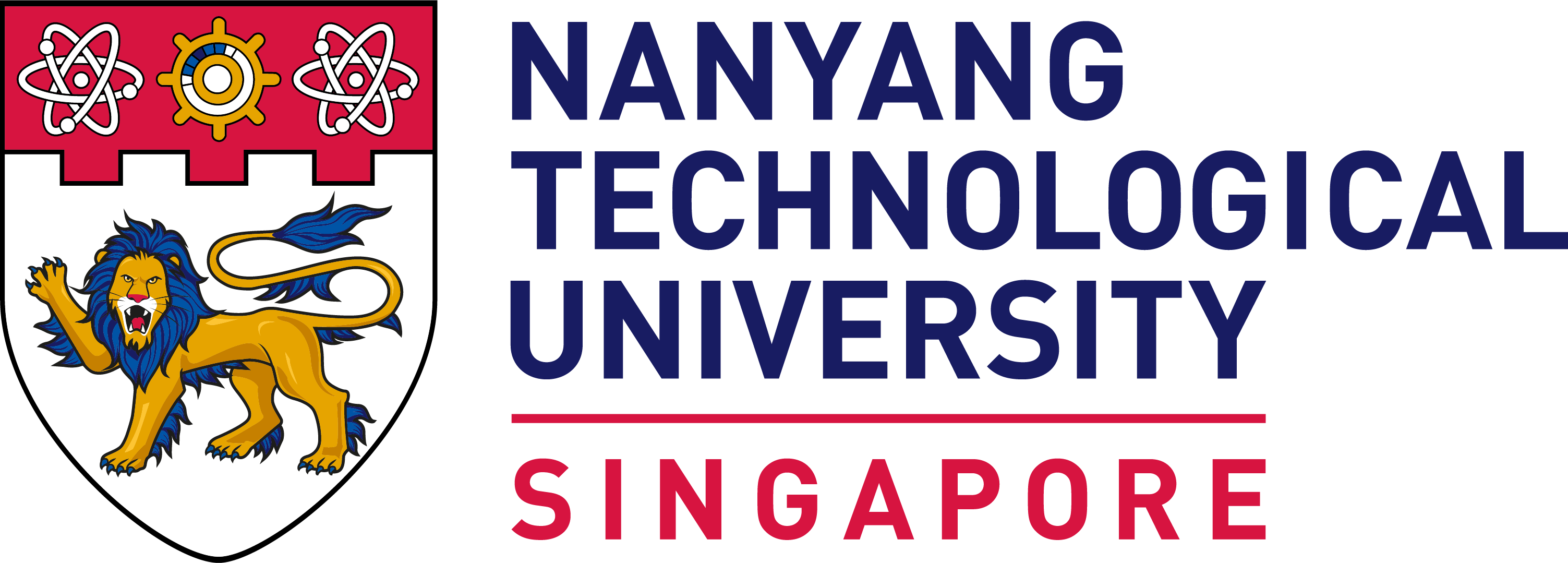}\vtwologosep\vtwologo{26pt}{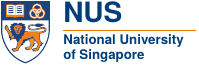}}
\date{December 2026}

\hypersetup{
  pdftitle={Simulate, Render, Measure: A Video Generation Agent That Measures Its Own Physics},
  pdfauthor={Xin Li, Yuchen Xie, Hao Jiang, Wei Chow, Jia-Wang Bian, Chau Yuen}
}

\begin{document}
\maketitle
\newcommand{\HeadOurs}{86.3}
\newcommand{\HeadBill}{55.7}
\newcommand{\HeadAstra}{94.3}\newcommand{\HeadOpus}{98.7}
\begin{abstract}
Video generators can render a convincing bouncing ball, but its motion rarely follows the prompt.
Recent agents simulate the motion first and have a generator render it, but none checks the delivered video against its simulation, and the generator can drift from it. 
We introduce \ours, an agent that also measures acceleration, period and \mbox{rebound} ratio in each generated video and reconciles them with its own simulation. 
Where the two disagree, it repairs a wrong program by simulating again, at no generator cost, and a drifted render with one more generator call.
Every delivered video comes with a physics bill that lists the requested, simulated and measured values.
To test it, we build \bench, 600 rigid-body tasks with simulated reference outcomes.
On a sealed split of 300 tasks, \ours passes \HeadOurs\% (\HeadBill\% under a verified check), while text-to-video generation reaches 1.6\% when a vision-language model picks the best of eight samples.
The verified check requires a correct program and a video whose tracked motion follows the simulation recorded in its bill.
With each of five planners, \ours passes 11.6 to 17.9 points more single-event tasks under an independent measurer than an agent that checks only the simulation. It uses 1.3 to 2.7 generator calls instead of eight. 
Verifiable outcomes also pick better renders than learned judges and train a better open planner than a judge's filter. 
\end{abstract}

\begin{figure}[!ht]
\centering
\includegraphics[width=\linewidth]{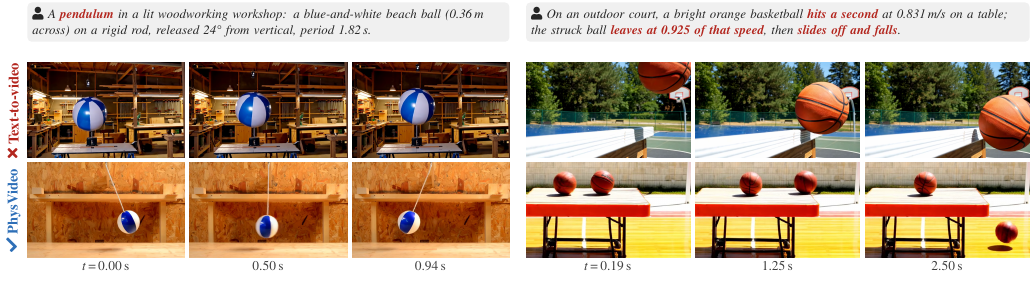}
\caption{\textbf{Two prompts written for display, outside \bench; both rows share the time stamps.} Top: the text-to-video clip the judge picks of 8 --- the ball stands on a pole, and a single ball drifts by with no collision. Bottom: \ours, with the ball swinging on its rod and a struck ball that leaves at 0.919 of the incoming speed (prompt: 0.925). Frames are cropped. Repaired episodes: appendix.}
\label{fig:teaser}
\end{figure}

\section{Introduction}
\label{sec:intro}

Ask a modern video generator for a clay ball dropped beside a workbench on Mars, rebounding to 0.514 of the previous height each time, and it will produce a clip that looks convincing.
Measure the ball in that clip, however, and it usually falls at the wrong rate, bounces too high or too often, or slows down for no reason.
Benchmarks of physical commonsense report the same gap across many generators~\cite{videophy2,phygenbench,physicsiq}, which have learned the appearance of motion but not the laws behind it.
Applications in education, previsualization and scientific illustration require videos that reproduce the intended physical motion.

A common remedy is to spend more compute at test time. Methods sample several videos and keep the best~\cite{wmreward}, or let an agent plan, generate, check and retry~\cite{physagent,newton,physrepair,phyt2v}.
Studies of resampling in language and image generation find that both strategies help only when a check can tell a correct output from a wrong one~\cite{cobbe2021verifiers,stroebl2024limits,depthbreadth}.
Current checks for physical motion either judge the plan~\cite{physagent} or ask a learned judge whether the video looks right~\cite{newton,wmreward}.
From frames alone, a vision-language model (VLM) can hardly tell whether a ball fell at $\SI{9.8}{m/s^2}$ or $\SI{3.7}{m/s^2}$. When the generator has not learned the law, more samples rarely contain one that obeys it. In our test, a Qwen3.5-397B judge shows no detectable preference above chance for the reference program's video over one that moves about as much but whose program changes one requested quantity. Our measurer scores 0.976 and an independent measurer 0.810 (0.5 is chance; \cref{sec:select}).

A simulation supplies the right answer, but agents that simulate first check only their program~\cite{physagent}, and the generator can still drift from the simulated motion. 
We therefore check every generated video against the agent's own simulation (\cref{fig:teaser}; \cref{tab:related}). 
Following simulation-driven generation~\cite{gpt4motion,physgen,physagent}, \ours (\cref{fig:method}) writes the event as a scene program and simulates it. A frozen generator then renders the video conditioned on the simulation.
The generator thus only has to render the appearance of the simulated motion.
A frozen measurer estimates the requested quantities by tracking the objects and fitting their trajectories.
The agent compares these estimates with its own simulation, which gives a physical reference for every task. Prior checks compare with a fitted motion model or a judge's impression instead~\cite{newton}.
When the two disagree, the agent separates errors in the program from videos that fail to show the simulated motion. It fixes a wrong program by simulating again at no generator cost.
The agent delivers the requested, simulated and measured values with the video as its \emph{physics bill}, which can be reproduced with the frozen measurer and simulation.

To test this approach, we build \bench, 600 rigid-body tasks (falls, throws, bounces, pendulums and collisions) with quantitative targets and simulated reference outcomes.
On a sealed split of 300 tasks, \ours passes \HeadOurs\% of the tasks (\HeadBill\% under the verified check of \cref{sec:setup}), while text-to-video generation reaches 1.6\% when a VLM judge picks the best of eight samples (\cref{sec:main}). 
With each of five planners, \ours passes 11.6 to 17.9 points more single-event tasks under an independent measurer than an agent that checks only its simulation, with 1.3 to 2.7 generator calls instead of eight (\cref{sec:recon}). 
Verifiable outcomes also train the planner.
When a 27B policy trains on its own trajectories filtered by these outcomes, it passes 8.3 to 9.7 points more test tasks under the verified check than with a VLM-judge filter~\cite{newton}. 
On hard tasks, episodes kept by measurement train a policy that passes 63.2\% under that check, against 52.2\% for episodes kept by a VLM judge (\cref{sec:train}). 
With the measurement filter on the main training pool, a 27B policy passes our measurer on 68.1\% of 120 hard tasks made after the method was fixed, 25.0 points above its start (16.4 verified; \cref{fig:traingain}b).

In summary, our contributions are:
\begin{itemize}
  \item We propose \ours, an agent that reconciles each generated video with its own simulation. It tells a wrong program from a drifted render and delivers each video with a physics bill that anyone can check. With each of five planners, it passes 11.6 to 17.9 points more single-event tasks under an independent measurer than a simulation-only agent, with 1.3 to 2.7 generator calls instead of eight. 
  \item We show that verifiable outcomes are also the better signal beyond the loop. On identical candidates, measurement keeps a passing video more often than VLM judges do, and filtering the planner's own trajectories by these outcomes trains it better than filtering with a VLM judge. 
  \item We introduce \bench, 600 rigid-body tasks with quantitative targets and simulated reference outcomes, and a video measurer that we check against the simulator's ground truth on single-event renders.
\end{itemize}

\section{Related Work}
\label{sec:related}
\TODO{Concurrent work after 2026-09-15 compared head-on; re-check every claim about other papers against their full text before submission. Ares boundary: no 3D-structure framing.}

\begin{table}[t]
  \caption{\textbf{Closest prior and concurrent work.} Sim.\ reference: simulated outcome; budget-matched: equal calls.}
  \label{tab:related}
  \centering
  \footnotesize
  \setlength{\tabcolsep}{7pt}
  \renewcommand{\arraystretch}{1.10}
  \newcommand{\y}{\ding{51}}
  \newcommand{\yo}{\textcolor{pvOurs}{\ding{51}}}
  \newcommand{\n}{\textcolor{pvBase}{--}}
  \newcommand{\q}{\ph{?}}
  \newcommand{\yp}{\ph{\ding{51}}}
  \newcommand{\np}{\ph{--}}
  \begin{tabular}{@{}F c c c c Z@{}}
    \toprule
    & Sim. & Measures & Closed & Budget- & Trained \\
    & reference & output video & loop & matched & policy \\
    \midrule
    PhysAgent~\cite{physagent} & \y & \n & \y & \n & \n \\
    NEWTON~\cite{newton} & \n & \n & \y & \n & \y \\
    PhysWeep~\cite{physweep} & \n & eval.\ only & \n & \n & \n \\
    PhysEval~\cite{physeval} & \n & eval.\ only & \n & \n & \n \\
    PhysWorldBench~\cite{physworldbench} & \y & eval.\ only & \n & \n & \n \\
    One Model~\cite{onemodeltwo} & \y & audit only & \n & \n & \n \\
    VideoCoCo~\cite{videococo} & \n & \n & \n & \n & \n \\
    VeriPhy~\cite{veriphy} & \n & \y & \n & \n & \n \\
    PhysRepair~\cite{physrepair} & \n & \y & \y & \n & \n \\
    \ourrow
    \ours & \yo & \yo & \yo & \yo & \yo \\
    \bottomrule
  \end{tabular}
\end{table}

\paragraph{Physics in video generation}
One line of work trains the generator for physics, on real or simulated videos or with rewards computed from the generated motion~\cite{newtonrewards,wisa,pisa,physisforcing}.
Another drives generation with an explicit simulation. GPT4Motion~\cite{gpt4motion} writes Blender scripts with a language model, and PhysGen~\cite{physgen} animates rigid bodies in an image with a simulator. Recent agents write physics programs and repair them before rendering~\cite{physagent,chronoagentic} or, for 4D synthesis, tune simulated force fields from trajectories tracked in rendered frames~\cite{physagent4d}.
PSIVG~\cite{psivg} puts a simulator in the generation loop.
VideoCoCo~\cite{videococo} reasons in code before generating, in one pass, and checks only a keyframed Blender preview. 
These pipelines check at most the plan or its simulation; \ours keeps the generator frozen and checks the video.

\paragraph{Evaluating physical correctness}
Benchmarks rate physical commonsense with human or learned judges~\cite{videophy2,phygenbench} or compare generated futures with real or simulated ones~\cite{physicsiq}. 
Closest to our measurer, Morpheus~\cite{morpheus} checks tracked objects against conservation laws, VeriPhy~\cite{veriphy} verifies typed physical requirements with segmentation and tracking, and PhysWeep~\cite{physweep} and PhysEval~\cite{physeval} measure requested quantities in frozen generators' videos for evaluation only. Galileo~\cite{galileo} and gradSim~\cite{gradsim} fit a simulator to an observed video to estimate object properties; we test a generated video against its own simulation. We control for motion magnitude (\cref{sec:validity}). 

\paragraph{Agents and test-time scaling for generation}
Agents that plan, generate, verify and revise have been proposed for physical video~\cite{physagent,newton}. Concurrently, PhysRepair~\cite{physrepair} has a multimodal model locate the first invalid state from tracking and depth evidence, and regenerates it from a simulated correction. Repairs are checked by re-diagnosis rather than against a simulated answer, over up to 20 repair rounds without a comparison at matched generator calls. 
PhyT2V~\cite{phyt2v} rewrites the prompt with language models before generating, without a simulator or measurement. 
Test-time scaling for video is a search over noise with learned rewards~\cite{videot1} or backtracking in time against a verifier~\cite{tbs}. GEOPHYS~\cite{geophys} scores plausibility from frame embeddings and Proprio~\cite{proprio} by how well the generator's own dynamics explain a sample; neither reads the quantities that a task asks for.
Self-correction works only with reliable external feedback~\cite{huang2024selfcorrect}, such as unit tests for code~\cite{selfdebug} or a detector checking the object layout written in an image prompt~\cite{sld}. The physics bill is such feedback for physical video: a simulator computes the answer, and our measurer reads it from the video.
NEWTON~\cite{newton} trains the planner with judge-based rewards, and Flow-GRPO~\cite{flowgrpo} trains the generator with learned ones. 
Our reward is verifiable in the sense of RLVR~\cite{tulu3,deepseekr1}.

\paragraph{Concurrent work}
In Genie~4~\cite{genie4}, Gemini reviews incoming frames in the loop to verify each step and adapts its plan, without a simulated answer to check against.
Learned selectors do not reliably recover the oracle headroom of larger pools~\cite{computevalue}. We recover it with known answers.

\section{Method}
\label{sec:method}
\begin{figure*}[t]
  \centering
  \includegraphics[width=\linewidth]{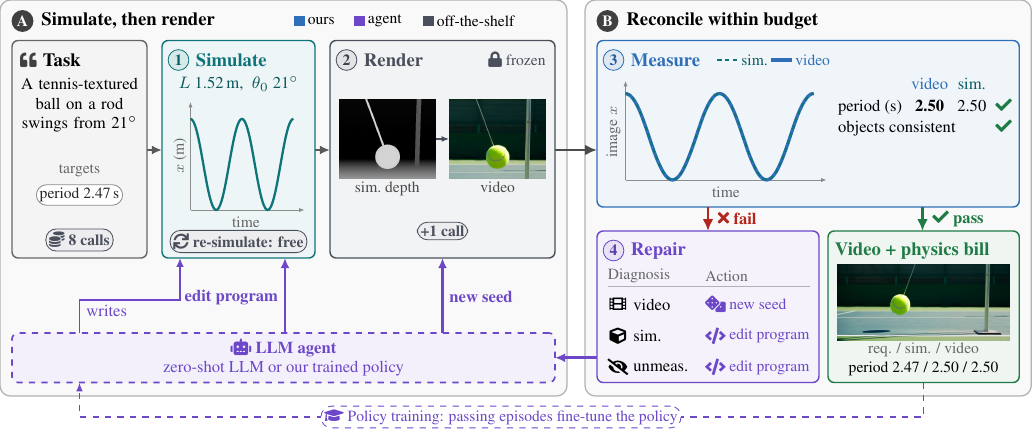}
  \caption{\textbf{The \ours loop.} Simulation gives the right answer, and the agent checks the video against it.
  In the example, a prompt written for display, the agent with the Qwen3.5-397B planner passes at the first render; a failed check goes to repair (step 4; appendix).}
  \label{fig:method}
\end{figure*}

\ours turns a request such as the one in \cref{fig:method} into a video with a measured record of its physics.

\subsection{Task and budget}
\label{sec:problem}

A task specifies a short rigid-body event in words.
It names the objects and their true sizes, and states one or two target quantities $\hat{q}_k$ that the video must show (\cref{tab:bench}).
The targets are outcomes, not program parameters: the request gives a rebound ratio, not a coefficient of restitution.
\begin{table}[t]\renewcommand{\arraystretch}{1.08}%
  \caption{\textbf{\bench tasks per split.} Targets are outcomes measured from the video; Unseen: 300 sealed tasks drawn like Test; Hard: 36 pendulum-then-collision tasks plus 40 sealed ones.}
  \label{tab:bench}
  \centering
  \footnotesize
  \setlength{\tabcolsep}{8pt}
  \begin{tabular}{@{}l l c c c@{}}
    \toprule
    Event & Targets & Cal. & Sel. & Test \\
    \midrule
    Free fall & acceleration $g$ & 20 & 29 & 48 \\
    Projectile & apex/range, flight time & 19 & 29 & 48 \\
    Bounce & rebound ratio, interval & 19 & 29 & 48 \\
    Pendulum & period & 19 & 29 & 48 \\
    Collision & speed ratio, incoming speed & 19 & 28 & 48 \\
    \midrule
    Proj., then bounce & as bounce & 24 & -- & -- \\
    Pend., then coll. & as collision & -- & 36 & -- \\
    Coll., then proj. & as collision & -- & -- & 60 \\
    \midrule
    All & & 120 & 180 & 300 \\
    \bottomrule
  \end{tabular}
\end{table}

Each task also has a reference $q^\star_k$, obtained by simulating a canonical scene program for the task. The visible target $\hat{q}_k$ is $q^\star_k$ rounded to three significant figures, and the agent never sees the canonical program (\eg its restitution coefficient).
A delivered video $v$ \emph{passes} when every target quantity measured from $v$ lies within a fixed tolerance $\epsilon_k$ of $q^\star_k$, the measurement is valid, and a consistency gate finds no vanishing, duplicated or reshaped objects.

The scarce resource is the video generator.
Every call to it counts toward a budget $b$, whether it renders a new program or the same program with a new seed; simulation, measurement and the gate are free.

\subsection{Scene program and simulation}
\label{sec:program}

The agent describes the scene in a declarative program (\emph{SceneSpec}, JSON). It lists the objects with their shape (sphere, box or cylinder), size, mass, appearance and initial state, including static props such as ramps. It also sets pairwise restitution and friction, optional pendulum constraints, gravity, the camera, and a text prompt for the video model.

PyBullet~\cite{coumans2016pybullet} executes the program at \SI{1920}{Hz} and returns trajectories, contact events and the key quantities of the task.
The key quantities are computed from the simulated trajectories by the \emph{same fitting code} that the measurer applies to the video (\cref{sec:measure}), so simulated and measured values share one estimator.
The simulator also projects every object through the program's camera and reports whether it stays in frame during measurement, its smallest apparent size, and occlusion by scenery.

\subsection{Rendering from the simulation}
\label{sec:render}

We render a depth video of the simulated scene with Blender~\cite{blender} and condition Wan2.2-Fun-A14B-Control~\cite{wan2025,videoxfun} on it together with the agent's prompt.
The generator thus sees every object's position in every frame. It can still deviate from the depth video, which we call render drift.

\def\BillRatio{0.77 & 0.7713 & 0.7734 & 0.89}
\def\BillInterval{1.35 & 1.295 & 1.297 & 0.89}
\def\BillStatus{ok}
\def\BillGate{pass}
\def\MeasTrack{(0.0000,443.6) (0.0625,440.8) (0.1250,432.5) (0.1875,419.1) (0.2500,400.1) (0.3125,375.0) (0.3750,344.2) (0.4375,307.7) (0.5000,265.6) (0.5625,217.0) (0.6250,163.0) (0.6875,104.9) (0.7500,68.9) (0.8125,124.1) (0.8750,169.5) (0.9375,214.4) (1.0000,251.9) (1.0625,281.2) (1.1250,309.0) (1.1875,328.6) (1.2500,344.1) (1.3125,350.6) (1.3750,356.3) (1.4375,355.1) (1.5000,347.5) (1.5625,333.6) (1.6250,314.4) (1.6875,289.9) (1.7500,261.3) (1.8125,225.8) (1.8750,185.0) (1.9375,138.5) (2.0000,86.5) (2.0625,77.0) (2.1250,125.7) (2.1875,166.2) (2.2500,200.9) (2.3125,229.8) (2.3750,252.7) (2.4375,269.2) (2.5000,280.9) (2.5625,286.5) (2.6250,287.5) (2.6875,282.2) (2.7500,271.0) (2.8125,254.3) (2.8750,232.1) (2.9375,206.8) (3.0000,174.9) (3.0625,137.1) (3.1250,87.8)}
\def\MeasDiam{69}
\def\MeasCam{0.0}
\def\MeasRatio{0.77}
\def\MeasInterval{1.30}
\def\MeasRtwo{0.9996}
\newsavebox{\pvBillTab}
\newcommand{\pvBillRows}{\toprule quantity & req. & sim. & meas. & conf. \\ \midrule rebound ratio & \BillRatio \\ interval (s) & \BillInterval \\ \midrule status / gate & & & \BillStatus & \BillGate \\ \bottomrule}%
\begin{figure}[t]
  \centering
  \scalebox{1.30}{\begin{minipage}{278pt}\centering
  \sbox{\pvBillTab}{\scriptsize\setlength{\tabcolsep}{2.5pt}\begin{tabular}{@{}l c c c c@{}}\pvBillRows\end{tabular}}%
  \begin{tikzpicture}[x=0.95\linewidth/100,y=1mm,
      st/.style={phbox,minimum height=10mm,text width=0.15\linewidth},
      ar/.style={-{Latex[length=1.2mm]},black!55},
      pnl/.style={anchor=south west,inner sep=0pt,draw=black!25,line width=0.3pt},
      tag/.style={font=\scriptsize,fill=white,fill opacity=0.8,text opacity=1,inner sep=0.8pt}]
    \node[font=\scriptsize\bfseries,anchor=west] at (-1,52.5) {(a) Measurer on this video};
    \node[pnl] (p1) at (0,34) {\includegraphics[width=0.22\linewidth]{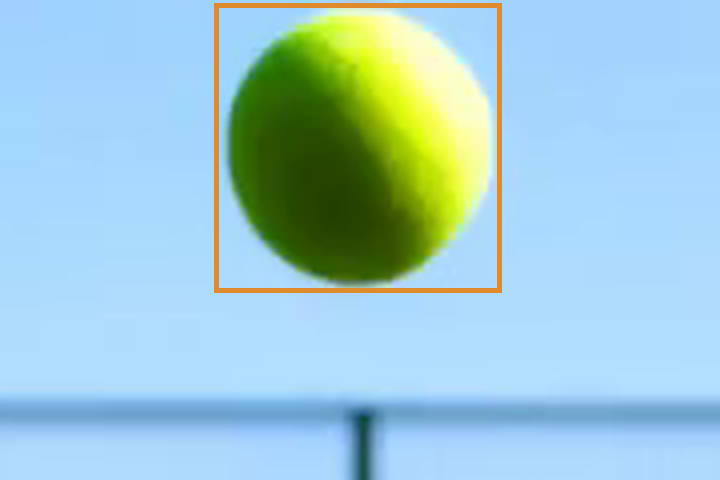}};
    \node[pnl] (p2) at (25.6,34) {\includegraphics[width=0.22\linewidth]{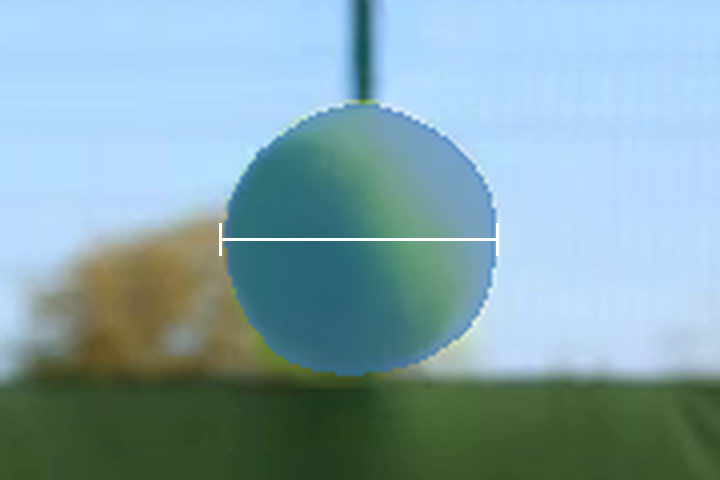}};
    \node[pnl] (p3) at (51.2,34) {\includegraphics[width=0.22\linewidth]{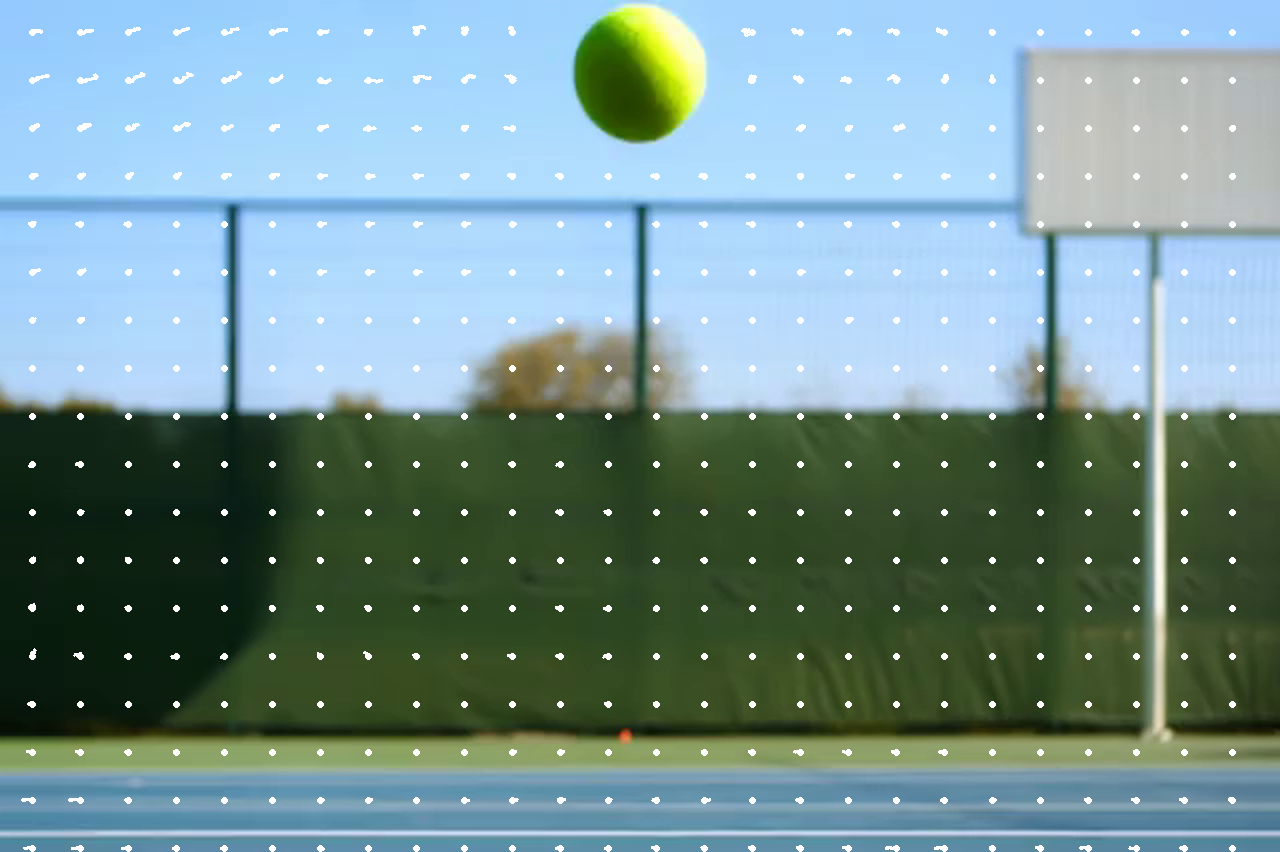}};
    \node[tag,anchor=north] at (p2.north) {\MeasDiam\,px $=$ 0.49\,m};
    \node[tag,anchor=north] at (p3.north) {camera \MeasCam\,px};
    \coordinate (p4) at (76.8,34);
    \begin{axis}[at={(p4)},anchor=south west,scale only axis,width=0.22\linewidth,height=0.1467\linewidth,
      xmin=0,xmax=3.25,ymin=40,ymax=470,ticks=none,axis line style={black!35},clip=false]
      \addplot[pvOurs,only marks,mark=*,mark size=0.55pt] coordinates {\MeasTrack};
      \node[tag,anchor=north east] at (rel axis cs:1,1) {\MeasRatio, \MeasInterval\,s};
    \end{axis}
    \foreach \x/\l in {11.6/{\fontsize{5}{5.2}\selectfont\shortstack{detect: ``large yellow\\tennis-textured ball''}},37.2/{segment + ruler},62.8/{camera check},88.4/{track + fit}}
      {\node[font=\scriptsize,anchor=north,inner sep=0pt] at (\x,33) {\l};}
    \foreach \x in {23.4,49.0,74.6} {\draw[ar] (\x-0.2,40) -- (\x+2.0,40);}
    \node[font=\scriptsize\bfseries,anchor=west] at (-1,23.2) {(b) Physics bill};
    \node[anchor=south west,inner sep=0pt] (bimg) at (0,1) {\includegraphics[height=\dimexpr(\ht\pvBillTab+\dp\pvBillTab)\relax]{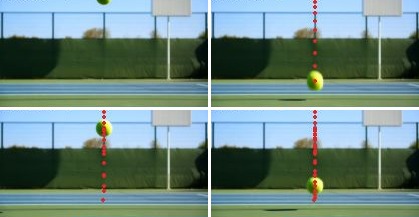}};
    \node[anchor=south east,inner sep=0pt] (tb) at (99.96,1) {\scriptsize\setlength{\tabcolsep}{2.5pt}%
      \begin{tabular*}{\dimexpr 0.9264\linewidth-(\ht\pvBillTab+\dp\pvBillTab)*419/217\relax}{@{\extracolsep{\fill}}l c c c c@{}}\pvBillRows\end{tabular*}};
  \end{tikzpicture}
  \end{minipage}}
  \caption{\textbf{Measurer and physics bill.}
  (a)~The measurer sees only the video, event type and objects; (b)~a delivered video's bill.}
  \label{fig:measure_bill}
\end{figure}

\subsection{Measuring the generated video}
\label{sec:measure}

The frozen measurer (\cref{fig:measure_bill}a) reads physical quantities from the video, using the object names and sizes in the task; it never sees the agent's program, simulation or reasoning.

\paragraph{Tracking, scale and camera}
Grounding DINO~\cite{liu2024grounding} detects each named object in the first frame, and SAM~2.1~\cite{ravi2025sam2} propagates its mask. Per frame, we keep the mask centroid and the equivalent diameter $d_\text{px}=2\sqrt{\text{area}/\pi}$, corrected by a mask bias calibrated on simulator renders.
The known diameter is the ruler: meters per pixel are the true diameter over the median $d_\text{px}$. A varying $d_\text{px}$ indicates motion in depth, so the measurer lowers the confidence.

\paragraph{Per-event fits and validity}
A parabola before landing gives the free-fall acceleration.
Linear horizontal and parabolic vertical fits give a projectile's apex-to-range ratio and flight time.
Segments split at ground contacts give the rebound ratio and the time between bounces.
A damped sinusoid gives a pendulum's period.
Linear velocity fits around the contact give a collision's speed ratio and incoming speed, and the object that moves first takes the striking role.
Each quantity carries a confidence (coverage, fit quality, scale stability).
It is \emph{unmeasurable} if coverage is below 0.8, the fit is poor, an event is missing, the object count is wrong or the camera moves over \SI{2}{px} per frame.

\paragraph{Consistency gate}
A frozen VLM, Qwen3-VL-8B~\cite{qwen3vl}, sees 16 frames and the object list, never the agent's reasoning.

\subsection{Reconciliation and the physics bill}
\label{sec:bill}

After every render the agent receives a reconciliation table (\cref{fig:measure_bill}b).
For each target it lists the requested value $\hat{q}_k$, the value $q^\text{sim}_k$ of its own simulation and the value $\tilde{q}_k$ measured from the video, with confidence, status and gate result.
With it, the agent distinguishes two gaps that would be conflated in a single score:
$\hat{q}_k$ versus $q^\text{sim}_k$ is the program's, fixable for free by re-simulating,
and $q^\text{sim}_k$ versus $\tilde{q}_k$ is the rendered video's.
An unmeasurable entry gives its reason.

The agent has three actions: simulate a program (free), render it with a seed and the default controls (one call, appendix), and finish.
Its prompt has a diagnosis rule: edit the program when the simulation misses a target or a quantity is unmeasurable, and render it again with a new seed when only the video misses (\cref{fig:method}, step 4).
The episode stops as soon as a video meets every target within tolerance, is measurable and passes the gate.
If the budget runs out first, the agent delivers its best video, ranked by
\begin{equation}
  s(v) = -\max_k e_k(\tilde{q}_k, \hat{q}_k),
  \label{eq:score}
\end{equation}
where $e_k$ is the relative error (for the rebound ratio, the absolute error rescaled to the same tolerance). Unmeasurable or gate-failing videos rank last, and ties go to the higher confidence.
Note that $s$ uses only the visible targets.
Together with the program and seed that produced the video, the final table is the video's \emph{physics bill} (\cref{fig:measure_bill}b).

\subsection{Training the policy}
\label{sec:policy}

We also train an open policy, Qwen3.5-27B~\cite{qwen35}, to write the program.
It starts from the task text alone and has the agent's three actions (\cref{sec:bill}).
It is first fine-tuned on tool-use episodes of frontier agents on training tasks, keeping episodes whose delivered video passes.
After that, the verifier that selects videos at test time becomes the training signal.
In rejection-sampling fine-tuning, we keep the policy's own passing episodes, in some rounds at most two per task (appendix). 
Learned models read the video; a program judges the physics. The consistency gate checks that the objects persist and keep their identity.
We train with a 4-step distilled version of the video model to keep episodes short, and evaluate with the full 20-step renderer. The two give the same pass decision for 90.8\% of 120 programs.

\section{Experiments}
\label{sec:experiments}
\TODO{Every number below is generated from exp/results/ into tables/ and figures/; figures over lists of numbers; tables without footnote marks (D-019).
Headline per D-084 (CLAIMS H); claim wording waits for the 10-26 decision (D-053). C3 numbers are descriptive only.
Numbers typed in the prose carry a src comment until they move into a generated macro file.
D-172/D-173: free-arm numbers (EXP-002 measure_seq, vlm_video) are attributed to the variant with control edits (research-1e 10-18 item 2) and replaced by A-locked numbers from EXP-032 sec. 1 (D-173 addenda 9-12, 31): tab:main, Sec. 4.3, Sec. 4.4, tab:checks block 1, figs. 4b / 5a and supp. (bill precision, known failures, GPU-minutes, drift split) done (W16-W20).}

\def\pvTBsplit#1,#2,#3,#4\relax#5{\expandafter\xdef\csname tb#5A\endcsname{#1}\expandafter\xdef\csname tb#5B\endcsname{#2}%
  \expandafter\xdef\csname tb#5C\endcsname{#3}\expandafter\xdef\csname tb#5D\endcsname{#4}}
\newcommand{\pvTBplot}[3]{
  \edef\pvTmp{\noexpand\addplot[#2,thick,forget plot] coordinates {(1,\csname tb#1A\endcsname) ({2+#3},\csname tb#1B\endcsname)};
    \noexpand\addplot[#2,thick,densely dashed,forget plot] coordinates {(1,\csname tb#1A\endcsname) ({2+#3},\csname tb#1C\endcsname)};
    \noexpand\addplot[#2,only marks,mark=*,mark size=1.3pt,forget plot] coordinates {(1,\csname tb#1A\endcsname)};
    \noexpand\addplot[#2,only marks,mark=o,mark size=1.7pt,thick,forget plot] coordinates {({2+#3},\csname tb#1D\endcsname)};}\pvTmp}
\newcommand{\pvSeedsPlot}[3]{
  \addplot[pvOurs,only marks,mark=#2,mark size=1.4pt,mark options={#3},error bars/.cd,y dir=both,y explicit,
    error bar style={pvOurs,line width=0.5pt},error mark options={pvOurs,mark size=1pt,rotate=90}] coordinates {#1};}
\newcommand{\figTrainBudget}{%
\begin{figure}[t]
  \centering
  \input{figures/gen/seeds031c_data}%
  \begin{tikzpicture}
    \begin{axis}[scale only axis,width=0.86\linewidth,height=1.9cm,
      xmin=0.5,xmax=6.5,ymin=-17,ymax=36,xtick={1,2,3,4,5,6},xticklabels={seed 0,1,2,3,4,all five},ytick={0,15,30},
      xlabel={Training seed (27B, harder tasks)},ylabel={Lead (points)},font=\scriptsize,ylabel shift=-3pt,
      xlabel shift=-3pt,clip=false,major tick length=2pt,
      legend style={font=\scriptsize,draw=none,fill=none,at={(0.5,1.03)},anchor=south,inner sep=0pt,
      /tikz/every even column/.append style={column sep=6pt}},legend columns=3,legend cell align=left]
      \fill[pvOurs!6] (axis cs:5.5,-17) rectangle (axis cs:6.5,36);
      \draw[pvBase,densely dotted] (axis cs:0.5,0) -- (axis cs:6.5,0);
      \expandafter\pvSeedsPlot\expandafter{\SeedsOurs}{*}{}\addlegendentry{our measurer}
      \expandafter\pvSeedsPlot\expandafter{\SeedsSecond}{square*}{fill=white}\addlegendentry{second measurer}
      \expandafter\pvSeedsPlot\expandafter{\SeedsIndep}{triangle*}{fill=white}\addlegendentry{independent (collisions)}
    \end{axis}
  \end{tikzpicture}
  \caption{\textbf{Training signal on harder tasks:} measurement filter minus simulation filter, per training seed (95\% intervals).}
  \label{fig:trainbudget}
\end{figure}}
\newcommand{\figTrainBudgetCalls}{%
\begin{figure}[t]
  \centering
  \input{figures/gen/trainbudget_data}%
  \expandafter\pvTBsplit\TrainBudgetSft\relax{Sft}\expandafter\pvTBsplit\TrainBudgetMeas\relax{Meas}%
  \expandafter\pvTBsplit\TrainBudgetSim\relax{Sim}\expandafter\pvTBsplit\TrainBudgetVlm\relax{Vlm}%
  \begin{tikzpicture}
    \begin{axis}[scale only axis,width=0.5\linewidth,height=2.8cm,xmin=0.75,xmax=2.25,ymin=38,ymax=66,xtick={1,2},
      ytick={40,50,60},clip=false,xlabel={Calls},ylabel={Pass rate (\%)},font=\scriptsize,ylabel shift=-3pt,
      xlabel shift=-3pt,major tick length=2pt,legend style={font=\scriptsize,draw=none,fill=none,at={(1.06,0.5)},
      anchor=west,inner sep=0pt},legend cell align=left,legend image post style={xscale=0.55}]
      \pvTBplot{Sft}{pvBase}{-0.05}
      \pvTBplot{Vlm}{pvVLM}{-0.017}
      \pvTBplot{Sim}{pvSim}{0.017}
      \pvTBplot{Meas}{pvOurs}{0.05}
      \addlegendimage{pvOurs,thick}\addlegendentry{measured video}
      \addlegendimage{pvSim,thick}\addlegendentry{simulation}
      \addlegendimage{pvVLM,thick}\addlegendentry{VLM judge}
      \addlegendimage{pvBase,thick}\addlegendentry{fine-tuned start}
    \end{axis}
  \end{tikzpicture}
  \caption{\textbf{One and two calls} on the selection split, by training signal. Solid: episodes and dashed: measure-and-stop, both at temperature 1; circles: greedy episodes at temperature 0.}
  \label{fig:s-calls}
\end{figure}}

\newcommand{\figQual}{%
\begin{figure}[t]
  \centering
  \begin{tikzpicture}[x=\linewidth/100,y=1mm]
    \foreach \r/\lab/\why in {0/{Program edit, then pass}/{simulation missed the target},
                              1/{New seed, then pass}/{video drifted from a correct simulation},
                              2/{Made observable}/{ball left the frame; camera moved back},
                              3/{No pass within budget}/{the bill shows why}}{
      \node[font=\scriptsize,anchor=west,inner sep=0pt] at (0,{27-\r*9.4}) {\textbf{\lab}\enspace\textcolor{black!70}{\why}};
      \foreach \c in {0,...,3}{
        \node[phbox,minimum width=0.125\linewidth,minimum height=6mm] at ({8+\c*15.2},{22.5-\r*9.4}) {};
      }
      \node[phbox,minimum width=0.31\linewidth,minimum height=6mm] at (83,{22.5-\r*9.4}) {bill};
    }
  \end{tikzpicture}
  \caption{\textbf{Reconciliation-agent episodes on fresh tasks} and their bills; four frames per video, measured trajectory overlaid.}
  \label{fig:qual}
\end{figure}}

\newcommand{\ClipBillProj}{\ClipBillFmt{Projectile}{flight time 1.37\,/\,1.369\,/\,1.365\,s}{peak height / range 0.567\,/\,0.5667\,/\,0.5673}}
\expandafter\def\csname ClipTrajProjsim\endcsname{(203.410,-334.350) (221.150,-293.790) (239.320,-256.530) (257.890,-222.740) (276.820,-192.560) (296.080,-166.140) (315.630,-143.610) (335.410,-125.060) (355.390,-110.580) (375.510,-100.260) (395.730,-94.120) (416.000,-92.220) (436.270,-94.550) (456.480,-101.100) (476.600,-111.850) (496.560,-126.730) (516.330,-145.690) (535.860,-168.610) (555.100,-195.410) (574.010,-225.960) (592.560,-260.100) (610.700,-297.700) (627.870,-333.550) (639.460,-323.130)}
\expandafter\def\csname ClipTrajProjmeas\endcsname{(204.040,-336.620) (219.660,-293.660) (237.810,-256.470) (258.780,-222.170) (277.430,-193.580) (295.310,-165.590) (315.520,-143.220) (334.600,-125.530) (355.570,-110.560) (375.750,-100.310) (397.880,-92.960) (417.070,-91.270) (436.160,-93.900) (456.360,-101.590) (477.520,-112.330) (496.920,-127.890) (516.630,-146.660) (537.370,-169.260) (554.960,-196.540) (573.800,-226.520) (592.250,-260.490) (613.130,-302.110) (628.210,-336.460) (632.680,-326.200)}
\newcommand{\ClipBillComp}{\ClipBillFmt{Collision, then projectile}{struck speed ratio 0.843\,/\,0.8382\,/\,0.834}{approach speed 1.33\,/\,1.329\,/\,1.34\,m/s}}
\expandafter\def\csname ClipTrajCompsim\endcsname{(352.360,-202.260) (352.360,-202.240) (352.360,-202.220) (352.360,-202.190) (352.360,-202.170) (352.360,-202.160) (352.360,-202.160) (366.930,-202.160) (381.740,-202.160) (396.550,-202.160) (411.340,-202.160) (426.130,-202.160) (440.910,-202.160) (455.680,-202.160) (470.450,-202.160) (485.210,-202.160) (499.950,-202.160) (514.690,-202.160) (529.400,-203.020) (543.820,-210.210) (557.710,-224.960) (570.950,-247.010) (583.420,-275.940) (595.040,-311.250) (605.750,-352.330) (615.210,-393.700) (620.050,-373.040) (624.360,-358.780)}
\expandafter\def\csname ClipTrajCompmeas\endcsname{(350.850,-203.020) (350.760,-203.050) (350.570,-203.020) (350.710,-203.110) (350.730,-203.160) (351.050,-203.140) (356.980,-203.130) (367.750,-202.590) (378.980,-202.040) (397.150,-202.620) (411.530,-203.080) (425.420,-202.330) (439.420,-202.670) (455.310,-202.610) (469.830,-202.060) (483.470,-201.500) (497.370,-201.540) (515.360,-200.960) (530.250,-204.210) (544.380,-212.060) (558.190,-224.010) (572.700,-248.140) (582.900,-277.540) (594.450,-314.450) (603.740,-357.110) (611.630,-406.950) (620.670,-374.430) (625.400,-357.100)}
\newcommand{\ClipBillBounce}{\ClipBillFmt{Bounce}{bounce height ratio 0.51\,/\,0.5103\,/\,0.5205}{rebound interval 2.02\,/\,1.986\,/\,1.985\,s}}
\expandafter\def\csname ClipTrajBouncesim\endcsname{(416.000,-69.850) (416.000,-70.570) (416.000,-72.730) (416.000,-76.320) (416.000,-81.360) (416.000,-87.840) (416.000,-95.770) (416.000,-105.160) (416.000,-116.010) (416.000,-128.340) (416.000,-142.150) (416.000,-157.470) (416.000,-174.290) (416.000,-192.640) (416.000,-212.530) (416.000,-233.990) (416.000,-257.030) (416.000,-281.660) (416.000,-307.920) (416.000,-335.840) (416.000,-365.420) (416.000,-396.710) (416.000,-429.730) (416.000,-419.380) (416.000,-396.960) (416.000,-376.160) (416.000,-356.960) (416.000,-339.340) (416.000,-323.300) (416.000,-308.810) (416.000,-295.860) (416.000,-284.440) (416.000,-274.540) (416.000,-266.150) (416.000,-259.270) (416.000,-253.880) (416.000,-249.980) (416.000,-247.580) (416.000,-246.660) (416.000,-247.230) (416.000,-249.280) (416.000,-252.820) (416.000,-257.860) (416.000,-264.390) (416.000,-272.420) (416.000,-281.960) (416.000,-293.020) (416.000,-305.610) (416.000,-319.740)}
\expandafter\def\csname ClipTrajBouncemeas\endcsname{(415.660,-70.770) (415.490,-72.020) (415.270,-74.140) (415.420,-77.650) (415.130,-82.230) (415.270,-88.620) (414.790,-96.250) (414.800,-105.410) (415.090,-116.010) (415.440,-128.490) (415.110,-142.460) (415.550,-157.320) (415.090,-173.650) (415.550,-192.580) (415.800,-212.310) (415.620,-233.000) (415.490,-254.970) (414.970,-281.670) (415.360,-306.110) (415.760,-333.850) (416.020,-364.110) (416.720,-400.600) (416.610,-431.640) (415.590,-419.240) (415.120,-397.230) (415.340,-375.540) (415.390,-357.760) (416.270,-339.920) (415.870,-323.610) (416.240,-308.320) (416.140,-295.260) (416.130,-284.940) (415.990,-275.270) (416.300,-266.580) (416.780,-259.550) (416.590,-254.020) (416.920,-249.700) (416.360,-246.560) (416.570,-245.190) (416.270,-245.250) (416.540,-246.800) (416.390,-250.240) (416.070,-254.970) (415.990,-261.360) (415.970,-268.890) (415.870,-278.840) (415.380,-290.290) (415.620,-302.670) (415.740,-317.830)}
\newcommand{\ClipBillFmt}[3]{\begin{tabular}[b]{@{}l@{\enspace}l@{}}\textbf{#1} & #2;\\ & #3\end{tabular}}
\newcommand{\clipRow}[1]{%
  \makebox[\linewidth][l]{\scriptsize\renewcommand{\arraystretch}{0.85}\csname ClipBill#1\endcsname}\\[0.3pt]
  \begin{tikzpicture}
    \node[anchor=north west,inner sep=0pt] (img) at (0,0) {\includegraphics[width=0.655\linewidth]{figures/gen/clips/#1.jpg}};
    \begin{axis}[pvaxis,at={(img.north east)},anchor=north west,xshift=1.2mm,scale only axis,
      width=0.315\linewidth,height=0.181\linewidth,ticks=none,xmin=0,xmax=832,ymin=-480,ymax=0]
      \edef\clipplot{\noexpand\addplot[pvOurs!55,line width=1.8pt] coordinates {\csname ClipTraj#1meas\endcsname};}\clipplot
      \edef\clipplot{\noexpand\addplot[pvSim,densely dashed,line width=0.7pt] coordinates {\csname ClipTraj#1sim\endcsname};}\clipplot
    \end{axis}
  \end{tikzpicture}}

\newcommand{\pvShowCell}[1]{\includegraphics[width=0.2094\linewidth,height=60.2pt]{figures/gen/showcase/#1}}
\newcommand{\figClips}{%
\begin{figure*}[t]
  \centering\scriptsize\setlength{\tabcolsep}{3pt}
  \resizebox{\linewidth}{!}{\begin{tabular}{@{}c cccc@{}}
    & \textbf{Pendulum} & \textbf{Collision} & \textbf{Collision, then projectile} & \textbf{Bounce} \\
    \rotatebox{90}{\makebox[60.2pt][c]{T2V}} & \pvShowCell{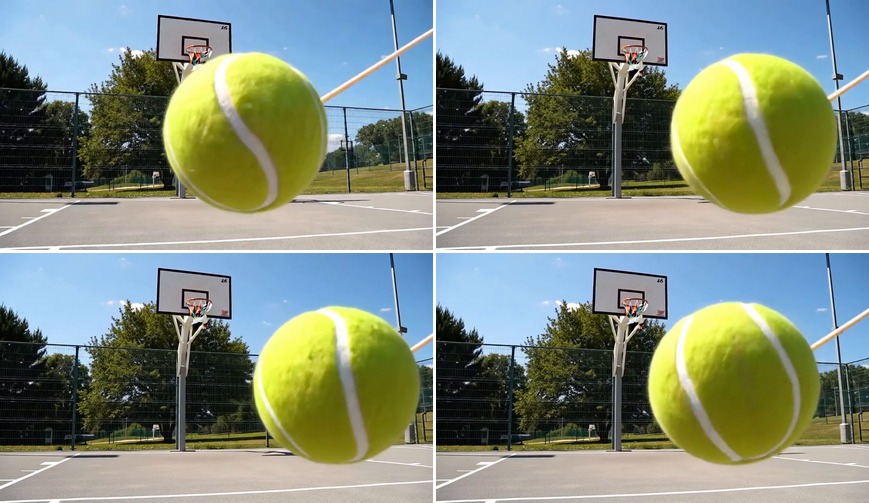} & \pvShowCell{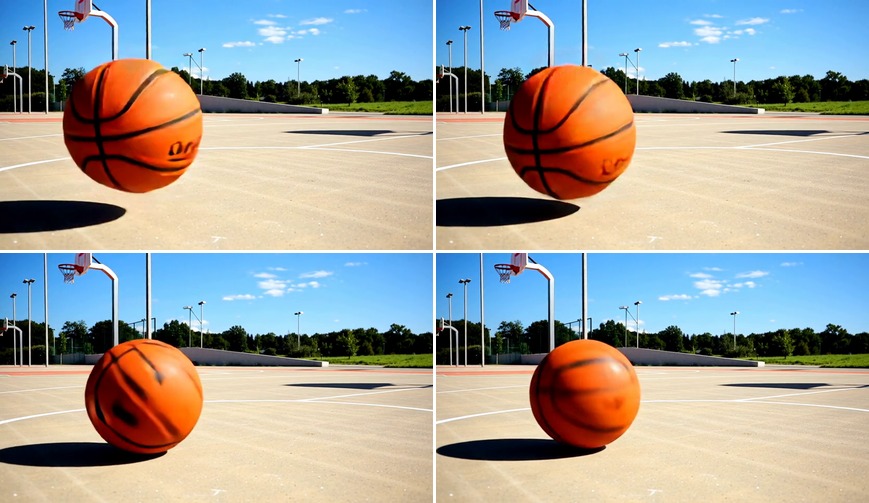} & \pvShowCell{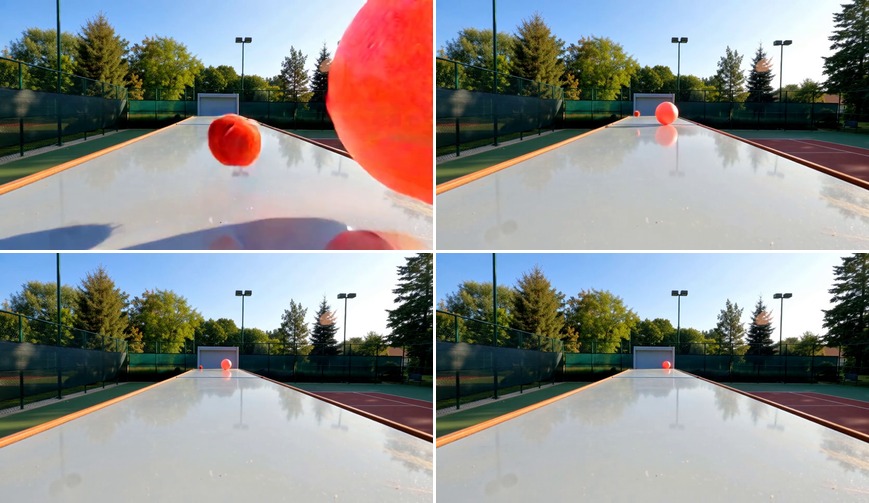} & \pvShowCell{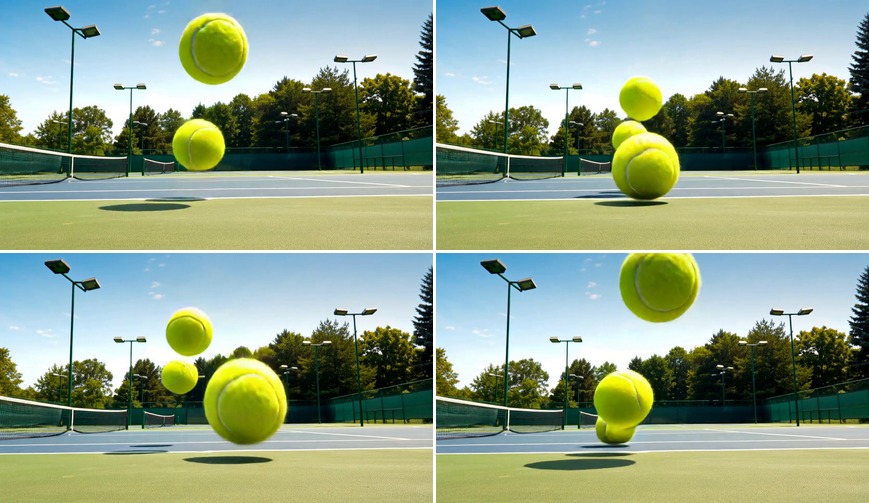} \\[-.5pt]
    \rotatebox{90}{\makebox[60.2pt][c]{\textbf{Ours}}} & \pvShowCell{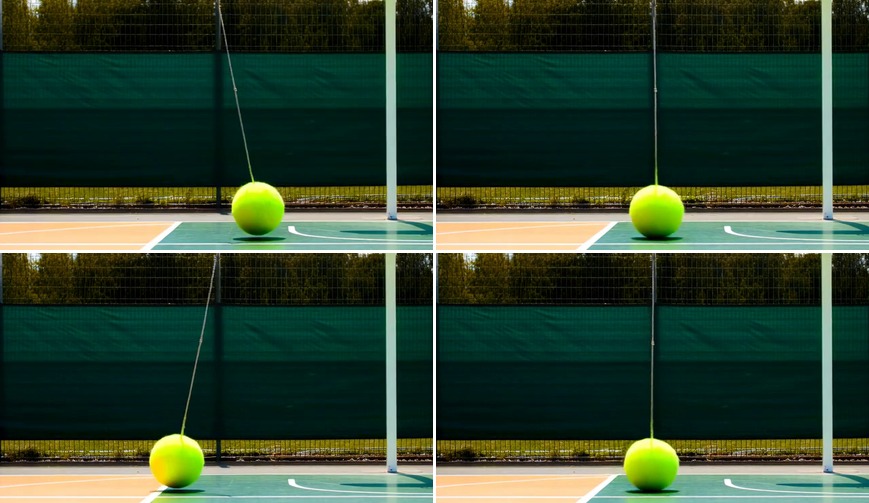} & \pvShowCell{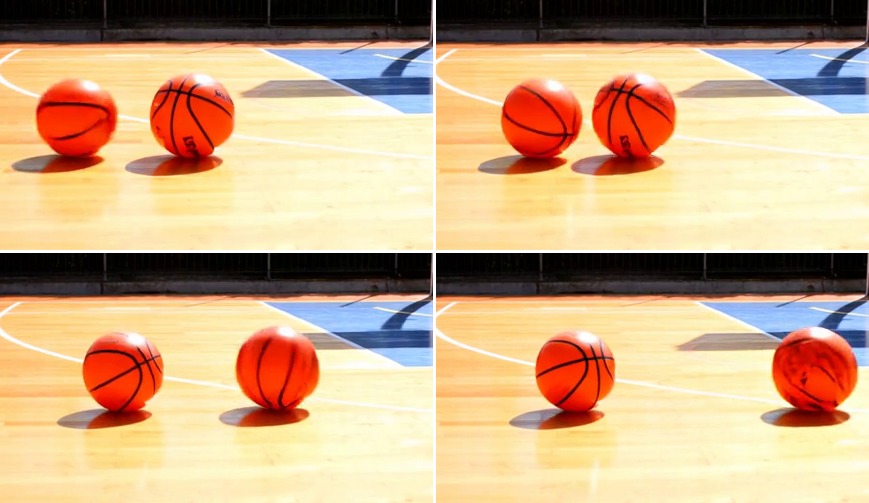} & \pvShowCell{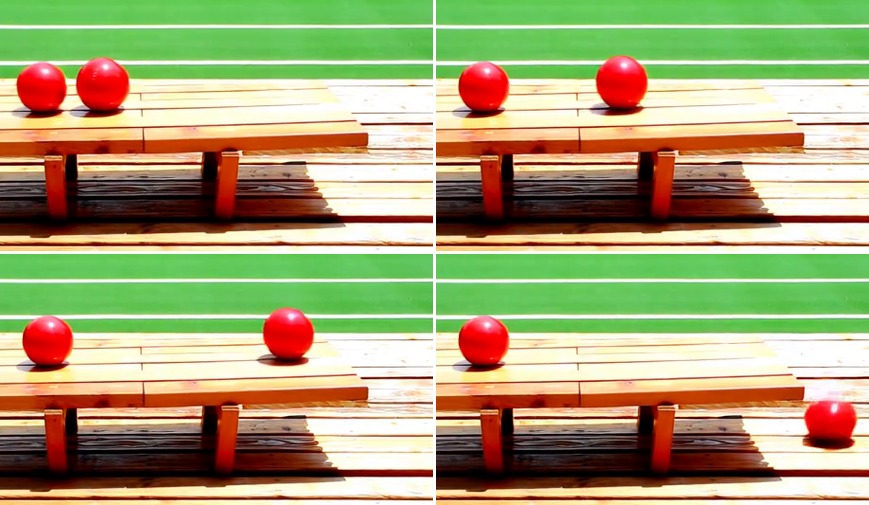} & \pvShowCell{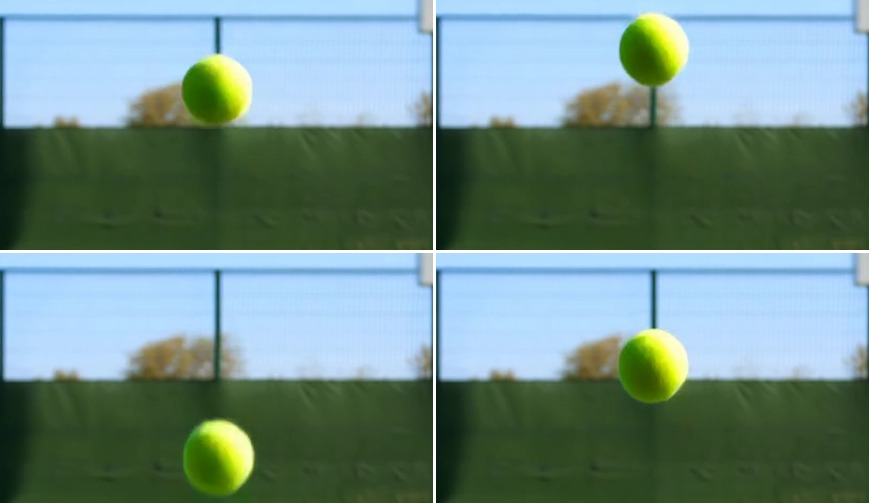} \\[-.5pt]
    & \shortstack{period 2.36\,s\\ (2.35)} & \shortstack{approach speed\\ 1.05\,m/s (1.04)} & \shortstack{approach speed\\ 0.87\,m/s (0.84)} & \shortstack{rebound 0.77\\ of prev.\ (0.77)} \\
  \end{tabular}}
  \caption{\textbf{Four prompts written for display,} outside \bench. Four frames per cell, in reading order; each row is cropped to its own clip. Top: text-to-video, the judge's pick of 8; bottom: ours, with what we measure in it below (the prompt's value in brackets).}
  \label{fig:clips}
\end{figure*}}

\newcommand{\figMethods}{%
\begin{figure*}[t]
  \centering\scriptsize\setlength{\tabcolsep}{1pt}
  \resizebox{\linewidth}{!}{\begin{tabular}{@{}c cccc@{}}
    & \textbf{Collision, then fall} & \textbf{Collision} & \textbf{Projectile} & \textbf{Free fall} \\
    \rotatebox{90}{\makebox[0.616in][c]{T2V}} & \includegraphics[width=0.2094\linewidth]{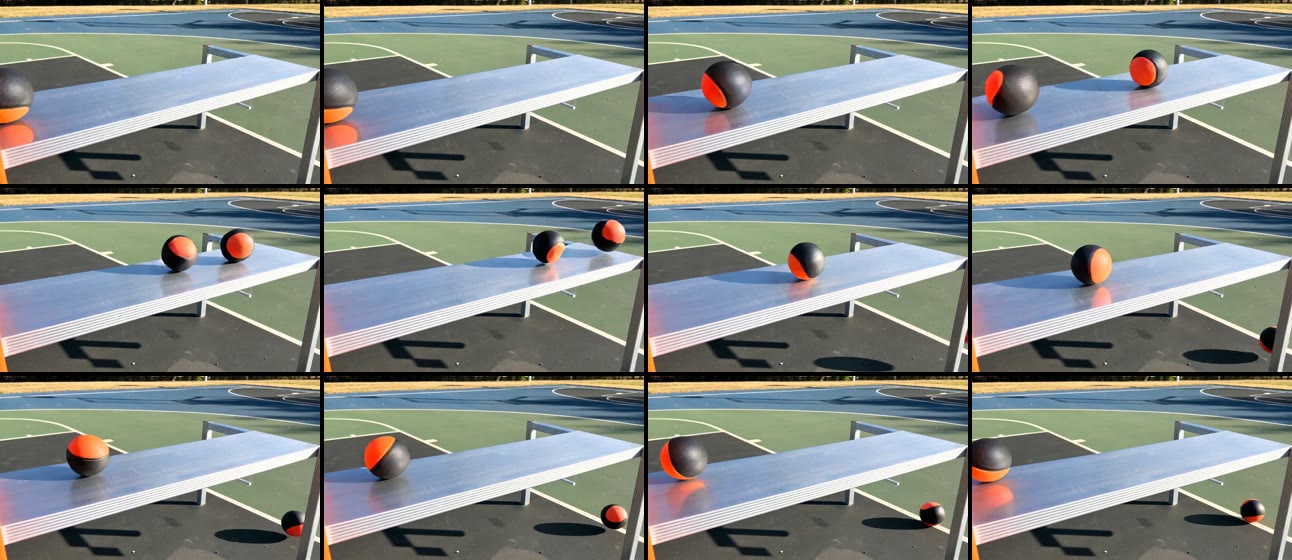} & \includegraphics[width=0.2094\linewidth]{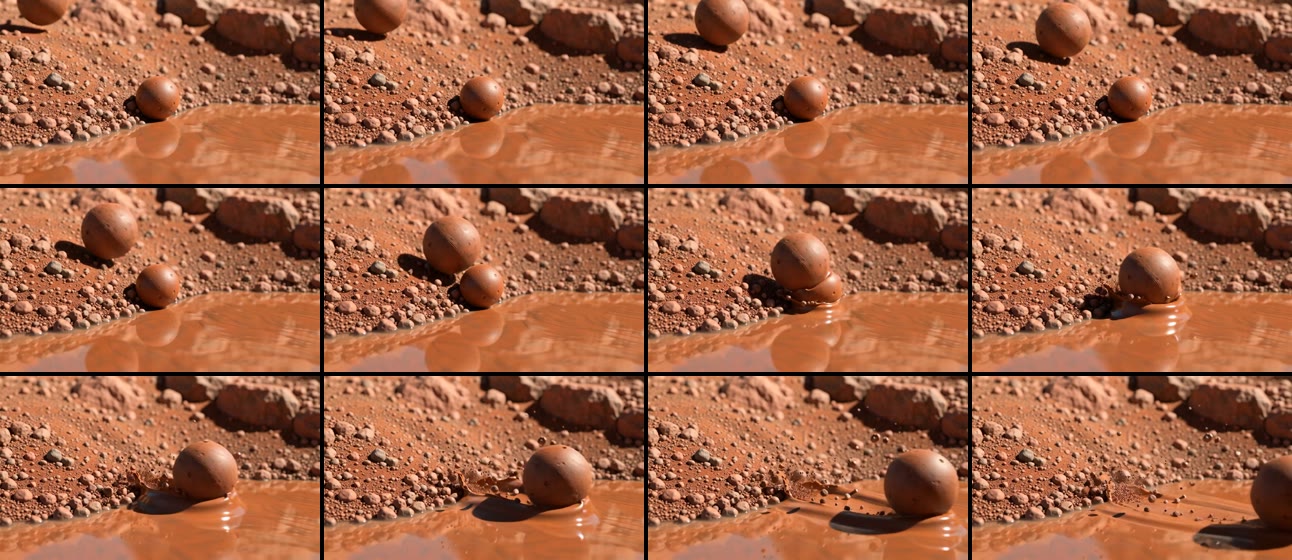} & \includegraphics[width=0.2094\linewidth]{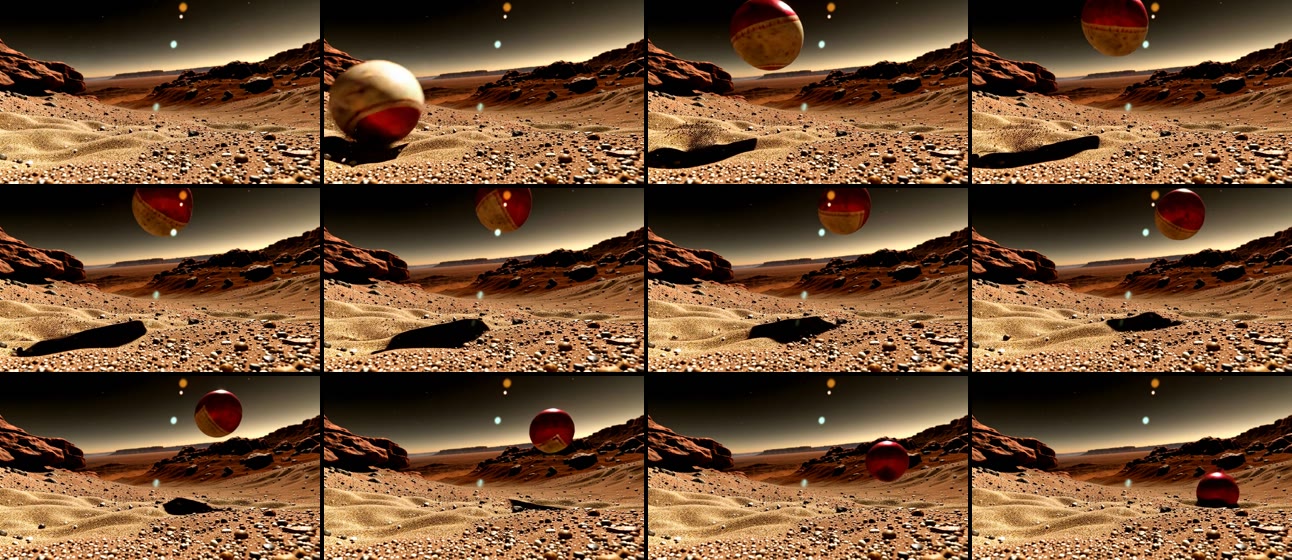} & \includegraphics[width=0.2094\linewidth]{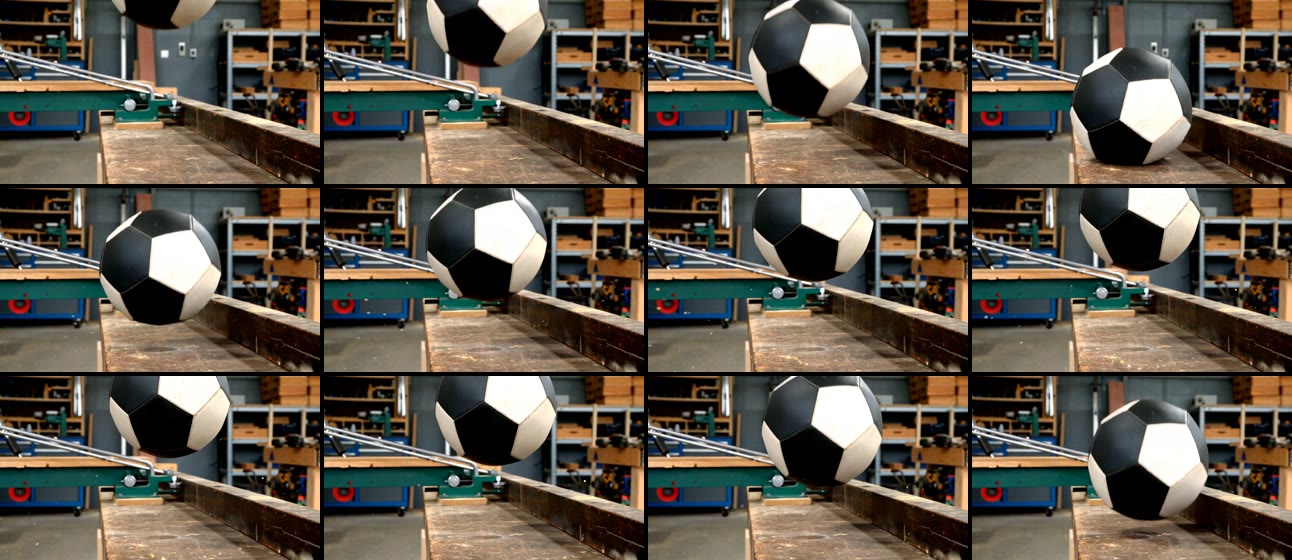} \\[-.5pt]
    \rotatebox{90}{\makebox[0.616in][c]{\textbf{Ours}}} & \includegraphics[width=0.2094\linewidth]{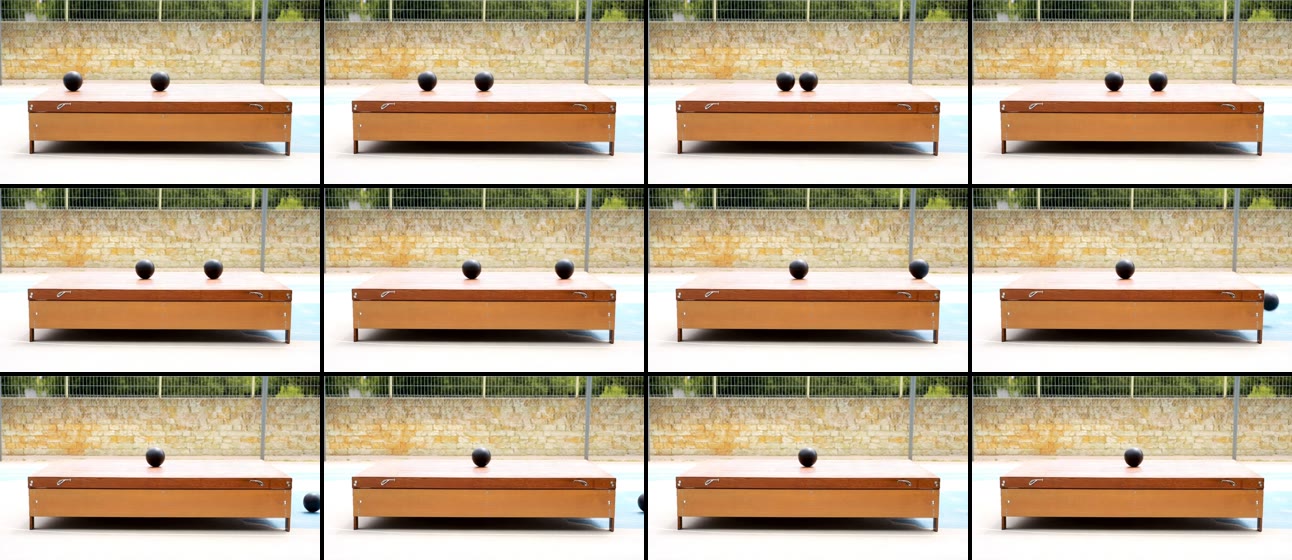} & \includegraphics[width=0.2094\linewidth]{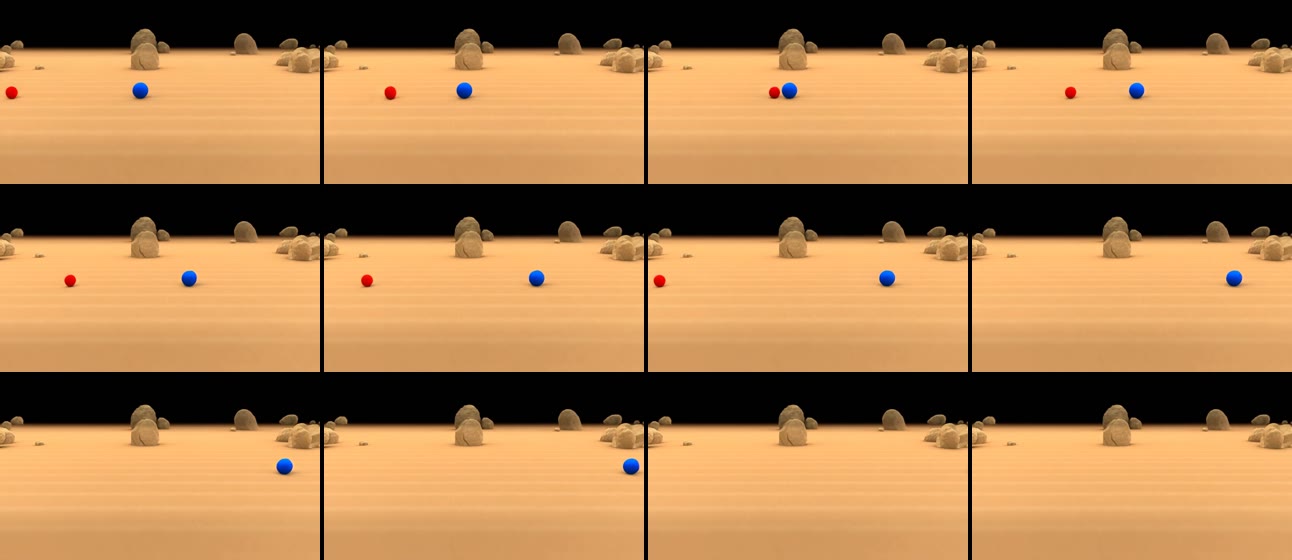} & \includegraphics[width=0.2094\linewidth]{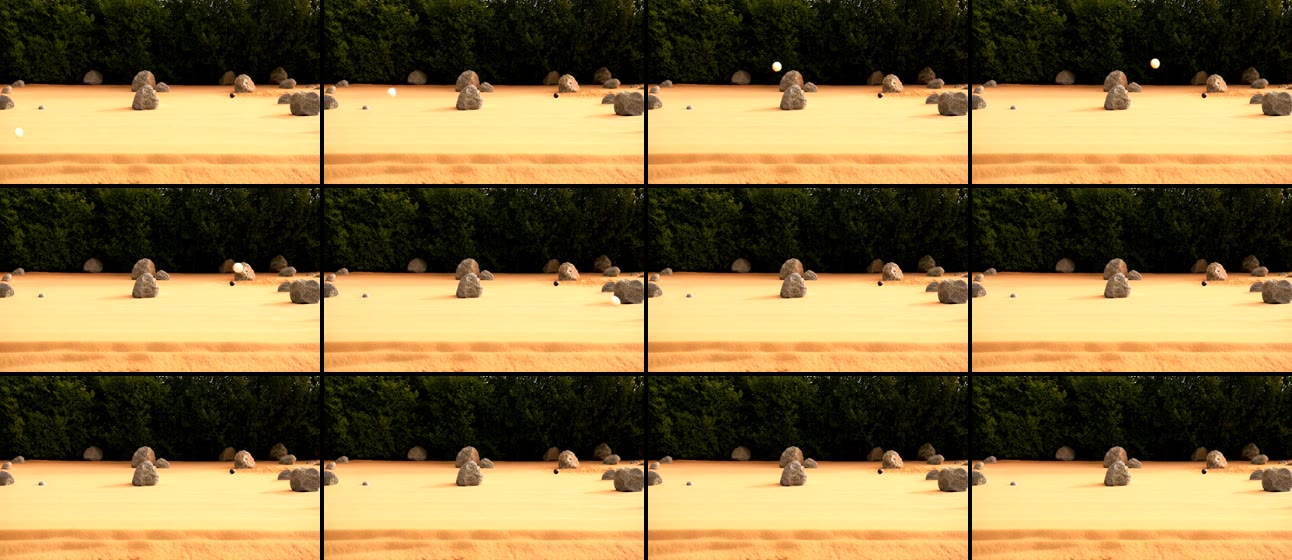} & \includegraphics[width=0.2094\linewidth]{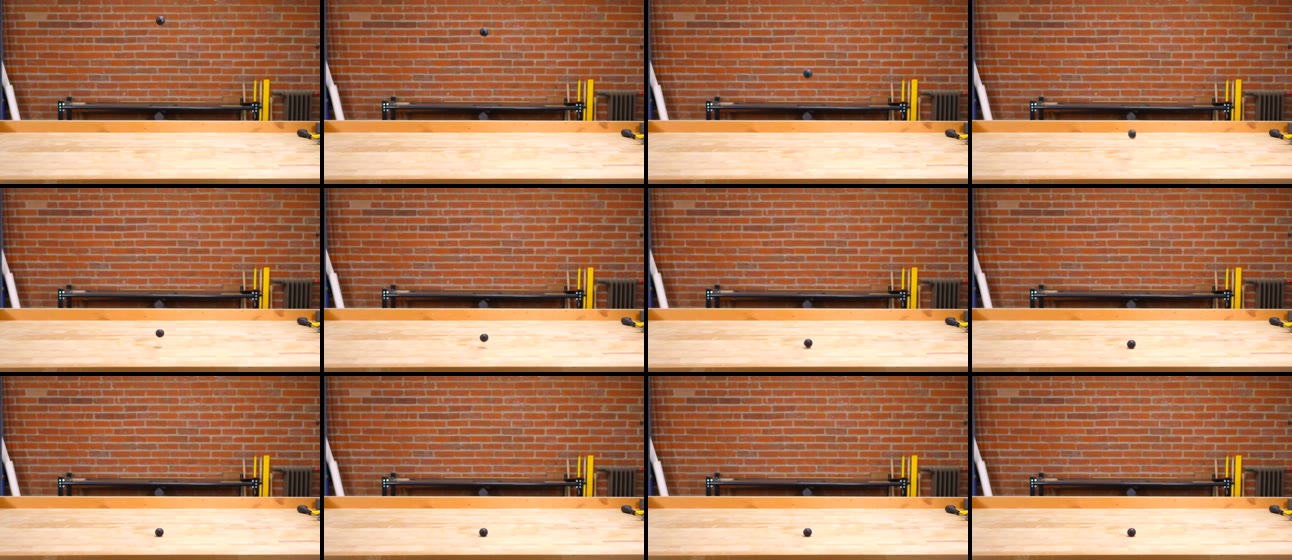} \\[-.5pt]
    & \shortstack{ratio 0.897 (0.904),\\ 1.256 (1.20)\,m/s} & \shortstack{ratio 0.458 (0.458),\\ 2.005 (2.226)\,m/s} & \shortstack{height/range 0.237 (0.241),\\ 2.445 (2.446)\,s} & \shortstack{$g$ 4.64 (4.78)\\ m/s$^2$} \\
  \end{tabular}}
  \caption{\textbf{Four test tasks, two methods.} Only our videos pass our measurer (bottom: measured, reference in parentheses); VideoCoCo ran the same four tasks and none of its videos is shown (see the text).}
  \label{fig:s-methods}
\end{figure*}}

\newcommand{\figClipsSupp}{%
\begin{figure}[t]
  \centering\scriptsize
  \clipRow{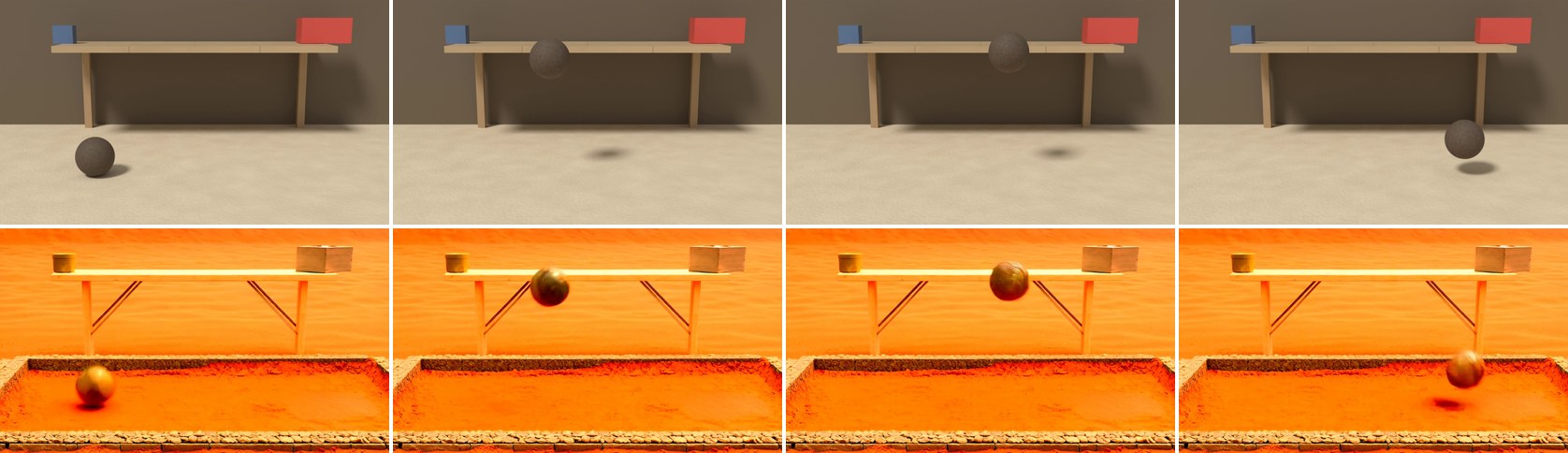}\\[1pt]
  \clipRow{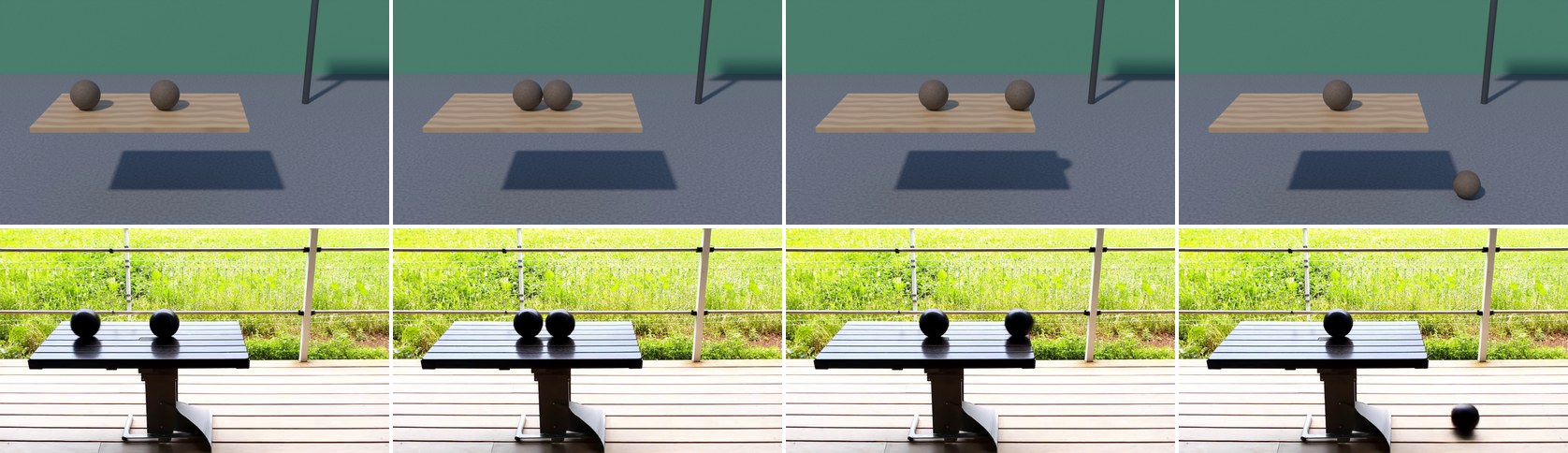}\\[1pt]
  \clipRow{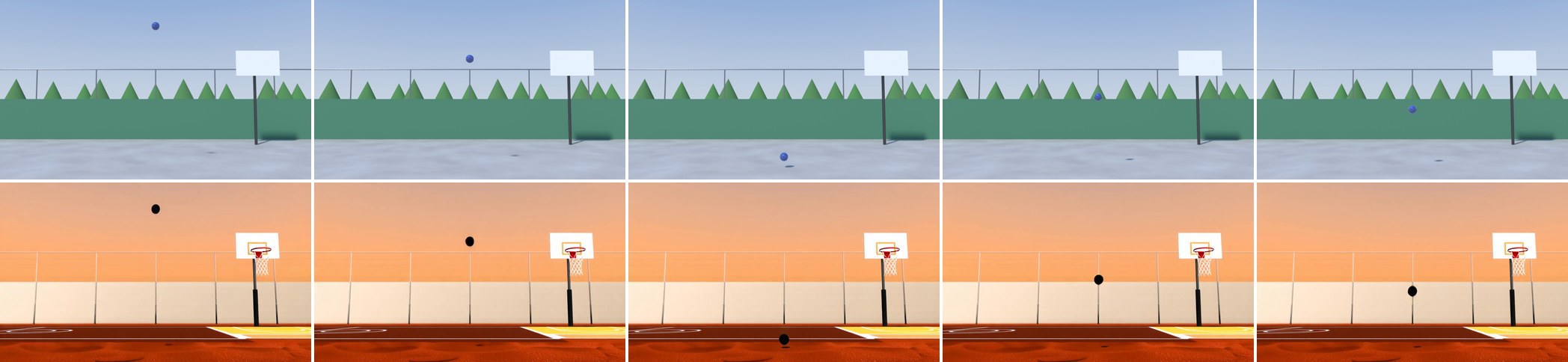}
  \caption{\textbf{Delivered videos on unseen tasks} (bottom), simulation (top). Solid\,/\,dashed: measured\,/\,simulated path; values: set\,/\,simulated\,/\,measured.}
  \label{fig:s-clips}
\end{figure}}

\newcommand{\figGap}{%
\begin{figure}[t]
  \centering
  \begin{tikzpicture}
    \begin{axis}[phaxis,name=g1,width=0.52\linewidth,height=4.2cm,xmin=-0.5,xmax=0.5,ymin=-0.5,ymax=0.5,
      xlabel={program error $(q^\text{sim}-\hat q)/\hat q$},ylabel={render error $(\tilde q-q^\text{sim})/q^\text{sim}$},
      title={Reconciliation agent}]
      \draw[pvPending,densely dotted] (axis cs:-0.1,-0.1) rectangle (axis cs:0.1,0.1);
    \end{axis}
  \end{tikzpicture}
  \caption{\textbf{Where the remaining error comes from.}
  Each delivered video is placed by its program error (simulated versus requested value) and its render error (measured versus simulated value); dotted box: $\pm$10\% on both axes.}
  \label{fig:gap}
\end{figure}}

\def\pvFiveA#1,#2,#3,#4,#5\relax{#1}\def\pvFiveB#1,#2,#3,#4,#5\relax{#2}\def\pvFiveC#1,#2,#3,#4,#5\relax{#3}
\def\pvFiveD#1,#2,#3,#4,#5\relax{#4}\def\pvFiveE#1,#2,#3,#4,#5\relax{#5}
\def\pvFourA#1,#2,#3,#4\relax{#1}\def\pvFourB#1,#2,#3,#4\relax{#2}\def\pvFourC#1,#2,#3,#4\relax{#3}\def\pvFourD#1,#2,#3,#4\relax{#4}
\def\pvSelBar#1,#2,#3,#4,#5\relax#6{\expandafter\xdef\csname sb#6A\endcsname{#1}\expandafter\xdef\csname sb#6B\endcsname{#2}%
  \expandafter\xdef\csname sb#6C\endcsname{#3}\expandafter\xdef\csname sb#6D\endcsname{#4}\expandafter\xdef\csname sb#6E\endcsname{#5}}
\newlength{\pvVerNameW}\newlength{\pvVerSeesW}\newlength{\pvVerTmpW}\newlength{\pvVerShift}
\newcommand{\pvVerWide}[2]{\settowidth{\pvVerTmpW}{\scriptsize #2}\ifdim\pvVerTmpW>#1\setlength{#1}{\pvVerTmpW}\fi}
\newcommand{\pvVer}[2]{\makebox[\pvVerNameW][l]{#1}\hspace{3pt}\makebox[\pvVerSeesW][l]{\textcolor{black!70}{#2}}}
\newcommand{\pvResWa}{0.235\linewidth}\newcommand{\pvResWb}{0.245\linewidth}\newcommand{\pvResH}{2.05cm}
\newcommand{\figResults}{%
\begin{figure*}[t]
  \centering
  \input{figures/gen/budget_data}%
  \input{figures/gen/select_curve}%
  \input{figures/gen/select_bars}%
  \input{tables/gen/select_rows}
  \input{figures/gen/select_cond}
  \foreach \k in {Rnd,Qwen,Gpt,Geo,SOne,STwo,SThree,Meas}{%
    \expandafter\expandafter\expandafter\pvSelBar\csname SelBar\k\endcsname\relax{\k}}%
  \setlength{\pvVerNameW}{0pt}\setlength{\pvVerSeesW}{0pt}%
  \pvVerWide\pvVerNameW{Random}\pvVerWide\pvVerNameW{VLM (397B)}\pvVerWide\pvVerNameW{VLM (GPT-6.1)}\pvVerWide\pvVerNameW{GEOPHYS}%
  \pvVerWide\pvVerNameW{S1: sim.\ check}\pvVerWide\pvVerNameW{S2: VLM vs.\ sim.}\pvVerWide\pvVerNameW{S3: S1, then S2}\pvVerWide\pvVerNameW{Measurement}%
  \pvVerWide\pvVerSeesW{nothing}\pvVerWide\pvVerSeesW{targets, video}\pvVerWide\pvVerSeesW{video}\pvVerWide\pvVerSeesW{targets, sim.}%
  \pvVerWide\pvVerSeesW{targets, sim., video}\pvVerWide\pvVerSeesW{targets, measured video}%
  \setlength{\pvVerShift}{\dimexpr\pvVerNameW+\pvVerSeesW+3pt+0.75cm\relax}
  \resizebox{\linewidth}{!}{\begin{tikzpicture}
    \begin{axis}[pvaxis,name=pa,scale only axis,width=\pvResWa,height=\pvResH,xmode=log,log basis x=2,
      xmin=0.85,xmax=19,xtick={1,2,4,8,16},xticklabels={1,2,4,8,16},ymin=0,ymax=100,ytick={0,20,...,100},
      xlabel={Generator calls per task ($b$)},ylabel={Pass rate (\%)},title={(a) Best of $b$, same candidates},
      legend to name=pvSelLegend,legend columns=3,legend style={font=\scriptsize,draw=none,/tikz/every even column/.append style={column sep=5pt}},legend cell align=left]
      \addplot[pvOurs,thick,mark=*,mark size=1.1pt] coordinates {\BudgetCtl};
      \addlegendentry{Measurement (= oracle)}
      \addplot[pvVLM,thick,mark=triangle*,mark size=1.4pt] coordinates {\SelCurveCtlVlm};
      \addlegendentry{VLM (Qwen3.5-397B)}
      \addplot[pvVLM,thick,densely dashed,mark=triangle,mark size=1.4pt] coordinates {\SelCurveCtlGpt};
      \addlegendentry{VLM (GPT-6.1)}
      \addplot[pvBase,thick,dashed,mark=diamond*,mark size=1.3pt] coordinates {\SelCurveCtlGeo};
      \addlegendentry{GEOPHYS}
      \addplot[pvSim,thick,mark=o,mark size=1.2pt] coordinates {\SelCurveCtlSThree};
      \addlegendentry{S3: S1, then S2}
      \addplot[pvBase,thin,dotted] coordinates {\SelCurveCtlRnd};
      \addlegendentry{Random}
    \end{axis}
    \begin{axis}[pvaxis,name=pc,at={(pa.east)},anchor=west,xshift=\pvVerShift,scale only axis,width=\pvResWb,height=\pvResH,
      xbar stacked,bar width=5pt,xmin=0,xmax=100,xtick={0,25,50,75,100},ytick={1,...,8},
      yticklabels={{\pvVer{Random}{nothing}},{\pvVer{VLM (397B)}{targets, video}},{\pvVer{VLM (GPT-6.1)}{targets, video}},{\pvVer{GEOPHYS}{video}},
        {\pvVer{S1: sim.\ check}{targets, sim.}},{\pvVer{S2: VLM vs.\ sim.}{targets, sim., video}},{\pvVer{S3: S1, then S2}{targets, sim., video}},
        {\pvVer{Measurement}{targets, measured video}}},
      y dir=reverse,ymin=0.4,ymax=8.6,xlabel={Kept videos at $b=8$ (\%)},title={(b) What each verifier sees and keeps},
      legend to name=pvBarLegend,legend columns=2,legend style={font=\scriptsize,draw=none,/tikz/every even column/.append style={column sep=4pt}},legend cell align=left]
      \addplot[fill=pvBase,draw=white,line width=0.2pt,forget plot] coordinates {(\sbRndA,1) (0,2) (0,3) (\sbGeoA,4) (0,5) (0,6) (0,7) (0,8)};
      \addplot[fill=pvVLM,draw=white,line width=0.2pt,forget plot] coordinates {(0,1) (\sbQwenA,2) (\sbGptA,3) (0,4) (0,5) (0,6) (0,7) (0,8)};
      \addplot[fill=pvSim,draw=white,line width=0.2pt,forget plot] coordinates {(0,1) (0,2) (0,3) (0,4) (\sbSOneA,5) (\sbSTwoA,6) (\sbSThreeA,7) (0,8)};
      \addplot[fill=pvOurs,draw=white,line width=0.2pt,forget plot] coordinates {(0,1) (0,2) (0,3) (0,4) (0,5) (0,6) (0,7) (\sbMeasA,8)};
      \addlegendimage{area legend,fill=black!80,draw=none}\addlegendentry{pass (verifier color)}
      \addplot[fill=black!40,draw=white,line width=0.2pt] coordinates {(\sbRndB,1) (\sbQwenB,2) (\sbGptB,3) (\sbGeoB,4) (\sbSOneB,5) (\sbSTwoB,6) (\sbSThreeB,7) (\sbMeasB,8)};\addlegendentry{out of tol.}
      \addplot[fill=black!15,draw=white,line width=0.2pt] coordinates {(\sbRndC,1) (\sbQwenC,2) (\sbGptC,3) (\sbGeoC,4) (\sbSOneC,5) (\sbSTwoC,6) (\sbSThreeC,7) (\sbMeasC,8)};\addlegendentry{unmeasurable}
      \addplot[fill=white,draw=black!45,line width=0.3pt] coordinates {(\sbRndD,1) (\sbQwenD,2) (\sbGptD,3) (\sbGeoD,4) (\sbSOneD,5) (\sbSTwoD,6) (\sbSThreeD,7) (\sbMeasD,8)};\addlegendentry{gate fail}
      \addlegendimage{only marks,mark=diamond*,mark size=2pt,mark options={fill=white,draw=black,line width=0.55pt}}\addlegendentry{pass, indep.\ measurer}
      \addlegendimage{only marks,mark=|,mark size=2.6pt,mark options={draw=black,line width=0.9pt}}\addlegendentry{same, measurable only}
    \end{axis}
    \begin{axis}[pvaxis,at={(pc.south west)},anchor=south west,scale only axis,width=\pvResWb,height=\pvResH,hide axis,
      xmin=0,xmax=100,ymin=0.4,ymax=8.6,y dir=reverse]
      \addplot[only marks,mark=|,mark size=2.6pt,mark options={draw=black,line width=0.9pt}] coordinates {(\sbRndF,1) (\sbQwenF,2) (\sbGptF,3) (\sbGeoF,4) (\sbSOneF,5) (\sbSTwoF,6) (\sbSThreeF,7) (\sbMeasF,8)};
      \addplot[only marks,mark=diamond*,mark size=2pt,mark options={fill=white,draw=black,line width=0.55pt}] coordinates {(\sbRndE,1) (\sbQwenE,2) (\sbGptE,3) (\sbGeoE,4) (\sbSOneE,5) (\sbSTwoE,6) (\sbSThreeE,7) (\sbMeasE,8)};
    \end{axis}
    \node[anchor=north west] at ([yshift=1pt]pa.outer south west) {\pgfplotslegendfromname{pvSelLegend}};
    \path (pa.outer south -| pc.south) ++(0,1pt) node[anchor=north] {\pgfplotslegendfromname{pvBarLegend}};
  \end{tikzpicture}}
  \caption{\textbf{Same generator, different verifier}.
  (a)~Best of $b$ from a pool of 16; (b)~kept videos at $b = 8$ and what each verifier sees (diamonds: independent measurer; ticks: same, measurable only).}
  \label{fig:results}
\end{figure*}}

\newcommand{\figStopEarly}{%
\begin{figure}[t]
  \centering
  \input{figures/gen/budget_data}%
  \begin{tikzpicture}
    \begin{axis}[pvaxis,width=0.8\linewidth,height=4.2cm,xmode=log,log basis x=2,
      xmin=1.5,xmax=10,xtick={2,4,8},xticklabels={2,4,8},ymin=0,ymax=100,ytick={0,20,...,100},
      xlabel={Generator calls spent per task},ylabel={Pass rate (\%)},
      legend columns=2,legend style={font=\scriptsize,draw=none,fill=none,at={(0.5,-0.36)},anchor=north,
      /tikz/every even column/.append style={column sep=5pt}},legend cell align=left]
      \addplot[pvOurs!45,thick,densely dashed,mark=*,mark size=0.8pt] coordinates {\BudgetCtl};
      \addlegendentry{best of $b$ (measurement)}
      \addplot[black!80,thick,mark=x,mark size=1.6pt] coordinates {\BudgetStopRnd};
      \addlegendentry{measure and stop, random order}
      \addplot[black!45,thick,mark=+,mark size=1.6pt] coordinates {\BudgetStopSOne};
      \addlegendentry{measure and stop, S1 order}
      \addplot[only marks,forget plot,pvOurs,mark=square*,mark size=1.9pt,mark options={draw=black,line width=0.3pt},error bars/.cd,y dir=both,y explicit] coordinates {\BudgetRecLocked};
      \addplot[only marks,forget plot,pvSim,mark=square*,mark size=1.9pt,mark options={draw=black,line width=0.3pt},error bars/.cd,y dir=both,y explicit] coordinates {\BudgetSim};
      \addplot[only marks,forget plot,pvVLM,mark=square*,mark size=1.9pt,mark options={draw=black,line width=0.3pt},error bars/.cd,y dir=both,y explicit] coordinates {\BudgetVlmLocked};
      \addlegendimage{only marks,pvOurs,mark=square*,mark size=1.9pt,mark options={draw=black,line width=0.3pt}}\addlegendentry{Reconciliation agent}
      \addlegendimage{only marks,pvSim,mark=square*,mark size=1.9pt,mark options={draw=black,line width=0.3pt}}\addlegendentry{Simulation-only agent}
      \addlegendimage{only marks,pvVLM,mark=square*,mark size=1.9pt,mark options={draw=black,line width=0.3pt}}\addlegendentry{Video-VLM agent}
    \end{axis}
  \end{tikzpicture}
  \caption{\textbf{Stopping early:} renders in random or S1 order until measurement passes, and the agents (squares), against the generator calls they spend.}
  \label{fig:s-stop}
\end{figure}}

\newcommand{\figOutcome}{%
\begin{figure}[t]
  \centering
  \input{figures/gen/outcome_data}%
  \edef\oTa{\expandafter\pvFourA\OutcomeTtv\relax}\edef\oTb{\expandafter\pvFourB\OutcomeTtv\relax}%
  \edef\oTc{\expandafter\pvFourC\OutcomeTtv\relax}\edef\oTd{\expandafter\pvFourD\OutcomeTtv\relax}%
  \edef\oSa{\expandafter\pvFiveA\OutcomeSim\relax}\edef\oSb{\expandafter\pvFiveB\OutcomeSim\relax}\edef\oSc{\expandafter\pvFiveC\OutcomeSim\relax}%
  \edef\oSd{\expandafter\pvFiveD\OutcomeSim\relax}\edef\oSe{\expandafter\pvFiveE\OutcomeSim\relax}%
  \edef\oVa{\expandafter\pvFiveA\OutcomeVlmLocked\relax}\edef\oVb{\expandafter\pvFiveB\OutcomeVlmLocked\relax}\edef\oVc{\expandafter\pvFiveC\OutcomeVlmLocked\relax}%
  \edef\oVd{\expandafter\pvFiveD\OutcomeVlmLocked\relax}\edef\oVe{\expandafter\pvFiveE\OutcomeVlmLocked\relax}%
  \edef\oRa{\expandafter\pvFiveA\OutcomeRecLocked\relax}\edef\oRb{\expandafter\pvFiveB\OutcomeRecLocked\relax}\edef\oRc{\expandafter\pvFiveC\OutcomeRecLocked\relax}%
  \edef\oRd{\expandafter\pvFiveD\OutcomeRecLocked\relax}\edef\oRe{\expandafter\pvFiveE\OutcomeRecLocked\relax}%
  \edef\oEa{\expandafter\pvFiveA\OutcomeRec\relax}\edef\oEb{\expandafter\pvFiveB\OutcomeRec\relax}\edef\oEc{\expandafter\pvFiveC\OutcomeRec\relax}%
  \edef\oEd{\expandafter\pvFiveD\OutcomeRec\relax}\edef\oEe{\expandafter\pvFiveE\OutcomeRec\relax}%
  \resizebox{\linewidth}{!}{\begin{tikzpicture}
    \begin{axis}[pvaxis,name=pc,scale only axis,width=5.3cm,height=2.35cm,
      xbar stacked,bar width=6pt,xmin=0,xmax=100,xtick={0,50,100},ytick={1,2,3,4},
      yticklabels={T2V (meas.\ of 8),Sim.-only,Video-VLM,Recon.},
      y dir=reverse,ymin=0.4,ymax=4.6,xlabel={Delivered videos (\%)},
      legend style={at={(0.46,-0.38)},anchor=north,draw=none},legend columns=3,legend cell align=left]
      \addplot[fill=pvBase,draw=white,line width=0.2pt,forget plot] coordinates {(\oTa,1) (0,2) (0,3) (0,4)};
      \addplot[fill=pvSim,draw=white,line width=0.2pt,forget plot] coordinates {(0,1) (\oSa,2) (0,3) (0,4)};
      \addplot[fill=pvVLM,draw=white,line width=0.2pt,forget plot] coordinates {(0,1) (0,2) (\oVa,3) (0,4)};
      \addplot[fill=pvOurs,draw=white,line width=0.2pt,forget plot] coordinates {(0,1) (0,2) (0,3) (\oRa,4)};
      \addlegendimage{area legend,fill=black!80,draw=none}\addlegendentry{pass (method color)}
      \addplot[fill=black!55,draw=white,line width=0.2pt] coordinates {(0,1) (\oSb,2) (\oVb,3) (\oRb,4)};\addlegendentry{drift only}
      \addplot[fill=black!35,draw=white,line width=0.2pt] coordinates {(\oTb,1) (\oSc,2) (\oVc,3) (\oRc,4)};\addlegendentry{other wrong}
      \addplot[fill=black!18,draw=white,line width=0.2pt] coordinates {(\oTc,1) (\oSd,2) (\oVd,3) (\oRd,4)};\addlegendentry{unmeasurable}
      \addplot[fill=white,draw=black!45,line width=0.3pt] coordinates {(\oTd,1) (\oSe,2) (\oVe,3) (\oRe,4)};\addlegendentry{gate fail}
    \end{axis}
  \end{tikzpicture}}
  \caption{\textbf{How delivered videos fail}, read by our measurer ($b = 8$). Drift only: correct program, drifted render.}
  \label{fig:outcome}
\end{figure}}

\tikzset{pvPairOursLine/.style={pvOurs,thick},pvPairOursMark/.style={circle,fill=pvOurs,draw=pvOurs,inner sep=0pt,minimum size=3.6pt},
  pvPairIndLine/.style={pvOurs!70,thick},pvPairIndMark/.style={circle,fill=white,draw=pvOurs,thick,inner sep=0pt,minimum size=3.6pt}}
\def\pvPairOne#1,#2,#3\relax#4#5{\draw[pvPair#5Line] (axis cs:#2,#4) -- (axis cs:#3,#4); \node[pvPair#5Mark] at (axis cs:#1,#4) {};}
\def\pvPairRowB#1#2#3#4#5{\pvPairOne#1\relax{#4}{Ours}\pvPairOne#2\relax{#5}{Ind}}
\def\pvPairRow#1#2#3{\expandafter\pvPairRowB#1{#2}{#3}}
\newcommand{\figPairs}{%
\begin{figure}[t]
  \centering
  \input{figures/gen/pairs_data}%
  \begin{tikzpicture}
    \begin{axis}[pvaxis,width=0.74\linewidth,height=3.0cm,xmin=-15,xmax=40,ymin=0.4,ymax=6.6,
      xtick={-10,0,10,20,30,40},xlabel={Reconciliation agent minus the named agent (points)},
      ytick={0.9,1.8,3.6,4.5,5.4},
      yticklabels={vs.\ w/ control edits,vs.\ measure-and-stop,vs.\ w/ control edits,vs.\ video-VLM (229 tasks),vs.\ simulation-only},
      y tick label style={font=\scriptsize},major tick length=0pt,
      legend style={at={(0.5,1.02)},anchor=south,font=\scriptsize,draw=none,fill=none},legend columns=2,legend cell align=left]
      \addlegendimage{only marks,mark=*,mark size=1.5pt,pvOurs}\addlegendentry{our measurer}
      \addlegendimage{only marks,mark=o,mark size=1.5pt,thick,pvOurs}\addlegendentry{independent measurer}
      \draw[black!40,thin] (axis cs:0,0.4) -- (axis cs:0,6.6);
      \draw[black!25,thin,densely dotted] (axis cs:-15,2.85) -- (axis cs:40,2.85);
      \node[anchor=west,font=\scriptsize\itshape,text=black!65,fill=white,inner sep=0.6pt] at (axis cs:-14.6,6.12) {240 single-event tasks};
      \node[anchor=west,font=\scriptsize\itshape,text=black!65,fill=white,inner sep=0.6pt] at (axis cs:-14.6,2.45) {150 fresh two-event tasks};
      \pvPairRow\PairSimOnly{5.55}{5.25}
      \pvPairRow\PairVideoVLM{4.65}{4.35}
      \pvPairRow\PairCtlEdits{3.75}{3.45}
      \pvPairRow\PairFreshStop{1.95}{1.65}
      \pvPairRow\PairFreshCtlEdits{1.05}{0.75}
    \end{axis}
  \end{tikzpicture}
  \caption{\textbf{Agent comparisons under two measurers} ($b = 8$, 95\% intervals); two-event rows: second measurer, descriptive.}
  \label{fig:pairs}
\end{figure}}

\newcommand{\pvPairsToCoords}[2]{\gdef#1{}\foreach \x/\y in #2{\xdef#1{#1 (\x,\y)}}}
\newcommand{\pvPairsToCoordsRev}[2]{\gdef#1{}\foreach \x/\y in #2{\xdef#1{(\x,\y) #1}}}
\newcommand{\figNoise}{%
\begin{figure}[t]
  \centering
  \input{figures/gen/noise_curve}%
  \pvPairsToCoords\pvNoiseMeanC\NoiseMean\pvPairsToCoords\pvNoiseLoC\NoiseLo\pvPairsToCoordsRev\pvNoiseHiR\NoiseHi
  \begin{tikzpicture}
    \begin{axis}[pvaxis,width=0.6\linewidth,height=4.2cm,xmin=0,xmax=30,ymin=40,ymax=70,xtick={0,5,10,15,20,30},
      xlabel={Relative noise $\sigma$ on measured values (\%)},ylabel={Pass rate (\%)},
      legend style={font=\scriptsize,draw=none,fill=none,at={(1.04,0.5)},anchor=west},legend cell align=left]
      \edef\pvTmp{\noexpand\addplot[fill=pvOurs!18,draw=none,forget plot] coordinates {\pvNoiseLoC\space\pvNoiseHiR} -- cycle;}\pvTmp
      \edef\pvTmp{\noexpand\addplot[pvOurs,thick,mark=*,mark size=1.1pt] coordinates {\pvNoiseMeanC};}\pvTmp
      \addlegendentry{Measurement + noise}
      \addplot[pvVLM,thick,densely dashed] coordinates {(0,\NoiseSelGptSix) (30,\NoiseSelGptSix)};\addlegendentry{VLM (GPT-6.1)}
      \addplot[pvSim,thick] coordinates {(0,\NoiseSelSThree) (30,\NoiseSelSThree)};\addlegendentry{S3: S1, then S2}
      \addplot[pvVLM,thick] coordinates {(0,\NoiseSelQwen) (30,\NoiseSelQwen)};\addlegendentry{VLM (Qwen3.5-397B)}
      \addplot[pvBase,thin,dotted] coordinates {(0,\NoiseSelRandom) (30,\NoiseSelRandom)};\addlegendentry{Random}
      \addplot[pvBase,thick,dashdotted] coordinates {(0,\NoiseSelWmr) (30,\NoiseSelWmr)};\addlegendentry{WMReward}
      \addplot[pvBase,thick,dashed] coordinates {(0,\NoiseSelGeophys) (30,\NoiseSelGeophys)};\addlegendentry{GEOPHYS}
    \end{axis}
  \end{tikzpicture}
  \caption{\textbf{Measurement selection under measurement error} (controlled pool, 240 single-event tasks, $b = 8$, independent measurer). Band: 2.5--97.5\% over 200 noise draws; horizontal lines: verifiers that do not measure the video.}
  \label{fig:noise}
\end{figure}}

\newcommand{\pvBTpanel}[1]{%
  \addplot[ybar,bar width=5pt,fill=black!12,draw=none,area legend] coordinates {\csname BT#1Unm\endcsname};
  \addlegendentry{Unmeasurable by the check}
  \addplot[pvOurs,thick,mark=*,mark size=1.1pt] coordinates {\csname BT#1Inloop\endcsname};
  \addlegendentry{Pass, our measurer (picks the video)}
  \addplot[black!75,thick,mark=square*,mark size=1.0pt] coordinates {\csname BT#1Check\endcsname};
  \addlegendentry{Pass, check}
  \addplot[black!75,thick,densely dashed,mark=triangle*,mark size=1.4pt,error bars/.cd,y dir=both,y explicit,
    error bar style={black!60,solid}] coordinates {\csname BT#1Conf\endcsname};
  \addlegendentry{Confirmed: check passes when ours passes (95\% CI)}
  \draw[black!40,densely dotted] (axis cs:5.657,0) -- (axis cs:5.657,100);
  \node[font=\tiny,text=black!55,anchor=south east,inner sep=1pt] at (axis cs:5.4,1) {seeds};
  \node[font=\tiny,text=black!55,anchor=south west,inner sep=1pt] at (axis cs:5.95,1) {+ programs};}
\newcommand{\figBudgetTrust}{%
\begin{figure*}[t]
  \centering
  \input{figures/gen/budget_trust_data}%
  \resizebox{0.96\linewidth}{!}{\begin{tikzpicture}
    \begin{axis}[pvaxis,width=0.38\linewidth,height=3.9cm,xmode=log,log basis x=2,xmin=0.75,xmax=21,
      xtick={1,2,4,8,16},xticklabels={1,2,4,8,16},ymin=0,ymax=100,ytick={0,20,...,100},xlabel={Candidates searched per task ($k$)},name=ba,ylabel={Share (\%)},title={(a) Independent measurer, \BTIndN\ single-event test tasks},
      legend to name=pvBTLegend,legend columns=2,legend style={font=\scriptsize,draw=none,/tikz/every even column/.append style={column sep=6pt}},legend cell align=left]
      \pvBTpanel{Ind}
    \end{axis}
    \begin{axis}[pvaxis,width=0.38\linewidth,height=3.9cm,xmode=log,log basis x=2,xmin=0.75,xmax=21,
      xtick={1,2,4,8,16},xticklabels={1,2,4,8,16},ymin=0,ymax=100,ytick={0,20,...,100},xlabel={Candidates searched per task ($k$)},name=bb,at={(ba.east)},anchor=west,xshift=1.3cm,title={(b) Second measurer, \BTAltN\ two-event tasks},legend to name=pvBTLegendB]
      \pvBTpanel{Alt}
    \end{axis}
  \end{tikzpicture}}\\[2pt]
  \pgfplotslegendfromname{pvBTLegend}
  \caption{\textbf{More search, checked by another measurer:} the best of the first $k$ candidates by our measurer on the controlled pools, re-scored by the check. The check's pass rate rises with ours, and the share of our passes it confirms shows no significant drop from $k = 1$ to 16 (\BTIndConfDiff\ and \BTAltConfDiff\ points); bars: videos the check cannot measure.}
  \label{fig:budgettrust}
\end{figure*}}

\newcommand{\figPassK}{%
\begin{figure}[t]
  \centering
  \input{figures/gen/passk_data}%
  \input{figures/gen/passk_r2_data}%
  \begin{tikzpicture}
    \begin{axis}[pvaxis,width=0.95\linewidth,height=4.2cm,xmode=log,log basis x=2,xmin=0.75,xmax=700,title={(a) Fine-tuned start},title style={font=\scriptsize,yshift=-4pt},
      xtick={1,4,16,64,256},xticklabels={1,4,16,64,256},ymin=0,ymax=100,ytick={0,20,...,100},
      xlabel={Episodes per task ($k$)},ylabel={pass@$k$ (\%)},
      legend style={font=\scriptsize,draw=none,fill=none,at={(0.02,0.98)},anchor=north west},legend cell align=left]
      \edef\pvTmp{\noexpand\addplot[pvOurs,thick,mark=*,mark size=1.2pt] coordinates {\PKA};}\pvTmp
      \addlegendentry{\PKAN\ training tasks}
      \edef\pvTmp{\noexpand\addplot[pvOurs!55,thick,densely dashed,mark=square*,mark size=1.1pt,mark options={solid}] coordinates {\PKB};}\pvTmp
      \addlegendentry{\PKBN\ training tasks}
      \edef\pvTmp{\noexpand\addplot[black!60,thick,densely dotted,mark=triangle*,mark size=1.4pt,mark options={solid}] coordinates {\PKP};}\pvTmp
      \addlegendentry{\PKPN\ probe tasks, never trained on}
    \end{axis}
  \end{tikzpicture}\\[2pt]
  \begin{tikzpicture}
    \begin{axis}[pvaxis,width=0.95\linewidth,height=3.6cm,xmode=log,log basis x=2,xmin=0.75,xmax=64,
      xtick={1,2,4,8,16,48},xticklabels={1,2,4,8,16,48},ymin=0,ymax=124,ytick={0,20,...,100},
      xlabel={Episodes per task ($k$)},ylabel={pass@$k$ (\%)},title={(b) \PKHN\ sealed tasks: trained seeds and the start},title style={font=\scriptsize,yshift=-4pt},
      legend style={font=\scriptsize,draw=none,fill=none,at={(0.99,0.99)},anchor=north east,/tikz/every even column/.append style={column sep=4pt}},legend columns=4,legend cell align=left]
      \edef\pvTmp{\noexpand\addplot[pvOurs,thick,mark=*,mark size=1.2pt] coordinates {\PKHsA};}\pvTmp
      \addlegendentry{seed 0}
      \edef\pvTmp{\noexpand\addplot[pvOurs!70,thick,mark=square*,mark size=1.1pt] coordinates {\PKHsB};}\pvTmp
      \addlegendentry{seed 1}
      \edef\pvTmp{\noexpand\addplot[pvOurs!45,thick,mark=triangle*,mark size=1.4pt] coordinates {\PKHsC};}\pvTmp
      \addlegendentry{seed 2}
      \edef\pvTmp{\noexpand\addplot[black!60,thick,densely dashed,mark=o,mark size=1.2pt,mark options={solid}] coordinates {\PKHv};}\pvTmp
      \addlegendentry{start}
    \end{axis}
  \end{tikzpicture}
  \caption{\textbf{pass@$k$ on two-ball pendulum collisions}: the chance that at least one of $k$ episodes, each with $b = 8$ calls, passes under our measurer. (a) The fine-tuned 27B start; (b) the start and the policy after two rounds of measurement-filtered online training, one curve per training seed.} 
  \label{fig:s-passk}
\end{figure}}

\def\pvVQptB#1#2#3#4#5#6#7#8#9{%
  \draw[#9!70,thin] (axis cs:#3,#2) -- (axis cs:#4,#2);
  \draw[#9!70,thin] (axis cs:#1,#5) -- (axis cs:#1,#6);
  \node[circle,fill=#9,inner sep=1.2pt] at (axis cs:#1,#2) {};
  \node[font=\scriptsize,anchor=#8,inner sep=1.8pt,text=#9!85!black] at (axis cs:#1,#2) {#7};}
\def\pvVQpt#1#2#3#4{\expandafter\pvVQptB#1{#2}{#3}{#4}}
\newcommand{\figVQ}{%
\begin{figure}[t]
  \centering
  \input{figures/gen/vq_scatter_data}%
  \begin{tikzpicture}
    \begin{axis}[pvaxis,width=0.95\linewidth,height=5.2cm,xmin=0.42,xmax=0.88,ymin=-0.08,ymax=0.66,
      xtick={0.5,0.6,0.7,0.8},ytick={0,0.2,0.4,0.6},
      xlabel={Agreement with the independent measurer (AUC)},ylabel={Oracle gain recovered},
      legend style={font=\scriptsize,draw=none,fill=none,at={(0.02,0.98)},anchor=north west},legend cell align=left]
      \edef\pvTmp{\noexpand\addplot[black!45,thin,densely dashed,mark=o,mark size=1.1pt,mark options={solid}] coordinates {\VQNoise};}\pvTmp
      \addlegendentry{measurement + noise}
      \edef\pvTmp{\noexpand\addplot[black!45,thin,densely dotted,mark=triangle,mark size=1.4pt,mark options={solid}] coordinates {\VQSwap};}\pvTmp
      \addlegendentry{measurement, records swapped}
      \pvVQpt\VQRandom{}{south east}{pvBase}
      \pvVQpt\VQWMR{WMReward, Random}{north west}{pvBase}
      \pvVQpt\VQStwo{S2}{west,xshift=3pt}{pvSim}
      \pvVQpt\VQQwen{397B VLM}{south east}{pvVLM}
      \pvVQpt\VQSone{S1}{south}{pvSim}
      \pvVQpt\VQSthree{S3}{south west}{pvSim}
      \pvVQpt\VQGPT{GPT-6.1}{south east}{pvVLM}
      \pvVQpt\VQMeasure{Measurement}{south east}{pvOurs}
    \end{axis}
  \end{tikzpicture}
  \caption{\textbf{Verifier agreement and test-time return} (240 single-event test tasks, $b = 8$, independent measurer). Bars: the two task halves; gray: measurement selection with noise or swapped records.}
  \label{fig:s-vq}
\end{figure}}

\newcommand{\figTtv}{%
\begin{figure}[t]
  \centering
  \input{figures/gen/select_curve}%
  \begin{tikzpicture}
    \begin{axis}[pvaxis,name=pt,width=0.62\linewidth,height=4.4cm,xmode=log,log basis x=2,
      xmin=3.4,xmax=19,xtick={4,8,16},xticklabels={4,8,16},ymin=0,ymax=20,
      xlabel={Generator calls per task ($b$)},ylabel={Pass rate (\%)},title={Text-to-video candidates},legend style={font=\scriptsize,draw=none,at={(1.04,0.5)},anchor=west},legend cell align=left]
      \addplot[pvOurs,thick,mark=*,mark size=1.1pt] coordinates {\SelCurveTtvMeas};\addlegendentry{Measurement}
      \addplot[pvVLM,thick,mark=triangle*,mark size=1.4pt] coordinates {\SelCurveTtvVlm};\addlegendentry{VLM (397B)}
      \addplot[pvBase,thick,dashed,mark=diamond*,mark size=1.3pt] coordinates {\SelCurveTtvWmr};\addlegendentry{WMReward}
      \addplot[pvBase,thin,dotted] coordinates {\SelCurveTtvRnd};\addlegendentry{Random}
    \end{axis}
  \end{tikzpicture}
  \caption{\textbf{The verifiers on text-to-video candidates.} Test split, 16 text-to-video samples per task, same protocol as Fig.~4a of the main paper.}
  \label{fig:ttv}
\end{figure}}

\pgfplotsset{pvbars/.style={pvaxis,xbar,bar shift=0pt,scale only axis,xmin=0,xmax=124,xtick=\empty,y dir=reverse,ytick style={draw=none},
    every axis title/.append style={yshift=-4pt},axis x line*=bottom,axis y line*=left,tick label style={font=\scriptsize},
    nodes near coords={\pgfmathprintnumber[fixed,fixed zerofill,precision=1]{\pgfplotspointmeta}},point meta=x,
    every node near coord/.append style={font=\tiny,inner xsep=1pt,inner ysep=0pt,black!75}},
  pvbarlegend/.style={legend columns=-1,legend cell align=left,legend style={font=\scriptsize,draw=none,/tikz/every even column/.append style={column sep=2pt}}}}
\newcommand{\pvRowVal}[4]{\node[font=\tiny,anchor=west,inner xsep=0pt,inner ysep=0pt] at (axis cs:104,#4) {\textcolor{#1}{\pgfmathprintnumber[fixed,fixed zerofill,precision=1]{#2}} \textcolor{pvOurs}{\pgfmathprintnumber[fixed,fixed zerofill,precision=1]{#3}}};}
\newcommand{\figBeyond}{%
\pgfplotsset{pvswatch/.style={area legend,legend image code/.code={\draw[##1] (0cm,-0.1cm) rectangle (0.3cm,0.1cm);}}}
\begin{figure}[t]
  \centering
  \input{figures/gen/p8_data}%
  \resizebox{\linewidth}{!}{\begin{tikzpicture}
    \begin{axis}[pvbars,name=pa,width=1.65cm,height=2.60cm,bar width=3.2pt,ytick={1,2,3},yticklabels={{Ours\\[-3pt]{\tiny 240 tasks}},{Indep.\\[-3pt]{\tiny 240 tasks}},{Verified\\[-3pt]{\tiny all 300}}},yticklabel style={align=right},ymin=0.45,ymax=3.55,
        title={(a) Unseen},legend to name=pvBeyondLegend,pvbarlegend,clip=false]
      \addlegendimage{pvswatch,fill=pvBase,draw=none}\addlegendentry{T2V}
      \addlegendimage{pvswatch,fill=pvSim,draw=none}\addlegendentry{Sim.-only}
      \addlegendimage{pvswatch,fill=pvOurs,draw=none}\addlegendentry{\ours}
      \addplot[fill=pvBase,draw=none,forget plot] coordinates {(\pAaTo,0.8) (\pAaTi,1.8)};
      \addplot[fill=pvOurs,draw=none,forget plot] coordinates {(\pAaRo,1.2) (\pAaRi,2.2) (\HeadBill,3.2)};
      \node[font=\tiny,anchor=west,inner xsep=1pt,inner ysep=0pt,text=black!75] at (axis cs:0,2.8) {T2V: no program to check};
    \end{axis}
    \begin{axis}[pvbars,name=pc,at={(pa.south east)},anchor=south west,xshift=2.55cm,width=1.4cm,height=0.44cm,bar width=3pt,xmax=10,clip=false,nodes near coords={},xtick={0,5,10},x tick label style={font=\tiny},xtick style={draw=black!60},
        ytick={1,2},yticklabels={Indep.,Second},ymin=0.55,ymax=2.45,
        title={(c) Cosmos, \pgfmathprintnumber[fixed,fixed zerofill,precision=1]{\pAcCo} vs \pgfmathprintnumber[fixed,fixed zerofill,precision=1]{\pAcCs} calls}]
      \addplot[fill=pvOurs,draw=none] coordinates {(\pAcDi,1) (\pAcDs,2)};
      \node[font=\tiny,anchor=west,inner xsep=0pt,inner ysep=0pt] at (axis cs:10.4,1) {\textcolor{pvOurs}{\pgfmathprintnumber[fixed,fixed zerofill,precision=1,showpos]{\pAcDi}}};
      \node[font=\tiny,anchor=west,inner xsep=0pt,inner ysep=0pt] at (axis cs:10.4,2) {\textcolor{pvOurs}{\pgfmathprintnumber[fixed,fixed zerofill,precision=1,showpos]{\pAcDs}}};
    \end{axis}
    \begin{axis}[pvbars,name=pb,at={(pc.north west)},anchor=south west,yshift=0.5cm,width=1.4cm,height=0.95cm,bar width=1.95pt,xmax=100,clip=false,nodes near coords={},
        ytick={1,2,3,4.25},yticklabels={76: verified,76: second,76: wrong prog.\,$\downarrow$,100: verified},ymin=0.55,ymax=4.7,
        title={(b) Hard tasks}]
      \addplot[fill=pvSim,draw=none] coordinates {(\pAbSv,0.82) (\pAbSs,1.82) (\pAbSw,2.82) (\pAbSn,4.07)};
      \addplot[fill=pvOurs,draw=none] coordinates {(\pAbRv,1.18) (\pAbRs,2.18) (\pAbRw,3.18) (\pAbRn,4.43)};
      \pvRowVal{pvSim}{\pAbSv}{\pAbRv}{1}\pvRowVal{pvSim}{\pAbSs}{\pAbRs}{2}\pvRowVal{pvSim}{\pAbSw}{\pAbRw}{3}\pvRowVal{pvSim}{\pAbSn}{\pAbRn}{4.25}
    \end{axis}
    \node[anchor=north,inner sep=0pt] at ([yshift=-0.1cm]current bounding box.south) {\pgfplotslegendfromname{pvBeyondLegend}};
  \end{tikzpicture}}
  \caption{\textbf{The lead under other measurers and the verified check} (\%). T2V: best of 8; (c) \ours minus Sim.-only with Cosmos-Transfer2.5 on 600 collisions, in points.}
  \label{fig:beyond}
\end{figure}}
\newcommand{\figBeyondFull}{%
\pgfplotsset{pvswatch/.style={area legend,legend image code/.code={\draw[##1] (0cm,-0.1cm) rectangle (0.3cm,0.1cm);}}}%
\begin{figure}[t]
  \centering
  \input{figures/gen/p8_data}%
  \begin{tikzpicture}
    \begin{axis}[pvbars,name=pb,width=1.4cm,height=2.0cm,bar width=1.95pt,xmax=100,clip=false,nodes near coords={},ytick={1,2,3,4,5.34,6.73,7.98},
        yticklabels={76: ours,76: second,76: verified,76: wrong prog.\,$\downarrow$,100: verified,100: second,100: wrong prog.\,$\downarrow$},ymin=0.5,ymax=8.67,
        title={Hard tasks},legend to name=pvBeyondFullLegend,pvbarlegend]
      \addlegendimage{pvswatch,fill=pvSim,draw=none}\addlegendentry{Sim.-only}
      \addlegendimage{pvswatch,fill=pvSim!45,draw=none}\addlegendentry{+ meas.\ selection}
      \addlegendimage{pvswatch,fill=pvSim!65!black,draw=none}\addlegendentry{uncapped}
      \addlegendimage{pvswatch,fill=pvOurs,draw=none}\addlegendentry{\ours}
      \addplot[fill=pvSim,draw=none,forget plot] coordinates {(\pAbSo,0.82) (\pAbSs,1.82) (\pAbSv,2.82) (\pAbSw,3.82) (\pAbSn,4.92) (\pAbSa,6.31) (\pAbSm,7.70)};
      \addplot[fill=pvSim!45,draw=none,forget plot] coordinates {(\pAbBn,5.2) (\pAbBa,6.59)};
      \addplot[fill=pvSim!65!black,draw=none,forget plot] coordinates {(\pAbUn,5.48) (\pAbUa,6.87) (\pAbUm,7.98)};
      \addplot[fill=pvOurs,draw=none,forget plot] coordinates {(\pAbRo,1.18) (\pAbRs,2.18) (\pAbRv,3.18) (\pAbRw,4.18) (\pAbRn,5.76) (\pAbRa,7.15) (\pAbRm,8.26)};
      \pvRowVal{pvSim}{\pAbSo}{\pAbRo}{1}\pvRowVal{pvSim}{\pAbSs}{\pAbRs}{2}\pvRowVal{pvSim}{\pAbSv}{\pAbRv}{3}\pvRowVal{pvSim}{\pAbSw}{\pAbRw}{4}\node[font=\tiny,anchor=west,inner xsep=0pt,inner ysep=0pt] at (axis cs:104,5.34) {\textcolor{pvSim}{\pgfmathprintnumber[fixed,fixed zerofill,precision=1]{\pAbSn}} \textcolor{pvSim!60}{\pgfmathprintnumber[fixed,fixed zerofill,precision=1]{\pAbBn}} \textcolor{pvSim!65!black}{\pgfmathprintnumber[fixed,fixed zerofill,precision=1]{\pAbUn}} \textcolor{pvOurs}{\pgfmathprintnumber[fixed,fixed zerofill,precision=1]{\pAbRn}}};\node[font=\tiny,anchor=west,inner xsep=0pt,inner ysep=0pt] at (axis cs:104,6.73) {\textcolor{pvSim}{\pgfmathprintnumber[fixed,fixed zerofill,precision=1]{\pAbSa}} \textcolor{pvSim!60}{\pgfmathprintnumber[fixed,fixed zerofill,precision=1]{\pAbBa}} \textcolor{pvSim!65!black}{\pgfmathprintnumber[fixed,fixed zerofill,precision=1]{\pAbUa}} \textcolor{pvOurs}{\pgfmathprintnumber[fixed,fixed zerofill,precision=1]{\pAbRa}}};\node[font=\tiny,anchor=west,inner xsep=0pt,inner ysep=0pt] at (axis cs:104,7.98) {\textcolor{pvSim}{\pgfmathprintnumber[fixed,fixed zerofill,precision=1]{\pAbSm}} \textcolor{pvSim!65!black}{\pgfmathprintnumber[fixed,fixed zerofill,precision=1]{\pAbUm}} \textcolor{pvOurs}{\pgfmathprintnumber[fixed,fixed zerofill,precision=1]{\pAbRm}}};
    \end{axis}
    \node[anchor=north,inner sep=0pt] at ([yshift=-0.1cm]current bounding box.south) {\pgfplotslegendfromname{pvBeyondFullLegend}};
  \end{tikzpicture}
  \caption{\textbf{All runs on the hard tasks of the main paper's Fig.~6b} (\%; 76: bf16; 100: sealed, FP8; uncapped: no limit on re-simulation).}
  \label{fig:s-beyond-full}
\end{figure}}
\newcommand{\figTrainGain}{%
\begin{figure}[t]
  \centering
  \input{figures/gen/p8_data}%
  \resizebox{\linewidth}{!}{\begin{tikzpicture}
    \begin{axis}[pvbars,name=pa,width=2.25cm,height=2.60cm,bar width=2.4pt,ytick={1,2,3.1},yticklabels={300: verified,300: ours,76: verified},ymin=0.42,ymax=3.44,
        title={(a) Test and hard tasks},legend to name=pvTrainLegend,pvbarlegend]
      \addlegendimage{area legend,fill=pvBase,draw=none}\addlegendentry{Start}
      \addlegendimage{area legend,fill=pvVLM,draw=none}\addlegendentry{VLM filter}
      \addlegendimage{area legend,fill=pvSim,draw=none}\addlegendentry{Sim.\ filter}
      \addlegendimage{area legend,fill=pvOurs,draw=none}\addlegendentry{Meas.\ filter}
      \addplot[fill=pvBase,draw=none,forget plot] coordinates {(\pBaStv,0.64) (\pBaSto,1.64)};
      \addplot[fill=pvVLM,draw=none,forget plot] coordinates {(\pBaVlv,0.88) (\pBaVlo,1.88) (\pBaHvv,2.98)};
      \addplot[fill=pvSim,draw=none,forget plot] coordinates {(\pBaSiv,1.12) (\pBaSio,2.12)};
      \addplot[fill=pvOurs,draw=none,forget plot] coordinates {(\pBaMev,1.36) (\pBaMeo,2.36) (\pBaHmv,3.22)};
    \end{axis}
    \begin{axis}[pvbars,name=pb,at={(pa.south east)},anchor=south west,xshift=1.45cm,width=1.95cm,height=2.60cm,bar width=3pt,xmax=100,ytick={1,2,3.25,4.25},
        yticklabels={120: ours,120: verified,40: ours,40: verified},ymin=0.5,ymax=4.75,title={(b) Hard tasks},nodes near coords={},clip=false]
      \addplot[fill=pvBase,draw=none] coordinates {(\pBbSo,0.8) (\pBbSv,1.8) (0,3.05) (0,4.05)};
      \addplot[fill=pvOurs,draw=none] coordinates {(\pBbPo,1.2) (\pBbPv,2.2) (\pBbCo,3.45) (\pBbCv,4.45)};
      \addplot[only marks,mark=*,mark size=0.8pt,mark options={fill=white,draw=black,line width=0.3pt}] coordinates {(\pBbPoDa,1.2) (\pBbPoDb,1.2) (\pBbPoDc,1.2) (\pBbPvDa,2.2) (\pBbPvDb,2.2) (\pBbPvDc,2.2) (\pBbCoDa,3.45) (\pBbCoDb,3.45) (\pBbCoDc,3.45) (\pBbCvDa,4.45) (\pBbCvDb,4.45) (\pBbCvDc,4.45)};
      \pvRowVal{pvBase}{\pBbSo}{\pBbPo}{1}\pvRowVal{pvBase}{\pBbSv}{\pBbPv}{2}\pvRowVal{pvBase}{0}{\pBbCo}{3.25}\pvRowVal{pvBase}{0}{\pBbCv}{4.25}
    \end{axis}
    \node[anchor=north,inner sep=0pt] at ([yshift=-0.1cm]$(pa.south west)!0.5!(pb.south east)$) {\pgfplotslegendfromname{pvTrainLegend}};
  \end{tikzpicture}}
  \caption{\textbf{Training on verifiable outcomes} (pass \%). Dots: checkpoints, all gain; Meas.\ filter: online; 120 tasks: main pool.}
  \label{fig:traingain}
\end{figure}}

\newcommand{\figPassKMain}{%
\begin{figure}[t]
  \centering
  \input{figures/gen/passk_data}%
  \input{figures/gen/passk_r2_data}%
  \resizebox{\linewidth}{!}{\begin{tikzpicture}
    \begin{axis}[pvaxis,name=ka,scale only axis,width=2.85cm,height=2.60cm,xmode=log,log basis x=2,xmin=0.75,xmax=700,title={(a) Fine-tuned start},title style={font=\scriptsize,yshift=-5pt},
      xtick={1,4,16,64,256},xticklabels={1,4,16,64,256},ymin=0,ymax=100,ytick={0,50,100},xlabel={Episodes per task ($k$)},ylabel={pass@$k$ (\%)},xlabel shift=-3pt,ylabel shift=-4pt,clip=false]
      \edef\pvTmp{\noexpand\addplot[pvOurs,thick,mark=*,mark size=1.0pt] coordinates {\PKA};}\pvTmp
      \edef\pvTmp{\noexpand\addplot[pvOurs!55,thick,densely dashed,mark=square*,mark size=0.9pt,mark options={solid}] coordinates {\PKB};}\pvTmp
      \edef\pvTmp{\noexpand\addplot[black!60,thick,densely dotted,mark=triangle*,mark size=1.2pt,mark options={solid}] coordinates {\PKP};}\pvTmp
      \node[font=\tiny,text=pvOurs,anchor=south east,inner sep=1pt,xshift=-2.5pt] at (axis cs:16,12) {\PKAN\ train};
      \node[font=\tiny,text=pvOurs!70,anchor=north west,inner sep=1pt] at (axis cs:100,36) {\PKBN\ train};
      \node[font=\tiny,text=black!70,anchor=south east,inner sep=1pt] at (axis cs:52,54) {\PKPN\ probe};
    \end{axis}
    \begin{axis}[pvaxis,name=kb,at={(ka.south east)},anchor=south west,xshift=0.72cm,scale only axis,width=2.7cm,height=2.60cm,xmode=log,log basis x=2,xmin=0.75,xmax=64,
      xtick={1,2,4,8,16,48},xticklabels={1,2,4,8,16,48},ymin=0,ymax=100,ytick={0,50,100},xlabel={Episodes per task ($k$)},xlabel shift=-3pt,
      title={(b) \PKHN\ sealed tasks},title style={font=\scriptsize,yshift=-5pt},clip=false]
      \edef\pvTmp{\noexpand\addplot[pvOurs,thick,mark=*,mark size=1.0pt] coordinates {\PKHsA};}\pvTmp
      \edef\pvTmp{\noexpand\addplot[pvOurs!70,thick,mark=square*,mark size=0.9pt] coordinates {\PKHsB};}\pvTmp
      \edef\pvTmp{\noexpand\addplot[pvOurs!45,thick,mark=triangle*,mark size=1.2pt] coordinates {\PKHsC};}\pvTmp
      \edef\pvTmp{\noexpand\addplot[black!60,thick,densely dashed,mark=o,mark size=1.0pt,mark options={solid}] coordinates {\PKHv};}\pvTmp
      \node[font=\tiny,text=pvOurs,anchor=north west,inner sep=1pt] at (axis cs:4.6,80) {seeds 0--2};
      \node[font=\tiny,text=black!70,anchor=south east,inner sep=1pt] at (axis cs:13,22) {start};
    \end{axis}
  \end{tikzpicture}}
  \caption{\textbf{pass@$k$ under training-time sampling} (temperature 1, 4-step renderer; \cref{fig:traingain}: temperature 0, 20 steps). (a) Fine-tuned start. (b) The 40 sealed tasks of \cref{fig:traingain}b, one curve per seed.}
  \label{fig:passk}
\end{figure}}

\newcommand{\pvFigPair}[2]{%
\begin{figure*}[t]
  \centering
  \renewenvironment{figure}[1][]{\begin{minipage}[t]{0.485\textwidth}}{\end{minipage}}%
  \noindent#1\hfill#2%
\end{figure*}}


\subsection{Setup}
\label{sec:setup}
\label{sec:indep}

\gdef\MainRowsNoAgent{%
    T2V, single sample & -- & 0.1 & 0.0 & 0.1 & 6.4 & 0.0 & 0.1 & 1.1 & 81.5 & 1.00 \\
    T2V, best of 8 & VLM & 0.0 & 0.0 & 0.4 & 6.9 & 0.0 & 0.4 & 1.3 & 77.3 & 8.00 \\
    T2V, best of 8 & WMReward & 1.0 & 0.0 & 0.6 & 7.1 & 0.0 & 0.0 & 1.4 & 80.4 & 8.00 \\
    Controlled render, single sample & -- & 25.3 & 39.8 & 64.5 & 95.2 & 41.9 & 33.6 & 49.4 & 27.1 & 1.00 \\
}
\gdef\MainRowsNoAgentInd{%
    T2V, single sample & -- & 0.1 & 0.0 & 0.1 & 6.4 & 0.0 & 0.1 & 1.1 & 81.5 & 1.00 & -- & 1.3 & 0.9 \\
    T2V, best of 8 & VLM & 0.0 & 0.0 & 0.4 & 6.9 & 0.0 & 0.4 & 1.3 & 77.3 & 8.00 & -- & 1.4 & 1.6 \\
    T2V, best of 8 & WMReward & 1.0 & 0.0 & 0.6 & 7.1 & 0.0 & 0.0 & 1.4 & 80.4 & 8.00 & -- & 0.0 & 1.3 \\
    Controlled render, single sample & -- & 25.3 & 39.8 & 64.5 & 95.2 & 41.9 & 33.6 & 49.4 & 27.1 & 1.00 & 45.8 & -- & 49.7 \\
}
\gdef\MainRowsUpperBound{%
    \pvUB{T2V, best of 8 (oracle)} & \pvUB{measurement} & \pvUB{1.0} & \pvUB{0.0} & \pvUB{1.0} & \pvUB{37.9} & \pvUB{0.0} & \pvUB{0.8} & \pvUB{6.6} & \pvUB{39.2} & \pvUB{8.00} \\
    \pvUB{Controlled render, best of 8 (oracle, 8 calls)} & \pvUB{measurement} & \pvUB{73.9} & \pvUB{87.5} & \pvUB{98.4} & \pvUB{100.0} & \pvUB{81.5} & \pvUB{78.6} & \pvUB{86.3} & \pvUB{2.2} & \pvUB{8.00} \\
}
\gdef\MainRowsUpperBoundInd{%
    \pvUB{T2V, best of 8 (oracle)} & \pvUB{measurement} & \pvUB{1.0} & \pvUB{0.0} & \pvUB{1.0} & \pvUB{37.9} & \pvUB{0.0} & \pvUB{0.8} & \pvUB{6.6} & \pvUB{39.2} & \pvUB{8.00} & \pvUB{--} & \pvUB{9.3} & \pvUB{6.0} \\
    \pvUB{Controlled render, best of 8 (oracle, 8 calls)} & \pvUB{measurement} & \pvUB{73.9} & \pvUB{87.5} & \pvUB{98.4} & \pvUB{100.0} & \pvUB{81.5} & \pvUB{78.6} & \pvUB{86.3} & \pvUB{2.2} & \pvUB{8.00} & \pvUB{67.3} & \pvUB{--} & \pvUB{--} \\
}
\gdef\MainRowSimOnly{%
    \textcolor{pvSim}{\rule{1.6ex}{1.6ex}}\ Simulation-only & VLM on sim. render & 20.8 & 41.7 & \second{81.3} & \second{97.9} & 47.9 & \second{56.7} & \second{57.7} & 20.0 & 7.97 \\
}
\gdef\MainRowSimOnlyInd{%
    \textcolor{pvSim}{\rule{1.6ex}{1.6ex}}\ Simulation-only & VLM on sim. render & 20.8 & 41.7 & \second{81.3} & \second{97.9} & 47.9 & \second{56.7} & \second{57.7} & 20.0 & 7.97 & 49.2 & 60.7 & 56.7 \\
}
\gdef\MainRowSimOnlyMeasSel{%
    \quad + measurement selection & measurement & 56.3 & 68.8 & 89.6 & 100.0 & 64.6 & 76.7 & 76.0 & 9.7 & 7.97 \\
}
\gdef\MainRowSimOnlyMeasSelInd{%
    \quad + measurement selection & measurement & 56.3 & 68.8 & 89.6 & 100.0 & 64.6 & 76.7 & 76.0 & 9.7 & 7.97 & 59.2 & -- & 75.7 \\
}
\gdef\MainRowVLMVideoLocked{%
    \textcolor{pvVLM}{\rule{1.6ex}{1.6ex}}\ Video-VLM & VLM on video & \second{31.3} & \second{45.8} & 72.9 & 85.4 & \second{52.1} & 48.3 & 55.7 & 22.3 & 1.80 \\
}
\gdef\MainRowVLMVideoLockedInd{%
    \textcolor{pvVLM}{\rule{1.6ex}{1.6ex}}\ Video-VLM & VLM on video & \second{31.3} & \second{45.8} & 72.9 & 85.4 & \second{52.1} & 48.3 & 55.7 & 22.3 & 1.80 & 42.8 & 49.3 & -- \\
}
\gdef\MainRowReconLocked{%
    \textcolor{pvOurs}{\rule{1.6ex}{1.6ex}}\ Reconciliation & measurement & \best{56.3} & \best{87.5} & \best{97.9} & \best{100.0} & \best{83.3} & \best{90.0} & \best{86.0} & 2.7 & 2.72 \\
}
\gdef\MainRowReconLockedInd{%
    \textcolor{pvOurs}{\rule{1.6ex}{1.6ex}}\ Reconciliation & measurement & \best{56.3} & \best{87.5} & \best{97.9} & \best{100.0} & \best{83.3} & \best{90.0} & \best{86.0} & 2.7 & 2.72 & 60.8 & 86.7 & 86.3 \\
}
\gdef\MainRowCtlEdits{%
    \quad w/ control edits & measurement & 83.3 & 72.9 & 93.8 & 100.0 & 81.3 & 85.0 & 86.0 & 5.3 & 2.85 \\
}
\gdef\MainRowCtlEditsInd{%
    \quad w/ control edits & measurement & 83.3 & 72.9 & 93.8 & 100.0 & 81.3 & 85.0 & 86.0 & 5.3 & 2.85 & 64.6 & 85.3 & -- \\
}
\gdef\MainRowVLMVideoCtlEdits{%
    \textcolor{pvVLM}{\rule{1.6ex}{1.6ex}}\ Video-VLM, with control edits & VLM on video & 22.9 & 52.1 & 64.6 & 77.1 & 47.9 & 53.3 & 53.0 & 21.3 & 2.03 \\
}
\gdef\MainRowVLMVideoCtlEditsInd{%
    \textcolor{pvVLM}{\rule{1.6ex}{1.6ex}}\ Video-VLM, with control edits & VLM on video & 22.9 & 52.1 & 64.6 & 77.1 & 47.9 & 53.3 & 53.0 & 21.3 & 2.03 & 42.5 & -- & -- \\
}

\gdef\MainCompactBody{%
     & T2V & 1.1\G{} & \NA\G{} & 1.1\G{} & 0.9\G{} & 0.0\G{} & 81.5 & 1.00 \\
     & T2V + VLM judge & 0.9\G{} & \NA\G{} & 1.3\G{} & 1.6\G{} & 0.0\G{} & 77.3 & 8.00 \\
     & T2V + WMReward & 1.4\G{} & \NA\G{} & 1.4\G{} & 1.3\G{} & 0.0\G{} & 80.4 & 8.00 \\
     & T2V + VeriPhy~\cite{veriphy} & 1.1\G{} & \NA\G{} & 1.1\G{} & 0.6\G{} & 0.0\G{} & 81.9 & 8.00 \\
    \multirow{-5}[0]{*}{\rotlab{Video only}} & Controlled render & 45.8\G{} & 47.4\G{} & 49.4\G{} & 49.7\G{} & 3.1\G{} & 27.1 & 1.00 \\
    \midrule
     & VideoCoCo~\cite{videococo} & 1.3\G{} & \NA\G{} & 0.0\G{} & 1.7\G{} & 0.0\G{} & 78.0 & 1.00 \\
     & PhysAgent~\cite{physagent} + VLM judge & 1.3\G{} & \NA\G{} & 0.0\G{} & 0.0\G{} & 0.0\G{} & 95.0 & 7.52 \\
     & NEWTON~\cite{newton} & 8.8\G{} & \NA\G{} & 7.0\G{} & \NA\G{} & 0.0\G{} & 69.0 & 2.23 \\
    \ourrow \cellcolor{white}\multirow{-4}[0]{*}{\rotlab{100-task\\subset}} & Qwen3.5-397B + Ours & 56.3\G{} & 54.0\G{} & 87.0\G{} & 86.3\G{} & 65.8\G{} & 1.0 & 2.87 \\
    \midrule
    \gstrut & Qwen3.5-397B & 49.2\G{} & 55.0\G{} & 57.7\G{} & 56.7\G{} & 10.5\G{} & 20.0 & 7.97 \\
    \ourrow \cellcolor{white}\gstrut\multirow{-2}[tb4]{*}{\rotlab{Checker}} & \quad + Ours & 60.8\G{11.6} & 60.7\Gg{5.7} & 86.0\G{28.3} & 86.3\G{29.6} & 65.8\G{55.3} & 2.7 & 2.72 \\
    \midrule
     & GPT-6 Astra & 65.4\G{} & 84.0\G{} & 80.3\G{} & 77.3\G{} & 31.6\G{} & 3.7 & 8.00 \\
    \ourrow \cellcolor{white} & \quad + Ours & 77.1\G{11.7} & 89.0\G{5.0} & 94.3\G{14.0} & 93.0\G{15.7} & 86.8\G{55.2} & 0.0 & 1.95 \\
     & GPT-6.1 Sol & 64.6\G{} & 80.7\G{} & 79.3\G{} & 74.7\G{} & 39.5\G{} & 3.0 & 8.00 \\
    \ourrow \cellcolor{white} & \quad + Ours & 82.5\G{17.9} & 85.3\Gg{4.6} & 93.0\G{13.7} & 92.0\G{17.3} & 88.2\G{48.7} & 0.0 & 1.94 \\
     & Opus~5.5 & 66.7\G{} & 82.3\G{} & 81.0\G{} & 78.7\G{} & 56.6\G{} & 3.7 & 8.00 \\
    \ourrow \cellcolor{white} & \quad + Ours & 83.8\G{17.1} & 87.3\Gg{5.0} & 98.7\G{17.7} & 98.7\G{20.0} & 97.4\G{40.8} & 0.0 & 1.37 \\
     & Gemini~4 Argon & 69.6\G{} & 83.3\G{} & 81.3\G{} & 81.7\G{} & 56.6\G{} & 6.0 & 8.00 \\
    \ourrow \cellcolor{white}\multirow{-8}[0]{*}{\rotlab{Frontier LLMs}} & \quad + Ours & 82.5\G{12.9} & 91.0\G{7.7} & 99.3\G{18.0} & 100.0\G{18.3} & 96.1\G{39.5} & 0.0 & 1.32 \\
}

\begin{table*}[t]
  \caption{\textbf{Main results on \bench} (pass \%, $b = 8$; test split except Hard, Unseen; \cref{sec:setup}, appendix). Indep.\ and Verified are read outside the agent's stopping rule, and Test, Unseen and Hard are pass \% under our measurer; $\uparrow$: gain over the planner's first row (grey: CI spans 0); --: not applicable (no simulation program that we can check) or not reported; Unseen and Hard are always full splits.}
  \label{tab:main}
  \centering
  \footnotesize
  \setlength{\tabcolsep}{5pt}
  \setlength{\aboverulesep}{0.15ex}\setlength{\belowrulesep}{0.2ex}
  \providecommand{\G}[1]{\makebox[15pt][l]{\if\relax\detokenize{#1}\relax\else\smash{\textsuperscript{\textcolor{pvOurs}{$\uparrow$#1}}}\fi}}
  \providecommand{\Gg}[1]{\makebox[15pt][l]{\smash{\textsuperscript{\textcolor{black!45}{$\uparrow$#1}}}}}
  \providecommand{\NA}{\makebox[16pt][c]{\textcolor{black!35}{--}}}
  \setlength{\bigstrutjot}{1.4pt}\providecommand{\gstrut}{\rule[-\dimexpr\dp\csname @arstrutbox\endcsname+\bigstrutjot\relax]{0pt}{\dimexpr\ht\csname @arstrutbox\endcsname+\dp\csname @arstrutbox\endcsname+2\bigstrutjot\relax}}
  \providecommand{\rotlab}[1]{\rotatebox[origin=c]{90}{\scriptsize\color{black!60}\shortstack[c]{#1}}}
  \begin{tabular}{@{}>{\centering\arraybackslash}p{17pt}@{\hspace{4pt}}l r r r r r r r}
    \toprule
    & & \multicolumn{2}{c}{Outside the loop} & \multicolumn{3}{c}{Our measurer} & & \\
    \cmidrule(lr){3-4}\cmidrule(lr){5-7}
    & Method & \multicolumn{1}{c}{Indep.\ $\uparrow$} & \multicolumn{1}{c}{Verified $\uparrow$} & \multicolumn{1}{c}{Test $\uparrow$} & \multicolumn{1}{c}{Unseen $\uparrow$} & \multicolumn{1}{c}{Hard $\uparrow$} & \multicolumn{1}{c}{Unmeas.\ $\downarrow$} & \multicolumn{1}{c}{Calls} \\
    \midrule
    \MainCompactBody
    \bottomrule
  \end{tabular}
\end{table*}

\paragraph{\bench}
The 600 evaluation tasks form calibration, selection and test splits (\cref{tab:bench}). The splits share no scene templates, object names, parameter ranges or combined events. \emph{Unseen} adds 300 sealed tasks drawn like the test split. \emph{Hard} is 76 pendulum-then-collision tasks (36 from the selection split, 40 sealed).
About 2,500 further calibration-domain tasks only train policies.
Tolerances are 10\% relative error, or 0.06 absolute for the rebound ratio.



\paragraph{Measurer}
Our measurer reads 98.8\% of 340 held-out photorealistic simulated clips within 5\% of the truth.
On generated video, it reads 92.3\% of depth-controlled renders of 300 curated programs within tolerance of their simulation.

\paragraph{Protocol}
Methods, with or without an agent, are compared at budgets of 4, 8 and 16 generator calls, with 8 in the main text. \emph{Calls} is the number used (a run that fails before generation makes none), and simulations do not count toward it.
Differences are paired by task and bootstrapped over tasks. Every quoted difference excludes zero except where we write that no difference is detected; Tabs.~\suppTabTextCI{} and \suppTabTextCIReg{} of the appendix list the 95\% intervals.
The measurer, prompts, selectors and all thresholds are fixed on the calibration and selection splits before the test split is scored. Each method runs once per test task; single-sample rows average 16 candidates.
Seed-only rendering, the one choice that used test-split episodes, preceded the sealed splits (appendix).
We also report a \emph{verified} pass. It reuses our tracks and requires the simulation to meet every target and every tracked object to follow its simulated trajectory; it is not a subset of the Test pass (appendix). 
Our measurer reads the Test, Unseen and Hard columns with the tolerance of the agent's stopping rule; the verified pass and the independent measurer are outside that rule. We compare the agent with the simulation-only agent on readings outside that rule and name our measurer wherever it reads a difference. 
The independent measurer tracks with CoTracker3~\cite{karaev2025cotracker3} and shares only our detector, ruler and incoming-speed definition. A second measurer locates each object in 3D from the camera geometry instead of the ruler (appendix). 

\figResults
\paragraph{Verifiers}
A verifier keeps one of $b$ candidates (\cref{fig:results}b): at random, by our measurement (\cref{eq:score}), with a learned judge, or with the simulation without measuring the video.
One judge is a VLM (Qwen3.5-397B-A17B~\cite{qwen35} or GPT\nobreakdash-6.1) that sees the task with its targets and a 16-frame grid of each video. The other is GEOPHYS~\cite{geophys}, a general physical-plausibility score from frame embeddings; WMReward~\cite{wmreward} is in the appendix.
Each test task has one pool of 16 controlled renders (four programs $\times$ four seeds). The oracle keeps a passing video if one exists.

\paragraph{Generators and agents}
Text-to-video (T2V) candidates come from Wan2.2-T2V-A14B~\cite{wan2025}; \emph{controlled} candidates are rendered from the planner's programs through the simulation.
The three \emph{zero-shot agents} share the Qwen3.5-397B planner, tools, starting program and budget, and stop on a passing check. They differ in what they check and in how often they may re-simulate (appendix).
The \emph{simulation-only} agent checks only the simulation, as in~\cite{physagent}, but with our tools. It renders its final program $b$ times and keeps one with the Qwen3.5-397B judge.
The \emph{video-VLM} agent sees the generated video but no measurements.
The \emph{reconciliation} agent, \ours without training, sees the reconciliation table (\cref{sec:bill}).
\emph{Frontier agents} (GPT-6 Astra, GPT-6.1 Sol, Opus~5.5 and Gemini~4 Argon) run in their native CLIs with the same three actions. \emph{Other agents} run on 100 pre-drawn test tasks with our 397B planner. VideoCoCo~\cite{videococo} (one call) and PhysAgent~\cite{physagent} (best of 8) use official code and their own generators, also on Unseen and Hard; NEWTON's public loop~\cite{newton} uses our 397B judge and controlled Wan2.2 generator (appendix).

\subsection{Text-to-video and prior agents fall short}
\label{sec:main}
\pvFigPair{\figOutcome}{%
\pgfplotsset{pvswatch/.style={area legend,legend image code/.code={\draw[##1] (0cm,-0.1cm) rectangle (0.3cm,0.1cm);}}}
\begin{figure}[t]
  \centering
  \input{figures/gen/p8_data}%
  \resizebox{\linewidth}{!}{\begin{tikzpicture}
    \begin{axis}[pvbars,name=pa,width=1.65cm,height=2.60cm,bar width=3.2pt,ytick={1,2,3},yticklabels={{Ours\\[-3pt]{\tiny 240 tasks}},{Indep.\\[-3pt]{\tiny 240 tasks}},{Verified\\[-3pt]{\tiny all 300}}},yticklabel style={align=right},ymin=0.45,ymax=3.55,
        title={(a) Unseen},legend to name=pvBeyondLegend,pvbarlegend,clip=false]
      \addlegendimage{pvswatch,fill=pvBase,draw=none}\addlegendentry{T2V}
      \addlegendimage{pvswatch,fill=pvSim,draw=none}\addlegendentry{Sim.-only}
      \addlegendimage{pvswatch,fill=pvOurs,draw=none}\addlegendentry{\ours}
      \addplot[fill=pvBase,draw=none,forget plot] coordinates {(\pAaTo,0.8) (\pAaTi,1.8)};
      \addplot[fill=pvOurs,draw=none,forget plot] coordinates {(\pAaRo,1.2) (\pAaRi,2.2) (\HeadBill,3.2)};
      \node[font=\tiny,anchor=west,inner xsep=1pt,inner ysep=0pt,text=black!75] at (axis cs:0,2.8) {T2V: no program to check};
    \end{axis}
    \begin{axis}[pvbars,name=pc,at={(pa.south east)},anchor=south west,xshift=2.55cm,width=1.4cm,height=0.44cm,bar width=3pt,xmax=10,clip=false,nodes near coords={},xtick={0,5,10},x tick label style={font=\tiny},xtick style={draw=black!60},
        ytick={1,2},yticklabels={Indep.,Second},ymin=0.55,ymax=2.45,
        title={(c) Cosmos, \pgfmathprintnumber[fixed,fixed zerofill,precision=1]{\pAcCo} vs \pgfmathprintnumber[fixed,fixed zerofill,precision=1]{\pAcCs} calls}]
      \addplot[fill=pvOurs,draw=none] coordinates {(\pAcDi,1) (\pAcDs,2)};
      \node[font=\tiny,anchor=west,inner xsep=0pt,inner ysep=0pt] at (axis cs:10.4,1) {\textcolor{pvOurs}{\pgfmathprintnumber[fixed,fixed zerofill,precision=1,showpos]{\pAcDi}}};
      \node[font=\tiny,anchor=west,inner xsep=0pt,inner ysep=0pt] at (axis cs:10.4,2) {\textcolor{pvOurs}{\pgfmathprintnumber[fixed,fixed zerofill,precision=1,showpos]{\pAcDs}}};
    \end{axis}
    \begin{axis}[pvbars,name=pb,at={(pc.north west)},anchor=south west,yshift=0.5cm,width=1.4cm,height=0.95cm,bar width=1.95pt,xmax=100,clip=false,nodes near coords={},
        ytick={1,2,3,4.25},yticklabels={76: verified,76: second,76: wrong prog.\,$\downarrow$,100: verified},ymin=0.55,ymax=4.7,
        title={(b) Hard tasks}]
      \addplot[fill=pvSim,draw=none] coordinates {(\pAbSv,0.82) (\pAbSs,1.82) (\pAbSw,2.82) (\pAbSn,4.07)};
      \addplot[fill=pvOurs,draw=none] coordinates {(\pAbRv,1.18) (\pAbRs,2.18) (\pAbRw,3.18) (\pAbRn,4.43)};
      \pvRowVal{pvSim}{\pAbSv}{\pAbRv}{1}\pvRowVal{pvSim}{\pAbSs}{\pAbRs}{2}\pvRowVal{pvSim}{\pAbSw}{\pAbRw}{3}\pvRowVal{pvSim}{\pAbSn}{\pAbRn}{4.25}
    \end{axis}
    \node[anchor=north,inner sep=0pt] at ([yshift=-0.1cm]current bounding box.south) {\pgfplotslegendfromname{pvBeyondLegend}};
  \end{tikzpicture}}
  \caption{\textbf{The lead under other measurers and the verified check} (\%). T2V: best of 8; (c) \ours minus Sim.-only with Cosmos-Transfer2.5 on 600 collisions, in points.}
  \label{fig:beyond}
\end{figure}}%

On the sealed Unseen split, the agent passes 86.3\% of the tasks, and 55.7\% under the verified check (appendix), while T2V reaches 1.6\% when a VLM judge picks the best of eight samples (\cref{tab:main}). The verified check also requires a passing simulation (\cref{sec:setup}).
It outperforms T2V best-of-8 with measurement selection, the registered comparison, by 77.3 points or more on the appendix's two sealed splits.
The independent measurer re-scores the 240 single-event tasks of the test and Unseen splits.
On Unseen, the agent's lead over T2V exceeds 50 points under both measurers (\cref{fig:beyond}a). 
One render of the planner's program already passes 49.4\% of the test tasks, against 1.1\% for one T2V sample, or 4.1\% at four times the tolerance. The threshold is not what holds T2V back: its measurable videos miss the target by a median of over seven tolerances (appendix). 
Even with a perfect pick from eight T2V samples, only 6.6\% of the tasks pass (0\% on Hard). 
On the 100-task subset, NEWTON's public loop passes 7.0\% and our agent 87.0\% (Indep.: 8.8\% and 56.3\%). 
On VideoCoCo's generator, our agent passes 74.0\%, and 29\% of its first renders are unmeasurable, before any measurement reaches the loop, against 78\% of VideoCoCo's videos (appendix). Most unmeasurable videos of VideoCoCo and PhysAgent lack the requested event or do not follow its law (appendix). 

\subsection{More passes with fewer generator calls}
\label{sec:recon}

With each of the five planners, the agent passes 11.6 to 17.9 points more single-event tasks under the independent measurer than the simulation-only agent, using 1.3 to 2.7 generator calls instead of eight (\cref{tab:headline}). 
For each of the five planners, the simulation-only agent can also keep the best of its eight renders: the pick reaches 59.2 to 82.9\%, and ours reaches 60.8 to 83.8\% with 1.3 to 2.7 calls. 
On Unseen, under our measurer, reconciliation adds 15.7 to 20.0 points for each of the four frontier planners (\cref{tab:main}), with fewer than two generator calls per task on average instead of about eight.
\paragraph{Most remaining failures are drifted renders}
For every agent, most measured videos that miss the targets come from a correct program whose render drifted (\cref{fig:outcome}; appendix); \cref{fig:clips} shows four prompts written for display, and Fig.~S7 four test tasks under T2V, VideoCoCo and ours. 
\begin{table}[t]
  \caption{\textbf{Five planners, without and with reconciliation} (test split; Indep.: pass \% under the independent measurer). + pick: the best of the eight, scored by our measurer.}
  \label{tab:headline}
  \centering
  \footnotesize
  \setlength{\tabcolsep}{7pt}
  \renewcommand{\arraystretch}{1.10}\begin{tabular}{@{}l c c c c c c@{}}
    \toprule
    & \multicolumn{4}{c}{Indep.\ $\uparrow$} & \multicolumn{2}{c}{Calls $\downarrow$} \\
    \cmidrule(lr){2-5}\cmidrule(l){6-7}
    Planner & Sim. & + pick & \ours & Gain & Sim. & \ours \\
    \midrule
    Qwen3.5-397B & 49.2 & 59.2 & 60.8 & +11.6 & 7.97 & 2.72 \\
    GPT-6 Astra & 65.4 & 72.9 & 77.1 & +11.7 & 8.00 & 1.95 \\
    GPT-6.1 Sol & 64.6 & 70.0 & 82.5 & +17.9 & 8.00 & 1.94 \\
    Opus~5.5 & 66.7 & 75.0 & 83.8 & +17.1 & 8.00 & 1.37 \\
    Gemini~4 Argon & 69.6 & 82.9 & 82.5 & +12.9 & 8.00 & 1.32 \\
    \bottomrule
  \end{tabular}
\end{table}
\figClips

\subsection{Hard tasks and a second generator}
\label{sec:hard}
\label{sec:external}
\label{sec:chain}

\paragraph{The agent gains where the planner often writes a wrong program}
On Hard and on 100 further hard tasks, sealed before any run, the agent leads the simulation-only agent under the verified check, by 17.1 points on Hard (\cref{fig:beyond}b). On Hard, it delivers a wrong program for 32.9\% of the tasks, against 57.9\%, and simulates 15.3 times per task, against 5.8 under that agent's limit of five re-simulations. With the limit lifted and a measurement pick from eight renders, that agent shows no detectable difference from ours under this check (appendix), at eight generator calls against~3.4~and~3.7. In a post-hoc follow-up on 100 event-chain tasks (not a held-out test), our agent starts from that agent's uncapped program and passes 62.0\% against 41.0\% for a measurement pick from eight renders of it (44.0\% against 30.0\% under the verified check; appendix). 

\paragraph{Matched-budget controls}
Measure-and-stop re-renders until it passes. On 200 program-sensitive collisions under the independent measurer, the agent leads it by 3.5 points and the simulation-only agent with measurement selection by 6.0; shuffling the agent's feedback there costs 11.0 points. The agent also leads measure-and-stop in an equal-simulation audit under the second measurer (appendix).
At equal calls, the agent shows no detectable lead over the simulation-only agent with measurement selection on the test split under the verified check. On the sealed Unseen split, it leads by 4.7 points (appendix, Tab.~\suppTabTextCIReg). 

With Cosmos-Transfer2.5~\cite{cosmos}, the agent leads the simulation-only agent on 600 new collision tasks selected by simulation, under the independent and second measurers (\cref{fig:beyond}c), with 1.3 calls against 7.9. 

\subsection{Measuring picks better than learned judges}
\label{sec:select}
\label{sec:validity}

To isolate the verifier, each keeps one video from random subsets of $b$ of the task's pool (\cref{fig:results}). Measurement selection is the oracle by construction.

\paragraph{Judges recover about a third of the gain}
Of the learned judges, only GPT\nobreakdash-6.1 does so at every budget (\cref{fig:results}a, \cref{tab:pick}).
Measurement selection keeps a passing video 24.1 points more often than GPT\nobreakdash-6.1 (\cref{fig:results}b). In a $2{\times}2$ over verifier kinds, measuring the video adds 16.1 points and knowing the targets 4.7 (independent measurer; appendix). A newer open VLM leaves the gap in place: against Qwen3.8-27B~\cite{qwen38} as the judge, measurement selection keeps a passing video 33.1 points more often. On the selection split, Gemini~4 Argon scoring whole videos picks no better than at random (appendix).

\paragraph{The lead holds under the independent measurer}
Measurement selection stays 11.9 points above GPT\nobreakdash-6.1 (appendix, Tab.~\suppTabTextCI) and recovers about half of the oracle's gain, GPT\nobreakdash-6.1 about a quarter. When every verifier picks only among measurable videos that pass the gate, measurement selection still leads GPT\nobreakdash-6.1 by 5.0 points (appendix).
Both measurers also prefer the reference program's video over one that moves about as much (ours 0.976, independent 0.810; 0.5 is chance), and the Qwen3.5-397B judge shows no detectable preference (0.514; appendix). 
Human annotators judged whether each of 280 videos meets its request. With peak optical flow controlled, the measurement score correlates positively with their judgment (partial rank correlation 0.345); its own correlation with that flow exceeds the registered bound (appendix). On the 200 videos with a unanimous human verdict, the annotators accept 45 of the 46 that the measurer passes (appendix). 
\gdef\PickRows{%
    Random pick & 49.4 & -- & 27.1 & 45.8 \\
    GEOPHYS & 47.2 & \textcolor{black!45}{$-$2.2} & 33.2 & 45.3 \\
    Qwen3.5-397B judge & 52.1 & +2.7 & 22.1 & 48.7 \\
    GPT\nobreakdash-6.1 judge & 62.3 & +12.9 & 17.1 & 55.4 \\
    Measurement (= oracle) & 86.3 & +36.9 & 2.2 & 67.3 \\
}%
\begin{table}[t]
  \caption{\textbf{Five verifiers pick one of the same eight renders} (test split; pass \% of the pick; Indep.\ never selects; grey: not detected).}
  \label{tab:pick}
  \centering
  \footnotesize
  \setlength{\tabcolsep}{8pt}
  \renewcommand{\arraystretch}{1.10}%
  \begin{tabular}{@{}l c c c c@{}}
    \toprule
    & \multicolumn{3}{c}{Our measurer} & Indep. \\
    \cmidrule(lr){2-4}\cmidrule(l){5-5}
    Verifier & Pass $\uparrow$ & Gain & Unmeas.\ $\downarrow$ & Pass $\uparrow$ \\
    \midrule
    \PickRows
    \bottomrule
  \end{tabular}
\end{table}
\subsection{Verifiable outcomes improve the planner}
\label{sec:train}
\pvFigPair{%
\begin{figure}[t]
  \centering
  \input{figures/gen/p8_data}%
  \resizebox{\linewidth}{!}{\begin{tikzpicture}
    \begin{axis}[pvbars,name=pa,width=2.25cm,height=2.60cm,bar width=2.4pt,ytick={1,2,3.1},yticklabels={300: verified,300: ours,76: verified},ymin=0.42,ymax=3.44,
        title={(a) Test and hard tasks},legend to name=pvTrainLegend,pvbarlegend]
      \addlegendimage{area legend,fill=pvBase,draw=none}\addlegendentry{Start}
      \addlegendimage{area legend,fill=pvVLM,draw=none}\addlegendentry{VLM filter}
      \addlegendimage{area legend,fill=pvSim,draw=none}\addlegendentry{Sim.\ filter}
      \addlegendimage{area legend,fill=pvOurs,draw=none}\addlegendentry{Meas.\ filter}
      \addplot[fill=pvBase,draw=none,forget plot] coordinates {(\pBaStv,0.64) (\pBaSto,1.64)};
      \addplot[fill=pvVLM,draw=none,forget plot] coordinates {(\pBaVlv,0.88) (\pBaVlo,1.88) (\pBaHvv,2.98)};
      \addplot[fill=pvSim,draw=none,forget plot] coordinates {(\pBaSiv,1.12) (\pBaSio,2.12)};
      \addplot[fill=pvOurs,draw=none,forget plot] coordinates {(\pBaMev,1.36) (\pBaMeo,2.36) (\pBaHmv,3.22)};
    \end{axis}
    \begin{axis}[pvbars,name=pb,at={(pa.south east)},anchor=south west,xshift=1.45cm,width=1.95cm,height=2.60cm,bar width=3pt,xmax=100,ytick={1,2,3.25,4.25},
        yticklabels={120: ours,120: verified,40: ours,40: verified},ymin=0.5,ymax=4.75,title={(b) Hard tasks},nodes near coords={},clip=false]
      \addplot[fill=pvBase,draw=none] coordinates {(\pBbSo,0.8) (\pBbSv,1.8) (0,3.05) (0,4.05)};
      \addplot[fill=pvOurs,draw=none] coordinates {(\pBbPo,1.2) (\pBbPv,2.2) (\pBbCo,3.45) (\pBbCv,4.45)};
      \addplot[only marks,mark=*,mark size=0.8pt,mark options={fill=white,draw=black,line width=0.3pt}] coordinates {(\pBbPoDa,1.2) (\pBbPoDb,1.2) (\pBbPoDc,1.2) (\pBbPvDa,2.2) (\pBbPvDb,2.2) (\pBbPvDc,2.2) (\pBbCoDa,3.45) (\pBbCoDb,3.45) (\pBbCoDc,3.45) (\pBbCvDa,4.45) (\pBbCvDb,4.45) (\pBbCvDc,4.45)};
      \pvRowVal{pvBase}{\pBbSo}{\pBbPo}{1}\pvRowVal{pvBase}{\pBbSv}{\pBbPv}{2}\pvRowVal{pvBase}{0}{\pBbCo}{3.25}\pvRowVal{pvBase}{0}{\pBbCv}{4.25}
    \end{axis}
    \node[anchor=north,inner sep=0pt] at ([yshift=-0.1cm]$(pa.south west)!0.5!(pb.south east)$) {\pgfplotslegendfromname{pvTrainLegend}};
  \end{tikzpicture}}
  \caption{\textbf{Training on verifiable outcomes} (pass \%). Dots: checkpoints, all gain; Meas.\ filter: online; 120 tasks: main pool.}
  \label{fig:traingain}
\end{figure}}{\figPassKMain}%


Trained on its own trajectories filtered by verifiable outcomes, the 27B planner scores higher under the verified check than with a VLM-judge filter (NEWTON~\cite{newton}; \cref{fig:traingain}a). This holds whether the filter reads the simulation or, with online training on hard tasks, the measured video; each training seed then beats the start at every $k$ (\cref{fig:passk}). On the 76 hard tasks, episodes kept by measurement train a better policy than those kept by a VLM judge, under our measurer (appendix) and the verified check (63.2\% against 52.2\%; \cref{fig:traingain}a). 
On 40 sealed pendulum collisions, it passes 69.2\% after online training (\cref{fig:traingain}b). 
On 200 held-out tasks that the start passes at most half the time, the policy trained with the measurement filter closes about 88\% of the start's gap to the Qwen3.5-397B agent (appendix). 

\subsection{Scope: real photographs}
\label{sec:scope}

Morpheus~\cite{morpheus} is outside the measurer's scope: its real photographs request no constants, and the measurer cannot read most of its slow-motion videos in the loop. Asked for a constant on 57 of these photographs, the agent passes 17.5 points more often under our measurer than the simulation-only agent, which renders once (appendix). 
\par

\section{Conclusion}
\label{sec:conclusion}
\TODO{Final wording after the claims freeze (11-06). Measurer limitations in full go to the supplementary Limitations section (D-030).}

A video agent should check the video that it delivers, not only the program that it simulates. \ours reconciles each generated video with its own simulation. A wrong program is repaired by a free re-simulation and a drifted render by one more generator call, so the agent stops at the first render that passes. 
 Across five planners, it passes 11.6 to 17.9 points more single-event tasks under the independent measurer than the simulation-only agent, with 1.3 to 2.7 generator calls instead of eight.
Every delivered video carries a physics bill that anyone can check against the video and reproduce with the measurer and simulation. 
Because the measurer both steers and scores the agent, we also check, outside the agent's stopping rule, that tracked motion follows the simulation. This check shows that rewriting and re-simulating pays off on hard tasks, where the planner often writes a wrong program.
\bench and the current measurer target rigid bodies (appendix). 
Verifiable outcomes also select better renders than learned judges, keeping a passing video 24.1 points more often than GPT\nobreakdash-6.1, and train the planner better than a VLM-judge filter. 
The measurement that steers the agent is also the better signal. 
\section*{LLM Usage Statement}
LLMs are part of the method and the experiments; \cref{sec:method,sec:experiments} and the appendix describe these components.
Beyond them, we used LLM coding agents (Claude Code from Anthropic and OpenAI Codex) under the authors' direction for ideation, literature search, coding, running experiments, and drafting, translating and revising the paper; they wrote code and drafted text for author revision.
Claude, GPT and Gemini (Google) models also gave reviewer-style feedback and wording suggestions on our drafts.
The authors reviewed and verified the resulting content and take full responsibility for the final manuscript.
{
    \small
    \bibliographystyle{ieeenat_fullname}
    \bibliography{main}
}

\clearpage
\setcounter{section}{0}
\renewcommand{\thesection}{\Alph{section}}
\renewcommand{\theHsection}{appendix.\Alph{section}}
\setcounter{figure}{0}
\setcounter{table}{0}
\setcounter{footnote}{0}
\renewcommand{\thefigure}{S\arabic{figure}}
\renewcommand{\thetable}{S\arabic{table}}
\renewcommand{\theHfigure}{S\arabic{figure}}
\renewcommand{\theHtable}{S\arabic{table}}
\renewcommand{\theHfootnote}{S\arabic{footnote}}
\section*{Appendix}

This appendix gives the full rules of \bench and \bench-Chain (\cref{sec:s-bench,sec:s-chain}), the measurer and consistency gate, their validation and limitations (\cref{sec:s-measurer}), the independent measurer (\cref{sec:s-ind}), the verifiers and agents (\cref{sec:s-agents}), policy training (\cref{sec:s-train}), additional results (\cref{sec:s-results}), reproducibility notes (\cref{sec:s-repro}) and the licenses of all assets (\cref{sec:s-licenses}).


\section{\bench}
\label{sec:s-bench}

\paragraph{Events and targets}
Every clip has 81 frames at \SI{16}{fps} (\SI{5}{s}) and $832{\times}480$ pixels.
Each event has one or two target quantities, and at least one of them depends on the time scale, because a generator that plays the motion too slowly or too fast leaves spatial ratios such as the rebound ratio unchanged.
\begin{itemize}
  \item \emph{Free fall}: effective gravitational acceleration $g$, read with the object's known diameter as the ruler; $g \in [1.0, 12.0]\,\si{m/s^2}$, landing time 1.0--2.0\,s.
  \item \emph{Projectile}: apex-to-range ratio ($\tan\theta/4$ for launch angle $\theta$) and flight time; launch angle 20--70$^\circ$, flight time 1.2--3.0\,s, no rebound.
  \item \emph{Bounce}: mean rebound height ratio ($=e^2$ for restitution $e$) and time between the first two contacts; $e \in [0.6, 0.9]$, drop height 2--4\,m.
  \item \emph{Pendulum}: period; length 0.25--1.5\,m, release angle 10--25$^\circ$, at least two periods in 5\,s.
  \item \emph{Collision}: speed ratio $v_2'/v_1$ (struck ball after impact over striking ball before) and incoming speed $v_1$; mass ratio 0.5--4 (log-uniform), $e \in [0.5, 1]$, $v_1 \in [0.8, 3]\,\si{m/s}$, collision between 1.2 and 2.5\,s with at least 16 frames on either side.
\end{itemize}
Combined events chain two of these: projectile then bounce (calibration), pendulum then collision (selection) and collision then projectile, a struck ball rolling off a table (test).

\paragraph{Sampling and rejection}
Parameters are redrawn until the measured motion lasts at least 1\,s and fits in the clip, and every ball is at least \SI{20}{px} wide and fully in frame during the measured window.
Each object name is used only with diameters plausible for it (for example, 0.23--0.25\,m for a basketball), because the measurer converts pixels to meters with the diameter given in the task.
The task text states outcomes and the setting (height, planet or $g$, object sizes) but never program parameters such as restitution, length or launch speed, and is generated from at least four templates per event.
The visible targets are the reference values rounded to three significant figures.

\paragraph{Splits}
The calibration (120 tasks), selection (180) and test (300) splits use disjoint environment templates (three each), disjoint object names, disjoint ranges of the parameter that drives the main target (each range is cut into six bins, assigned two per split) and different combined events.
The scene templates are living room, lab and studio for training and calibration, gym, warehouse and park for selection, and court, tabletop and planet for test, so the test split is a deliberate shift to scenes no method was tuned on; single-event numerical targets, in contrast, usually have close neighbors in the training pool with different parameters.
About 2,500 training tasks share the calibration domain and are used only for policy training.
Each sealed split comes from the task generator with a new seed and is deduplicated against all earlier task sets; its task list and hidden references are committed before any rendering. 

\paragraph{Tolerances}
A target passes within 10\% relative error, or 0.06 absolute for the rebound ratio.
This is twice the 5\% bound that the measurer meets on 98.8\% of held-out ground-truth clips (\cref{tab:measurer}; on more collision-then-projectile clips it overestimates the incoming speed by about 4\%, \cref{sec:s-measurer}) and far below the errors of current generators (main paper, Tab.~3).

\section{\bench-Chain}
\label{sec:s-chain}

\paragraph{Ramp, roll and box}
A ball is released at rest on a fixed ramp, rolls onto the floor and pushes a box, which slides to a stop.
The task gives the ramp angle, the distance from the foot of the ramp to the box, both objects' sizes and masses and the planet or $g$; the targets are the time from release to impact $t_\text{hit}$ and the distance $d_\text{box}$ the box slides.
The agent must infer the release point and the restitution and friction that produce $d_\text{box}$.

\paragraph{Three-ball chain}
Three balls of different sizes and masses lie in a row on a low-friction table; the first one strikes the second, which strikes the third.
The targets are the ratio of the third ball's speed after impact to the first ball's incoming speed, and the time between the two collisions.

\paragraph{Splits and measurement}
The chain splits reuse the calibration, selection and test domains; the test split has 50 tasks of each type.
The measurer tracks every listed object under its own name and color and checks each contact separately; the struck object must be at rest before each contact.
On Blender renders of the 100 test tasks, the measurer stays within 5\% of the simulation on 97 (48 of 50 ramp-and-box tasks and 49 of 50 three-ball chains). 

\section{Measurer}
\label{sec:s-measurer}
\Cref{tab:measurer} breaks down the measurer's accuracy on simulator ground truth by event (main paper, Sec.~4.1).
\gdef\MeasurerRows{%
    Fall & acceleration & 60 & 100.0 & 0.86 & 0.0 \\
    \grouprow Projectile & apex/range, time & 60 & 98.3 & 0.10 & 1.7 \\
    Bounce & ratio, interval & 60 & 100.0 & 0.04 & 0.0 \\
    \grouprow Pendulum & period & 60 & 100.0 & 0.00 & 0.0 \\
    Collision & ratio, speed & 60 & 100.0 & 0.40 & 0.0 \\
    \grouprow Coll.\ + proj. & ratio, speed & 40 & 92.5 & 0.88 & 0.0 \\
    \midrule
    All & & 340 & 98.8 & 0.17 & 0.3 \\
}

\begin{table}[t]
  \caption{\textbf{Measurer accuracy on simulator ground truth.} ``$\le$5\%'': clips whose largest relative error is at most 5\%; ``Med.\ err.'': median of that error; all columns but $n$ in \%.}
  \label{tab:measurer}
  \centering
  \footnotesize
  \setlength{\tabcolsep}{3.2pt}
  \newcommand{\z}{\ph{00.0}}
  \begin{tabular}{@{}F l r c c Z@{}}
    \toprule
    Event & Quantity & $n$ & $\le$5\% $\uparrow$ & Med.\ err. $\downarrow$ & Unmeas. $\downarrow$ \\
    \midrule
    \MeasurerRows
    \bottomrule
  \end{tabular}
\end{table}

\paragraph{Fits}
Every quantity comes from the fit in \cref{tab:fits}; the same code, applied to the simulated trajectories, gives the reference values.
A mask that comes within 2\,px of the image border is discarded as an incomplete object, and one smaller than 12\,px does not count as a detection; among the three highest-scoring candidates, those whose largest displacement is at least the larger of 3\,px and half a diameter count as moving and are chosen first.
A fit needs at least five tracked frames per fitted segment.
A quantity is unmeasurable when its fit fails, the camera moves by more than 2\,px per frame within the fit window, the objects are tracked in fewer than 80\% of the window's frames, or $R^2$ is below the event's floor.
Its confidence is the product of the tracked fraction, the $R^2$ margin $(R^2 - R^2_\text{min})/(1 - R^2_\text{min})$ and the ruler stability $1 - \mathrm{CV}/0.3$, each clipped to $[0, 1]$, where CV is the relative spread of the object's pixel diameter over the frames.
\begin{table*}[t]
  \caption{\textbf{Per-event fits of the measurer.} Windows are in frames at 16\,fps.}
  \label{tab:fits}
  \centering
  \footnotesize
  \setlength{\tabcolsep}{4pt}
  \begin{tabular}{@{}>{\raggedright}p{2.2cm} >{\raggedright}p{2.5cm} p{0.6\textwidth} c@{}}
    \toprule
    Event & Quantities & Window and fit & Min.\ $R^2$ \\
    \midrule
    Free fall & $g$ & Vertical parabola from release (highest point before landing) to the frame before landing (first contact minimum) & 0.98 \\
    Projectile & apex/range, flight time & Vertical parabola and horizontal line from the first tracked frame until the ball is back within 2\% of its rise above launch height; flight time between the parabola's roots at launch height & 0.98 \\
    Bounce & rebound ratio, interval & Contacts: the first two minima that rise by at least 5\% of the vertical range on both sides; one parabola per arc (release to contact 1, contact 1 to 2, contact 2 to the next minimum; at least 4 frames each), contacts where neighboring parabolas meet; ratio: mean of $h_1/h_0$ and $h_2/h_1$; interval: width of the middle arc at contact level; the second apex must be in view & 0.95 \\
    Pendulum & period & Damped sinusoid on the horizontal position over all tracked frames, at least 1.5 periods & 0.90 \\
    Collision & speed ratio, incoming speed & Contact: first frame in which the struck ball is more than 0.15 diameters from rest (median of its first 8 tracked frames); lines over the 12 frames before the contact, leaving out the 2 frames just before it (incoming ball), and over 12 frames from 2 frames after it (struck ball) & 0.95 \\
    Pendulum, then collision & as collision & Incoming speed: parabola over the 6 frames before the contact (2 left out), differentiated at the contact time & 0.95 \\
    Projectile, then bounce & as bounce & As bounce & 0.95 \\
    Collision, then projectile & as collision & As collision & 0.95 \\
    \bottomrule
  \end{tabular}
\end{table*}

\paragraph{Camera check}
Times are resolved below one frame from the fitted curves.
The camera's translation along each image axis is estimated from brightness profiles of the background, after removing every row or column that any object crosses in any frame, widened by one object diameter.
An axis with fewer than 20 remaining rows or columns, or with almost no contrast, falls back to the signed median displacement of CoTracker3 background tracks.
A clip with more than \SI{2}{px} of translation per frame is unmeasurable.
On 25 ground-truth scenes shifted synthetically by 0, 3 and \SI{5}{px} per frame, horizontally and vertically, no unshifted scene was flagged, every shifted scene was flagged, and the readings were within 20\% of the true shift.
On plain backgrounds the horizontal axis often has too little contrast and falls back to the tracker, whose background tracks a ball moving sideways can drag along: 2 of 40 generated static-camera clips (5\%) were flagged.
\TODO{Sensitivity analysis: the main results when clips that fail only the camera check are accepted; p737 [33]}

\paragraph{Limitations: scope of the measurer}
The measurer covers the rigid-body events of \bench and their combinations; deformable objects, fluids and light are outside its range.
A video is measurable only if the camera moves by at most 2\,px per frame within the fit window, the detector finds the objects from their names, and the objects stay visible and tracked in at least 80\% of the window's frames; otherwise it counts as a failure.
On real photographs it rarely measures collisions: 152 of the agent's 164 collision measurement calls on Morpheus return no value (\cref{sec:s-results}).
The loop's gain over searches that measure without its feedback is shown on program-sensitive tasks selected on Wan2.2 renders (\cref{sec:s-hard}) and in the equal-simulation audit, where all arms share the first render and the gain arises on the tasks where it fails the in-loop check.
Measurability bounds where the loop can act: a video that it cannot measure gives it no feedback. 
The measurer can track the wrong object when a large static object matches the noun, and the collision fit assumes that the struck ball is at rest before contact.
Programs without a support surface can violate this; across the delivered test videos of the reconciliation agent at $b = 8$, 4 clips show a struck ball that moves before contact yet received a reading; counting every such task as failed changes its pass rate from 86.0\% to 85.7\% (79.7\% to 79.0\% at $b = 4$, 93.7\% to 92.3\% at $b = 16$), and leaves the video-VLM agent at 55.7\%.
The measurers of all three combined events meet the same standard as the single events (at least 90\% of all clips and 85\% of each event's clips within 5\% of the truth) on held-out ground truth; \cref{tab:measurer} lists the test combination.
The larger collision-then-projectile ground-truth set quantifies a bias in the incoming speed: on 300 clips sampled from 1,600 new training tasks of this event and weighted back to them, our measurer reads it 4.2\% [4.0, 4.4] high on average and within 5\% on 68.3\% [66.7, 69.6] of the clips, most often for small balls, close cameras and slow approaches.
Since these clips render the simulation itself, this is an error of the measurer, not of the video.
On the same clips the speed ratio is within 5\% throughout (mean absolute error 0.16\%), and the second measurer (\cref{sec:s-ind}) measures every clip, with a mean absolute error of 0.11\% on the incoming speed.

\paragraph{Consistency gate}
Re-running the gate on the same 1,600 clips changes 8 decisions (99.5\% agreement) because GPU inference is nondeterministic; all results use one fixed run.

\section{Independent measurer}
\label{sec:s-ind}
\Cref{tab:s-checks-ci} checks the verifier without our measurer and gives the values that the main paper quotes, with 95\% intervals.

\paragraph{Perspective}
A search that renders until our measurer passes also collects the measurer's misreadings, most often through perspective.
Perspective causes the largest misreading of our measurer.
In a collision, the two balls move at different depths and in different time windows.
The camera therefore magnifies them differently, and the ratio of their pixel speeds is not the ratio of their speeds in the world.
On one test task, the same fit window gives a speed ratio of 0.828 in world coordinates and 0.742 from the ideal pixel trajectory.
The verified check does not turn pixels into speeds: it compares the tracked path with the simulation projected into the image, and it checks the requested values in the simulation. 

\begin{table}[h]
  \caption{\textbf{Checking the verifier without our measurer} ($b = 8$).}
  \label{tab:s-checks-ci}
  \centering
  \footnotesize
  \setlength{\tabcolsep}{2.6pt}
  \newcommand{\ci}{{\scriptsize\ph{[0.0, 0.0]}}}
  \begin{tabular}{@{}F c Z@{}}
    \toprule
    Check & Value & 95\% CI \\
    \midrule
    \multicolumn{3}{@{}l}{\textit{Verifier $2{\times}2$ on fixed pools, $b = 8$ (pp), 240 single-event tasks}} \\
    Measuring the video & +16.1 & {\scriptsize[12.8, 19.4]} \\
    \grouprow Knowing the targets & +4.7 & {\scriptsize[2.5, 7.0]} \\
    Interaction & +5.0 & {\scriptsize[0.9, 9.3]} \\
    \midrule
    \multicolumn{3}{@{}l}{\textit{Human ratings, 280 videos}} \\
    Residual $\rho$(measured score, physics $|$ motion) & +0.33 & {\scriptsize[0.21, 0.44]} \\
    \grouprow $|\rho|$(measured score, motion) $\downarrow$ & 0.55 & {\scriptsize[0.47, 0.62]} \\
    Agreement / $\kappa$, unanimous annotators ($n$ = 200) & \multicolumn{2}{c@{}}{0.645 / 0.343} \\
    \midrule
    \multicolumn{3}{@{}l}{\textit{Model-judge proxy: residual $\rho$(score, rating $|$ motion)}} \\
    Measured score & +0.39 & {\scriptsize[0.28, 0.49]} \\
    \grouprow VLM judge (Qwen3.5-397B) & +0.13 & {\scriptsize[0.001, 0.25]} \\ 
    WMReward & +0.09 & {\scriptsize[$-$0.04, 0.23]} \\
    \grouprow GEOPHYS (reported only) & $-$0.02 & {\scriptsize[$-$0.14, 0.11]} \\
    \bottomrule
  \end{tabular}
\end{table}

The independent measurer follows each object with CoTracker3 point tracks seeded inside the first-frame detection and takes their robust median as the object center; each quantity has a different estimator from the main measurer (for example, a robust mean of central-difference accelerations for free fall instead of a parabola fit).
It shares with the main measurer the object detector, the ruler (the object diameter given in the task) and the definition of a collision's incoming speed: the velocity over the 12 frames before the contact, leaving out the 2 frames just before it, where each measurer detects the contact frame in the video itself.
Neither measurer reads the hidden reference: the task gives only the event type, the object names and their diameters, and the simulator computes the reference with the same fitting code and the same definitions (\cref{tab:fits}).
It was tuned on ground-truth clips of the training domain and validated on 116 fresh held-out clips under the main measurer's standard (at least 90\% of all clips and 85\% of each event's clips within 5\% of the truth): 92.2\% of the clips are within 5\%, every single event passes, and 13 of 20 collision-then-projectile clips do, with its pixel scale about 10\% too small on that event.
Because the collision-then-projectile event is below the per-event bar, it re-scores only the 240 single-event test tasks.
Of the 204 delivered videos of the locked reconciliation agent on these tasks whose bill reports a pass, the independent measurer confirms 141 of the 160 videos it can measure (88.1\%) and cannot measure 44.

\paragraph{A second measurer from camera geometry}
A second measurer places each object in 3D from the camera geometry instead of the ruler: OWLv2~\cite{owlv2} detections and SAM~2.1 masks give the object's image position, and each viewing ray is intersected with the plane of motion of the candidate's own simulation.
Its localization and scale are thus independent of our measurer, but it turns the trajectory into physical quantities with the same per-event fits; \cref{tab:s-measurers} lists what the three measurers share.
\begin{table}[t]
  \caption{\textbf{What the three measurers share.} No measurer reads the hidden reference.}
  \label{tab:s-measurers}
  \centering
  \footnotesize
  \setlength{\tabcolsep}{2.4pt}
  \newcommand{\same}{\textcolor{pvBase}{= ours}}
  \begin{tabular}{@{}F >{\raggedright\arraybackslash}p{0.22\linewidth} >{\raggedright\arraybackslash}p{0.22\linewidth} >{\raggedright\arraybackslash}p{0.22\linewidth}@{}}
    \toprule
    & Ours & Independent & Second \\
    \midrule
    Detection & Grounding DINO & \same & OWLv2 \\
    \grouprow Position & SAM~2.1 mask centroid & CoTracker3 tracks, robust median & SAM~2.1 mask \\
    Scale & object diameter & \same & camera ray on the plane of motion \\
    \grouprow Quantities & per-event fits & own estimators & \same \\
    Incoming speed & 12 frames before contact & \same & \same \\
    \grouprow Validated on & all events & single events & single, collision $\to$ projectile \\
    In the loop & yes & no & no \\
    \bottomrule
  \end{tabular}
\end{table}

It measures all 300 held-out single-event ground-truth clips and all 40 collision-then-projectile clips within 5\%, and every clip of the larger collision-then-projectile set of \cref{sec:s-measurer}, all within 5\%.
We use it where the target is hidden: 50 compound-pendulum tasks give the rod length, the rod and bob masses, the ball diameter and the release angle but not the period, so measurement selection can only reconcile each video with the candidate's own simulation.
On a controlled pool of four programs with four seeds per task, a passing video (measurable, through the gate, period within 10\% of the hidden reference) is kept more often by measurement selection than by the Qwen3.5-397B judge at $b = 8$: 11.2 points [6.2, 17.2] when the second measurer decides the pass and 16.6 [10.1, 23.9] when ours does.

\begin{figure*}[tp]
  \centering
  \includegraphics[height=.437\linewidth]{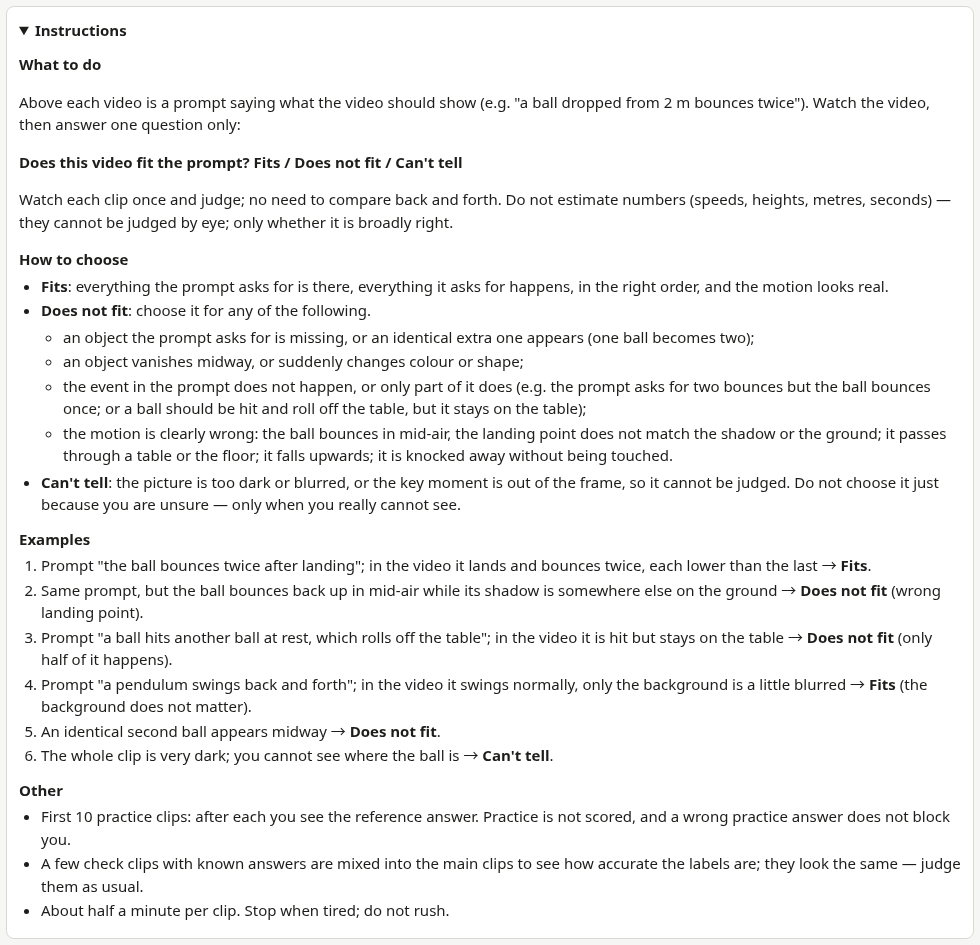}\hfill
  \includegraphics[height=.437\linewidth]{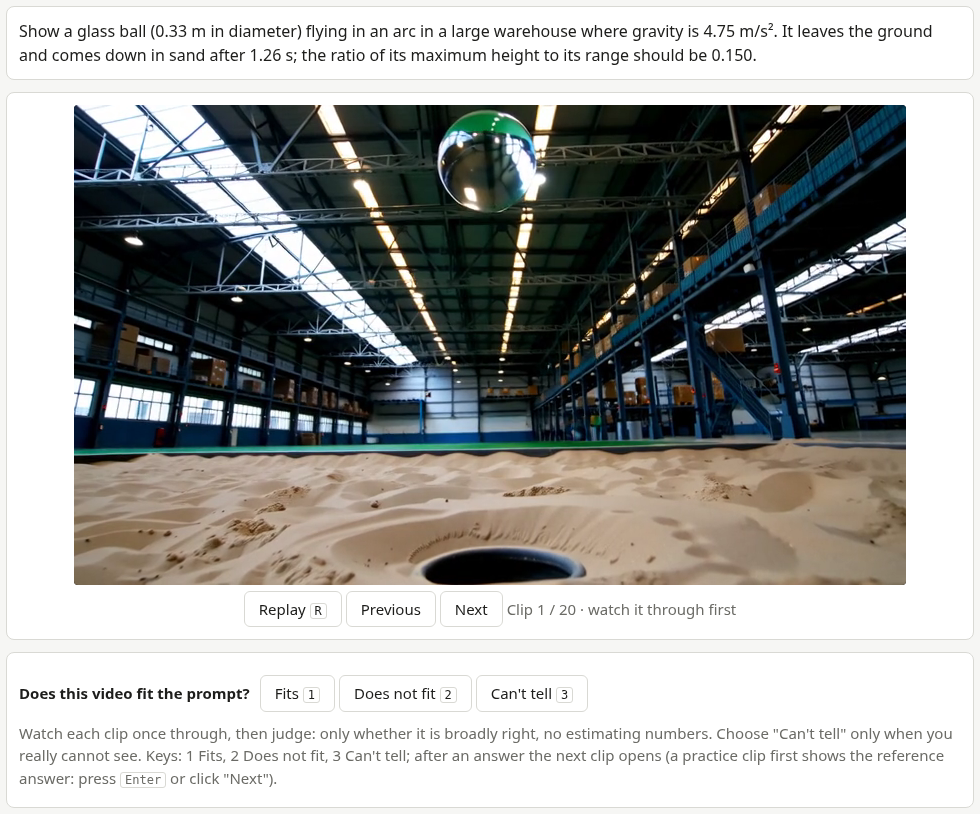}\\[3pt]
  \includegraphics[height=.437\linewidth]{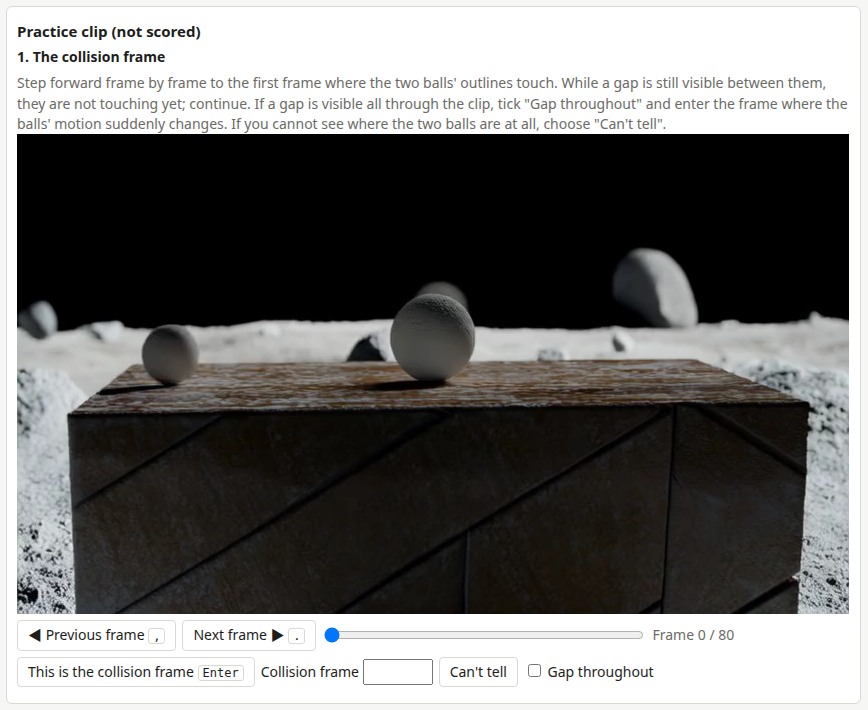}\hfill
  \includegraphics[height=.437\linewidth]{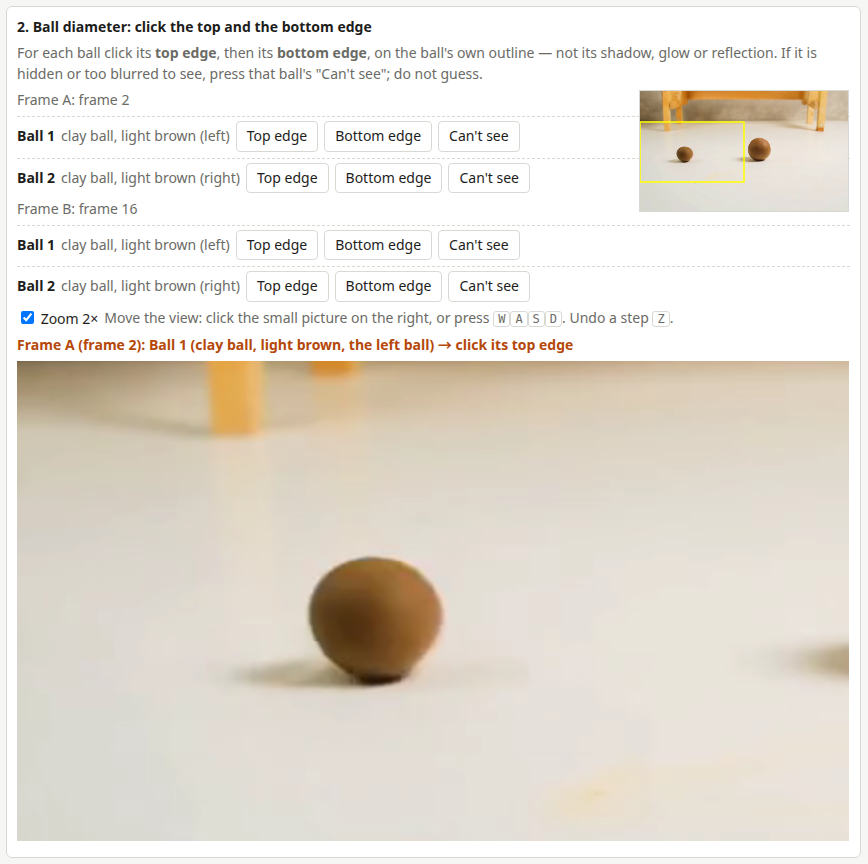}
  \caption{\textbf{The pages of the two human checks:} the rating study (top: its instructions, and one video with its request and the three answers) and the collision check (bottom: the contact frame, and the ball diameters). The text is translated into English for display; the annotators used the Chinese pages.}
  \label{fig:s-annot}
\end{figure*}

\paragraph{Human ratings}
Annotators rate 280 videos, with 20 quality-control videos mixed in.
They read only the task text, without a rendered reference, and answer one question: does the video meet the task's requirements (yes, no or cannot tell)?
\Cref{fig:s-annot} (top) shows the page, where the three answers read \emph{Fits}, \emph{Does not fit} and \emph{Can't tell}.
Six annotators took part. One of them answered two of seven quality-control videos wrongly, and the rule fixed in advance excludes that annotator's answers. Of the 280 videos, 166 then have two annotators, 88 have three and 26 have four.
A video's human score is the share of its annotators who answer yes. Five answers of ``cannot tell'' are left out, which leaves two videos with a single answer.
\Cref{tab:s-human} gives the readout, whose rules were fixed before any answer was read.
With peak optical flow controlled, the measured score correlates positively with the human score (partial Spearman correlation 0.345), and the interval excludes zero.
The second registered condition bounds the measured score's own correlation with peak flow at 0.5; that correlation is $-0.549$, so the bound is exceeded (see \emph{Score and motion} below).
On the 200 videos where all annotators of a video agree, they accept 45 of the 46 videos that the measurer passes.
The measurer is the stricter of the two: it passes 45 of the 115 videos that the annotators accept. The two agree on 129 of the 200 videos (0.645; Cohen's $\kappa$ 0.343).
Between two annotators, $\kappa$ is 0.526 on the 278 videos with at least two answers; when a video has more, we take the two earliest.
Three limits apply. Most videos have two annotators. An annotator cannot see a numerical error of 10\%. The question asks whether a video meets its request, which is closer to what the measurer checks than a rating of physical plausibility.
\begin{table}[t]
  \caption{\textbf{Human ratings: the registered readout.} $M$: measured score; $H$: human score; $F$: peak optical flow; intervals from a bootstrap over tasks.}
  \label{tab:s-human}
  \centering
  \footnotesize
  \setlength{\tabcolsep}{3pt}
  \begin{tabular}{@{}>{\raggedright\arraybackslash}p{4.3cm} l@{}}
    \toprule
    \multicolumn{2}{@{}l}{\emph{Registered conditions (280 videos)}} \\
    (a) partial $\rho(M, H \mid F) > 0$ & 0.345 [0.234, 0.450] \\
    \quad with spline residuals & 0.329 [0.215, 0.438] \\
    \quad without 11 hard-to-see videos (269) & 0.340 [0.229, 0.448] \\
    (b) $|\rho(M, F)| < 0.5$: exceeded & $-0.549$ [$-0.620$, $-0.472$] \\
    \midrule
    \multicolumn{2}{@{}l}{\emph{Measurer and unanimous annotators (200 videos)}} \\
    annotators accept: measurer passes / fails & 45 / 70 \\
    annotators reject: measurer passes / fails & 1 / 84 \\
    agreement, Cohen's $\kappa$ & 0.645, 0.343 \\
    \quad without the 11 videos (190) & 0.642, 0.329 \\
    \midrule
    \multicolumn{2}{@{}l}{\emph{Between annotators (278 videos)}} \\
    agreement, Cohen's $\kappa$ & 0.766, 0.526 \\
    \bottomrule
  \end{tabular}
\end{table}

\paragraph{Motion confound}
A score can correlate with the physics rating only because both follow how much moves in the clip.
We therefore rank the score and the rating, regress each rank on the logarithm of the clip's peak optical flow with a natural spline of 5 degrees of freedom, and correlate the residuals (residual $\rho$, \cref{tab:s-checks-ci}).
The registered analysis covers the VLM judge and WMReward; GEOPHYS results are descriptive.
On synthetic data without any true correlation, where both quantities depend on motion as an inverted U, the spline residuals report a significant correlation in about 5\% of the runs (at most 8\% with the 280 rated clips of our study).

\gdef\MotionRows{%
    \multicolumn{5}{@{}l}{\emph{Sealed 300 tasks, our measurer}} \\
    \quad Agent $-$ T2V best-of-8, measurement selection & $-$1.842 {\scriptsize[$-$2.126, $-$1.578]} & +78.0 {\scriptsize[70.0, 86.0]} & +85.0 {\scriptsize[78.0, 92.0]} & +78.0 {\scriptsize[70.0, 86.0]} \\
    \midrule
    \multicolumn{5}{@{}l}{\emph{Program-sensitive collisions (200), independent measurer}} \\
    \quad Agent $-$ measure-and-stop resampling & $-$0.001 {\scriptsize[$-$0.008, 0.006]} & +7.5 {\scriptsize[1.5, 13.4]} & 0.0 {\scriptsize[$-$4.5, 4.5]} & +4.5 {\scriptsize[0.0, 10.4]} \\
    \quad Agent $-$ writing new programs & $-$0.003 {\scriptsize[$-$0.011, 0.002]} & +4.5 {\scriptsize[0.0, 10.4]} & +7.6 {\scriptsize[1.5, 13.6]} & +4.5 {\scriptsize[$-$1.5, 11.9]} \\
    \quad Agent $-$ simulation-only, measurement selection & $-$0.000 {\scriptsize[$-$0.006, 0.006]} & +6.0 {\scriptsize[1.5, 11.9]} & +7.6 {\scriptsize[0.0, 15.2]} & +4.5 {\scriptsize[0.0, 10.4]} \\
}
\paragraph{Score and motion}
As registered, the validation also requires that the measured score itself correlate with peak optical flow by less than 0.5 in absolute value (Spearman, point estimate).
On the 280 videos chosen for rating the correlation is $-0.549$ [$-0.620$, $-0.472$] (bootstrap over tasks), and $-0.541$ on all 788 scored videos.
By the registered rule, selection and training gains are claimed on the \bench metric; only human ratings controlled for motion can show physically more plausible videos.
A post-hoc split by how the videos were made gives $-0.112$ for controlled renders (96 videos), $-0.157$ for videos chosen by the verifiers (89) and $-0.172$ for text-to-video samples (95); $-0.119$, $-0.151$ and $-0.196$ on the measurable videos alone; $-0.141$ with ranks normalised within each group; and $-0.206$, $-0.082$ and $-0.085$ on all 788 videos.
Most of the pooled correlation thus comes from differences between the groups: controlled renders move least (median peak flow 0.43 pixels per frame, against 2.34 and 2.05) and are most often measurable (80\%, against 38\% and 20\%), while measurement selection chooses only within one pool.
\begin{table*}[tp]
  \caption{\textbf{Descriptive motion comparisons.} Brackets show pointwise 95\% task-bootstrap intervals without multiplicity correction; flow differences use only the pairs in which both videos have a valid flow.}
  \label{tab:s-motion}
  \centering
  \footnotesize
  \resizebox{\linewidth}{!}{\begin{tabular}{@{}l c c c c@{}}
    \toprule
    & & \multicolumn{3}{c}{Pass-rate difference (points) by motion third} \\
    \cmidrule(lr){3-5}
    Comparison & $\Delta$ peak flow (px/frame) & Low & Mid & High \\
    \midrule
\MotionRows
    \bottomrule
  \end{tabular}}
\end{table*}

To see whether the gains come from choosing videos that move less, we compare the peak optical flow of the two arms' delivered videos, computed with the same Farneback settings as the correlation above (\cref{tab:s-motion}).
The comparison uses the task--seed pairs in which both arms delivered a video and its flow could be computed.
We also split each experiment's tasks into thirds by the largest per-frame displacement of the moving objects in the reference simulation; each third keeps the registered primary readout and its original denominator.
Against T2V best-of-8 with measurement selection on the sealed 300 tasks, the mean paired difference in peak flow is $-1.842$ [$-2.126$, $-1.578$] pixels per frame.
On the program-sensitive collisions, the flow difference of every comparison has an interval that includes 0.
For the comparisons and measurers shown in \cref{tab:s-motion}, every pass-rate difference has a point estimate of at least 0 in each third. 

\paragraph{Collisions checked by hand}
On collision tasks, two readings of the measurer rest on things that a person can check in the video.
The ball's diameter in pixels sets the scale, and the frame in which the balls touch separates the motion before the collision from the motion after it.
We drew 30 delivered videos of collision tasks from the test split: 15 single collisions and 15 collisions followed by a projectile, half from the reconciliation agent and half from the simulation-only agent.
Three annotators took part, and two of them marked each video.
In two given frames, they clicked the top and the bottom edge of each ball.
They also gave the frame in which the balls first touch or, when a gap stays visible between the balls, the frame in which their motion changes (\cref{fig:s-annot}, bottom).
All three annotators passed four control clips rendered from the simulation, in which the diameters and the contact frame are known.
The two thresholds were fixed before any answer was read.

On the 26 videos in which both annotators measured the diameter of the same ball, the measurer's diameter is 0.997 of theirs at the median (95\% interval 0.986 to 1.014); the threshold asks for a median between 0.97 and 1.03 and an interval inside 0.95 to 1.05.
A scale error of this size changes a measured incoming speed by 0.3\%.
If a ball counts as soon as one annotator measured it, all 30 videos enter and the median is 1.002.
The measurer's contact frame lies within one frame of the annotators' on 28 of the 29 videos in which both marked one, against a threshold of 80\%.

\gdef\RCOc{0.976}
\gdef\RCOcLo{0.946}
\gdef\RCOcHi{0.997}
\gdef\RCOctwo{0.938}
\gdef\RCOctwoLo{0.833}
\gdef\RCOctwoHi{1.000}
\gdef\RCOcthree{0.973}
\gdef\RCOcthreeLo{0.929}
\gdef\RCOcthreeHi{1.000}
\gdef\RCOcfive{1.000}
\gdef\RCOcfiveLo{1.000}
\gdef\RCOcfiveHi{1.000}
\gdef\RCOa{0.981}
\gdef\RCOaLo{0.960}
\gdef\RCOaHi{0.996}
\gdef\RCOatwo{0.969}
\gdef\RCOatwoLo{0.913}
\gdef\RCOatwoHi{1.000}
\gdef\RCOathree{0.975}
\gdef\RCOathreeLo{0.950}
\gdef\RCOathreeHi{0.994}
\gdef\RCOafive{1.000}
\gdef\RCOafiveLo{1.000}
\gdef\RCOafiveHi{1.000}
\gdef\RCOm{1.000}
\gdef\RCOmLo{1.000}
\gdef\RCOmHi{1.000}
\gdef\RCOmtwo{1.000}
\gdef\RCOmtwoLo{1.000}
\gdef\RCOmtwoHi{1.000}
\gdef\RCOmthree{1.000}
\gdef\RCOmthreeLo{1.000}
\gdef\RCOmthreeHi{1.000}
\gdef\RCOmfive{1.000}
\gdef\RCOmfiveLo{1.000}
\gdef\RCOmfiveHi{1.000}
\gdef\RCIc{0.810}
\gdef\RCIcLo{0.739}
\gdef\RCIcHi{0.875}
\gdef\RCIctwo{0.688}
\gdef\RCIctwoLo{0.500}
\gdef\RCIctwoHi{0.854}
\gdef\RCIcthree{0.768}
\gdef\RCIcthreeLo{0.643}
\gdef\RCIcthreeHi{0.875}
\gdef\RCIcfive{0.913}
\gdef\RCIcfiveLo{0.825}
\gdef\RCIcfiveHi{0.975}
\gdef\RCIa{0.823}
\gdef\RCIaLo{0.775}
\gdef\RCIaHi{0.867}
\gdef\RCIatwo{0.750}
\gdef\RCIatwoLo{0.656}
\gdef\RCIatwoHi{0.838}
\gdef\RCIathree{0.806}
\gdef\RCIathreeLo{0.737}
\gdef\RCIathreeHi{0.875}
\gdef\RCIafive{0.913}
\gdef\RCIafiveLo{0.825}
\gdef\RCIafiveHi{0.975}
\gdef\RCIm{0.954}
\gdef\RCImLo{0.918}
\gdef\RCImHi{0.985}
\gdef\RCImtwo{0.966}
\gdef\RCImtwoLo{0.914}
\gdef\RCImtwoHi{1.000}
\gdef\RCImthree{1.000}
\gdef\RCImthreeLo{1.000}
\gdef\RCImthreeHi{1.000}
\gdef\RCImfive{0.913}
\gdef\RCImfiveLo{0.825}
\gdef\RCImfiveHi{0.975}
\gdef\RCAc{0.984}
\gdef\RCAcLo{0.957}
\gdef\RCAcHi{1.000}
\gdef\RCActwo{0.938}
\gdef\RCActwoLo{0.833}
\gdef\RCActwoHi{1.000}
\gdef\RCActhree{1.000}
\gdef\RCActhreeLo{1.000}
\gdef\RCActhreeHi{1.000}
\gdef\RCAcfive{1.000}
\gdef\RCAcfiveLo{1.000}
\gdef\RCAcfiveHi{1.000}
\gdef\RCAa{0.958}
\gdef\RCAaLo{0.929}
\gdef\RCAaHi{0.983}
\gdef\RCAatwo{0.906}
\gdef\RCAatwoLo{0.831}
\gdef\RCAatwoHi{0.969}
\gdef\RCAathree{0.969}
\gdef\RCAathreeLo{0.913}
\gdef\RCAathreeHi{1.000}
\gdef\RCAafive{1.000}
\gdef\RCAafiveLo{1.000}
\gdef\RCAafiveHi{1.000}
\gdef\RCAm{1.000}
\gdef\RCAmLo{1.000}
\gdef\RCAmHi{1.000}
\gdef\RCAmtwo{1.000}
\gdef\RCAmtwoLo{1.000}
\gdef\RCAmtwoHi{1.000}
\gdef\RCAmthree{1.000}
\gdef\RCAmthreeLo{1.000}
\gdef\RCAmthreeHi{1.000}
\gdef\RCAmfive{1.000}
\gdef\RCAmfiveLo{1.000}
\gdef\RCAmfiveHi{1.000}
\gdef\RCVc{0.514}
\gdef\RCVcLo{0.438}
\gdef\RCVcHi{0.587}
\gdef\RCVctwo{0.500}
\gdef\RCVctwoLo{0.344}
\gdef\RCVctwoHi{0.646}
\gdef\RCVcthree{0.589}
\gdef\RCVcthreeLo{0.438}
\gdef\RCVcthreeHi{0.741}
\gdef\RCVcfive{0.469}
\gdef\RCVcfiveLo{0.369}
\gdef\RCVcfiveHi{0.569}
\gdef\RCVa{0.500}
\gdef\RCVaLo{0.448}
\gdef\RCVaHi{0.552}
\gdef\RCVatwo{0.469}
\gdef\RCVatwoLo{0.381}
\gdef\RCVatwoHi{0.556}
\gdef\RCVathree{0.556}
\gdef\RCVathreeLo{0.456}
\gdef\RCVathreeHi{0.656}
\gdef\RCVafive{0.475}
\gdef\RCVafiveLo{0.388}
\gdef\RCVafiveHi{0.563}
\gdef\RCVm{0.469}
\gdef\RCVmLo{0.410}
\gdef\RCVmHi{0.531}
\gdef\RCVmtwo{0.491}
\gdef\RCVmtwoLo{0.379}
\gdef\RCVmtwoHi{0.612}
\gdef\RCVmthree{0.438}
\gdef\RCVmthreeLo{0.321}
\gdef\RCVmthreeHi{0.563}
\gdef\RCVmfive{0.475}
\gdef\RCVmfiveLo{0.388}
\gdef\RCVmfiveHi{0.563}
\gdef\RCWc{0.418}
\gdef\RCWcLo{0.326}
\gdef\RCWcHi{0.511}
\gdef\RCWctwo{0.521}
\gdef\RCWctwoLo{0.333}
\gdef\RCWctwoHi{0.708}
\gdef\RCWcthree{0.411}
\gdef\RCWcthreeLo{0.250}
\gdef\RCWcthreeHi{0.589}
\gdef\RCWcfive{0.363}
\gdef\RCWcfiveLo{0.225}
\gdef\RCWcfiveHi{0.500}
\gdef\RCWa{0.496}
\gdef\RCWaLo{0.433}
\gdef\RCWaHi{0.563}
\gdef\RCWatwo{0.538}
\gdef\RCWatwoLo{0.438}
\gdef\RCWatwoHi{0.638}
\gdef\RCWathree{0.575}
\gdef\RCWathreeLo{0.463}
\gdef\RCWathreeHi{0.675}
\gdef\RCWafive{0.375}
\gdef\RCWafiveLo{0.263}
\gdef\RCWafiveHi{0.500}
\gdef\RCWm{0.495}
\gdef\RCWmLo{0.418}
\gdef\RCWmHi{0.572}
\gdef\RCWmtwo{0.569}
\gdef\RCWmtwoLo{0.414}
\gdef\RCWmtwoHi{0.724}
\gdef\RCWmthree{0.589}
\gdef\RCWmthreeLo{0.446}
\gdef\RCWmthreeHi{0.732}
\gdef\RCWmfive{0.375}
\gdef\RCWmfiveLo{0.263}
\gdef\RCWmfiveHi{0.500}
\gdef\RCOs{0.986}
\gdef\RCOsLo{0.970}
\gdef\RCOsHi{1.000}
\gdef\RCOstwo{0.979}
\gdef\RCOstwoLo{0.938}
\gdef\RCOstwoHi{1.000}
\gdef\RCOsthree{0.973}
\gdef\RCOsthreeLo{0.929}
\gdef\RCOsthreeHi{1.000}
\gdef\RCOsfive{1.000}
\gdef\RCOsfiveLo{1.000}
\gdef\RCOsfiveHi{1.000}
\gdef\RCOsa{0.985}
\gdef\RCOsaLo{0.969}
\gdef\RCOsaHi{0.998}
\gdef\RCOsatwo{0.994}
\gdef\RCOsatwoLo{0.981}
\gdef\RCOsatwoHi{1.000}
\gdef\RCOsathree{0.963}
\gdef\RCOsathreeLo{0.919}
\gdef\RCOsathreeHi{0.994}
\gdef\RCOsafive{1.000}
\gdef\RCOsafiveLo{1.000}
\gdef\RCOsafiveHi{1.000}
\gdef\RCIs{0.902}
\gdef\RCIsLo{0.853}
\gdef\RCIsHi{0.946}
\gdef\RCIstwo{0.854}
\gdef\RCIstwoLo{0.708}
\gdef\RCIstwoHi{0.979}
\gdef\RCIsthree{0.821}
\gdef\RCIsthreeLo{0.732}
\gdef\RCIsthreeHi{0.911}
\gdef\RCIsfive{0.988}
\gdef\RCIsfiveLo{0.963}
\gdef\RCIsfiveHi{1.000}
\gdef\RCIsa{0.877}
\gdef\RCIsaLo{0.840}
\gdef\RCIsaHi{0.913}
\gdef\RCIsatwo{0.838}
\gdef\RCIsatwoLo{0.763}
\gdef\RCIsatwoHi{0.906}
\gdef\RCIsathree{0.819}
\gdef\RCIsathreeLo{0.744}
\gdef\RCIsathreeHi{0.888}
\gdef\RCIsafive{0.975}
\gdef\RCIsafiveLo{0.938}
\gdef\RCIsafiveHi{1.000}
\gdef\RCVs{0.489}
\gdef\RCVsLo{0.421}
\gdef\RCVsHi{0.554}
\gdef\RCVstwo{0.521}
\gdef\RCVstwoLo{0.375}
\gdef\RCVstwoHi{0.667}
\gdef\RCVsthree{0.384}
\gdef\RCVsthreeLo{0.241}
\gdef\RCVsthreeHi{0.527}
\gdef\RCVsfive{0.544}
\gdef\RCVsfiveLo{0.463}
\gdef\RCVsfiveHi{0.619}
\gdef\RCVsa{0.525}
\gdef\RCVsaLo{0.477}
\gdef\RCVsaHi{0.573}
\gdef\RCVsatwo{0.569}
\gdef\RCVsatwoLo{0.481}
\gdef\RCVsatwoHi{0.656}
\gdef\RCVsathree{0.494}
\gdef\RCVsathreeLo{0.406}
\gdef\RCVsathreeHi{0.581}
\gdef\RCVsafive{0.513}
\gdef\RCVsafiveLo{0.438}
\gdef\RCVsafiveHi{0.588}
\gdef\RCnptwo{26}
\gdef\RCnttwo{24}
\gdef\RCratetwo{32.5}
\gdef\RCstilltwo{0}
\gdef\RCnpthree{35}
\gdef\RCntthree{28}
\gdef\RCratethree{43.8}
\gdef\RCstillthree{3}
\gdef\RCnpfive{66}
\gdef\RCntfive{40}
\gdef\RCratefive{82.5}
\gdef\RCstillfive{0}
\gdef\RCnp{127}
\gdef\RCnt{92}
\gdef\RCnpm{173}
\gdef\RCntm{97}
\gdef\RCOwin{233}
\gdef\RCOloss{2}
\gdef\RCOtie{5}
\gdef\RCIwin{185}
\gdef\RCIloss{30}
\gdef\RCItie{25}
\gdef\RCAwin{228}
\gdef\RCAloss{8}
\gdef\RCAtie{4}
\gdef\RCVwin{70}
\gdef\RCVloss{70}
\gdef\RCVtie{100}
\gdef\RCWwin{119}
\gdef\RCWloss{121}
\gdef\RCWtie{0}
\gdef\RCthrtwo{0.072}
\gdef\RCthrthree{0.063}
\gdef\RCthrfive{0.022}
\paragraph{Reference-consistency test}
Does a verifier prefer the video that follows the reference program when the two videos move about equally?
We take 120 tasks, the first 40 feasible ones of each kind for projectiles, bounces and collisions (seed stream 80001), and render two programs per task with the controlled renderer of the main experiments (Wan2.2-Fun-A14B-Control, 20 steps, depth control, strength 1.0) and the same two render seeds.
Program $A$ is the one that produced the hidden reference.
Program $B$ changes one requested quantity, fixed in advance for each kind, by the first step that keeps its simulated peak pixel speed within 5\% of $A$'s.
$B$ keeps the stated heights, angles, diameters and gravity, and its other requested quantities stay within 9\% of the request (for collisions, the incoming speed as well).
So $B$ meets every request except the changed one within tolerance, although its other values are not identical to $A$'s.
$B$ may follow a different but consistent physics, and the test does not call it wrong.
Free falls and pendulums are left out.
For them, any change of a requested quantity also changes how much moves: the landing speed is $\sqrt{2gh}$, and a pendulum's peak speed grows with the square root of its length.

A pair is one task with one render seed, which gives 240 pairs.
The peak optical flow of a clip is the largest per-frame mean of its optical flow, computed as in the motion analysis above.
It mixes in the background, the object's area and its texture, and it does not control displacement, mean motion or the time of events.
A pair has close peak optical flow when the larger peak flow is at most 1.15 times the smaller and neither clip is near-still.
A clip is near-still when its peak flow is below 10\% of the median over that kind's $A$ clips.
This holds for \RCnptwo\ pairs from \RCnttwo\ tasks for projectiles, \RCnpthree\ from \RCntthree\ for bounces and \RCnpfive\ from \RCntfive\ for collisions (\cref{tab:s-e080-flow}).
Each kind meets the registered minimum of 20 pairs from 10 tasks, so all three enter the pooled reading (\RCnp\ pairs from \RCnt\ tasks).

Each verifier ranks the two videos with its rule from the selection experiments.
Our measurer and the independent one take the largest error over the requested quantities, relative to each tolerance, and rank an unmeasurable or gated-out video last.
The Qwen3.5-397B judge sees the task with its targets and a frame grid of each video, once per video.
The second measurer reads the program behind each video, and WMReward does not read the request.
A pair scores 1 when the $A$ video ranks first, 0 when the $B$ video does, and 0.5 on a tie, including two unmeasurable videos.
We average the scores over the pairs of a task and then over tasks; the intervals are 95\% percentile intervals of 10,000 bootstraps over tasks, stratified by kind.
No score is missing, so the two registered sensitivity readings for missing scores equal the main reading.
\begin{table*}[t]
  \caption{\textbf{Reference-consistency test.} Each verifier's preference for the video driven by the reference program over the one with a changed requested quantity (0.5: chance), with 95\% intervals; the last column gives the preference for the changed video after its value becomes the request. Grey: the interval includes 0.5.}
  \label{tab:s-e080}
  \centering
  \footnotesize
  \setlength{\tabcolsep}{5pt}
  \newcommand{\gy}[1]{\textcolor{black!45}{#1}}
  \resizebox{\linewidth}{!}{\begin{tabular}{@{}l c c c c c c@{}}
    \toprule
    & \multicolumn{4}{c}{Peak optical flow close} & & Request swapped \\
    \cmidrule(lr){2-5}
    Verifier & Projectiles & Bounces & Collisions & Pooled & All pairs & (prefers $B$) \\
    \quad pairs (tasks) & \RCnptwo\ (\RCnttwo) & \RCnpthree\ (\RCntthree) & \RCnpfive\ (\RCntfive) & \RCnp\ (\RCnt) & 240 (120) & \RCnp\ (\RCnt) \\
    \midrule
    \multicolumn{7}{@{}l}{\textit{Video only, scored against the request}} \\
    \quad ours & \begin{tabular}[t]{@{}c@{}}\RCOctwo\\[-1pt]{\scriptsize[\RCOctwoLo, \RCOctwoHi]}\end{tabular} & \begin{tabular}[t]{@{}c@{}}\RCOcthree\\[-1pt]{\scriptsize[\RCOcthreeLo, \RCOcthreeHi]}\end{tabular} & \begin{tabular}[t]{@{}c@{}}\RCOcfive\\[-1pt]{\scriptsize[\RCOcfiveLo, \RCOcfiveHi]}\end{tabular} & \begin{tabular}[t]{@{}c@{}}\RCOc\\[-1pt]{\scriptsize[\RCOcLo, \RCOcHi]}\end{tabular} & \begin{tabular}[t]{@{}c@{}}\RCOa\\[-1pt]{\scriptsize[\RCOaLo, \RCOaHi]}\end{tabular} & \begin{tabular}[t]{@{}c@{}}\RCOs\\[-1pt]{\scriptsize[\RCOsLo, \RCOsHi]}\end{tabular} \\[2pt]
    \quad independent & \gy{\begin{tabular}[t]{@{}c@{}}\RCIctwo\\[-1pt]{\scriptsize[\RCIctwoLo, \RCIctwoHi]}\end{tabular}} & \begin{tabular}[t]{@{}c@{}}\RCIcthree\\[-1pt]{\scriptsize[\RCIcthreeLo, \RCIcthreeHi]}\end{tabular} & \begin{tabular}[t]{@{}c@{}}\RCIcfive\\[-1pt]{\scriptsize[\RCIcfiveLo, \RCIcfiveHi]}\end{tabular} & \begin{tabular}[t]{@{}c@{}}\RCIc\\[-1pt]{\scriptsize[\RCIcLo, \RCIcHi]}\end{tabular} & \begin{tabular}[t]{@{}c@{}}\RCIa\\[-1pt]{\scriptsize[\RCIaLo, \RCIaHi]}\end{tabular} & \begin{tabular}[t]{@{}c@{}}\RCIs\\[-1pt]{\scriptsize[\RCIsLo, \RCIsHi]}\end{tabular} \\[2pt]
    \multicolumn{7}{@{}l}{\textit{Reads the request}} \\
    \quad Qwen3.5-397B judge & \gy{\begin{tabular}[t]{@{}c@{}}\RCVctwo\\[-1pt]{\scriptsize[\RCVctwoLo, \RCVctwoHi]}\end{tabular}} & \gy{\begin{tabular}[t]{@{}c@{}}\RCVcthree\\[-1pt]{\scriptsize[\RCVcthreeLo, \RCVcthreeHi]}\end{tabular}} & \gy{\begin{tabular}[t]{@{}c@{}}\RCVcfive\\[-1pt]{\scriptsize[\RCVcfiveLo, \RCVcfiveHi]}\end{tabular}} & \gy{\begin{tabular}[t]{@{}c@{}}\RCVc\\[-1pt]{\scriptsize[\RCVcLo, \RCVcHi]}\end{tabular}} & \gy{\begin{tabular}[t]{@{}c@{}}\RCVa\\[-1pt]{\scriptsize[\RCVaLo, \RCVaHi]}\end{tabular}} & \gy{\begin{tabular}[t]{@{}c@{}}\RCVs\\[-1pt]{\scriptsize[\RCVsLo, \RCVsHi]}\end{tabular}} \\[2pt]
    \multicolumn{7}{@{}l}{\textit{Reads each video's program}} \\
    \quad second & \begin{tabular}[t]{@{}c@{}}\RCActwo\\[-1pt]{\scriptsize[\RCActwoLo, \RCActwoHi]}\end{tabular} & \begin{tabular}[t]{@{}c@{}}\RCActhree\\[-1pt]{\scriptsize[\RCActhreeLo, \RCActhreeHi]}\end{tabular} & \begin{tabular}[t]{@{}c@{}}\RCAcfive\\[-1pt]{\scriptsize[\RCAcfiveLo, \RCAcfiveHi]}\end{tabular} & \begin{tabular}[t]{@{}c@{}}\RCAc\\[-1pt]{\scriptsize[\RCAcLo, \RCAcHi]}\end{tabular} & \begin{tabular}[t]{@{}c@{}}\RCAa\\[-1pt]{\scriptsize[\RCAaLo, \RCAaHi]}\end{tabular} & -- \\[2pt]
    \multicolumn{7}{@{}l}{\textit{Does not read the request}} \\
    \quad WMReward & \gy{\begin{tabular}[t]{@{}c@{}}\RCWctwo\\[-1pt]{\scriptsize[\RCWctwoLo, \RCWctwoHi]}\end{tabular}} & \gy{\begin{tabular}[t]{@{}c@{}}\RCWcthree\\[-1pt]{\scriptsize[\RCWcthreeLo, \RCWcthreeHi]}\end{tabular}} & \gy{\begin{tabular}[t]{@{}c@{}}\RCWcfive\\[-1pt]{\scriptsize[\RCWcfiveLo, \RCWcfiveHi]}\end{tabular}} & \gy{\begin{tabular}[t]{@{}c@{}}\RCWc\\[-1pt]{\scriptsize[\RCWcLo, \RCWcHi]}\end{tabular}} & \gy{\begin{tabular}[t]{@{}c@{}}\RCWa\\[-1pt]{\scriptsize[\RCWaLo, \RCWaHi]}\end{tabular}} & -- \\[2pt]
    \bottomrule
  \end{tabular}}
\end{table*}

\begin{table}[t]
  \caption{\textbf{Optical flow of the test pairs} (pixels per frame; ratio: larger over smaller peak flow of a pair).}
  \label{tab:s-e080-flow}
  \centering
  \footnotesize
  \setlength{\tabcolsep}{4pt}
  \begin{tabular}{@{}l r r r r r@{}}
    \toprule
    Quantile & 10\% & 25\% & 50\% & 75\% & 90\% \\
    \midrule
    \multicolumn{6}{@{}l}{\textit{Projectiles: 26 of 80 pairs close (32.5\%)}} \\
    \quad peak flow, $A$ & 0.28 & 0.49 & 0.72 & 1.31 & 2.06 \\
    \quad peak flow, $B$ & 0.24 & 0.38 & 0.62 & 1.18 & 2.26 \\
    \quad mean flow, $A$ & 0.05 & 0.06 & 0.14 & 0.18 & 0.30 \\
    \quad mean flow, $B$ & 0.05 & 0.06 & 0.13 & 0.18 & 0.24 \\
    \quad peak-flow ratio & 1.03 & 1.13 & 1.28 & 1.63 & 2.26 \\
    \multicolumn{6}{@{}l}{\textit{Bounces: 35 of 80 pairs close (43.8\%)}} \\
    \quad peak flow, $A$ & 0.14 & 0.33 & 0.63 & 0.92 & 1.45 \\
    \quad peak flow, $B$ & 0.15 & 0.29 & 0.55 & 0.87 & 1.23 \\
    \quad mean flow, $A$ & 0.04 & 0.09 & 0.16 & 0.27 & 0.38 \\
    \quad mean flow, $B$ & 0.05 & 0.09 & 0.17 & 0.26 & 0.36 \\
    \quad peak-flow ratio & 1.03 & 1.07 & 1.19 & 1.46 & 1.96 \\
    \multicolumn{6}{@{}l}{\textit{Collisions: 66 of 80 pairs close (82.5\%)}} \\
    \quad peak flow, $A$ & 0.16 & 0.18 & 0.22 & 0.28 & 0.34 \\
    \quad peak flow, $B$ & 0.15 & 0.18 & 0.22 & 0.28 & 0.34 \\
    \quad mean flow, $A$ & 0.07 & 0.09 & 0.11 & 0.14 & 0.17 \\
    \quad mean flow, $B$ & 0.07 & 0.08 & 0.10 & 0.13 & 0.16 \\
    \quad peak-flow ratio & 1.01 & 1.03 & 1.06 & 1.12 & 1.18 \\
    \bottomrule
  \end{tabular}
\end{table}

On the pairs with close peak optical flow, our measurer (\RCOc\ [\RCOcLo, \RCOcHi]) and the independent measurer (\RCIc\ [\RCIcLo, \RCIcHi]) prefer the video driven by the reference program (\cref{tab:s-e080}).
The Qwen3.5-397B judge (\RCVc\ [\RCVcLo, \RCVcHi]) and WMReward (\RCWc\ [\RCWcLo, \RCWcHi]) show no detectable preference above chance.
WMReward does not read the request, so it is a diagnostic baseline rather than a comparison.
By kind, the independent measurer prefers the reference-driven video for bounces and collisions. 
The second measurer reads the program behind each video, so we report it on its own: \RCAc\ [\RCAcLo, \RCAcHi].
Over all 240 pairs, the preferences are \RCOa\ for our measurer, \RCIa\ for the independent one, \RCAa\ for the second measurer, \RCVa\ for the judge and \RCWa\ for WMReward.
Our measurer ranks the reference-driven video first in \RCOwin\ of these pairs and second in \RCOloss, and \RCOtie\ pairs tie because neither video is measurable.
The same counts are \RCIwin, \RCIloss\ and \RCItie\ for the independent measurer, \RCAwin, \RCAloss\ and \RCAtie\ for the second measurer, \RCVwin, \RCVloss\ and \RCVtie\ for the judge, and \RCWwin, \RCWloss\ and \RCWtie\ for WMReward.
On the \RCnpm\ pairs (\RCntm\ tasks) that all five verifiers score with finite values, the preferences are \RCOm, \RCIm, \RCAm, \RCVm\ and \RCWm\ in the same order.

A second reading needs no new videos.
We replace the requested value of the changed quantity by $B$'s simulated value, in both the task text and its targets (three significant digits, as the task generator writes them).
The two measurers are rescored from their stored measurements, and the judge scores every video again.
On the close pairs, the preference for the $B$ video is then \RCOs\ [\RCOsLo, \RCOsHi] for our measurer, \RCIs\ [\RCIsLo, \RCIsHi] for the independent one and \RCVs\ [\RCVsLo, \RCVsHi] for the judge.
The measurers' ranking thus follows the request; this shows that it depends on the request, not that the measurers' physics is more accurate.
The test covers discrimination on these renders: the human ratings remain the test of physical plausibility, and no registered readout changes.

\gdef\BTIndN{240}
\gdef\BTIndInloop{(1,48.3) (2,56.3) (4,63.8) (8,83.8) (16,93.3)}
\gdef\BTIndCheck{(1,43.3) (2,48.8) (4,53.8) (8,63.8) (16,69.6)}
\gdef\BTIndUnm{(1,35.0) (2,30.8) (4,27.9) (8,21.7) (16,20.0)}
\gdef\BTIndConf{(1,79.3) += (0,6.9) -= (0,7.5) (2,79.3) += (0,6.6) -= (0,7.0) (4,77.8) += (0,6.4) -= (0,6.7) (8,73.1) += (0,5.8) -= (0,6.3) (16,72.8) += (0,5.8) -= (0,6.0)}
\gdef\BTIndInloopGain{+45.0 [38.8, 51.3]}
\gdef\BTIndCheckGain{+26.3 [19.6, 32.9]}
\gdef\BTIndConfDiff{$-6.5$ [$-13.8$, 0.9]}
\gdef\BTAltN{150}
\gdef\BTAltInloop{(1,26.7) (2,30.7) (4,36.7) (8,54.7) (16,74.7)}
\gdef\BTAltCheck{(1,36.7) (2,38.7) (4,41.3) (8,55.3) (16,75.3)}
\gdef\BTAltUnm{(1,36.7) (2,36.0) (4,35.3) (8,23.3) (16,10.7)}
\gdef\BTAltConf{(1,90.0) += (0,7.8) -= (0,10.0) (2,84.8) += (0,9.7) -= (0,11.3) (4,85.5) += (0,8.8) -= (0,10.0) (8,89.0) += (0,6.3) -= (0,7.3) (16,90.2) += (0,5.3) -= (0,5.8)}
\gdef\BTAltInloopGain{+48.0 [40.0, 56.0]}
\gdef\BTAltCheckGain{+38.7 [30.0, 48.0]}
\gdef\BTAltConfDiff{+0.2 [$-9.6$, 11.1]}
\paragraph{Search budget and the checks}
A post-hoc analysis asks whether searching harder with our measurer finds videos that only our measurer passes (\cref{fig:budgettrust}).
On each controlled pool of 16 candidates per task (four programs, four seeds each), we keep the candidate our measurer ranks best among the first $k$ and re-score it with a check: the independent measurer on the 240 single-event test tasks and the second measurer on the 150 two-event tasks of the clean test (\cref{sec:s-agents}).
Up to $k = 4$ the candidates differ only in the seed; from $k = 8$ they include further programs.
From $k = 1$ to 16 the pass rate rises by \BTIndInloopGain\ points under our measurer and by \BTIndCheckGain\ under the independent measurer, and on the two-event tasks by \BTAltInloopGain\ and \BTAltCheckGain\ under the second measurer; the share of our passes that the check confirms changes by \BTIndConfDiff\ and \BTAltConfDiff\ points.
Neither check is fully separate from ours: the independent measurer shares our detector and metric scale, and the second measurer shares our fitting code and tracking model and also reads the scene program.
\begin{figure*}[t]
  \centering
  \input{figures/gen/budget_trust_data}%
  \resizebox{0.96\linewidth}{!}{\begin{tikzpicture}
    \begin{axis}[pvaxis,width=0.38\linewidth,height=3.9cm,xmode=log,log basis x=2,xmin=0.75,xmax=21,
      xtick={1,2,4,8,16},xticklabels={1,2,4,8,16},ymin=0,ymax=100,ytick={0,20,...,100},xlabel={Candidates searched per task ($k$)},name=ba,ylabel={Share (\%)},title={(a) Independent measurer, \BTIndN\ single-event test tasks},
      legend to name=pvBTLegend,legend columns=2,legend style={font=\scriptsize,draw=none,/tikz/every even column/.append style={column sep=6pt}},legend cell align=left]
      \pvBTpanel{Ind}
    \end{axis}
    \begin{axis}[pvaxis,width=0.38\linewidth,height=3.9cm,xmode=log,log basis x=2,xmin=0.75,xmax=21,
      xtick={1,2,4,8,16},xticklabels={1,2,4,8,16},ymin=0,ymax=100,ytick={0,20,...,100},xlabel={Candidates searched per task ($k$)},name=bb,at={(ba.east)},anchor=west,xshift=1.3cm,title={(b) Second measurer, \BTAltN\ two-event tasks},legend to name=pvBTLegendB]
      \pvBTpanel{Alt}
    \end{axis}
  \end{tikzpicture}}\\[2pt]
  \pgfplotslegendfromname{pvBTLegend}
  \caption{\textbf{More search, checked by another measurer:} the best of the first $k$ candidates by our measurer on the controlled pools, re-scored by the check. The check's pass rate rises with ours, and the share of our passes it confirms shows no significant drop from $k = 1$ to 16 (\BTIndConfDiff\ and \BTAltConfDiff\ points); bars: videos the check cannot measure.}
  \label{fig:budgettrust}
\end{figure*}

\section{Verifiers and agents}
\label{sec:s-agents}

\begin{table}[t]\renewcommand{\arraystretch}{0.93}
  \caption{\textbf{What each verifier sees.} All keep one of the same $b$ renders; only measurement reads the requested quantities from them.}
  \label{tab:verifiers}
  \centering
  \footnotesize
  \setlength{\tabcolsep}{3pt}
  \newcommand{\y}{\ding{51}}
  \newcommand{\n}{\textcolor{pvBase}{--}}
  \begin{tabular}{@{}l c c c c@{}}
    \toprule
    Verifier & Targets & Sim. & Video & Measures \\
    \midrule
    Random & \n & \n & \n & \n \\
    VLM judge (397B, GPT-6.1) & \y & \n & \y & \n \\
    GEOPHYS, WMReward & \n & \n & \y & \n \\
    S1: sim.\ vs.\ targets & \y & \y & \n & \n \\
    S2: VLM, video and sim. & \y & \y & \y & \n \\
    S3: S1, then S2 & \y & \y & \y & \n \\
    Measurement (ours) & \y & \n & \y & \y \\
    \bottomrule
  \end{tabular}
\end{table}
\paragraph{Verifiers}
GEOPHYS runs the released code of its arXiv version.
As in the main paper, S1 ranks candidates by how well their simulated quantities meet the targets, S2 compares each video with a rendering of its own simulation, and S3 orders the candidates that pass S1 by S2.
Three vision-language model (VLM) judges score the candidates: Qwen3.5-397B-A17B, Qwen3.8-27B~\cite{qwen38} and GPT\nobreakdash-6.1 with low reasoning effort.
Each sees a 16-frame grid of the candidate, the task text, the targets with tolerances and the object sizes, and returns a score from 1 to 10.
A tie for the top score counts as a uniform pick among the tied candidates; an unparsable answer scores lowest for both Qwen judges and ties with the top score for GPT\nobreakdash-6.1 and S2.
Qwen3.8-27B scores each video in one call, with thinking on, at temperature 0 and with up to 16,384 tokens; its answer cannot be parsed for 146 of the 4,800 test videos.
S3 ranks by S1 first and by S2 within each S1 level, and WMReward keeps the video with the lowest surprise.
The measurement keeps the smallest error, with unmeasurable or gate-failing videos last and ties broken by confidence.
Our WMReward reproduction ranks candidates by the surprise of V-JEPA~2 (ViT-L); it separates ground-truth clips from copies corrupted by duplication, disappearance or slow motion with an AUC of 0.506.
S1 counts a candidate whose program yields no simulated key quantity as failing the simulation check.
For S2, every candidate's own program and simulated trajectory are rendered as untextured gray geometry with the camera, frame rate and duration of the controlled render, and GPT\nobreakdash-6.1 sees this grid next to the candidate's grid at the same 16 times.
S2 and S3 use GPT\nobreakdash-6.1 as the judge, chosen over Gemini\nobreakdash-3.8-Flash on the selection split.
A selection-split comparison evaluates two Gemini~4 Argon judges that watch whole videos instead of frame grids (100 tasks, $b = 8$).
Scoring the candidate video directly, with the same inputs as the GPT\nobreakdash-6.1 selector, it is no better than a random pick (54.6\% against 54.8\%) and stays 8.0 points [4.0, 12.2] below GPT\nobreakdash-6.1 with the grid; measurement selection is 28.4 points [22.3, 35.0] above it.
Comparing the candidate with a gray rendering of its own simulation, the video version of S2, it reaches 54.9\% alone and 58.8\% when combined with S1 as in S3, differing from the grid version by $-0.3$ [$-0.9$, $+0.3$].
On the test split the gap between measurement selection and S3 grows with the budget: 22.3 points [19.7, 24.9] at $b = 4$, 29.9 [26.3, 33.6] at $b = 8$ and 35.0 [30.7, 39.4] at $b = 16$.
At $b = 8$, 19.1 points of it come from S3 picking videos that cannot be measured, which follows from the measurement deciding the pass; counting only picks that are measured but miss the reference, the gap is 8.5 points [5.4, 11.5].
Against the Qwen3.8-27B judge, measurement selection is 25.1 points [22.5, 27.6], 33.1 [29.4, 36.7] and 38.7 [33.6, 43.9] ahead at $b = 4$, 8 and 16; the judge itself keeps a passing video in 52.3\% of the tasks at $b = 4$ and 53.0\% at $b = 16$ (47.8 and 51.4\% under the independent measurer).
Selection curves average over all subsets of $b$ candidates from each task's pool, for every verifier; measure-and-stop averages over 200 random orders of the pool.
\Cref{tab:select} gives the values behind the main paper's verifier comparison at $b = 8$ with their intervals, and \cref{fig:ttv} the same verifiers on text-to-video candidates, where passing samples are so rare that even the oracle reaches only 10.3\% at $b = 16$.

\gdef\SelectRows{%
    Random & 49.4 & -- & 27.1 & 22.1 & 45.8 \\
    \grouprow VLM (Qwen3.5-397B) & 52.1 & +2.7 {\scriptsize[+0.5, +4.9]} & 22.1 & 24.8 & 48.7 \\
    VLM (Qwen3.8-27B) & 53.3 & +3.9 {\scriptsize[+1.5, +6.3]} & 21.1 & 23.5 & 49.1 \\
    \grouprow VLM (GPT-6.1) & 62.3 & +12.9 {\scriptsize[+10.6, +15.2]} & 17.1 & 18.8 & 55.4 \\
    WMReward & 49.9 & +0.5 {\scriptsize[$-$2.4, +3.3]} & 30.5 & 18.1 & 45.8 \\
    \grouprow GEOPHYS & 47.2 & $-$2.2 {\scriptsize[$-$5.1, +0.7]} & 33.2 & 19.2 & 45.3 \\
    S1: sim.\ check & 56.3 & +6.9 {\scriptsize[+4.0, +9.7]} & 21.7 & 19.3 & 49.4 \\
    \grouprow S2: VLM vs.\ sim. & 50.5 & +1.1 {\scriptsize[+0.4, +1.8]} & 25.4 & 22.6 & 47.0 \\
    S3: S1, then S2 & 56.4 & +7.0 {\scriptsize[+4.1, +9.9]} & 21.3 & 19.5 & 50.1 \\
    \midrule
    Measurement (= oracle) & 86.3 & +36.9 {\scriptsize[+33.9, +40.0]} & 2.2 & 11.0 & 67.3 \\
}
\gdef\SelectIndOracle{85.2}
\gdef\SelectIndMeasGpt{+11.9 [+8.5, +15.3]}

\begin{table}[t]
  \caption{\textbf{Choosing among the same candidates} (test split, $b = 8$ of 16 controlled renders per task; \% of tasks; $\Delta$: difference of the printed rates, task-paired 95\% interval in brackets). Unmeas.\ / Out of tol.: picks that cannot be measured / miss the tolerance; Indep.: independent measurer, 240 single-event tasks (its oracle: \SelectIndOracle).}
  \label{tab:select}
  \centering
  \footnotesize
  \setlength{\tabcolsep}{1.5pt}
  \begin{tabular}{@{}F c c c c Z@{}}
    \toprule
    Verifier & Pass $\uparrow$ & $\Delta$ vs.\ random & \shortstack{Un-\\meas.\\$\downarrow$} & \shortstack{Out\\of tol.\\$\downarrow$} & \shortstack{In-\\dep.\\$\uparrow$} \\
    \midrule
    \SelectRows
    \bottomrule
  \end{tabular}
\end{table}

\expandafter\gdef\csname FactorPass@measure@mind\endcsname{67.3}
\expandafter\gdef\csname FactorPass@S1@mind\endcsname{49.4}
\expandafter\gdef\csname FactorPass@vlm397@mind\endcsname{48.7}
\expandafter\gdef\csname FactorPass@vlm61@mind\endcsname{55.4}
\expandafter\gdef\csname FactorPass@fitq@mind\endcsname{60.1}
\expandafter\gdef\csname FactorPass@random@mind\endcsname{45.8}
\expandafter\gdef\csname FactorPass@vlm397nt@mind\endcsname{46.5}
\expandafter\gdef\csname FactorMain@measure@mind\endcsname{+16.1 [12.8, 19.4]}
\expandafter\gdef\csname FactorMain@target@mind\endcsname{+4.7 [2.5, 7.0]}
\expandafter\gdef\csname FactorMain@interaction@mind\endcsname{+5.0 [0.9, 9.3]}
\expandafter\gdef\csname FactorDiff@measure@S1@mind\endcsname{+17.9 [14.6, 21.4]}
\expandafter\gdef\csname FactorDiff@S1@measure@mind\endcsname{$-$17.9 [$-$21.4, $-$14.6]}
\expandafter\gdef\csname FactorDiff@measure@vlm397@mind\endcsname{+18.6 [14.5, 22.7]}
\expandafter\gdef\csname FactorDiff@vlm397@measure@mind\endcsname{$-$18.6 [$-$22.7, $-$14.5]}
\expandafter\gdef\csname FactorDiff@measure@vlm61@mind\endcsname{+11.9 [8.5, 15.3]}
\expandafter\gdef\csname FactorDiff@vlm61@measure@mind\endcsname{$-$11.9 [$-$15.3, $-$8.5]}
\expandafter\gdef\csname FactorDiff@measure@fitq@mind\endcsname{+7.2 [4.3, 10.3]}
\expandafter\gdef\csname FactorDiff@fitq@measure@mind\endcsname{$-$7.2 [$-$10.3, $-$4.3]}
\expandafter\gdef\csname FactorDiff@S1@vlm397@mind\endcsname{+0.7 [$-$2.7, 4.1]}
\expandafter\gdef\csname FactorDiff@vlm397@S1@mind\endcsname{$-$0.7 [$-$4.1, 2.7]}
\expandafter\gdef\csname FactorDiff@S1@vlm61@mind\endcsname{$-$6.0 [$-$9.1, $-$2.9]}
\expandafter\gdef\csname FactorDiff@vlm61@S1@mind\endcsname{+6.0 [2.9, 9.1]}
\expandafter\gdef\csname FactorDiff@S1@fitq@mind\endcsname{$-$10.7 [$-$14.4, $-$7.0]}
\expandafter\gdef\csname FactorDiff@fitq@S1@mind\endcsname{+10.7 [7.0, 14.4]}
\expandafter\gdef\csname FactorDiff@vlm397@vlm61@mind\endcsname{$-$6.7 [$-$10.3, $-$3.3]}
\expandafter\gdef\csname FactorDiff@vlm61@vlm397@mind\endcsname{+6.7 [3.3, 10.3]}
\expandafter\gdef\csname FactorDiff@vlm397@fitq@mind\endcsname{$-$11.4 [$-$15.4, $-$7.5]}
\expandafter\gdef\csname FactorDiff@fitq@vlm397@mind\endcsname{+11.4 [7.5, 15.4]}
\expandafter\gdef\csname FactorDiff@vlm61@fitq@mind\endcsname{$-$4.7 [$-$8.2, $-$1.1]}
\expandafter\gdef\csname FactorDiff@fitq@vlm61@mind\endcsname{+4.7 [1.1, 8.2]}
\expandafter\gdef\csname FactorDiff@vlm397@vlm397nt@mind\endcsname{+2.2 [$-$1.0, 5.3]}
\expandafter\gdef\csname FactorDiff@vlm397nt@vlm397@mind\endcsname{$-$2.2 [$-$5.3, 1.0]}
\expandafter\gdef\csname FactorDiff@fitq@vlm397nt@mind\endcsname{+13.6 [9.9, 17.4]}
\expandafter\gdef\csname FactorDiff@vlm397nt@fitq@mind\endcsname{$-$13.6 [$-$17.4, $-$9.9]}
\expandafter\gdef\csname FactorDiff@measure@vlm397nt@mind\endcsname{+20.8 [16.7, 24.9]}
\expandafter\gdef\csname FactorDiff@vlm397nt@measure@mind\endcsname{$-$20.8 [$-$24.9, $-$16.7]}
\expandafter\gdef\csname FactorPass@measure@m014\endcsname{88.3}
\expandafter\gdef\csname FactorPass@S1@m014\endcsname{57.5}
\expandafter\gdef\csname FactorPass@vlm397@m014\endcsname{55.4}
\expandafter\gdef\csname FactorPass@vlm61@m014\endcsname{64.6}
\expandafter\gdef\csname FactorPass@fitq@m014\endcsname{76.9}
\expandafter\gdef\csname FactorPass@random@m014\endcsname{53.3}
\expandafter\gdef\csname FactorPass@vlm397nt@m014\endcsname{52.6}
\expandafter\gdef\csname FactorMain@measure@m014\endcsname{+28.6 [25.0, 32.2]}
\expandafter\gdef\csname FactorMain@target@m014\endcsname{+7.1 [5.1, 9.2]}
\expandafter\gdef\csname FactorMain@interaction@m014\endcsname{+8.6 [4.9, 12.5]}
\expandafter\gdef\csname FactorDiff@measure@S1@m014\endcsname{+30.8 [26.8, 34.8]}
\expandafter\gdef\csname FactorDiff@S1@measure@m014\endcsname{$-$30.8 [$-$34.8, $-$26.8]}
\expandafter\gdef\csname FactorDiff@measure@vlm397@m014\endcsname{+32.9 [28.9, 36.9]}
\expandafter\gdef\csname FactorDiff@vlm397@measure@m014\endcsname{$-$32.9 [$-$36.9, $-$28.9]}
\expandafter\gdef\csname FactorDiff@measure@vlm61@m014\endcsname{+23.7 [20.4, 26.9]}
\expandafter\gdef\csname FactorDiff@vlm61@measure@m014\endcsname{$-$23.7 [$-$26.9, $-$20.4]}
\expandafter\gdef\csname FactorDiff@measure@fitq@m014\endcsname{+11.4 [8.9, 14.1]}
\expandafter\gdef\csname FactorDiff@fitq@measure@m014\endcsname{$-$11.4 [$-$14.1, $-$8.9]}
\expandafter\gdef\csname FactorDiff@S1@vlm397@m014\endcsname{+2.1 [$-$1.1, 5.6]}
\expandafter\gdef\csname FactorDiff@vlm397@S1@m014\endcsname{$-$2.1 [$-$5.6, 1.1]}
\expandafter\gdef\csname FactorDiff@S1@vlm61@m014\endcsname{$-$7.1 [$-$10.2, $-$4.1]}
\expandafter\gdef\csname FactorDiff@vlm61@S1@m014\endcsname{+7.1 [4.1, 10.2]}
\expandafter\gdef\csname FactorDiff@S1@fitq@m014\endcsname{$-$19.4 [$-$23.4, $-$15.3]}
\expandafter\gdef\csname FactorDiff@fitq@S1@m014\endcsname{+19.4 [15.3, 23.4]}
\expandafter\gdef\csname FactorDiff@vlm397@vlm61@m014\endcsname{$-$9.2 [$-$12.5, $-$6.1]}
\expandafter\gdef\csname FactorDiff@vlm61@vlm397@m014\endcsname{+9.2 [6.1, 12.5]}
\expandafter\gdef\csname FactorDiff@vlm397@fitq@m014\endcsname{$-$21.5 [$-$25.5, $-$17.4]}
\expandafter\gdef\csname FactorDiff@fitq@vlm397@m014\endcsname{+21.5 [17.4, 25.5]}
\expandafter\gdef\csname FactorDiff@vlm61@fitq@m014\endcsname{$-$12.3 [$-$15.7, $-$8.7]}
\expandafter\gdef\csname FactorDiff@fitq@vlm61@m014\endcsname{+12.3 [8.7, 15.7]}
\expandafter\gdef\csname FactorDiff@vlm397@vlm397nt@m014\endcsname{+2.8 [$-$0.1, 5.7]}
\expandafter\gdef\csname FactorDiff@vlm397nt@vlm397@m014\endcsname{$-$2.8 [$-$5.7, 0.1]}
\expandafter\gdef\csname FactorDiff@fitq@vlm397nt@m014\endcsname{+24.3 [20.4, 28.3]}
\expandafter\gdef\csname FactorDiff@vlm397nt@fitq@m014\endcsname{$-$24.3 [$-$28.3, $-$20.4]}
\expandafter\gdef\csname FactorDiff@measure@vlm397nt@m014\endcsname{+35.7 [31.5, 40.0]}
\expandafter\gdef\csname FactorDiff@vlm397nt@measure@m014\endcsname{$-$35.7 [$-$40.0, $-$31.5]}
\expandafter\gdef\csname FactorPass@measure@all\endcsname{86.3}
\expandafter\gdef\csname FactorPass@S1@all\endcsname{56.3}
\expandafter\gdef\csname FactorPass@vlm397@all\endcsname{52.1}
\expandafter\gdef\csname FactorPass@vlm61@all\endcsname{62.3}
\expandafter\gdef\csname FactorPass@fitq@all\endcsname{72.9}
\expandafter\gdef\csname FactorPass@random@all\endcsname{49.4}
\expandafter\gdef\csname FactorDiff@measure@S1@all\endcsname{+30.0 [26.6, 33.8]}
\expandafter\gdef\csname FactorDiff@S1@measure@all\endcsname{$-$30.0 [$-$33.8, $-$26.6]}
\expandafter\gdef\csname FactorDiff@measure@vlm397@all\endcsname{+34.2 [30.5, 38.1]}
\expandafter\gdef\csname FactorDiff@vlm397@measure@all\endcsname{$-$34.2 [$-$38.1, $-$30.5]}
\expandafter\gdef\csname FactorDiff@measure@vlm61@all\endcsname{+24.0 [21.2, 27.0]}
\expandafter\gdef\csname FactorDiff@vlm61@measure@all\endcsname{$-$24.0 [$-$27.0, $-$21.2]}
\expandafter\gdef\csname FactorDiff@measure@fitq@all\endcsname{+13.4 [10.9, 16.1]}
\expandafter\gdef\csname FactorDiff@fitq@measure@all\endcsname{$-$13.4 [$-$16.1, $-$10.9]}
\expandafter\gdef\csname FactorDiff@S1@vlm397@all\endcsname{+4.2 [0.8, 7.5]}
\expandafter\gdef\csname FactorDiff@vlm397@S1@all\endcsname{$-$4.2 [$-$7.5, $-$0.8]}
\expandafter\gdef\csname FactorDiff@S1@vlm61@all\endcsname{$-$6.0 [$-$9.1, $-$3.1]}
\expandafter\gdef\csname FactorDiff@vlm61@S1@all\endcsname{+6.0 [3.1, 9.1]}
\expandafter\gdef\csname FactorDiff@S1@fitq@all\endcsname{$-$16.6 [$-$20.6, $-$12.8]}
\expandafter\gdef\csname FactorDiff@fitq@S1@all\endcsname{+16.6 [12.8, 20.6]}
\expandafter\gdef\csname FactorDiff@vlm397@vlm61@all\endcsname{$-$10.2 [$-$13.3, $-$7.2]}
\expandafter\gdef\csname FactorDiff@vlm61@vlm397@all\endcsname{+10.2 [7.2, 13.3]}
\expandafter\gdef\csname FactorDiff@vlm397@fitq@all\endcsname{$-$20.8 [$-$24.4, $-$17.3]}
\expandafter\gdef\csname FactorDiff@fitq@vlm397@all\endcsname{+20.8 [17.3, 24.4]}
\expandafter\gdef\csname FactorDiff@vlm61@fitq@all\endcsname{$-$10.6 [$-$13.9, $-$7.3]}
\expandafter\gdef\csname FactorDiff@fitq@vlm61@all\endcsname{+10.6 [7.3, 13.9]}
\gdef\FactorPass#1#2{\csname FactorPass@#1@#2\endcsname}
\gdef\FactorDiff#1#2#3{\csname FactorDiff@#1@#2@#3\endcsname}
\gdef\FactorMain#1#2{\csname FactorMain@#1@#2\endcsname}

\begin{table}[t]
  \caption{\textbf{Measuring the video versus knowing the targets} (240 single-event test tasks, $b = 8$, pass rate in \%; differences of the printed rates, with task-paired 95\% intervals).}
  \label{tab:s-factor}
  \centering
  \scriptsize
  \setlength{\tabcolsep}{1.8pt}
  \begin{tabular}{@{}l c c c c@{}}
    \toprule
    Selector & Measures & Targets & Indep.\ & Ours \\
    \midrule
    Measurement selection & yes & yes & \FactorPass{measure}{mind} & \FactorPass{measure}{m014} \\
    Fit quality only & yes & -- & \FactorPass{fitq}{mind} & \FactorPass{fitq}{m014} \\
    S1, simulation check & -- & yes & \FactorPass{S1}{mind} & \FactorPass{S1}{m014} \\
    GPT-6.1 judge & -- & yes & \FactorPass{vlm61}{mind} & \FactorPass{vlm61}{m014} \\
    Qwen3.5-397B judge & -- & yes & \FactorPass{vlm397}{mind} & \FactorPass{vlm397}{m014} \\
    397B judge, no targets & -- & -- & \FactorPass{vlm397nt}{mind} & \FactorPass{vlm397nt}{m014} \\
    Random & & & \FactorPass{random}{mind} & \FactorPass{random}{m014} \\
    \midrule
    \multicolumn{3}{@{}l}{\textit{Effect, 397B $2{\times}2$ (points)}} & Indep.\ & Ours \\
    Measuring the video & & & \FactorMain{measure}{mind} & \FactorMain{measure}{m014} \\
    Knowing the targets & & & \FactorMain{target}{mind} & \FactorMain{target}{m014} \\
    Interaction & & & \FactorMain{interaction}{mind} & \FactorMain{interaction}{m014} \\
    \midrule
    \multicolumn{3}{@{}l}{\textit{Difference (points)}} & Indep.\ & Ours \\
    Measurement $-$ fit quality & & & \FactorDiff{measure}{fitq}{mind} & \FactorDiff{measure}{fitq}{m014} \\
    Fit quality $-$ GPT-6.1 & & & \FactorDiff{fitq}{vlm61}{mind} & \FactorDiff{fitq}{vlm61}{m014} \\
    Fit quality $-$ S1 & & & \FactorDiff{fitq}{S1}{mind} & \FactorDiff{fitq}{S1}{m014} \\
    Fit quality $-$ 397B & & & \FactorDiff{fitq}{vlm397}{mind} & \FactorDiff{fitq}{vlm397}{m014} \\
    397B $-$ 397B no targets & & & \FactorDiff{vlm397}{vlm397nt}{mind} & \FactorDiff{vlm397}{vlm397nt}{m014} \\
    \bottomrule
  \end{tabular}
\end{table}

Without the simulation, S3 is no better than S1 and S2 alone barely beats random (\cref{tab:select}).
\Cref{tab:s-factor} adds a \emph{fit-quality} selector that measures every candidate but ignores the targets: among videos that pass the gate and are measurable, it keeps the one whose trajectory the event's motion model fits best ($R^2$ of the stored fit; for bounces, the most consistent restitution across bounces); videos that fail the gate or cannot be measured rank last, and ties are broken at random.
The VLM judges and the simulation check all see the targets but do not measure the video, and the fit-quality selector beats each of them under both measurers; measurement selection, which also uses the targets, beats fit quality in turn.
A Qwen3.5-397B judge that sees no targets completes a $2{\times}2$ of verifier kinds: a VLM judge without the targets (neither), a VLM judge with them (targets only), a fit-quality check that measures the video without the targets, as auditors such as VeriPhy~\cite{veriphy} do (measuring only), and measurement selection (both).
Under the independent measurer, measuring the video adds \FactorMain{measure}{mind} points and knowing the targets \FactorMain{target}{mind}, and the targets pay off mainly when the video is measured (interaction \FactorMain{interaction}{mind}): given to the 397B judge they add \FactorDiff{vlm397}{vlm397nt}{mind}, and without them the judge picks about as well as random (\FactorPass{vlm397nt}{mind}\% against \FactorPass{random}{mind}\%).
Under our measurer all three effects point the same way, with intervals above zero.
%
\begin{figure}[t]
  \centering
  \input{figures/gen/select_curve}%
  \begin{tikzpicture}
    \begin{axis}[pvaxis,name=pt,width=0.62\linewidth,height=4.4cm,xmode=log,log basis x=2,
      xmin=3.4,xmax=19,xtick={4,8,16},xticklabels={4,8,16},ymin=0,ymax=20,
      xlabel={Generator calls per task ($b$)},ylabel={Pass rate (\%)},title={Text-to-video candidates},legend style={font=\scriptsize,draw=none,at={(1.04,0.5)},anchor=west},legend cell align=left]
      \addplot[pvOurs,thick,mark=*,mark size=1.1pt] coordinates {\SelCurveTtvMeas};\addlegendentry{Measurement}
      \addplot[pvVLM,thick,mark=triangle*,mark size=1.4pt] coordinates {\SelCurveTtvVlm};\addlegendentry{VLM (397B)}
      \addplot[pvBase,thick,dashed,mark=diamond*,mark size=1.3pt] coordinates {\SelCurveTtvWmr};\addlegendentry{WMReward}
      \addplot[pvBase,thin,dotted] coordinates {\SelCurveTtvRnd};\addlegendentry{Random}
    \end{axis}
  \end{tikzpicture}
  \caption{\textbf{The verifiers on text-to-video candidates.} Test split, 16 text-to-video samples per task, same protocol as Fig.~4a of the main paper.}
  \label{fig:ttv}
\end{figure}
On text-to-video candidates GEOPHYS differs from a random pick by +0.3 points [$-0.4$, +1.0] at $b = 8$; since a pass requires the requested values, even the oracle reaches only 6.6\% at $b = 8$.
VeriPhy~\cite{veriphy} in the main paper's Tab.~3 runs from its official code (commit 6d9938f; we only log the verdict on each claim) with its default components, Qwen3-VL-30B-A3B as planner and verifier, and its cloud fallback off.
VeriPhy gives no scalar score, so we rank a video by the share of its claims judged contradicted (lower first), then by the share judged supported (higher first); tied videos count by their average.
On the test split the draws are those of the other T2V rows; on Unseen, each task's eight videos are ranked together. 
Every video received a verdict (4,800 on the test split, 2,400 on Unseen); one used VeriPhy's fallback-claim path. 
VideoCoCo~\cite{videococo} in the main paper's Tab.~3 runs on the 100-task subset, where the independent measurer covers the 80 single-event tasks.
For its Unseen and Hard cells, it also runs on all 300 sealed Unseen tasks and all 76 hard tasks, which we score with our measurer only. 
Its skills are written for a Codex agent; we run it with Qwen3.5-397B as the planner. We raised our wrapper's limit on repairs of a failing draft script from 2 to 8, so the script runs at most 9 times; VideoCoCo's skills set no limit. A draft must still exit without error and have at least 100 frames. One Unseen task has no draft after the last repair; it counts as a failure and makes no generator call. 
We also ran our agent on HY-OmniWeaving, the generator VideoCoCo uses, on the same 100 tasks with the same loop and budget (3.87 calls on average).
It passes 74.0\% under our measurer and 53.8\% of the 80 single-event tasks under the independent measurer, against 0.0\% and 1.3\% for VideoCoCo (differences 74.0 [65.0, 82.0] and 52.5 [41.3, 62.5]). 
The independent measurer cannot read 27.5\% of our agent's single-event videos, which count as failures.
This compares two systems on one generator and does not isolate the effect of the loop.
PhysAgent~\cite{physagent} in the main paper's Tab.~3 also runs on the 100-task subset, from its official code (commit 39839c6) with its own Genesis simulator and RealWonder-distilled Wan2.1-Fun-V1.1-1.3B-InP generator.
We replace its default planner with Qwen3.5-397B, and its input image is frame~0 of our delivered video on each task.
The released code lacks the generation entry point, so we take the one in RealWonder~\cite{realwonder} (commit 51f5f80). We also let SAM 3D Objects return the intrinsics that it computes, run Genesis with OSMesa, and use torch 2.7.1 with matching libraries, which our GPUs need. Prompts, repair rounds and sampling settings are unchanged.
It renders eight seeds and keeps one with the Qwen3.5-397B judge.
Its pipeline crashed on 20 tasks in a first run. We ran each of them again from the start, up to three more times, and kept the first attempt that did not crash, without looking at its video or score; the other tasks ran once.
Two kinds of crash come from the input image, and for the new attempts we changed the image when it was a frame of our delivered video.
When its program refers to an object that its scene reconstruction did not recover (on collision and collision-then-projectile tasks), the input is another frame of that video. It is the earliest frame in which each object lies fully inside the image, at least 4 pixels from every edge, and at least 2 frames before the objects first touch.
When its simulator stops on a bounds assertion because the objects are too small in the image, the input is a 416$\times$240 crop of frame~0 that holds the whole motion of all objects. We enlarge the crop by a factor of 2 to 832$\times$480.
This changed the image of 4 tasks; with their original images, the row has the same Test and Indep.
After the reruns, its pipeline still crashes on 6 tasks, which count as failures and use no generator calls.
Clips rendered after its mask check rejected the scene also count as failures (10 tasks); all 10 were unmeasurable as well.
Seed 0 alone gives the same Test and Indep., with 90.0 unmeasured and 0.94 calls.
Its videos last 8.1 s at 10 fps, and Tab.~3 reads the first 5 s at 16 fps. With the pick still made on those 5 s, reading the videos in full or retimed to simulated time leaves Test at 0.0 and gives Indep.\ 2.5 and 1.3. 
For its Unseen and Hard cells, PhysAgent also runs on all 300 sealed Unseen tasks and all 76 hard tasks, which we score with our measurer only. 
The setting is that of the 100-task subset: eight seeds with the same Qwen3.5-397B judge, frame~0 of our delivered video as the input image, and up to three more attempts on a task whose pipeline crashed.
On 62 tasks (61 Unseen, 1 hard) this frame was not available, and the input is frame~0 of the first T2V sample; without these tasks it still passes none.
Its pipeline crashed on 82 Unseen and 5 hard tasks in the first run. After the reruns, which changed the image of 4 Unseen tasks as on the subset, it still crashes on 18 Unseen tasks and on no hard task. Of these, 16 crashed while it ran the simulation that it had set up and 2 while it rebuilt the scene from the input image. These tasks count as failures and use no generator calls.
We discarded and reran every run that a failure of our machines or of the planner server interrupted. On one Unseen task, all three reruns were interrupted in this way, so its first run counts.
Its mask check rejected the scene on 31 and 4 further tasks; the clips rendered there also count as failures.
Of the other 251 Unseen and 72 hard videos, our measurer cannot read 233 and 70 (\cref{tab:s-unmeas-uh}); 16 and 2 are measured but outside the tolerance, and 2 Unseen videos fail the gate.
In all, 94.0\% and 97.4\% of these tasks are unmeasurable, counted as in the main paper's Tab.~3, and it uses 7.52 and 8.00 generator calls per task on average (8 on every task with a video).
The NEWTON row of the main paper's Tab.~3 runs the public inference loop of NEWTON~\cite{newton} (commit 072bda2, MIT license) on the same 100 tasks.
Its trained planner is not released, so this row covers the loop only and none of NEWTON's training; the main paper's Tab.~1 describes the system of its paper.
The public loop simulates the scene in Genesis to give the generator a reference video, and a judge compares each generated video with a text-only baseline clip in a blind pair. It does not measure the video.
We replace its proprietary components with open ones. Qwen3.5-397B replaces GPT\nobreakdash-5.5 as the planner and Gemini as the judge, which sees 16-frame grids. Qwen-Image-2512 and Qwen-Image-Edit-2511 replace the image generator, and the tool that searches for images is removed.
Wan2.2 replaces Seedance~2.0 as the generator. A call with a simulated reference video goes to the depth channel of our controlled generator. A call with only a first frame goes to image-to-video, and a call with only text to text-to-video. Of the 123 generator calls, 121 used the depth channel and 2 only text; surplus reference images are dropped.
The depth channel makes the video follow the simulation frame by frame, whereas Seedance takes the simulated video as a loose motion reference. This favours the row. The row also shares its planner and controlled generator with our agent.
We let the loop take 14 turns instead of its default 8, so that it can make up to 8 generator calls, one of which is its text-only baseline clip. Calls counts that clip, so a task without a delivered video counts one call.
Five more adaptations favour this row. The simulation runs in real time instead of slowed down. The default camera is level and keeps the whole motion in view. Reference images that only show appearance are not used as the first frame. The planner may write 16,384 tokens instead of 4,096, and the particle interface is adapted to Genesis~0.3.1. We did not adjust the cameras of VideoCoCo and PhysAgent in this way.
The loop passes 7.0\% under our measurer and 8.8\% of the 80 single-event tasks under the independent measurer, against 87.0\% and 56.3\% for our agent (differences 80.0 [71.0, 88.0] and 47.5 [35.0, 60.0]).
On 28 tasks, the loop's condition check, which the judge runs, rejected every one of the 14 turns, so no video was generated and the task counts as a failure. With the text-only baseline clip in their place, the loop passes 8 of 100 tasks, and if all 28 passed it would pass 35. One more task had not finished after 155 minutes alone on a GPU; we stopped it and count it as a failure without a video. Had it passed, the loop would pass 8.0\% and 10.0\% under the two measurers. The loop used 9.22 turns on average and stopped early on 51\% of the 99 tasks that finished.
For its Hard cell, the loop also runs with the same settings on all 76 hard tasks, which we score with our measurer only. It passes none of them.
On 31 of these tasks, its condition check rejected all 14 turns, so no video was generated and the task counts as a failure.
Of the other 45 videos, our measurer cannot read 35, and 10 are measured but outside the tolerance; in all, 86.8\% of the hard tasks are unmeasurable.
The loop uses 2.34 generator calls per task on average there, counting its text-only baseline clip. We discarded and reran every run that a failure of our machines interrupted (40 tasks).

\paragraph{Why most videos of the external agents are unmeasurable}
\Cref{tab:s-unmeas} gives the cause for every unmeasurable task of the 100-task subset and for T2V, and \cref{fig:s-unmeas} shows examples.
\Cref{tab:s-unmeas-uh} does the same for VideoCoCo and PhysAgent on the Unseen and hard tasks. On these tasks, 76.3\% and 67.1\% are unmeasurable for VideoCoCo, and 94.0\% and 97.4\% for PhysAgent. 
Most unmeasurable videos lack the requested event or do not follow its law: 59 of 78 for VideoCoCo and 62 of 79 for PhysAgent. 
For the NEWTON loop, most unmeasurable tasks have no video (29 of 69) or an event too short to read (13). 
Our agent stops at a video that our measurer can read, so the 1\% on its delivered videos partly reflects the loop.
Its first render comes before any measurement reaches the agent, so it gives the comparison without measurement feedback (last row of the table).
There, 25 of 100 are unmeasurable on Wan2.2 and 29 of 100 on VideoCoCo's generator, against 78 of 100 for VideoCoCo and 89 of 94 for PhysAgent.
The independent measurer, which is outside the loop, points the same way on the 80 single-event tasks.
It cannot read 57 of 80 videos from VideoCoCo, 50 of 74 from PhysAgent and 22 of 80 from our agent on VideoCoCo's generator. 
On 340 simulated ground-truth clips, our measurer returns no value for 0.3\% (\cref{tab:measurer}).
As a spot check, Claude Sonnet 5.5 read 125 clips sampled by cause, 24 of them controls that our measurer reads, as 12-frame grids.
Each clip went to one of three fresh sessions that saw neither the method nor the measurer's verdict.
It found the video fine or the measurer's reason wrong on 6 of 24 VideoCoCo clips, 4 of 21 PhysAgent clips, 9 of 36 T2V clips and 6 of 17 of our first renders.
Three PhysAgent clips rejected by PhysAgent's own mask check are not compared.
One annotator rated all 125 clips and found the video fine or the measurer's reason wrong on 11 of 24 VideoCoCo clips, 7 of 21 PhysAgent clips, 21 of 36 T2V clips and 13 of 17 of our first renders.
Two further annotators rated 67 and 12 clips; we read their answers as description, not counts.
We had planned for a second annotator to rate every clip so that the two could be compared; that comparison was not completed.
The sample is small, so we read the check as a direction: it gives no sign that the measurer is more lenient on our videos.
The measurer's reasons hold up least on our first renders.
\paragraph{Wider tolerances}
\Cref{tab:s-floor} re-judges the delivered videos of the baselines with every tolerance doubled and quadrupled.
The re-judging is descriptive and was done after the results were read; it uses the same videos.
At four times the tolerance, 4.1\% of the test tasks pass with one T2V sample and at most 5.1\% with the best of eight, against 68.2\% with one controlled render.
The measurable T2V videos miss the requested value by a median of more than seven tolerances, on the test split and on Unseen.
\begin{table*}[t]
  \caption{\textbf{Why videos are unmeasurable.} Tasks of the 100-task subset (T2V: \% of its 4,800 samples on the 300 test tasks); a video with several causes counts in the first row that applies. Last row: unmeasurable out of rendered videos, for our agent its first render.}
  \label{tab:s-unmeas}
  \centering
  \footnotesize
  \setlength{\tabcolsep}{2.5pt}
  \resizebox{\linewidth}{!}{\begin{tabular}{@{}l r r r r r r@{}}
    \toprule
    & VideoCoCo & PhysAgent & NEWTON loop & Ours, Wan2.2 & Ours, VideoCoCo's generator & T2V (\%) \\
    \midrule
    No video produced & 0 & 6 & 29 & 0 & 0 & 0.0 \\
    Delivered after its own mask check rejected the scene & 0 & 10 & 0 & 0 & 0 & 0.0 \\
    Requested objects not found & 1 & 0 & 0 & 0 & 0 & 16.3 \\
    Camera moves & 0 & 0 & 3 & 0 & 0 & 1.1 \\
    Object lost while tracking & 9 & 6 & 8 & 0 & 0 & 11.7 \\
    Requested event does not occur & 36 & 27 & 8 & 1 & 2 & 18.9 \\
    Event cut off or too short to read & 9 & 11 & 13 & 0 & 0 & 14.6 \\
    Motion does not follow the event's law & 23 & 35 & 8 & 0 & 2 & 18.9 \\
    \midrule
    Total unmeasurable & 78 & 95 & 69 & 1 & 4 & 81.5 \\
    \midrule
    Before any measurement reaches the agent & 78 / 100 & 89 / 94 & 40 / 71 & 25 / 100 & 29 / 100 & 81.5 \\
    \bottomrule
  \end{tabular}}
\end{table*}

\begin{table*}[t]
  \caption{\textbf{Why the external agents' videos are unmeasurable on Unseen and Hard} (tasks, of 300 and 76), read as \cref{tab:s-unmeas}.}
  \label{tab:s-unmeas-uh}
  \centering
  \footnotesize
  \setlength{\tabcolsep}{5pt}
  \begin{tabular}{@{}l r r r r@{}}
    \toprule
    & \multicolumn{2}{c}{VideoCoCo} & \multicolumn{2}{c@{}}{PhysAgent} \\
    \cmidrule(lr){2-3}\cmidrule(l){4-5}
    & Unseen & Hard & Unseen & Hard \\
    \midrule
    No video produced & 1 & 0 & 18 & 0 \\
    Delivered after its own mask check rejected the scene & 0 & 0 & 31 & 4 \\
    Requested objects not found & 19 & 12 & 5 & 0 \\
    Camera moves & 2 & 1 & 0 & 0 \\
    Object lost while tracking & 36 & 11 & 14 & 3 \\
    Requested event does not occur & 82 & 12 & 110 & 24 \\
    Event cut off or too short to read & 22 & 4 & 25 & 8 \\
    Motion does not follow the event's law & 67 & 11 & 79 & 35 \\
    \midrule
    Total unmeasurable & 229 & 51 & 282 & 74 \\
    Share of the tasks (\%) & 76.3 & 67.1 & 94.0 & 97.4 \\
    \bottomrule
  \end{tabular}
\end{table*}

\begin{table}[t]
  \caption{\textbf{Baselines under wider tolerances} (pass \%; the same videos re-judged at 1, 2 and 4 times the tolerance). Meas.: tasks with a measurable video (\%); Err.: median error of the measurable videos in tolerances, on Unseen (NEWTON: 100-task subset).}
  \label{tab:s-floor}
  \centering
  \footnotesize
  \setlength{\tabcolsep}{2.2pt}
  \begin{tabular}{@{}l r r r r r r r r r@{}}
    \toprule
    & \multicolumn{3}{c}{Unseen} & \multicolumn{3}{c}{Pass} & \multicolumn{2}{c}{Meas.} & Err. \\
    \cmidrule(lr){2-4}\cmidrule(lr){5-7}\cmidrule(lr){8-9}
    Method & $\times$1 & $\times$2 & $\times$4 & $\times$1 & $\times$2 & $\times$4 & Unseen & Pass & \\
    \midrule
    T2V & 0.9 & 1.6 & 3.5 & 1.1 & 2.1 & 4.1 & 20.0 & 18.5 & 7.5 \\
    T2V + VLM judge & 1.6 & 2.4 & 4.5 & 1.3 & 2.4 & 5.1 & 24.9 & 22.7 & 7.7 \\
    T2V + WMReward & 1.3 & 2.3 & 4.7 & 1.4 & 2.5 & 4.7 & 18.7 & 19.6 & 7.2 \\
    T2V + VeriPhy & 0.6 & 1.6 & 3.3 & 1.1 & 2.2 & 4.1 & 17.8 & 18.1 & 8.6 \\
    VideoCoCo & 1.7 & 2.3 & 3.3 & 0.0 & 0.0 & 1.0 & 23.7 & 22.0 & 9.2 \\
    PhysAgent & 0.0 & 0.0 & 0.3 & 0.0 & 0.0 & 1.0 & 6.0 & 5.0 & 8.6 \\
    NEWTON loop & -- & -- & -- & 7.0 & 10.0 & 11.0 & -- & 31.0 & 2.9 \\
    \midrule
    Controlled render & 49.7 & 60.3 & 67.4 & 49.4 & 60.3 & 68.2 & 73.0 & 72.9 & 0.3 \\
    \bottomrule
  \end{tabular}
\end{table}
\begin{figure*}[t]
  \centering
  \footnotesize
  \setlength{\tabcolsep}{1.5pt}
  \newcommand{\unmp}[2]{\begin{tabular}[t]{@{}c@{}}\includegraphics[width=.31\linewidth]{figures/gen/unmeas/#1.jpg}\\ #2\end{tabular}}
  \newcommand{\unml}[1]{\rotatebox{90}{\makebox[.92in][c]{#1}}}
  \begin{tabular}{@{}c c c c@{}}
    \unml{T2V} & \unmp{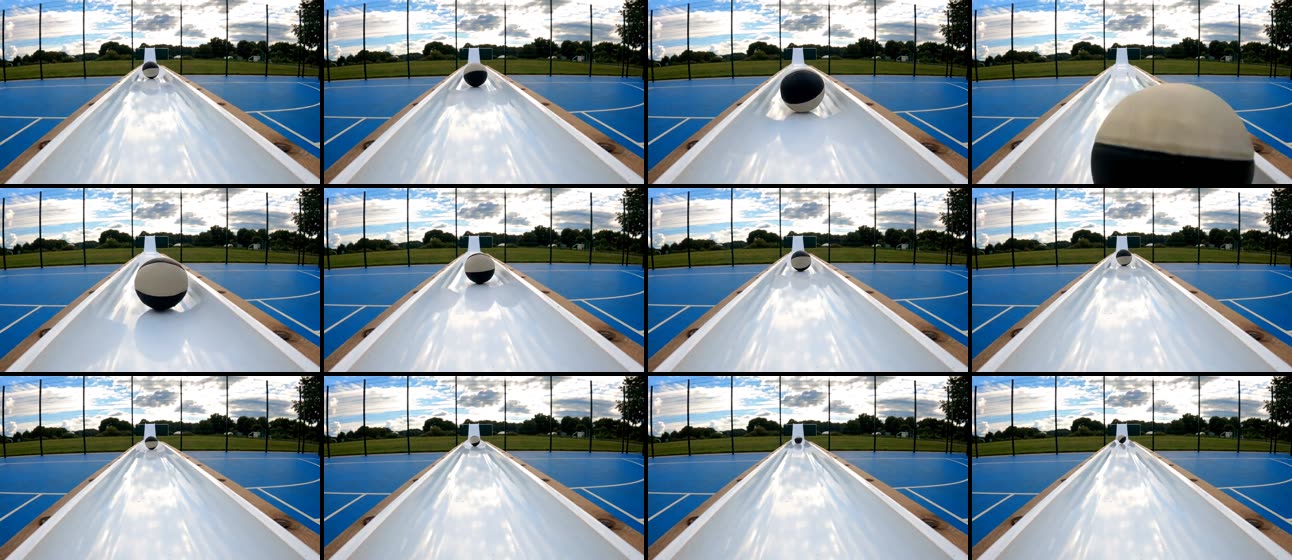}{Objects not found} & \unmp{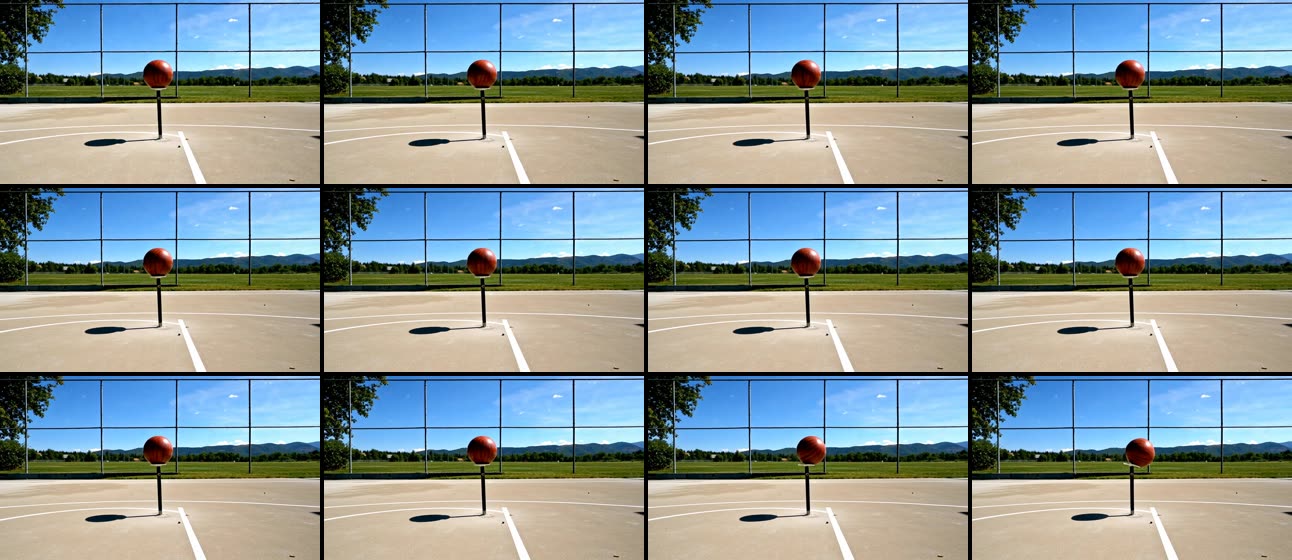}{Event does not occur} & \unmp{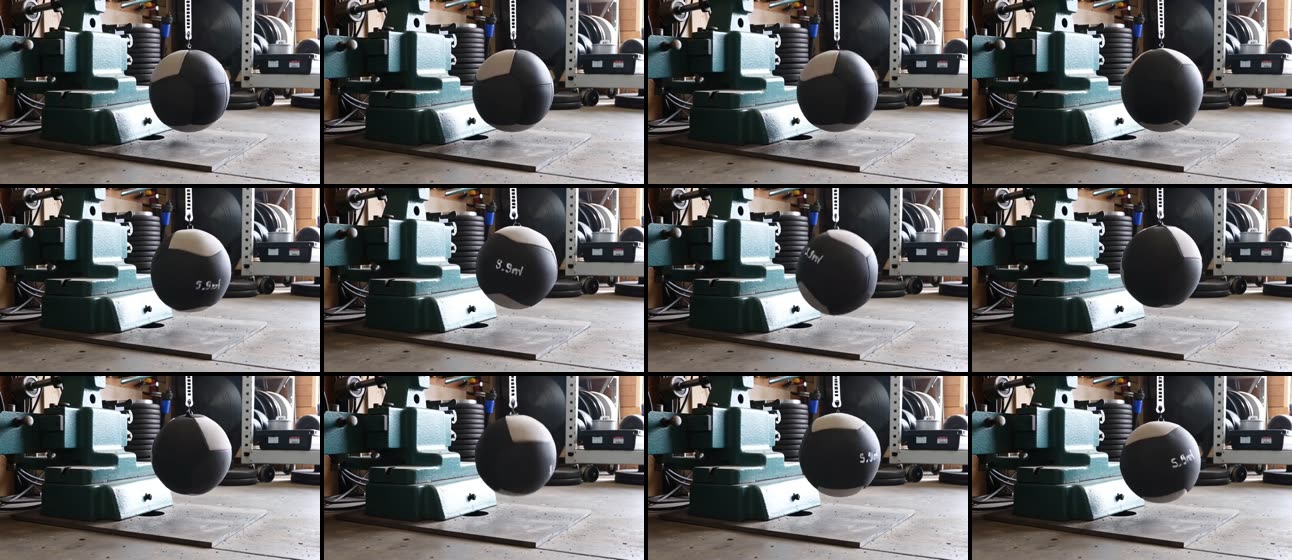}{Does not follow the event's law} \\[2pt]
    \unml{Ours, first render} & \unmp{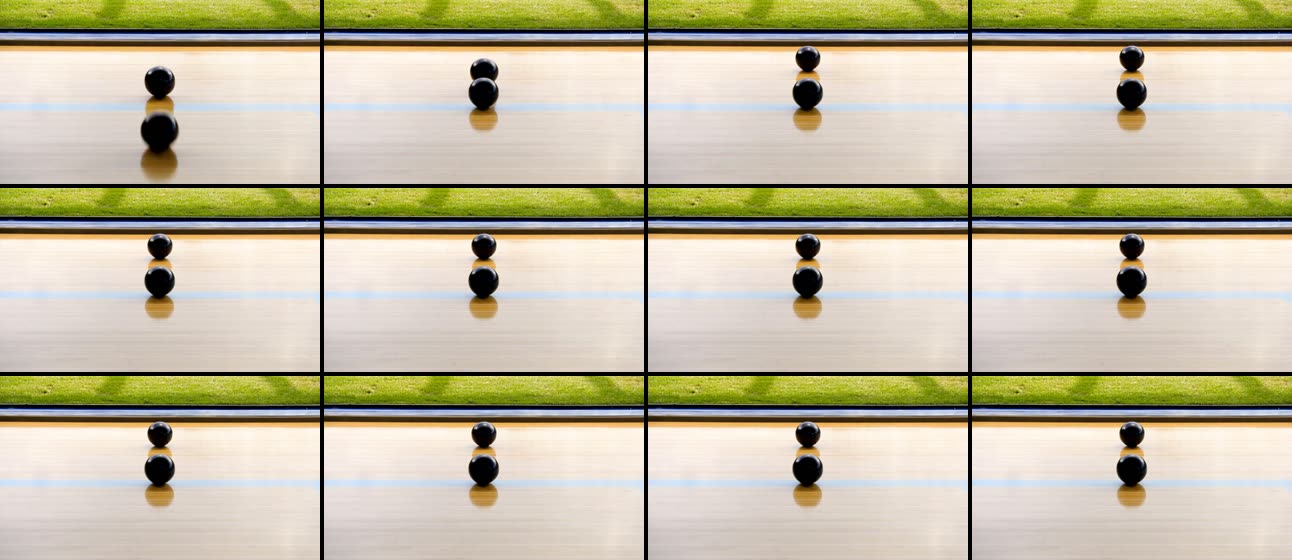}{Event does not occur} & \unmp{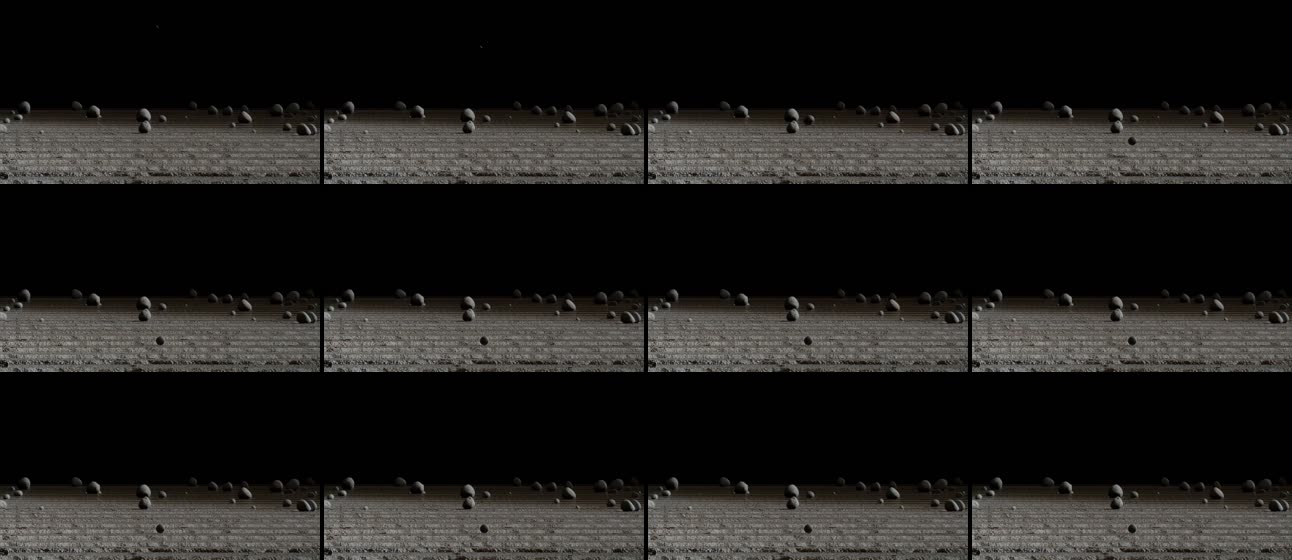}{Too short to read} & \unmp{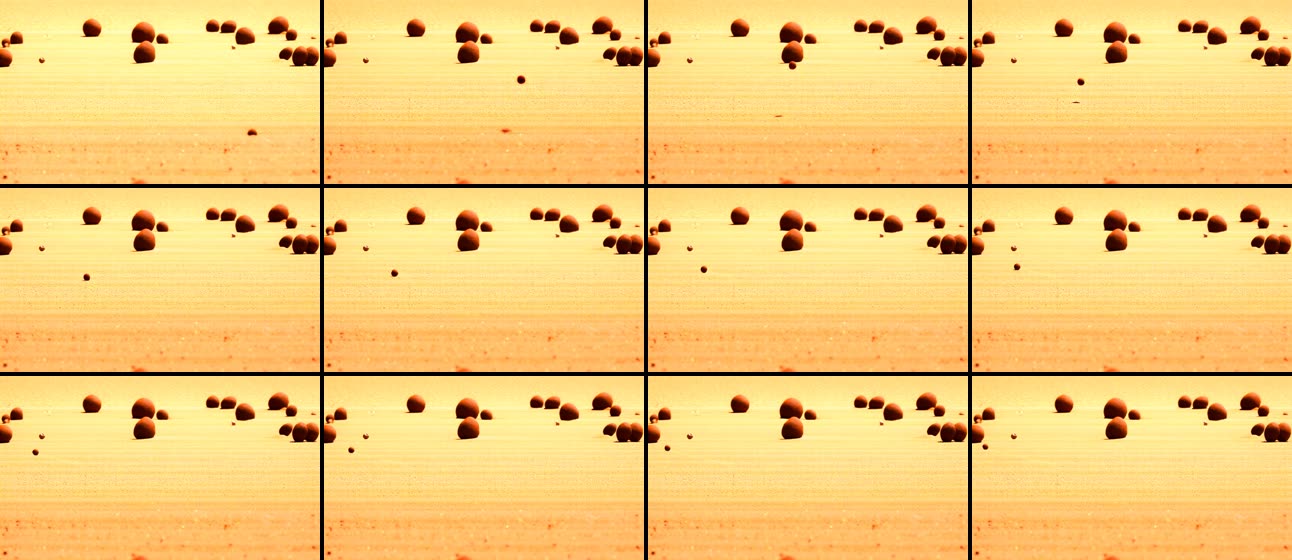}{Does not follow the event's law} \\
  \end{tabular}
  \caption{\textbf{Videos that our measurer cannot read.} Each panel shows twelve frames of one video and the cause from \cref{tab:s-unmeas}.}
  \label{fig:s-unmeas}
\end{figure*}

By phenomenon at $b = 8$, S3 picks free falls no better than random (25.7\% against 25.3\%; measurement 73.9\%) and bounces worse than random (59.7\% against 64.5\%), while for pendulums every verifier except GEOPHYS (90.1\%) and WMReward (86.7\%) exceeds 95\%.
\figNoise
Measurement selection degrades gracefully with measurement error (\cref{fig:noise}): with relative noise $\sigma$ added to every measured value before picking, its pass rate under the independent measurer falls from 67.3\% to 62.3\% at $\sigma = 10\%$ and to 58.2\% at $\sigma = 30\%$, still above every verifier that does not measure the video.
At tolerances from 5\% to 20\% instead of 10\%, measurement selection stays ahead of every verifier, whereas whether GEOPHYS and the Qwen3.5-397B judge beat a random pick changes with the tolerance.
When every verifier may pick only among videos that are measurable and pass the gate, 97.4\% of the draws at $b = 8$ contain such a video.
In those draws, measurement selection keeps a passing video in 69.1\% against 58.2--64.0\% for the other verifiers.
Counting a draw without such a video as a miss, measurement selection stays 5.0 points [2.2, 7.9] ahead of GPT\nobreakdash-6.1 and 10.6 points [7.8, 13.5] ahead of a random pick among the same videos, both under the independent measurer on the 240 single-event tasks. 
Gemini~4 Argon watching the whole video keeps a passing video in 48.8\% of the 240 tasks against 67.3\% for measurement selection (18.5 points [14.8, 22.3]), 14\% of measurement selection's gain over a random pick.

\paragraph{Suspect readings}
Our measurer can misread a correct trajectory, for example a rebound whose apex leaves the frame.
We flag clips whose tracked path stays within 3\,px (median) of the projected simulation while a quantity misses that clip's own simulation, and clips whose key event happens out of frame; all flagged clips, or only the geometric ones (event out of or at the frame border), are then counted as unmeasurable or re-read by the second measurer, which also re-reads clips declared lost while the object is in view (\cref{tab:s-misread}).
Measurement selection stays 23.4 to 23.8 points ahead of GPT\nobreakdash-6.1 under every treatment.
\begin{table}[t]
  \caption{\textbf{Sensitivity to suspect readings} ($b = 8$, task-paired gaps in points with 95\% intervals). Flagged clips dropped as unmeasurable or re-read by the second measurer.}
  \label{tab:s-misread}
  \centering
  \footnotesize
  \setlength{\tabcolsep}{2.6pt}
  \begin{tabular}{@{}F c c@{}}
    \toprule
    & \multicolumn{2}{c}{Measurement $-$ GPT-6.1} \\
    \cmidrule(l){2-3}
    Suspect clips & Ours & Indep. \\
    \midrule
    As read (frozen) & 24.1 {\scriptsize[21.2, 27.0]} & 11.9 {\scriptsize[8.5, 15.3]} \\
    \grouprow Dropped, all & 23.4 {\scriptsize[20.6, 26.4]} & 11.9 {\scriptsize[8.5, 15.3]} \\
    Dropped, geometric & 23.5 {\scriptsize[20.7, 26.5]} & 12.0 {\scriptsize[8.5, 15.4]} \\
    \grouprow Re-read, all & 23.6 {\scriptsize[20.7, 26.6]} & 10.4 {\scriptsize[7.0, 13.9]} \\
    Re-read, geometric & 23.8 {\scriptsize[20.9, 26.8]} & 10.9 {\scriptsize[7.5, 14.3]} \\
    \bottomrule
  \end{tabular}
\end{table}

\figVQ
\paragraph{Verifier agreement and return}
The more a verifier agrees with the independent measurer, the more of the oracle's gain it recovers when it picks one of $b = 8$ renders (\cref{fig:s-vq}); the relation is descriptive.
Agreement is the within-task AUC: over every pair of a task's candidates of which the independent measurer passes one and fails the other, the share the verifier ranks the right way round.
So that the two axes do not share noise, we split the 240 tasks into halves balanced by event, compute agreement on one half and the recovered gain on the other, and average the two directions; the bars span the two directions.
Over the eight verifiers and the variants, the rank correlation between the axes is \VQRhoA{} and \VQRhoB{} in the two directions.
Measurement selection agrees most (AUC 0.83) and recovers most (0.55), and GPT\nobreakdash-6.1 (0.65 and 0.24) lies near the variant of it in which half of the measurement records are swapped.
The variants add Gaussian noise with standard deviation $\sigma \in \{0.5, 1, 2, 4\}$ to the logarithm of each candidate's measured error, or give each candidate, with probability $p \in \{0.25, 0.5, 0.75\}$, the record of a random candidate of the same task; each point averages three draws.
Noise leaves unmeasurable videos unmeasurable, so its agreement stays above about 0.73, whereas swapping moves the unmeasurable records too and so fills agreements from 0.58 to 0.75.
Under our measurer, measurement selection would be scored by the measurement it ranks with, so we do not draw that version.

\paragraph{Agents}
\Cref{tab:s-methods} lists, for every method of the main paper, what its checker sees and what each generator call can change.
\begin{table*}[t]
  \caption{\textbf{Methods of the main paper.} Every generator call counts toward $b$, simulation and measurement are free; $\le b$: stops once its check passes.}
  \label{tab:s-methods}
  \centering
  \footnotesize
  \setlength{\tabcolsep}{3pt}
  \newcolumntype{Y}[1]{>{\raggedright\arraybackslash}p{#1\linewidth}}
  \begin{tabular}{@{}Y{0.2} Y{0.16} Y{0.36} Y{0.16} c@{}}
    \toprule
    Method & Program & Checker sees & Each generator call & Calls \\
    \midrule
    T2V, single sample / best of $b$ & none (text prompt) & -- / a VLM, WMReward or our measurement on each video & new sample & 1 / $b$ \\
    \grouprow Controlled render, best of $b$ & four planner programs, four renders each & a verifier on $b$ of the 16 renders (random, VLM, GEOPHYS, S1--S3, measurement) & -- (pool) & $b$ \\
    Measure-and-stop resampling & same pool & our measurement & next pool render, random or S1 order & $\le b$ \\
    \midrule
    \grouprow Simulation-only agent & edits the program & simulated quantities and renders of the simulation; the Qwen3.5-397B judge picks among the final videos & final program, new seed & $b$ \\
    Video-VLM agent & edits the program & the generated video, no measurements & new seed & $\le b$ \\
    \grouprow Reconciliation agent (\ours) & edits the program & the reconciliation table: target, simulated and measured values & new seed & $\le b$ \\
    \quad with control edits (both agents) & edits the program & as without & new seed, control channel, strength, denoising range or preview & $\le b$ \\
    \grouprow Frontier agents, trained policy & edits the program & the reconciliation table & new seed & $\le b$ \\
    \bottomrule
  \end{tabular}
\end{table*}

Except for the variants with control edits, every agent's render tool takes only a seed and renders with the default control, depth at full strength over all 20 denoising steps; the frontier agents and the policy use the same three tools.
The variants with control edits may also set the control channel, its strength and the range of denoising steps it applies to, and render low-resolution previews, each at the cost of one call; their prompt differs accordingly, so comparing them with the seed-only agents changes the action space together with the prompt.
With control edits, the video-VLM agent passes 53.0\% at $b = 8$ with 2.03 calls on average (42.5\% under the independent measurer); the locked video-VLM agent of the main table differs from it by 2.7 points [$-3.0$, 8.3] under our measurer and 0.0 [$-7.0$, 7.0] under the independent one (229 tasks).
Its independent-measurer pass rate in the main table, 42.8\%, leaves out 11 tasks whose delivered videos were lost before re-scoring.
Frontier-agent rows start from the task text alone; the simulation-only control and the reconciliation agent share the same starting program.
All zero-shot agents start from the same program, planned once per task by the same model at temperature 0, and use prompts tuned only on the calibration split.
The candidate pool of the main paper's Sec.~4.5 is separate: four programs per task sampled independently from the same planner at temperature 0.7, each allowed up to three free corrections against its own simulation, and four seeds per program.
The simulation-only agent may re-simulate up to five times and then renders its final program $b$ times and keeps one with the Qwen3.5-397B judge. The other two zero-shot agents may re-simulate at most eight times between renders, as each render resets the count.
The simulation-only rows of the four frontier planners deliver in the same way: the same judge keeps one of the eight videos that the agent rendered. 
On the calibration split, the judge's pick and WMReward's pick each pass 22 of 30 tasks, so our registered tie rule would have chosen WMReward.
We keep the judge, the stronger selector on controlled renders at $b = 8$: 52.1\% against 49.9\% for WMReward and 49.4\% for a random pick (\cref{tab:select}).
\paragraph{Prompts, tools and an example episode}
Every agent receives the system prompt of \cref{lst:system}; the harness fills the placeholders in double braces with the task, the budget and the tool paragraph and actions of its setting.
The reconciliation agent and the policy use the setting of \cref{lst:recon}, the simulation-only agent that of \cref{lst:simonly}; each section of these files fills the placeholder it is named after.
Each turn the agent replies with one JSON object that names an action, and each tool returns JSON.
\cref{lst:episode} shows a test episode of the reconciliation agent, the projectile of \cref{fig:s-clips}: the planner's program already meets both targets in simulation, the agent renders once with seed 0, the measured values meet the targets, and the harness ends the episode and writes the bill.
\begin{lstlisting}[caption={System prompt shared by all agents.},label={lst:system}]
You are a video-generation agent that must produce a short video whose physics matches a quantitative specification.

You do not draw the video yourself. You work through tools:
1. You write a **scene program** (SceneSpec JSON) that describes the objects, their physical parameters, initial state and the camera.
2. A **physics simulator** runs your program and reports what happens: trajectories, events and the key quantities.
3. A **video generator** (Wan2.2 with control signals rendered from your simulation) produces the video. Each render costs 1 unit of a limited **generator budget**: {{budget}} renders in total for this task. Simulation is free.
{{arm_tools_paragraph}}

## The task
{{task_text}}

Objects and their true sizes (the size is used as a ruler in the video): {{objects_json}}
Target quantities and tolerances: {{targets_with_tolerances}}
Video format: 81 frames at 16 fps (5.0 s), 832×480. Everything that matters must happen within these 5 s and stay inside the frame.

## SceneSpec (v0.1)
SI units, z axis up, ground at z = 0.
```
{"spec_version": "0.1",
 "world": {"gravity": <m/s^2, positive scalar, acts downward>,
           "ground": {"present": true, "material": "<text>"}, "environment": "<text>"},
 "objects": [{"id": "ball1", "shape": "sphere|box|cylinder",
              "size": {"radius": r} | {"x":..,"y":..,"z":..} | {"radius":..,"height":..},
              "mass": <kg, >0 unless static>, "static": false, "appearance": "<text>",
              "init": {"pos": [x,y,z], "vel": [vx,vy,vz], "angvel": [0,0,0]}}],
 "contacts": [{"pair": ["ball1", "ground"], "restitution": e, "friction": mu, "rolling_friction": 0.001}],
 "constraints": [{"type": "pendulum", "object": "<id>", "pivot": [x,y,z]}],
 "camera": {"pos": [x,y,z], "look_at": [x,y,z], "fov_deg": <horizontal field of view>},
 "prompt": "<visual description passed to the video generator: objects, appearance, environment, motion; no numbers needed>",
 "render": {"fps": 16, "frames": 81, "resolution": [832, 480]}}
```
- `restitution` is the pairwise coefficient: the normal speed after impact = e × the normal speed before. The rebound height ratio is e².
- A pendulum is a light rigid rod from `pivot` to the object's initial position. The rod length is that distance.
- Contact pairs you do not list default to restitution 0.5, friction 0.5, rolling friction 0.001.
- Physics is ideal: no air drag.
- Camera advice, in priority order: (1) keep the motion roughly in a plane perpendicular to the camera axis; (2) keep every object fully in frame during the part of the motion that the target quantities are measured on (the simulator reports this as `in_frame_ratio_window`; frames after that part do not matter); (3) make each ball about 20 px across where (2) allows, and never below about 15 px. Never give up (2) to gain (3). A ball of diameter d at distance D with horizontal FOV f spans about 832·d / (2·D·tan(f/2)) px.
- The scene has a backdrop and floor behind the objects. The simulator reports `unoccluded_ratio_window` per object; if it is below 1, scenery hides the object during the measured part, so move the camera.
- A ball keeps rolling after it lands unless friction stops it. If it rolls out of frame after the measured part, that is fine.
- Limits: at most 40 turns per episode and at most 8 `simulate` calls between two renders. An action beyond a limit is refused.
- If the program you start from already meets every target in simulation and its framing is fine, do not edit it; go on to the next step of your setting.
- Use the object sizes given in the task exactly, and an appearance consistent with the object names.

## Output format
Reply with exactly one JSON object per turn and nothing else:
`{"thought": "<at most 80 words>", "action": "<action name>", "args": {...}}`
Available actions for you: {{arm_action_list}}

Simulate first and compare the simulator's key quantities with the targets before you spend any render. Most mistakes in the program can be fixed for free at this stage. Do not spend many simulations polishing the camera once the targets are met and the framing rule above holds.
\end{lstlisting}
\begin{lstlisting}[caption={Setting of the reconciliation agent and the policy.},label={lst:recon}]
## arm_tools_paragraph
4. After each render, a **measurement tool** tracks the objects in the generated video and measures the same key quantities. You then get a reconciliation table with three columns, target (from the task), sim (your simulation) and measured (from the video), plus a measurement confidence, a status (`ok` or `unmeasurable` with a reason), an object-consistency check and an overlay image of the tracked trajectories. The episode ends automatically as soon as every target is met within tolerance by the **measured** values, the status is ok and the consistency check passes.

## arm_action_list
- `simulate` — args `{"scene": <SceneSpec>}`. Returns the simulation summary, key quantities, events, object visibility and 8 schematic preview frames (a quick drawing of your scene at true pixel size: balls, ground, rods). Free.
- `render` — args `{"seed": int}`. Renders the most recently simulated program with the fixed default control (depth). Costs 1 render. There are no other render settings.
- `finish` — args `{}`. Gives up early. The best measured video is delivered.

## How to read the table
- **sim ≠ target**: your program does not produce the required physics. Fix the program and re-simulate (free) before rendering again.
- **sim ≈ target, status ok, measured ≠ sim**: the video did not follow the simulation. Render the same program again with a different seed.
- **status unmeasurable, or the consistency check fails**: the measurement cannot be trusted. Make the quantity observable: move the camera back, keep the objects in frame, avoid occlusion, increase the ball's pixel size. Then re-simulate and re-render.
- If the confidence is low but the status is ok, treat the case as unmeasurable.
\end{lstlisting}
\begin{lstlisting}[caption={Setting of the simulation-only agent.},label={lst:simonly}]
## arm_tools_paragraph
4. In this setting you **cannot see the generated video**. You check your work on the simulation only: after each `simulate` you see the simulator's key quantities and 8 frames of a colour preview render of your scene (Blender Cycles, with the same geometry, materials and camera the video generator is conditioned on). When you call `finish`, your program is rendered {{budget}} times with different seeds, and an automatic selector delivers one of the renders.

## arm_action_list
- `simulate` — args `{"scene": <SceneSpec>}`. Returns the simulation summary, key quantities, events, object visibility and 8 preview frames. Free.
- `finish` — args `{"scene": <SceneSpec>}`. Ends the episode with this program.

## extra instructions
Check the preview frames for framing problems: objects leaving the frame, overlapping, too small, or a wrong camera direction. Check the key quantities against every target. Fix the program until both are right, then call `finish`. You start from a program that has already been simulated once; that simulation is not counted. You may simulate at most 5 more times.
\end{lstlisting}
\begin{lstlisting}[caption={A test episode of the reconciliation agent (\bench test split, $b = 8$).},label={lst:episode}]
# task (shown to the agent with the per-quantity tolerances)
{"text": "In a close-up scene beside a large wooden workbench on Mars, someone tosses a medicine ball from ground level so that it lands in a sand pit 1.37 s later. Its peak height should equal 0.567 of the horizontal distance it travels. The ball is 0.30 m across.", "objects": [{"id": "ball1", "query": "medicine ball", "diameter_m": 0.303}], "targets": [{"name": "peak_height_over_range", "value": 0.567}, {"name": "flight_time_s", "value": 1.37}]}
# harness -> agent: the planner's program, already simulated (preview image omitted)
{"spec_version": "0.1", "world": {"gravity": 3.71, "ground": {"present": true, "material": "sandy soil"}, "environment": "Mars surface with wooden workbench and sand pit"}, "objects": [{"id": "ball1", "shape": "sphere", "size": {"radius": 0.1515}, "mass": 5.0, "static": false, "appearance": "black rubber medicine ball with textured surface", "init": {"pos": [0, 0, 0.1515], "vel": [1.12, 0, 2.54], "angvel": [0, 0, 0]}}], "contacts": [{"pair": ["ball1", "ground"], "restitution": 0.3, "friction": 0.6, "rolling_friction": 0.01}], "camera": {"pos": [0.77, -3.5, 1.2], "look_at": [0.77, 0, 0.5], "fov_deg": 45}, "prompt": "Close-up beside large wooden workbench on Mars, medicine ball tossed from ground level landing in sand pit, red dusty Martian landscape in background", "render": {"fps": 16, "frames": 81, "resolution": [832, 480]}}
{"sim_id": "2afa9a2cfd592e73", "ok": true, "key_quantities": {"peak_height_over_range": 0.5667, "flight_time_s": 1.369}, "target_check": [{"name": "peak_height_over_range", "target": 0.567, "sim": 0.5667, "tolerance": "±10% relative", "within_tolerance": true}, {"name": "flight_time_s", "target": 1.37, "sim": 1.369, "tolerance": "±10% relative", "within_tolerance": true}], "events": [{"pair": ["ball1", "ground"], "t": 0.0005, "frame": 0}, {"pair": ["ball1", "ground"], "t": 1.3693, "frame": 22}, {"pair": ["ball1", "ground"], "t": 1.7786, "frame": 28}, {"pair": ["ball1", "ground"], "t": 1.8984, "frame": 30}], "visibility": {"ball1": {"in_frame_ratio": 0.469, "min_px_diameter": 83.7, "in_frame_ratio_window": 1.0, "min_px_diameter_window": 83.7, "unoccluded_ratio_window": 1.0}}}
# agent -> harness (turn 1)
{"thought": "Simulation shows both targets are met: peak_height_over_range=0.5667 (target 0.567) and flight_time=1.369s (target 1.37s), both within ±10% tolerance. The in_frame_ratio_window is 1.0, meaning the ball is fully visible during the measured portion (first flight). The ball diameter is 83.7px, well above the 20px recommendation. Ready to render.", "action": "render", "args": {"seed": 0}}
# harness -> agent: measurement of the render (overlay image omitted; camera checks abridged)
{"video_id": "P2-test2-0011-restricted-3d2170-v01", "reconciliation": [{"name": "peak_height_over_range", "target": 0.567, "tolerance": "±10% relative", "sim": 0.5667, "measured": 0.5673, "confidence": 0.927, "status": "ok", "reason": ""}, {"name": "flight_time_s", "target": 1.37, "tolerance": "±10% relative", "sim": 1.369, "measured": 1.365, "confidence": 0.927, "status": "ok", "reason": ""}], "consistency_check": {"gate_version": "g0.1", "persist": true, "no_duplicate": true, "no_morph": true, "pass": true}, "result": "every target met within tolerance by the measured values; episode finished", "renders_used": 1, "budget": 8, "checks": {"track_coverage": 1.0, "camera_motion_px": 0.0, "fit_r2": 0.9998, "scale_m_per_px": 0.0036165794754154427, "window": [0, 21]}}
# physics bill written at the end of the episode (scene program and prompt omitted; see above)
{"task_id": "P2-test2-0011", "budget": 8, "calls_used": 1, "quantities": [{"name": "peak_height_over_range", "target": 0.567, "sim": 0.5667, "measured": 0.5673, "confidence": 0.927, "status": "ok", "reason": "", "self_verdict": "pass"}, {"name": "flight_time_s", "target": 1.37, "sim": 1.369, "measured": 1.365, "confidence": 0.927, "status": "ok", "reason": "", "self_verdict": "pass"}], "gate": {"gate_version": "g0.1", "persist": true, "no_duplicate": true, "no_morph": true, "pass": true}, "measure_version": "m0.1.4", "gate_version": "g0.1", "finished_by": "harness:all_targets_met", "final": {"video_id": "P2-test2-0011-restricted-3d2170-v01", "sim_id": "2afa9a2cfd592e73", "render": {"seed": 0, "control": "depth", "steps": 20}}}
\end{lstlisting}

\paragraph{Locked controls}
Locking the controls follows a post-hoc analysis of earlier episodes, including test-split ones: after a failed measurement, renders with edited controls passed less often than new seeds of the same program would have.
The video-VLM and reconciliation agents (with either planner) switched to seed-only rendering after this analysis, so their test-split rows are test-informed, not held-out; the frontier agents and the policy have rendered with seeds only from the start.
On the test split at $b = 8$, the locked reconciliation agent passes 86.0\% with 2.72 calls on average, 79.4 points [75.1, 83.6] above T2V best-of-8 with measurement selection, and differs from the variant with control edits by 0.0 points [$-4.7$, 4.7] (86.0\%, 2.85 calls; 25 tasks passed by each alone).
At $b = 4$ and 16 it is 75.8 and 83.3 points above T2V best-of-$b$ with measurement selection, and differs from the variant with control edits by 2.0 [$-2.7$, 6.7] and 2.7 [$-0.7$, 6.0].
Three repeated runs at $b = 8$ pass 86.0, 86.7 and 89.0\% (mean 87.2\%, s.d.\ 1.6).
Under the independent measurer the locked reconciliation agent is also 18.8 points [12.7, 24.9] above the locked video-VLM agent (229 tasks; 27.1 under ours).
The clean test, registered before it ran, uses 200 newly generated tasks (150 collision-then-projectile, 50 collision), deduplicated against all other task sets, at $b = 8$.
Under our measurer, the locked reconciliation agent passes 90.5\% with 2.61 calls on average, against 72.5\% with 4.08 calls for measure-and-stop resampling of the controlled pool (18.0 points [10.9, 25.2]), and is 12.5 points [5.5, 19.5] above the variant with control edits, a comparison of the action space together with its prompt.
Its gain over resampling comes from tasks on which at most two of the pool's four programs meet the targets in simulation (95 tasks, 34.2 points [22.9, 45.3]); where three or four do, the difference is 3.3 points [$-4.3$, 10.9] (105 tasks).
The four test tasks of \cref{fig:s-methods} come from the 100-task subset, which VideoCoCo and PhysAgent both ran. A task qualifies if our delivered video passes our measurer and the verified check, and the independent measurer on single-event tasks. The agent must also have used at least two generator calls, so that the loop had to repair its first render. VideoCoCo and PhysAgent must each have produced a video that our measurer does not pass, and PhysAgent's own mask check must have accepted its video. Our measurer must pass none of the 16 text-to-video samples.
Thirteen tasks qualify. We choose four of them by hand for legibility, one per event. In the text-to-video row, we show the clip that the VLM judge picks from the first eight samples (the first sample on a tie). 
VideoCoCo ran these four tasks too; we show none of its videos, because it generates with HY-OmniWeaving. Our measurer accepts no value on three of them (no collision detected; no landing observed; a trajectory it does not fit) and reads $0.003$\,m/s$^2$ against the requested $4.78$ on the free fall.
The prompts of the main paper's Figs.~1, 2, 3 and~7 are not \bench tasks. We wrote 60 further prompts for display. They cover the six events of \bench and are checked with its tolerances. The scenes are outdoors in daylight or indoors under artificial light, and the balls are 0.35 to 0.50\,m across in light or bright colors. Each prompt ends with a sentence that asks for a close framing. With the settings of the Unseen split, the reconciliation agent ran once on each prompt and text-to-video generation drew eight samples; no prompt was rerun. On 40 of the 60, our delivered video passes our measurer, the consistency gate and the verified check, and we chose the four of Fig.~7 and the example of Fig.~2 by hand among these. The top row shows one of the eight text-to-video samples: the one ranked first by the VLM judge, or the earliest when several tie. Each cell of Fig.~7 shows four frames, left to right and top to bottom; the two rows of a column share the times. Fig.~3 shows the measurer's outputs and the bill of the bounce video of Fig.~7. No number in a table comes from these prompts. 
The videos of \cref{fig:s-clips} are delivered by the locked reconciliation agent on a pre-registered split of 150 unseen tasks. For each event, we show the passing video whose quantities are closest to the hidden reference (smallest maximum relative error), skipping videos too dark to show the ball.
The two prompts of the main paper's Fig.~1 are display prompts too: a pendulum and a table collision, chosen by hand among the same 40.
Each top row shows the clip that the VLM judge ranks first among the eight text-to-video samples (the earliest on a tie). Our measurer passes neither of these two clips: it cannot read a period on the pendulum clip and finds no second ball in the other.
Both rows of a prompt show the same frames, cropped: frames 0, 8 and 15 (0.00 to 0.94\,s) for the pendulum, and frames 3, 20 and 40 (0.19 to 2.50\,s) for the collision. The prompt boxes print the prompts shortened, with their numbers unchanged. 
\figMethods
\figClipsSupp

\section{Policy training}
\label{sec:s-train}
All policy training uses training tasks only, with rejection-sampling fine-tuning. 
Our locked protocol named a smaller policy, Qwen3.5-9B, for judging the training claim; after seeing the 27B results on the selection split and the harder tasks, we changed it to the 27B policy.

\paragraph{Demonstrations and filtering}
The fine-tuned start learns from 480 demonstrations by Codex with GPT-6 Astra, zero-shot, on 500 single-event training tasks, of which 483 delivered a video that passes our measurer; they were collected with an interface that can also set the render controls, of which the test-time interface, whose render action takes only a seed, is a subset.
In the first round of rejection-sampling fine-tuning, the current start samples 8 episodes on each of 600 training tasks (4,800 episodes); the round on harder tasks does the same on 596 tasks (4,768). 
In both rounds, random downsampling leaves the filters with the same number of episodes for each event, and each policy trains on the episodes that its filter keeps together with the 480 demonstrations. 
The first round, on single-event tasks, keeps 4,200 episodes after balancing, and the round on harder tasks keeps 3,547 of 4,768 episodes.
Training, selection (180) and test (300) tasks are disjoint, training tasks use parameter ranges different from the test split, and harder training tasks within 5\% of any evaluation task are removed; filters use the hidden reference, which the policy never sees.

\paragraph{Fine-tuning recipe}
Every policy, the fine-tuned start included, is a full fine-tune of the released Qwen3.5-27B weights on the demonstrations plus the episodes a filter keeps, with the vision encoder frozen and thinking off, using verl's supervised trainer (FSDP, bfloat16 mixed precision, gradient checkpointing) on one node of eight GPUs.
Each run trains for 2 epochs with AdamW ($\beta = (0.9, 0.999)$, weight decay 0.01, gradient clipping at 1.0) and learning rate $10^{-5}$ with cosine decay to 0 and no warm-up, on 32 sequences of up to 32,768 tokens per step, with the loss on the assistant's tokens only.
This gives 30 steps for the start (480 sequences), 250 for the round on harder tasks (4,027) and 54 for the round on tasks the start passes one to three times in eight (883; 46 and 739 for the VLM-filtered run, which keeps 259 episodes there).
The measurement-filtered policy of \cref{tab:s-train-rows} takes two rounds on 600 training tasks with collisions between two pendulum balls.
The first round keeps 95 passing episodes, at most four per task (34 steps, 575 sequences).
The second keeps 733, at most four per task from each round's samples (101 from the start, 632 from the first round), and weights every task equally (74 steps, 1,213 sequences).
The simulation-filtered policy trains on the round on harder tasks (250 steps, 4,027 sequences).
The VLM-filtered policy keeps at most two episodes per task, the highest-scoring first, and one on tasks the start always passes, which make up about 10\% of its episodes.
Each event then keeps no more episodes than the measurement filter keeps on the same pool, which leaves 808 episodes (80 steps, 1,288 sequences). 
For the Hard column of \cref{tab:s-train-rows} and the 76-task row of the main paper's Fig.~8a, a VLM-filtered policy trains on the candidates of the measurement-filtered online run, with the same recipe and the same number of episodes (733); its score threshold of 2 is set mechanically to reach that number. 
Repeated runs differ only in the training seed. 
Each episode also has a score that compares its delivered video with the hidden reference and charges every call, $R = -\min\bigl(1, \max_k e_k(\tilde{q}_k, q^\star_k)\bigr) - \lambda\, n_\text{calls}$, with $e_k$ the relative error of the main paper's Eq.~(1).
It is $R = -1 - \lambda\, n_\text{calls}$ when the video is unmeasurable or fails the gate and $R = -1 - \lambda b$ when the episode ends without any render, with $\lambda = 0.01$, so that eight calls cost less than the width of the tolerance.
Training uses the filter's pass or fail to decide which episodes to keep, and $\lambda$ plays no part in it.
The round on tasks the start passes one to three times in eight keeps at most two passing episodes per task, those with the smallest error under the filter first (the highest score for the VLM filter).
The first round and the round on harder tasks keep every passing episode before balancing. 

\paragraph{Test split}
We also train the 27B policy with the measurement filter on the main training pool. On the 300 test tasks (\cref{tab:s-27b-test}), it passes 8.5 points [4.1, 13.0] more than its start and 11.9 [7.9, 15.8] more than the policy trained with the Qwen3.5-397B judge as filter.
These differences are paired by task over the 290 and 291 tasks that all passes of both policies complete; the table averages each policy over its own completed tasks.
The judge-filtered policy was trained on a different pool of hard tasks; trained on that pool with the measurement filter, the 27B policy passes 83.0\% of the test tasks. 
Under the independent measurer, this policy is 6.3 points [1.5, 11.1] ahead of the policy trained with the VLM-judge filter and 5.3 [0.4, 10.1] ahead of its start (240 tasks); under the second measurer, it is 11.2 points [7.1, 15.3] ahead of that policy and 9.8 [5.4, 14.4] ahead of its start. Both differences under the independent measurer are paired over all the single-event tasks registered for it. 
\gdef\MainTrainBody{%
     & Qwen3.5-27B, SFT & 67.6\G{} & 59.6\G{} & 75.4\G{} & 74.7\G{} & 0.0\G{} & 9.8 & 2.69 \\
     & \quad + VLM filter~\cite{newton} & 66.7\G{} & 59.0\G{} & 72.3\G{} & 78.7\G{} & 61.0\G{} & 4.5 & 3.03 \\
    \ourrow \cellcolor{white} & \quad + Ours, sim.\ filter & 72.4\G{5.7} & 67.3\G{8.3} & 82.8\G{10.5} & 79.4\Gg{1.0} & 66.7\Gg{5.7} & 4.9 & 2.49 \\
    \ourrow \cellcolor{white}\multirow{-4}[0]{*}{\rotlab{Trained\\policy}} & \quad + Ours, meas.\ filter & 68.1\Gg{1.4} & 68.7\G{9.7} & 81.0\G{8.9} & 83.9\Gg{5.4} & 71.5\G{10.5} & 4.4 & 2.58 \\
}

\begin{table*}[t]
  \caption{\textbf{Trained Qwen3.5-27B policies} in the columns of the main paper's Tab.~3 ($\uparrow$: gain over the VLM filter on common tasks, grey: CI spans 0; Hard: same candidates for all filters).}
  \label{tab:s-train-rows}
  \centering
  \footnotesize
  \setlength{\tabcolsep}{5pt}
  \setlength{\aboverulesep}{0.15ex}\setlength{\belowrulesep}{0.2ex}
  \providecommand{\G}[1]{\makebox[15pt][l]{\if\relax\detokenize{#1}\relax\else\smash{\textsuperscript{\textcolor{pvOurs}{$\uparrow$#1}}}\fi}}
  \providecommand{\Gg}[1]{\makebox[15pt][l]{\smash{\textsuperscript{\textcolor{black!45}{$\uparrow$#1}}}}}
  \providecommand{\NA}{\makebox[16pt][c]{\textcolor{black!35}{--}}}
  \providecommand{\NAp}{\makebox[16pt][c]{\textcolor{black!35}{N/A}}}
  \providecommand{\rotlab}[1]{\rotatebox[origin=c]{90}{\scriptsize\color{black!60}\shortstack[c]{#1}}}
  \begin{tabular}{@{}>{\centering\arraybackslash}p{17pt}@{\hspace{4pt}}l r r r r r r r}
    \toprule
    & & \multicolumn{2}{c}{Outside the loop} & \multicolumn{3}{c}{Our measurer} & & \\
    \cmidrule(lr){3-4}\cmidrule(lr){5-7}
    & Method & \multicolumn{1}{c}{Indep.\ $\uparrow$} & \multicolumn{1}{c}{Verified $\uparrow$} & \multicolumn{1}{c}{Test $\uparrow$} & \multicolumn{1}{c}{Unseen $\uparrow$} & \multicolumn{1}{c}{Hard $\uparrow$} & \multicolumn{1}{c}{Unmeas.\ $\downarrow$} & \multicolumn{1}{c}{Calls} \\
    \midrule
    \MainTrainBody
    \bottomrule
  \end{tabular}
\end{table*}
\begin{table}[h]
  \caption{\textbf{27B policies on the test split} ($b = 8$, \%; mean of three passes per task). Indep.: independent measurer, 240 single-event tasks.} 
  \label{tab:s-27b-test}
  \centering
  \footnotesize
  \setlength{\tabcolsep}{2pt}
  \begin{tabular}{@{}l c c c c@{}}
    \toprule
    Policy & Pass $\uparrow$ & Indep.\ $\uparrow$ & Unmeas.\ $\downarrow$ & Calls \\
    \midrule
    Fine-tuned start & 75.4 & 67.6 & 9.8 & 2.69 \\
    Filter: VLM judge & 72.3 & 66.7 & 4.5 & 3.03 \\
    Filter: measured video, main pool & 84.2 & 72.9 & 7.3 & 2.44 \\
    \bottomrule
  \end{tabular}
\end{table}

\paragraph{Tasks the start passes one to three times in eight}
Trained on these tasks, the 27B policy keeps 259 episodes with the Qwen3.5-397B filter and 403 with the measurement filter.
On the 200 held-out tasks, the measurement-filtered policy passes 11.5 points [5.5, 17.5] more often under our measurer. 

\paragraph{Harder training tasks}
Trained with the measurement filter on the main training pool (training seed 0), the 27B start gains 25.0 points [18.0, 32.5] under our measurer on 200 hard tasks (150 collision-then-projectile, 50 collision).
It goes from 58.5\% to 83.5\%, with 3.36 instead of 4.33 calls on average.
This pool has 600 harder training tasks of the same two kinds, generated by the training-domain rules and deduplicated against every evaluation set. 
This run was designed after the single-event result and after earlier runs had been read on the hard tasks, so the comparison is adaptive (\cref{tab:s-timeline}); evaluation uses the last checkpoint of a fixed recipe.
On the regular selection split, under our measurer, the model trained on the harder tasks shows no detectable change from its starting point (73.3\% against 72.8\%, 0.5 points [$-4.4$, 5.6]).
Under our measurer, the Qwen3.5-397B agent reaches 94.0\% on the 200 held-out tasks where the start passes at most half of its attempts and 90.0\% on the 200 hard tasks.
The fine-tuned start trails it by 20.0 and 31.5 points.
Trained with the measurement filter on the main training pool, the 27B policy closes about 88\% and 79\% of these gaps with one training seed (seed 0); the remaining differences are $-2.5$ [$-7.5$, 2.5] and $-6.5$ [$-13.5$, 0.0], so no difference is detected for either.
On the held-out tasks, this policy passes 91.5\% against 74.0\% for the start, 17.5 points [11.0, 24.0] more. 
\gdef\ENmd{25.0}
\gdef\ENmdLo{18.3}
\gdef\ENmdHi{31.9}
\gdef\ENmR{68.1}
\gdef\ENmV{43.1}
\gdef\ENad{23.1}
\gdef\ENadLo{16.7}
\gdef\ENadHi{29.4}
\gdef\ENaR{71.4}
\gdef\ENaV{48.3}
\gdef\ENfd{19.2}
\gdef\ENfdLo{13.3}
\gdef\ENfdHi{25.0}
\gdef\ENfR{63.9}
\gdef\ENfV{44.7}
\gdef\ENid{18.9}
\gdef\ENidLo{5.6}
\gdef\ENidHi{33.3}
\gdef\ENiR{71.1}
\gdef\ENiV{52.2}
\gdef\ENpd{24.7}
\gdef\ENpdLo{17.8}
\gdef\ENpdHi{31.7}
\gdef\ENpR{68.1}
\gdef\ENpV{43.3}
\gdef\ENaMax{26.5}
\gdef\ENmxA{30.1}
\gdef\ENmxB{32.9}
\gdef\ENfOver{4}
\gdef\ENsA{26.7}
\gdef\ENsaA{25.8}
\gdef\ENsB{11.7}
\gdef\ENsaB{9.2}
\gdef\ENsC{36.7}
\gdef\ENsaC{34.2}
\gdef\ENcCd{27.8}
\gdef\ENcCdLo{20.0}
\gdef\ENcCdHi{35.6}
\gdef\ENcCR{61.5}
\gdef\ENcCV{33.7}
\gdef\ENcPd{16.7}
\gdef\ENcPdLo{3.3}
\gdef\ENcPdHi{31.1}
\gdef\ENcPR{87.8}
\gdef\ENcPV{71.1}
\gdef\ENcallR{4.10}
\gdef\ENcallV{5.36}
\gdef\ENn{120}
\gdef\ENnC{90}
\gdef\ENnP{30}
\gdef\ENdmmR{92.9}
\gdef\ENdpmR{77.8}
\gdef\ENdmmV{78.1}
\gdef\ENdpmV{58.7}
\gdef\ENdmaR{87.6}
\gdef\ENdpaR{86.5}
\gdef\ENdmaV{76.3}
\gdef\ENdpaV{67.4}
\gdef\ENbm{21.2}
\gdef\ENbmLo{12.5}
\gdef\ENbmHi{30.0}
\gdef\ENbmK{239}
\gdef\ENbmN{360}
\gdef\ENba{20.3}
\gdef\ENbaLo{11.5}
\gdef\ENbaHi{29.2}
\gdef\ENbaK{230}
\gdef\ENbaN{360}
\gdef\ENbi{20.6}
\gdef\ENbiLo{5.0}
\gdef\ENbiHi{36.7}
\gdef\ENbiK{82}
\gdef\ENbiN{90}
\gdef\EOmd{18.3}
\gdef\EOmdLo{11.4}
\gdef\EOmdHi{25.3}
\gdef\EOmR{73.3}
\gdef\EOmV{55.0}
\gdef\EOad{15.6}
\gdef\EOadLo{9.2}
\gdef\EOadHi{22.2}
\gdef\EOaR{69.4}
\gdef\EOaV{53.9}
\gdef\EOvd{15.0}
\gdef\EOvdLo{8.6}
\gdef\EOvdHi{21.7}
\gdef\EOvR{73.9}
\gdef\EOvV{58.9}
\gdef\EOid{$-$4.4}
\gdef\EOidLo{$-$17.8}
\gdef\EOidHi{8.9}
\gdef\EOiR{68.9}
\gdef\EOiV{73.3}
\gdef\EOaMax{37.5}
\gdef\EOsd{3.6}
\gdef\EOsdLo{$-$1.7}
\gdef\EOsdHi{9.2}
\gdef\EOsvd{$-$0.6}
\gdef\EOsvdLo{$-$5.6}
\gdef\EOsvdHi{4.4}
%
\begin{table}[t]
  \caption{\textbf{Unmeasurable share of delivered videos on the 120 new hard tasks (\%).} Per arm, kind of task and run; bold: above the registered 30\% limit.}
  \label{tab:s-e079-cov}
  \centering
  \footnotesize
  \setlength{\tabcolsep}{4pt}
  \begin{tabular}{@{}l l c r r r r@{}}
    \toprule
    Arm & Tasks & Run & Ours & Second (rev.) & Second & Indep. \\
    \midrule
    Start & two-event (90) & 1 & 25.6 & 25.6 & \textbf{35.4} & -- \\
     &  & 2 & \textbf{30.1} & 26.5 & \textbf{47.0} & -- \\
     &  & 3 & \textbf{32.9} & 25.9 & \textbf{38.8} & -- \\
     & collision (30) & 1 & 0.0 & 21.4 & 25.0 & 10.7 \\
     &  & 2 & 0.0 & 16.7 & 20.0 & 6.7 \\
     &  & 3 & 0.0 & 13.3 & 20.0 & 0.0 \\
    \midrule
    Trained & two-event (90) & 1 & 5.9 & 17.6 & 27.1 & -- \\
     &  & 2 & 16.9 & 22.9 & \textbf{36.1} & -- \\
     &  & 3 & 6.0 & 7.1 & 21.4 & -- \\
     & collision (30) & 1 & 0.0 & 3.4 & 6.9 & 0.0 \\
     &  & 2 & 0.0 & 3.6 & 10.7 & 0.0 \\
     &  & 3 & 0.0 & 0.0 & 6.7 & 0.0 \\
    \bottomrule
  \end{tabular}
\end{table}
\paragraph{New hard tasks generated after the design was fixed}
Two later tests evaluate the 27B policy trained with the measurement filter on the main training pool against its fine-tuned start. Each uses 120 new hard tasks (90 collision-then-projectile, 30 collision), drawn from the generator of the 200 hard tasks above and deduplicated against every earlier task set.
Both use the protocol of the main results ($b = 8$, temperature 0, the 20-step renderer).
The trained policy is the three checkpoints of training seeds 0 to 2, each run once with its own render offset; the start runs three times with the same offsets, and each task averages its three runs.
The first test was registered on Nov 1; under its rule, the second measurer's check was insufficient, as more than 30\% of the delivered videos were unmeasurable in one cell of arm, kind of task and run.
We registered the second test on Nov 3, after reading the first, with the rule of the approved plan: an interval above 0 under our measurer, and the revised second measurer within the 30\% limit in every cell.
It confirms the gain on new tasks under this rule; it does not repeat the first test under that test's rule.
Its tasks come from a new seed stream, were generated after registration and are also deduplicated against every candidate task drawn for the first test.
The trained policy passes \ENmR\% against \ENmV\% for the start: \ENmd\ points [\ENmdLo, \ENmdHi] more under our measurer and \ENad\ [\ENadLo, \ENadHi] more under the revised second measurer, which leaves at most \ENaMax\% of the delivered videos unmeasurable in any cell (\cref{tab:s-e079-cov}).
The test therefore holds.
Under the verified check of the main paper, the trained policy passes 53.1\% against 36.7\% for the start, 16.4 points [9.2, 23.6] more. 
The revision shares its per-event fitting code with our measurer, so it is not independent, and its validation set contains none of the videos that it measures and the frozen version does not; their readings have not been checked against ground truth.
Under the frozen second measurer the gain is \ENfd\ points [\ENfdLo, \ENfdHi], with \ENfOver\ cells above the limit; our measurer itself exceeds the limit in two runs of the start (\ENmxA\ and \ENmxB\%), which the rule reports but does not use.
On the 30 collision tasks, the independent measurer gives \ENid\ points [\ENidLo, \ENidHi].
Under our measurer, each run gains (\ENsA, \ENsB\ and \ENsC\ points, each interval above 0), the gain is \ENcCd\ points on the collision-then-projectile tasks and \ENcPd\ on the collisions, and the trained policy uses \ENcallR\ generator calls per task against \ENcallV.
The estimate covers these three frozen checkpoints with their render offsets: the interval resamples tasks only and does not separate training seed from render offset.
One start episode passes at the four significant digits stored in its bill (relative error 0.0999) and fails at full precision (0.10009); the readout script, fixed before the episodes ran, uses full precision, as the tolerance is defined.
Scored at four digits, the gain is \ENpd\ points [\ENpdLo, \ENpdHi].
Post hoc, both the measurable share of delivered videos and the pass rate among measurable videos rise; because the conditioning set changes with the policy, this split does not identify the mechanism.
Under our measurer, \ENdmmR\% of the trained policy's delivered videos are measurable against \ENdmmV\% of the start's, and \ENdpmR\% of the measurable ones pass against \ENdpmV\%.
Restricted to the task-and-run pairs in which both arms deliver a measurable video, the gain is \ENbm\ points [\ENbmLo, \ENbmHi] under our measurer, \ENba\ [\ENbaLo, \ENbaHi] under the revised second measurer and \ENbi\ [\ENbiLo, \ENbiHi] under the independent one.


\gdef\PKA{(1,0.5) (2,0.9) (4,1.8) (8,3.7) (16,7.3)}
\gdef\PKAN{600}
\gdef\PKAOne{0.5}
\gdef\PKAMax{7.3}
\gdef\PKAK{16}
\gdef\PKB{(1,0.5) (2,1.1) (4,2.1) (8,4.1) (16,8.0) (32,15.3) (64,27.6) (128,46.3) (256,70.0)}
\gdef\PKBN{40}
\gdef\PKBOne{0.5}
\gdef\PKBMax{70.0}
\gdef\PKBK{256}
\gdef\PKP{(1,1.4) (2,2.7) (4,5.3) (8,10.2) (16,18.7) (32,32.0) (64,49.9) (128,69.6) (256,84.7) (512,88.9)}
\gdef\PKPN{18}
\gdef\PKPOne{1.4}
\gdef\PKPMax{88.9}
\gdef\PKPK{512}
%
\gdef\PKHv{(1,1.5) (2,2.9) (4,5.6) (8,10.5) (16,18.7) (32,30.9) (48,40.0)}
\gdef\PKHsA{(1,41.4) (2,63.5) (4,83.9) (8,95.3) (16,100.0)}
\gdef\PKHsB{(1,40.6) (2,63.4) (4,84.3) (8,95.8) (16,100.0)}
\gdef\PKHsC{(1,40.2) (2,62.9) (4,83.9) (8,95.5) (16,100.0)}
\gdef\PKHN{40}
\gdef\PKHvOne{1.5}
\gdef\PKHvSixteen{18.7}
\gdef\PKHvSolved{16}
\gdef\PKHrOne{40.7}
\gdef\PKHsAOne{41.4}
\gdef\PKHsBOne{40.6}
\gdef\PKHsCOne{40.2}
\gdef\PKHd{39.3}
\gdef\PKHdLo{35.2}
\gdef\PKHdHi{43.3}
\gdef\PKHjLo{31.6}
\gdef\PKHjHi{47.0}
\gdef\PKHsimR{45.6}
\gdef\PKHsimV{1.5}
\gdef\PKHdelR{58.6}
\gdef\PKHdelV{4.7}
\gdef\PKHdlvR{69.5}
\gdef\PKHdlvV{30.7}
\paragraph{pass@$k$ before and after training}
Before training on harder tasks, we estimate how often the fine-tuned 27B start passes two-ball pendulum collisions within $k$ episodes, each at $b = 8$ with temperature 1 and the four-step renderer (the main paper's Fig.~9a; unbiased estimator averaged over tasks, an undelivered or unmeasurable video counts as a fail).
Its pass@1 is \PKAOne\% on the \PKAN\ training tasks and reaches \PKAMax\% at $k = \PKAK$; on a sample of \PKBN\ training tasks it rises from \PKBOne\% to \PKBMax\% at $k = \PKBK$, and on \PKPN\ probe tasks never used for training from \PKPOne\% to \PKPMax\% at $k = \PKPK$, so some episode of the start already solves most of these tasks.
We then train the start online for two rounds on its own episodes that pass our measurer.
We evaluate it with the sampling used in training (temperature 1, four-step renderer, $b = 8$) on \PKHN\ sealed tasks of this kind, with 16 episodes per task for each of three training seeds and 48 for the start (the main paper's Fig.~9b).
Its pass@1 rises from \PKHvOne\% to \PKHrOne\% (\PKHsAOne, \PKHsBOne\ and \PKHsCOne\% per seed).
The gain of \PKHd\ points has a registered interval of [\PKHdLo, \PKHdHi] over tasks, with the checkpoints and sampling columns fixed; resampling tasks, sampling columns and training seeds together gives [\PKHjLo, \PKHjHi].
Its delivered programs are also correct in simulation more often: in \PKHsimR\% of episodes against \PKHsimV\%, it delivers a video that passes the gate from a program whose simulation meets every target.
Each training seed is above the start at every $k$; with 16 episodes, each seed passes all \PKHN\ tasks at least once, and the start passes \PKHvSolved\ of them within its 48 episodes.
The trained policy also delivers a video more often (\PKHdlvR\% of episodes against \PKHdlvV\%); among delivered videos alone, \PKHdelR\% pass against \PKHdelV\%, a descriptive comparison.

\gdef\PTR{69.2}
\gdef\PTV{0.0}
\gdef\PTdLo{58.3}
\gdef\PTdHi{79.2}
\gdef\PTjLo{54.2}
\gdef\PTjHi{82.5}
\gdef\PTsA{72.5}
\gdef\PTsB{75.0}
\gdef\PTsC{60.0}
\gdef\PTselR{67.6}
\gdef\PTselV{0.0}
\gdef\PTseldLo{57.4}
\gdef\PTseldHi{77.8}
\gdef\PTseljLo{50.0}
\gdef\PTseljHi{83.3}
\gdef\PTallR{68.4}
\gdef\PTallV{0.0}
\gdef\PTalldLo{61.0}
\gdef\PTalldHi{75.9}
\gdef\PTalljLo{57.9}
\gdef\PTalljHi{78.9}
\gdef\PTsimR{84.2}
\gdef\PTsimV{0.0}
\gdef\PTsimdLo{76.7}
\gdef\PTsimdHi{90.8}
\gdef\PTsimjLo{74.2}
\gdef\PTsimjHi{92.5}
\gdef\PTsimselR{86.1}
\gdef\PTsimselV{0.0}
\gdef\PTsimseldLo{78.7}
\gdef\PTsimseldHi{92.6}
\gdef\PTsimseljLo{75.0}
\gdef\PTsimseljHi{95.4}
\gdef\PTsimallR{85.1}
\gdef\PTsimallV{0.0}
\gdef\PTsimalldLo{79.4}
\gdef\PTsimalldHi{90.4}
\gdef\PTsimalljLo{77.6}
\gdef\PTsimalljHi{91.7}
\gdef\PTN{40}
\gdef\PTselN{36}
\gdef\PTallN{76}
\gdef\PTvDlv{17}
\gdef\PTvUnd{23}
\gdef\PTvCtx{18}
\gdef\PTvTurn{5}
\paragraph{The same tasks under the main protocol}
The main paper evaluates the trained policy and its start under the protocol of the main results (temperature 0, the 20-step renderer, $b = 8$, one episode per task).
On the \PTN\ sealed tasks, the trained policy passes \PTR\% (\PTsA, \PTsB\ and \PTsC\% for the three training seeds), 60.8\% under the verified check, and the start passes none. 
The registered interval of the gain, \PTR\ points, is [\PTdLo, \PTdHi]; it resamples tasks with the checkpoints fixed. Resampling tasks and training seeds together gives [\PTjLo, \PTjHi].
In \PTsimR\% of all episodes ([\PTsimdLo, \PTsimdHi] over tasks), the trained policy delivers a video that passes the gate from a program whose simulation meets every target; the start does so in none.
The start delivers a video in \PTvDlv\ of its \PTN\ episodes, and none of these passes; the other \PTvUnd\ end at the context limit (\PTvCtx) or the turn limit (\PTvTurn).
On the \PTselN\ tasks of this kind in the model-selection split, the trained policy passes \PTselR\% and the start none; over all \PTallN\ tasks it passes \PTallR\% ([\PTalldLo, \PTalldHi] over tasks, [\PTalljLo, \PTalljHi] jointly).
These rates follow the registered readout, which adds a validity check to the pass rate; with the plain pass rate of \cref{tab:s-train-rows}, the same runs pass 71.5\% of the \PTallN\ tasks. 

\section{Additional results}
\label{sec:s-results}

\begin{table*}[tp]
  \caption{\textbf{Main-text differences, gains over the video-VLM agent and frontier gains in Tab.~3, with 95\% intervals.} Points unless noted, paired by task; verified: the check defined in the main paper's Sec.~4.1; second: the second measurer of \cref{sec:s-ind}, which uses our per-event fits. Holm: a registered, Holm-corrected test on the sealed 300-task split (interval unadjusted); grey: interval includes 0.}
  \label{tab:s-text-ci}
  \centering
  \footnotesize
  \setlength{\tabcolsep}{4pt}\renewcommand{\arraystretch}{0.84}
  \newcommand{\gy}[1]{\textcolor{black!45}{#1}}
  \newcommand{\hd}[1]{\multicolumn{5}{@{}l}{\textit{#1}} \\}
  \resizebox{\linewidth}{!}{\begin{tabular}{@{}l l r l l@{}}
    \toprule
    Comparison & Measurer & $\Delta$ & 95\% CI & Test \\
    \midrule
    \hd{Sec.~4.4, hard tier (76 tasks): agent minus simulation-only agent}
    \quad pass rate & verified & 17.1 & [3.9, 30.3] & \\
     & ours & 55.3 & [43.4, 67.1] & \\
    \quad delivered a wrong program & & $-$25.0 & [$-$38.2, $-$11.8] & descriptive \\
    \quad pass rate, minus that agent with the cap lifted, renders picked by measurement & verified & \gy{$-$11.8} & \gy{[$-$25.0, 0.0]} & registered \\ 
     & ours & \gy{6.6} & \gy{[$-$5.3, 18.4]} & secondary \\ 
    \multicolumn{5}{@{}l}{\quad\scriptsize\textit{Cap-lifted rows: 76 paired tasks, 10,000 percentile bootstraps with the registered seed; interval ends fall on a grid of $100/76 \approx 1.3$ points.}} \\ 
    \hd{Sec.~4.2, sealed splits: agent minus T2V best of 8 with measurement selection}
    \quad 150 tasks & ours & 77.3 & [70.7, 83.3] & registered \\
    \quad 300 tasks & ours & 80.3 & [75.7, 84.7] & Holm \\
    \hd{Secs.~4.2 and 4.3, test split (300 tasks)}
    \quad controlled render minus T2V, one sample (1.1 to 49.4\%) & ours & 48.3 & [44.7, 52.0] & \\
    \quad agent minus video-VLM agent & ours & 30.3 & [24.7, 36.0] & \\
     & verified & 15.0 & [9.0, 21.0] & \\
     & independent (229 tasks) & 18.8 & [12.7, 24.9] & \\
    \hd{Sec.~4.5, selection at $b = 8$}
    \quad measurement minus GPT-6.1 & ours & 24.1 & [21.2, 27.0] & \\
     & independent & 11.9 & [8.5, 15.3] & \\
    \quad Qwen3.5-397B judge minus random & ours & 2.7 & [0.5, 4.9] & \\
    \quad GEOPHYS minus random & ours & \gy{$-$2.2} & \gy{[$-$5.1, 0.7]} & \\
    \quad GPT\nobreakdash-6.1 judge minus random & ours & 12.9 & [10.6, 15.2] & \\ 
    \quad measurement minus random & ours & 36.9 & [33.9, 40.0] & \\ 
    \quad $2{\times}2$: measuring the video & independent & 16.1 & [12.8, 19.4] & \\
    \quad $2{\times}2$: knowing the targets & independent & 4.7 & [2.5, 7.0] & \\ 
    \quad $2{\times}2$: targets $\times$ measuring (interaction) & independent & 5.0 & [0.9, 9.3] & \\
    \quad measurement minus Qwen3.8-27B judge & ours & 33.1 & [29.4, 36.7] & \\ 
    \quad measurement minus GPT\nobreakdash-6.1, a draw without a measurable video counted as a miss & independent (240 tasks) & 5.0 & [2.2, 7.9] & \\ 
    \hd{Sec.~4.3: agent minus simulation-only agent on the test and Unseen splits (calls not equalised; for the equal-call comparison see \cref{tab:s-text-ci-reg})}
    \quad test split (300 tasks) & ours & 28.3 & [23.0, 33.7] & \\
     & verified & \gy{5.7} & \gy{[$-$1.0, 12.0]} & \\
     & independent (240 tasks) & 11.6 & [4.6, 18.8] & \\ 
    \quad Unseen split (300 tasks) & ours & 29.6 & [24.3, 35.3] & Holm \\
     & verified & \gy{4.7} & \gy{[$-$1.0, 10.0]} & \\ 
    \hd{Sec.~4.4: agent minus simulation-only agent on 100 further hard tasks, sealed}
    \quad pass rate & verified & 16.0 & [6.0, 26.0] & registered \\ 
    \quad pass rate, minus that agent's eight renders re-picked by measurement & verified & 14.0 & [3.0, 25.0] & secondary \\ 
     & second & 18.0 & [7.0, 29.0] & descriptive \\ 
    \quad pass rate, minus that agent with the cap lifted, renders picked by measurement & verified & \gy{$-$6.0} & \gy{[$-$18.0, 6.0]} & registered \\ 
     & second & \gy{0.0} & \gy{[$-$12.0, 12.0]} & descriptive \\ 
    \quad that agent with the cap lifted, minus its capped version & verified & 20.0 & [9.0, 31.0] & secondary \\ 
    \hd{Sec.~4.4, 200 program-sensitive collisions: the agent minus three other runs}
    \quad minus the agent given shuffled feedback & independent & 11.0 & [7.0, 15.5] & secondary \\ 
    \quad minus measure-and-stop & independent & 3.5 & [1.0, 6.5] & \\ 
    \quad minus the simulation-only agent with measurement selection & independent & 6.0 & [2.5, 9.5] & \\ 
    \hd{Sec.~4.2, Unseen split, 240 single-event tasks: agent minus T2V best of 8 picked by the VLM judge}
    \quad pass rate & independent & 59.6 & [53.3, 65.8] & registered \\
     & ours & \multicolumn{2}{l}{87.5 against 2.1\%} & \\
    \hd{Secs.~1 and 4.6, 27B policies}
    \quad test split: simulation filter minus VLM-judge filter & verified & 8.3 & [4.6, 12.1] & \\
    \quad test split: online training on hard tasks minus VLM-judge filter & verified & 9.7 & [5.3, 14.1] & \\
    \quad Unseen split (299 tasks): online training on hard tasks minus VLM-judge filter & ours & \gy{5.4} & \gy{[$-$0.3, 11.0]} & \\
    \quad 76 harder tasks, same candidates: measurement minus VLM-judge filter & ours & 10.5 & [2.2, 18.9] & \\ 
     & verified & 11.0 & [3.5, 18.9] & descriptive \\ 
    \quad 120 new hard tasks: main-pool measurement filter minus its start & ours & \ENmd & [\ENmdLo, \ENmdHi] & registered \\
     & verified & 16.4 & [9.2, 23.6] & \\
    \quad 40 sealed pendulum-ball collisions: online training minus its start & ours & \PTR & [\PTdLo, \PTdHi] & \\
     & verified & 60.8 & [50.0, 70.8] & descriptive \\
    \hd{Sec.~4.4, two generators: agent minus simulation-only agent}
    \quad Cosmos-Transfer2.5, 600 new collisions & independent & 5.2 & [2.0, 8.3] & registered \\ 
     & second & 3.5 & [2.0, 5.0] & \\
    \quad Wan2.2, 150 unseen tasks & ours & 26.0 & [18.7, 33.3] & \\
    \hd{Sec.~4.7, Morpheus (57 photographs): agent minus the simulation-only agent, which renders once}
    \quad pass rate & ours & 17.5 & [5.3, 29.8] & registered \\ 
    \hd{Main paper's Tab.~3, frontier planners (300 tasks per split; independent: 240; hard tier: 76): agent minus the same planner's simulation-only run}
    \multicolumn{5}{@{}l@{}}{\begin{tabular}{@{}l@{\hskip 10pt}*{5}{r@{\hskip 4pt}l@{\hskip 10pt}}@{}}
      & \multicolumn{2}{@{}l}{ours} & \multicolumn{2}{@{}l}{independent} & \multicolumn{2}{@{}l}{verified} & \multicolumn{2}{@{}l}{ours, Unseen} & \multicolumn{2}{@{}l}{ours, hard tier} \\
      \quad GPT-6 Astra & 14.0 & [10.0, 18.3] & 11.7 & [5.4, 17.9] & 5.0 & [0.3, 9.7] & 15.7 & [11.3, 20.0] & 55.2 & [42.1, 68.4] \\ 
      \quad GPT-6.1 Sol & 13.7 & [9.7, 18.0] & 17.9 & [11.7, 24.2] & \gy{4.6} & \gy{[$-$0.7, 10.3]} & 17.3 & [12.7, 22.0] & 48.7 & [36.8, 60.5] \\ 
      \quad Opus~5.5 & 17.7 & [13.3, 22.3] & 17.1 & [10.8, 23.3] & \gy{5.0} & \gy{[0.0, 10.0]} & 20.0 & [15.3, 24.7] & 40.8 & [30.3, 51.3] \\ 
      \quad Gemini~4 Argon & 18.0 & [13.7, 22.3] & 12.9 & [6.3, 19.6] & 7.7 & [3.0, 12.7] & 18.3 & [14.0, 22.7] & 39.5 & [26.3, 52.6] \\ 
    \end{tabular}} \\
    \bottomrule
  \end{tabular}}
\end{table*}
\begin{table*}[t]
  \caption{\textbf{Registered comparisons}, with 95\% intervals; the main paper quotes the second; columns and notation as in \cref{tab:s-text-ci}.}
  \label{tab:s-text-ci-reg}
  \centering
  \footnotesize
  \setlength{\tabcolsep}{4pt}\renewcommand{\arraystretch}{0.90}
  \newcommand{\hdw}[1]{\multicolumn{5}{@{}p{\dimexpr\textwidth-8pt\relax}}{\textit{#1}} \\}
  \newcommand{\gy}[1]{\textcolor{black!45}{#1}}
  \newcommand{\hd}[1]{\multicolumn{5}{@{}l}{\textit{#1}} \\}
  \resizebox{\linewidth}{!}{\begin{tabular}{@{}l l r l l@{}}
    \toprule
    Comparison & Measurer & $\Delta$ & 95\% CI & Test \\
    \midrule
    \hd{Registered, not quoted in the main text ($b = 8$): agent with measurement selection minus simulation-only agent with measurement selection}
    \quad test split (300 tasks) & verified & \gy{$-$2.3} & \gy{[$-$8.0, 3.3]} & registered \\ 
    \quad Unseen split (300 tasks) & verified & \gy{$-$1.0} & \gy{[$-$6.7, 4.7]} & registered \\ 
    \hd{Registered (main paper's Sec.~4.4): agent minus simulation-only agent limited to the agent's number of calls, with measurement selection}
    \quad test split (300 tasks) & verified & \gy{2.7} & \gy{[$-$3.7, 9.3]} & registered \\ 
    \quad Unseen split (300 tasks) & verified & 4.7 & [0.3, 9.0] & registered \\ 
    \hdw{Registered: five planners on 240 single-event test tasks, agent minus simulation-only agent keeping the best of its eight renders, scored by our measurer; the two rates print in the main paper's Tab.~4}
    \quad Qwen3.5-397B & independent & \gy{1.6} & \gy{[$-$5.4, 8.8]} & registered \\ 
    \quad GPT-6 Astra & independent & \gy{4.2} & \gy{[$-$2.9, 10.8]} & registered \\ 
    \quad GPT-6.1 Sol & independent & 12.5 & [6.3, 18.8] & registered \\ 
    \quad Opus~5.5 & independent & 8.8 & [3.3, 14.6] & registered \\ 
    \quad Gemini~4 Argon & independent & \gy{$-$0.4} & \gy{[$-$6.7, 5.8]} & registered \\ 
    \hd{Registered, not quoted in the main text: human side-by-side comparison on the 91 paired tasks}
    \quad both annotators pick the agent's video, minus both picking the simulation-only agent's & human & \gy{4.4} & \gy{[0.0, 9.9]} & registered \\
    \bottomrule
  \end{tabular}}
\end{table*}

\Cref{tab:s-text-ci} gives the 95\% interval of the differences that the main text quotes, and \cref{tab:s-text-ci-reg} four registered comparisons, of which the main text quotes the second; the third compares the rates printed in the main paper's Tab.~4. Differences are computed before rounding, except where a row is aligned to the main paper's printed cells. 

\gdef\MainRowsUpperBoundIndS{%
    \pvUB{T2V, best of 8 (oracle)} & \pvUB{measurement} & \pvUB{1.0} & \pvUB{0.0} & \pvUB{1.0} & \pvUB{37.9} & \pvUB{0.0} & \pvUB{0.8} & \pvUB{6.6} & \pvUB{3.6} & \pvUB{39.2} & \pvUB{8.00} & \pvUB{--} & \pvUB{9.3} & \pvUB{6.0} \\
    \pvUB{Controlled render, best of 8 (oracle)} & \pvUB{measurement} & \pvUB{73.9} & \pvUB{87.5} & \pvUB{98.4} & \pvUB{100.0} & \pvUB{81.5} & \pvUB{78.6} & \pvUB{86.3} & \pvUB{74.6} & \pvUB{2.2} & \pvUB{8.00} & \pvUB{67.3} & \pvUB{--} & \pvUB{--} \\
}
\gdef\MainRowsNoAgentIndS{%
    T2V, single sample & -- & 0.1 & 0.0 & 0.1 & 6.4 & 0.0 & 0.1 & 1.1 & 0.5 & 81.5 & 1.00 & 1.1 & 1.3 & 0.9 \\
    T2V, best of 8 & VLM & 0.0 & 0.0 & 0.4 & 6.9 & 0.0 & 0.4 & 1.3 & 0.9 & 77.3 & 8.00 & 0.9 & 1.4 & 1.6 \\
    T2V, best of 8 & WMReward & 1.0 & 0.0 & 0.6 & 7.1 & 0.0 & 0.0 & 1.4 & 0.6 & 80.4 & 8.00 & 1.4 & 0.0 & 1.3 \\
    Controlled render, single sample & -- & 25.3 & 39.8 & 64.5 & 95.2 & 41.9 & 33.6 & 49.4 & 38.5 & 27.1 & 1.00 & 45.8 & -- & 49.7 \\
}
\gdef\MainRowSimOnlyIndS{%
    \textcolor{pvSim}{\rule{1.6ex}{1.6ex}}\ Simulation-only & VLM on sim. render & 20.8 & 41.7 & \second{81.3} & \second{97.9} & 47.9 & \second{56.7} & \second{57.7} & 44.0 & 20.0 & 7.97 & 49.2 & 60.7 & 56.7 \\
}
\gdef\MainRowSimOnlyMeasSelIndS{%
    \quad + measurement selection & measurement & 56.3 & 68.8 & 89.6 & 100.0 & 64.6 & 76.7 & 76.0 & 60.0 & 9.7 & 7.97 & 59.2 & -- & 75.7 \\
}
\gdef\MainRowVLMVideoLockedIndS{%
    \textcolor{pvVLM}{\rule{1.6ex}{1.6ex}}\ Video-VLM & VLM on video & \second{31.3} & \second{45.8} & 72.9 & 85.4 & \second{52.1} & 48.3 & 55.7 & 39.0 & 22.3 & 1.80 & 42.8 & 49.3 & -- \\
}
\gdef\MainRowReconLockedIndS{%
    \textcolor{pvOurs}{\rule{1.6ex}{1.6ex}}\ Reconciliation & measurement & \best{56.3} & \best{87.5} & \best{97.9} & \best{100.0} & \best{83.3} & \best{90.0} & \best{86.0} & 60.0 & 2.7 & 2.72 & 60.8 & 86.7 & 86.3 \\
}
\gdef\MainRowCtlEditsIndS{%
    \quad w/ control edits & measurement & 83.3 & 72.9 & 93.8 & 100.0 & 81.3 & 85.0 & 86.0 & 57.3 & 5.3 & 2.85 & 64.6 & 85.3 & -- \\
}
\gdef\MainRowVLMVideoCtlEditsIndS{%
    \textcolor{pvVLM}{\rule{1.6ex}{1.6ex}}\ Video-VLM, with control edits & VLM on video & 22.9 & 52.1 & 64.6 & 77.1 & 47.9 & 53.3 & 53.0 & 35.3 & 21.3 & 2.03 & 42.5 & -- & -- \\
}
\expandafter\gdef\csname Strict@astra\endcsname{73.7}
\expandafter\gdef\csname Strict@opus\endcsname{82.0}
\expandafter\gdef\csname Strict@opussim\endcsname{75.3}
\expandafter\gdef\csname Strict@astrasim\endcsname{63.7}
\expandafter\gdef\csname Strict@sol\endcsname{71.3}
\expandafter\gdef\csname Strict@solsim\endcsname{67.0}
\expandafter\gdef\csname Strict@gemini\endcsname{87.3}
\expandafter\gdef\csname Strict@geminisim\endcsname{70.3}
\providecommand{\StrictCell}[1]{\ifcsname Strict@#1\endcsname\csname Strict@#1\endcsname\else--\fi}

\begin{table*}[t]
  \caption{\textbf{Full results on the \bench test split}, $b = 8$, by event type (Comp.: two events; Strict: every tolerance halved, same videos; Unmeas.: no measurable video; Indep.: independent measurer, 240 single-event tasks, 229 for Video-VLM; Unseen: sealed splits).}
  \centering
  \footnotesize
  \setlength{\aboverulesep}{0.25ex}\setlength{\belowrulesep}{0.25ex}\renewcommand{\arraystretch}{0.96}
  \setlength{\tabcolsep}{2.2pt}
  \newcommand{\z}{\ph{00.0}}
  \newcommand{\pvUB}[1]{\textcolor{black!45}{#1}}
  \let\pvBestOrig\best\let\pvSecondOrig\second\protected\def\best{\pvBestOrig}\protected\def\second{\pvSecondOrig}%
  \newcommand{\pvPlain}[1]{#1}\newcommand{\pvNoRank}{\let\best\pvPlain\let\second\pvPlain}
  \newcolumntype{Q}{>{\pvNoRank}c}
  \resizebox{\linewidth}{!}{\begin{tabular}{@{}F l Q Q Q Q Q Q >{\columncolor{pvGroupBg}}c c c c c c Z@{}}
    \toprule
    & & \multicolumn{7}{c}{Pass rate (\%) $\uparrow$} & Strict & Unmeas. & Calls & Indep. & \multicolumn{2}{c@{}}{Unseen (\%) $\uparrow$} \\
    \cmidrule(lr){3-9}\cmidrule(l){14-15}
    Method & Checker & Fall & Proj. & Bounce & Pend. & Coll. & Comp. & All & (\%) $\uparrow$ & (\%) $\downarrow$ & used & (\%) $\uparrow$ & 150 & 300 \\
    \midrule
    \multicolumn{15}{@{}l}{\textit{\pvUB{Upper bounds}}} \\
    \MainRowsUpperBoundIndS
    \midrule
    \multicolumn{15}{@{}l}{\textit{Without the agent loop}} \\
    \MainRowsNoAgentIndS
    \midrule
    \multicolumn{15}{@{}l}{\textit{Zero-shot agents with Qwen3.5-397B as planner (same tools, different checker)}} \\
    \MainRowSimOnlyIndS
    \MainRowSimOnlyMeasSelIndS
    \MainRowVLMVideoLockedIndS
    \MainRowReconLockedIndS
    \MainRowCtlEditsIndS
    \midrule
    \multicolumn{15}{@{}l}{\textit{Frontier agents with the same tools}} \\
    Codex + GPT-6 Astra & measurement & 75.0 & 100.0 & 100.0 & 100.0 & 91.7 & 98.3 & 94.3 & \StrictCell{astra} & 0.0 & 1.95 & 77.1 & -- & 93.0 \\
    \quad simulation only & VLM on sim.\ render & 50.0 & 87.5 & 100.0 & 100.0 & 47.9 & 93.3 & 80.3 & \StrictCell{astrasim} & 3.7 & 8.00 & 65.4 & -- & 77.3 \\
    Codex + GPT-6.1 Sol & measurement & 70.8 & 100.0 & 100.0 & 100.0 & 85.4 & 100.0 & 93.0 & \StrictCell{sol} & 0.0 & 1.94 & 82.5 & -- & 92.0 \\
    \quad simulation only & VLM on sim.\ render & 50.0 & 89.6 & 100.0 & 97.9 & 39.6 & 95.0 & 79.3 & \StrictCell{solsim} & 3.0 & 8.00 & 64.6 & -- & 74.7 \\
    Claude Code + Opus 5.5 & measurement & 93.8 & 100.0 & 100.0 & 100.0 & 100.0 & 98.3 & 98.7 & \StrictCell{opus} & 0.0 & 1.37 & 83.8 & -- & 98.7 \\
    \quad simulation only & VLM on sim.\ render & 29.2 & 97.9 & 100.0 & 100.0 & 75.0 & 83.3 & 81.0 & \StrictCell{opussim} & 3.7 & 8.00 & 66.7 & -- & 78.7 \\
    Antigravity + Gemini 4 Argon & measurement & 95.8 & 100.0 & 100.0 & 100.0 & 100.0 & 100.0 & 99.3 & \StrictCell{gemini} & 0.0 & 1.32 & 82.5 & -- & 100.0 \\
    \quad simulation only & VLM on sim.\ render & 31.3 & 95.8 & 87.5 & 97.9 & 72.9 & 98.3 & 81.3 & \StrictCell{geminisim} & 6.0 & 8.00 & 69.6 & -- & 81.7 \\
    \bottomrule
  \end{tabular}}
  \label{tab:s-main-full}
\end{table*}

\begin{table*}[t]
  \caption{\textbf{Event types, second generator and real photographs.} (a) Pass rate (\%) on the test split under our measurer ($b = 8$, controlled render: one sample; Comp.: two events in a row). (b) Agent minus simulation-only agent at $b = 8$ (points; grey: interval includes 0).}
  \label{tab:events}
  \centering
  \footnotesize
  \renewcommand{\arraystretch}{0.93}
  \setlength{\tabcolsep}{4pt}
  \raisebox{-9.5pt}{\textbf{(a)}}\hspace{5pt}
\begin{tabular}[t]{@{}l r r r r r r r@{}}
    \toprule
    Method & Fall & Proj. & Bounce & Pend. & Coll. & Comp. & All \\
    \midrule
    T2V + VLM judge & 0.0 & 0.0 & 0.4 & 6.9 & 0.0 & 0.4 & 1.3 \\
    Controlled render & 25.3 & 39.8 & 64.5 & 95.2 & 41.9 & 33.6 & 49.4 \\
    Video-VLM agent & 31.3 & 45.8 & 72.9 & 85.4 & 52.1 & 48.3 & 55.7 \\
    Simulation-only agent & 20.8 & 41.7 & 81.3 & 97.9 & 47.9 & 56.7 & 57.7 \\
    \ourrow Reconciliation (ours) & 56.3 & 87.5 & 97.9 & 100.0 & 83.3 & 90.0 & 86.0 \\
    \bottomrule
  \end{tabular}
\unskip\hfill
  \raisebox{-9.5pt}{\textbf{(b)}}\hspace{5pt}
\begin{tabular}[t]{@{}l c c c@{}}
    \toprule
    Generator, tasks & Ours & Indep. & Second \\
    \midrule
    Wan2.2, 150 unseen & +26.0 & \textcolor{black!45}{+2.5} & \textcolor{black!45}{+7.3} \\
    Cosmos-Transfer2.5, 600 collisions & -- & +5.2 & +3.5 \\
    Morpheus, 57 photographs, 1 render & +17.5 & \textcolor{black!45}{+5.3} & -- \\
    \bottomrule
  \end{tabular}
\unskip
\end{table*}
\Cref{tab:s-main-full} breaks the main paper's Tab.~3 down by event type and adds a second sealed split. \Cref{tab:events} gives the test-split pass rates by event under our measurer and, for the second generator and the real photographs, the agent's gain over the simulation-only agent.
In the main paper's Tab.~3, Verified is the verified check on the test split. It keeps the consistency gate and requires the program's simulation to meet every target. Every tracked object must also follow its simulated trajectory in every motion phase (median deviation at most 2 px after removing one shared offset), and clips that cannot be tracked fail. It reuses our measurer's tracks, so it is a second reading rather than an independent check. Verified does not contain Test: it never fits a quantity from the video, so a video whose tracks follow a correct simulation passes it even when a fitted quantity misses its tolerance. For the simulation-only runs of the four frontier planners, 26 to 36 of the 300 test tasks pass Verified but not Test and 20 to 28 the reverse, so Verified is 1.3 to 3.7 points above Test in those rows. On the 300 sealed Unseen tasks, our agent with the Qwen3.5-397B planner passes 55.7\% under the verified check. Indep.\ is the independent measurer on the 240 single-event tasks. Hard, Unseen and Test use our measurer on the 76 hard tasks, the 300 sealed Unseen tasks and the 300 test tasks. Unmeas.\ is the share of tasks with no measurable video (none delivered, or the requested event cannot be measured in it), whether or not the video passes the gate. Unmeas.\ and Calls come from the same runs as Test: the test split, or its 100 tasks for the rows of the subset. Each 27B row of \cref{tab:s-train-rows} averages three runs (three training seeds, or three render seeds for the start); its Unseen cell is one run.
T2V has no program or simulation for the verified check to compare against; its Test column already scores the videos against the hidden reference. VideoCoCo, PhysAgent and the NEWTON loop have no simulation program in our task format for the check to replay. VideoCoCo authors keyframes, PhysAgent rebuilds its scene from the input image, and the NEWTON loop simulates its own Genesis scene. 
In the rows of the 100-task subset, the planner is our 397B model. Their Unseen and Hard cells are read on all 300 and 76 tasks, as in the other rows; the NEWTON loop ran on the subset and on the 76 hard tasks. 
In the Unseen column of the main paper's Tab.~3 (the sealed 300 tasks), the reconciliation agent and the simulation-only agent share a starting program and its first render.
The planner writes this program once and repairs it against the simulation for up to eight checks; a task whose program still misses the targets in simulation fails for both.
On these tasks, a delivered video's program must also meet the targets in simulation, and a task with no such video fails.
The frontier rows of this column run as on the test split: each agent starts from the task text alone, and our measurer scores the video that it delivers. 
On Unseen, with reconciliation they use 1.35 to 1.94 generator calls per task on average, against 7.97 to 8.00 for the simulation-only rows. 
The test-split runs do not have this delivery rule. 
In the Hard column of the main paper's Tab.~3 (76 harder tasks, one episode per task), the Qwen3.5-397B planner runs in bf16, as in the other columns. On these tasks, bf16 minus FP8 is $-7.9$ points for the simulation-only agent, $0.0$ for the reconciliation agent and $-2.6$ for Video-VLM, and none of the three differences is detectable. 
With the cap lifted and measurement picking from eight renders of its final program, the simulation-only agent passes 59.2\% of these tasks under our measurer and 47.4\% under the verified check, against 65.8\% and 35.5\% for the agent; neither difference is detected (\cref{tab:s-text-ci}). 
The 100 further hard tasks of the main paper's Sec.~4.4 are of the same kind as the 40 sealed ones. They were drawn and sealed before any run, and the planner runs in FP8, with one episode per agent. On these tasks, the reconciliation agent runs 13.4 simulations per task on average against 5.6 for the simulation-only agent. These counts include every simulator run in an episode: the starting program, each re-simulation the agent requests and, for the agents that stop on a finish call without rendering in the loop, a final check of the program they hand in. The simulation-only agent's limit of five re-simulations therefore allows at most seven runs. With the cap lifted, it runs 17.1. On Hard, the reconciliation agent uses 3.45 generator calls per task on average, and 3.70 on the 100 further tasks. With the cap lifted, the simulation-only agent renders eight videos for every task. 
\Cref{fig:s-beyond-full} gives the pass rates on both sets of hard tasks. 
\pgfplotsset{pvswatch/.style={area legend,legend image code/.code={\draw[##1] (0cm,-0.1cm) rectangle (0.3cm,0.1cm);}}}%
\begin{figure}[t]
  \centering
  \input{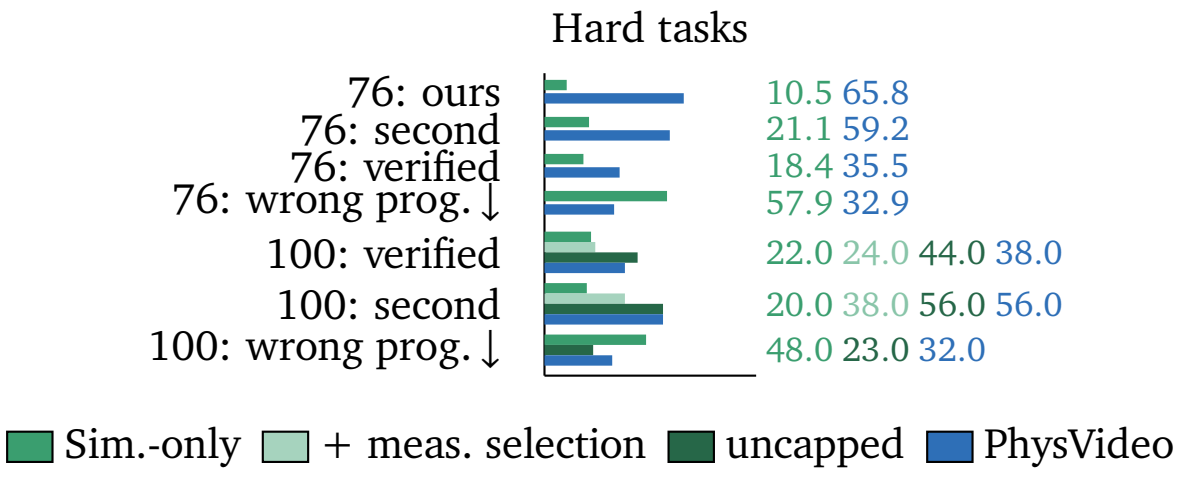}%
  \begin{tikzpicture}
    \begin{axis}[pvbars,name=pb,width=1.4cm,height=2.0cm,bar width=1.95pt,xmax=100,clip=false,nodes near coords={},ytick={1,2,3,4,5.34,6.73,7.98},
        yticklabels={76: ours,76: second,76: verified,76: wrong prog.\,$\downarrow$,100: verified,100: second,100: wrong prog.\,$\downarrow$},ymin=0.5,ymax=8.67,
        title={Hard tasks},legend to name=pvBeyondFullLegend,pvbarlegend]
      \addlegendimage{pvswatch,fill=pvSim,draw=none}\addlegendentry{Sim.-only}
      \addlegendimage{pvswatch,fill=pvSim!45,draw=none}\addlegendentry{+ meas.\ selection}
      \addlegendimage{pvswatch,fill=pvSim!65!black,draw=none}\addlegendentry{uncapped}
      \addlegendimage{pvswatch,fill=pvOurs,draw=none}\addlegendentry{\ours}
      \addplot[fill=pvSim,draw=none,forget plot] coordinates {(\pAbSo,0.82) (\pAbSs,1.82) (\pAbSv,2.82) (\pAbSw,3.82) (\pAbSn,4.92) (\pAbSa,6.31) (\pAbSm,7.70)};
      \addplot[fill=pvSim!45,draw=none,forget plot] coordinates {(\pAbBn,5.2) (\pAbBa,6.59)};
      \addplot[fill=pvSim!65!black,draw=none,forget plot] coordinates {(\pAbUn,5.48) (\pAbUa,6.87) (\pAbUm,7.98)};
      \addplot[fill=pvOurs,draw=none,forget plot] coordinates {(\pAbRo,1.18) (\pAbRs,2.18) (\pAbRv,3.18) (\pAbRw,4.18) (\pAbRn,5.76) (\pAbRa,7.15) (\pAbRm,8.26)};
      \pvRowVal{pvSim}{\pAbSo}{\pAbRo}{1}\pvRowVal{pvSim}{\pAbSs}{\pAbRs}{2}\pvRowVal{pvSim}{\pAbSv}{\pAbRv}{3}\pvRowVal{pvSim}{\pAbSw}{\pAbRw}{4}\node[font=\tiny,anchor=west,inner xsep=0pt,inner ysep=0pt] at (axis cs:104,5.34) {\textcolor{pvSim}{\pgfmathprintnumber[fixed,fixed zerofill,precision=1]{\pAbSn}} \textcolor{pvSim!60}{\pgfmathprintnumber[fixed,fixed zerofill,precision=1]{\pAbBn}} \textcolor{pvSim!65!black}{\pgfmathprintnumber[fixed,fixed zerofill,precision=1]{\pAbUn}} \textcolor{pvOurs}{\pgfmathprintnumber[fixed,fixed zerofill,precision=1]{\pAbRn}}};\node[font=\tiny,anchor=west,inner xsep=0pt,inner ysep=0pt] at (axis cs:104,6.73) {\textcolor{pvSim}{\pgfmathprintnumber[fixed,fixed zerofill,precision=1]{\pAbSa}} \textcolor{pvSim!60}{\pgfmathprintnumber[fixed,fixed zerofill,precision=1]{\pAbBa}} \textcolor{pvSim!65!black}{\pgfmathprintnumber[fixed,fixed zerofill,precision=1]{\pAbUa}} \textcolor{pvOurs}{\pgfmathprintnumber[fixed,fixed zerofill,precision=1]{\pAbRa}}};\node[font=\tiny,anchor=west,inner xsep=0pt,inner ysep=0pt] at (axis cs:104,7.98) {\textcolor{pvSim}{\pgfmathprintnumber[fixed,fixed zerofill,precision=1]{\pAbSm}} \textcolor{pvSim!65!black}{\pgfmathprintnumber[fixed,fixed zerofill,precision=1]{\pAbUm}} \textcolor{pvOurs}{\pgfmathprintnumber[fixed,fixed zerofill,precision=1]{\pAbRm}}};
    \end{axis}
    \node[anchor=north,inner sep=0pt] at ([yshift=-0.1cm]current bounding box.south) {\pgfplotslegendfromname{pvBeyondFullLegend}};
  \end{tikzpicture}
  \caption{\textbf{All runs on the hard tasks of the main paper's Fig.~6b} (\%; 76: bf16; 100: sealed, FP8; uncapped: no limit on re-simulation).}
  \label{fig:s-beyond-full}
\end{figure}
The four groups of \cref{tab:s-text-ci-reg} are registered comparisons. The first completes the agent's pool to eight renders: the agent's delivered program is rendered again with new seeds, and one video is picked by the rule that picks among the simulation-only agent's eight renders. Under the verified check, no difference is detected on the test and Unseen splits, which had been read before this comparison was registered.
The second group gives the simulation-only agent only as many renders as the agent used on that task, in generation order, and picks one by the same rule.
On Unseen the two arms also share the first render, so the gain of this second group can be read by what that render did.
We group the 300 tasks after the fact, from the same runs.
On the 139 tasks where the agent stopped after its first render, the equal-call rule gives the other arm that same clip, and both score 66.2\%.
On the 152 tasks where the agent rendered again, the agent passes 49.3\% against 40.1\%, a gain of 9.2 points [0.7, 17.8].
Nine tasks have no episode record on disk and are left out of this grouping, which reads the same results as the registered comparison.
The third is the comparison behind the pick column of the main paper's Tab.~4, for the five planners under the independent measurer. The Qwen3.5-397B cell was read on October 21 and the other four on November 12, with the same versions of the measurers and the gate and the same picking rule; the October read ran an earlier revision of our measurer's code. That cell is the `+ measurement selection' row of \cref{tab:s-main-full}. 
Its Strict column re-judges the same delivered videos offline with every tolerance halved. The fourth group is the side-by-side human comparison described below. 
\Cref{tab:s-hard-ci} gives the matched-budget controls of the main paper's Sec.~4.4 with task-paired 95\% intervals.
\begin{table}[h]
  \caption{\textbf{Matched-budget controls} ($b = 8$): paired differences in points with task-paired 95\% intervals.}
  \label{tab:s-hard-ci}
  \centering
  \footnotesize
  \setlength{\tabcolsep}{3pt}
  \begin{tabular}{@{}l r Z@{}}
    \toprule
    Reconciliation agent minus & $\Delta$ (pp) & 95\% CI \\
    \midrule
    \grouprow\multicolumn{3}{@{}l}{\textit{200 program-sensitive collisions, indep.\ measurer}} \\
    measure-and-stop & +3.5 & [1.0, 6.5] \\ 
    sim.-only + measurement selection & +6.0 & [2.5, 9.5] \\
    \grouprow\multicolumn{3}{@{}l}{\textit{Equal-simulation audit, 200 tasks, second measurer (2.42 vs.\ 3.61 calls)}} \\
    measure-and-stop & +8.5 & [3.0, 14.0] \\
    \bottomrule
  \end{tabular}
\end{table}

\begin{figure}[t]
  \centering
  \input{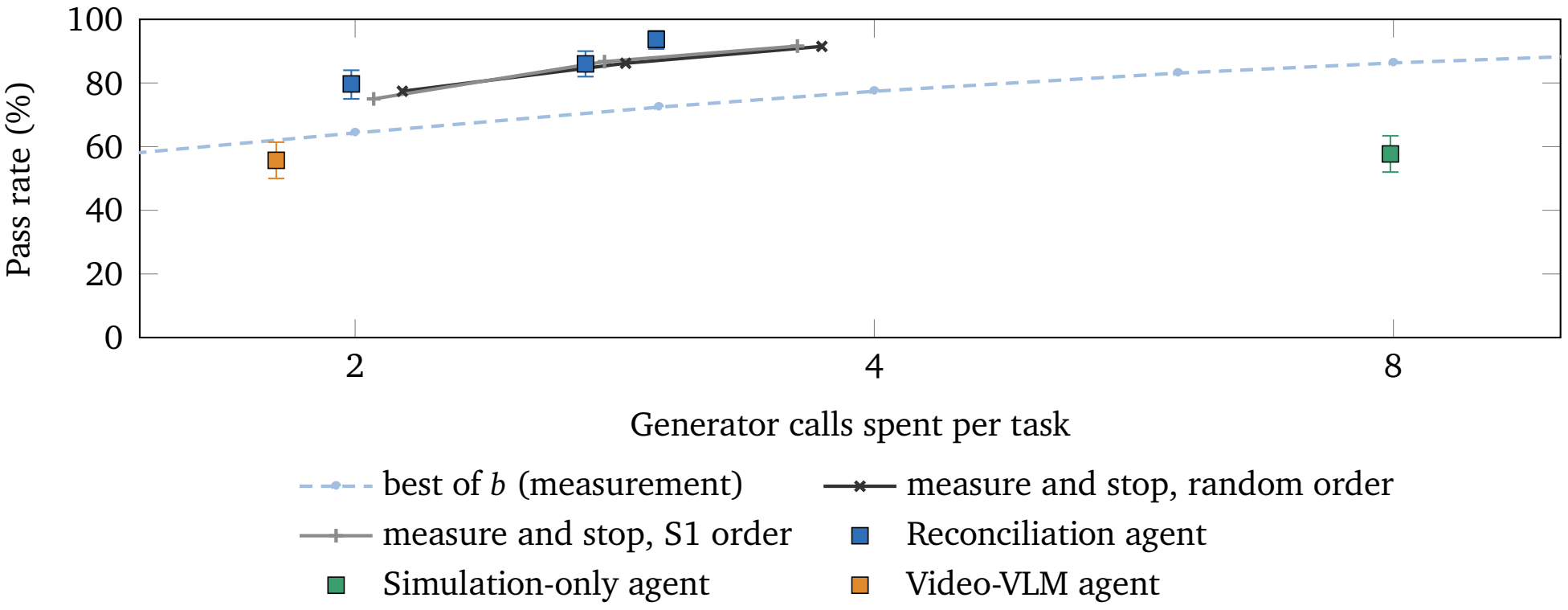}%
  \begin{tikzpicture}
    \begin{axis}[pvaxis,width=0.8\linewidth,height=4.2cm,xmode=log,log basis x=2,
      xmin=1.5,xmax=10,xtick={2,4,8},xticklabels={2,4,8},ymin=0,ymax=100,ytick={0,20,...,100},
      xlabel={Generator calls spent per task},ylabel={Pass rate (\%)},
      legend columns=2,legend style={font=\scriptsize,draw=none,fill=none,at={(0.5,-0.36)},anchor=north,
      /tikz/every even column/.append style={column sep=5pt}},legend cell align=left]
      \addplot[pvOurs!45,thick,densely dashed,mark=*,mark size=0.8pt] coordinates {\BudgetCtl};
      \addlegendentry{best of $b$ (measurement)}
      \addplot[black!80,thick,mark=x,mark size=1.6pt] coordinates {\BudgetStopRnd};
      \addlegendentry{measure and stop, random order}
      \addplot[black!45,thick,mark=+,mark size=1.6pt] coordinates {\BudgetStopSOne};
      \addlegendentry{measure and stop, S1 order}
      \addplot[only marks,forget plot,pvOurs,mark=square*,mark size=1.9pt,mark options={draw=black,line width=0.3pt},error bars/.cd,y dir=both,y explicit] coordinates {\BudgetRecLocked};
      \addplot[only marks,forget plot,pvSim,mark=square*,mark size=1.9pt,mark options={draw=black,line width=0.3pt},error bars/.cd,y dir=both,y explicit] coordinates {\BudgetSim};
      \addplot[only marks,forget plot,pvVLM,mark=square*,mark size=1.9pt,mark options={draw=black,line width=0.3pt},error bars/.cd,y dir=both,y explicit] coordinates {\BudgetVlmLocked};
      \addlegendimage{only marks,pvOurs,mark=square*,mark size=1.9pt,mark options={draw=black,line width=0.3pt}}\addlegendentry{Reconciliation agent}
      \addlegendimage{only marks,pvSim,mark=square*,mark size=1.9pt,mark options={draw=black,line width=0.3pt}}\addlegendentry{Simulation-only agent}
      \addlegendimage{only marks,pvVLM,mark=square*,mark size=1.9pt,mark options={draw=black,line width=0.3pt}}\addlegendentry{Video-VLM agent}
    \end{axis}
  \end{tikzpicture}
  \caption{\textbf{Stopping early:} renders in random or S1 order until measurement passes, and the agents (squares), against the generator calls they spend.}
  \label{fig:s-stop}
\end{figure}
\paragraph{Side-by-side human comparison}
We drew the pairs from the 291 Unseen tasks for which both agents delivered a video: 100 tasks, stratified by event type; on 9 of them the two agents had delivered the same video, which leaves 91 pairs.
Two of our annotators judged all 91 paired tasks a second time, with the two videos shown side by side and the left--right order drawn independently for each annotator, so that a position habit cannot push both of them the same way on the same task. Each pair sat next to a diagram of the reference motion, drawn by re-simulating the task's hidden reference and showing motion only, with no numbers; the annotators picked the video whose motion matches the diagram better, or answered that they saw no difference. On each task we score $+1$ when both pick the agent's video, $-1$ when both pick the simulation-only agent's, and $0$ when they disagree or either of them reports no visible difference. The readout was registered before the page existed and was run once. Both annotators answered the four hidden quality-control pairs correctly (4 of 4 each). The mean over the 91 tasks is 4.4 points, with a paired bootstrap interval of [0.0, 9.9] whose lower end falls exactly on zero, so this comparison does not separate the two agents. The two annotators had seen these videos before, judging them one at a time in earlier annotation; this is a second reading by raters who know the material, not an independent replication.
\paragraph{Program-sensitive tasks}
\label{sec:s-hard}
The 200 two-ball collisions of the main paper's Sec.~4.4 are newly generated and deduplicated against all other task sets.
The planner writes four programs per candidate, and the candidate is kept if, among those that meet the targets in simulation, at least one passes in one of its two renders and at least one passes in neither; selection renders use seeds disjoint from the evaluation seeds.
All arms share the starting program and its first render, and a task whose starting program misses the targets in simulation after eight checks fails in every arm (28 tasks).
The arms are the reconciliation agent; measure-and-stop resampling of the starting program; the simulation-only agent with the VLM pick; the agent given shuffled feedback (measurements of rejected candidates' selection renders, without the overlay image); new programs written without seeing any video (at each call after the first, the planner sees the task and the starting program and writes a fresh setting of the free variables at temperature 0.7, without any video, measurement or earlier setting; measure-and-stop); and the simulation-only agent's renders replayed with the reconciliation agent's stop-and-deliver rule (measurement selection).
The agent and the searches stop and select with a revised version of our measurer (released with the code); scoring uses the independent measurer.
Under the independent measurer they pass 69.5, 66.0, 60.0, 58.5, 64.0 and 63.5\%; the agent is also 9.5 points [3.5, 15.5] above the simulation-only agent with the VLM pick.
Shuffling the feedback costs the agent 11.0 points [7.0, 15.5].
On the 172 tasks whose starting program meets the targets, the agent uses 1.25 calls on average, against 1.54 for measure-and-stop resampling and 1.35 for new programs; all three stop after the first render on 142 of them.
On the other 30, where that first render fails the in-loop check, the agent passes 26, against 19 and 15, which accounts for its whole lead over both.
On new evaluation seeds of the same 200 tasks, the agent leads measure-and-stop resampling by 2.75 points [0.5, 5.5] and the replayed simulation-only agent by 3.75 [1.5, 6.25] (two seed sets).
\begin{table*}[t]
  \caption{\textbf{Event chains, 100 test tasks.} Pass rates under our measurer (the registered main reading) and under the verified check (a second reading on the same tracks), and the agent minus each method; grey: interval contains 0; --: not part of the readout.}
  \label{tab:s-chain}
  \centering
  \footnotesize
  \setlength{\tabcolsep}{5pt}
  \newcommand{\gy}[1]{\textcolor{black!45}{#1}}
  \resizebox{\linewidth}{!}{\begin{tabular}{@{}l rr cc rrr@{}}
    \toprule
     & \multicolumn{2}{c}{Pass rate (\%)} & \multicolumn{2}{c}{Passes by type (of 50)} & \multicolumn{3}{c}{Agent minus method (points, 95\% CI)} \\
    \cmidrule(lr){2-3}\cmidrule(lr){4-5}\cmidrule(l){6-8}
    Method & ours & verified & ours & verified & ours & verified & ours, 80 unread \\
    \midrule
    T2V, best of 8 (VLM judge) & 0.0 & -- & 0 / 0 & -- & 47.0 [37.0, 57.0] & -- & 45.0 [33.8, 56.3] \\
    Simulation-only agent & 9.0 & 9.0 & 1 / 8 & 1 / 8 & 38.0 [28.0, 49.0] & 18.0 [9.0, 27.0] & 36.3 [25.0, 47.5] \\
    Video-VLM agent & 17.0 & 14.0 & 9 / 8 & 4 / 10 & 30.0 [19.0, 41.0] & -- & 27.5 [15.0, 40.0] \\
    Simulation-only agent, uncapped + pick & 41.0 & 30.0 & 16 / 25 & 11 / 19 & \gy{6.0 [$-$6.0, 18.0]} & \gy{$-$3.0 [$-$13.0, 7.0]} & \gy{6.3 [$-$6.3, 18.8]} \\
    Agent (ours) & 47.0 & 27.0 & 20 / 27 & 7 / 20 & & & \\
    \bottomrule
  \end{tabular}}
\end{table*}

\paragraph{Event chains}
\Cref{tab:s-chain} compares the agents of the main paper on the 100 test tasks of \bench-Chain (\cref{sec:s-chain}), with the Qwen3.5-397B planner in FP8. Its \emph{uncapped + pick} row is the simulation-only agent without its re-simulation cap, types are ramp and box / three balls, and the \emph{80 unread} tasks are those that no earlier run had read.
The simulation-only agent may re-simulate five times. With the cap lifted, it may re-simulate 39 times, and measurement then picks one of eight renders of its final program, using only the visible targets and the gate.
The agent simulates 16.4 times per task, the simulation-only agent 6.0 and the uncapped agent 17.6. 
On chains, the verified check follows each object from the start or from the contact that sets it moving to its next contact or the end of the clip. It also requires a struck object to be at rest before its contact and checks the distance between centres at each contact, with the thresholds of the main paper. It reuses our measurer's tracks, so it is a second reading, not an independent check. 
On the tasks that only the agent passes, the other method's video cannot be measured on 32 of 41 for the simulation-only agent, 11 of 21 for the uncapped agent, 22 of 36 for the video-VLM agent and 41 of 47 for T2V. 
Of the agent's 47 passes under our measurer, 23 fail the verified check: in 14 the tracked motion leaves the simulated trajectory, and in 9 the program misses a target. Of the uncapped agent's 41, 13 fail it, all through the tracked motion. 

\paragraph{Follow-up on the chain tasks}
We designed this run after the main chain run and used the same 100 tasks, so it is not a held-out test.
Our agent starts from the final program of the uncapped simulation-only agent; planner, prompts, budget and seed rule are those of the main run.
It passes 62.0\% against 41.0\% for measurement picking from eight renders of that program (21.0 points [11.0, 31.0] more), and 44.0\% against 30.0\% under the verified check (14.0 [4.0, 24.0]).
On the 80 tasks that no run had read before the main chain run, the two differences are 22.5 [11.3, 33.8] and 13.8 [2.5, 25.0]. 
Eight of its passes under our measurer come from a wrong program, against none for the comparison.

\paragraph{Equal-simulation audit}
To check that the loop's lead over measure-and-stop is not just extra simulation, both arms start from the historical starting program of each task and share the same simulator pre-repair. Each arm has at most 8 simulation checks, counting the pre-repair, and 8 generator calls; measure-and-stop freezes the program after the pre-repair and only re-renders. The second measurer scores both arms (\cref{tab:s-eqsim}).
On the 200 tasks of the clean test above, the reconciling agent passes 8.5 points [3.0, 14.0] more often than measure-and-stop (Holm $p = 0.009$).
On the test split it passes 7.3 points [3.3, 11.3] more (Holm $p = 0.001$), but measure-and-stop leaves 31.2\% of its delivered videos unmeasurable, above the registered 30\% limit, so the check by the second measurer is insufficient there.
As a secondary readout, the independent measurer on the test split's 240 single-event tasks puts the reconciling agent 7.1 points [2.5, 11.7] above measure-and-stop (60.0 against 52.9\%), with 21.7 and 27.1\% of their planned videos unmeasurable, both under 30\%.
More simulation pre-repair by itself clearly helps: with the same repair strategy, raising the checks from 3 to 8 lifts measure-and-stop by 9.5 points [5.5, 13.5] on the clean-test tasks (1.7 on the test split, 0.7 on the sealed split), and the gain of the reconciliation loop is observed beyond it.
On the clean-test tasks the lead is 11.6 points [3.2, 20.0] where at most two of the pool's four programs meet the targets in simulation (95 tasks) and 5.7 [$-1.0$, 12.4] where three or four do (105 tasks); the first points the same way as the earlier result on these tasks.
There the reconciling agent uses 2.42 generator calls against 3.61, reaches the 8-call cap on 6.0\% of tasks against 32.5\%, and spends 16.0 against 24.6 GPU-hours on rendering and measurement, at about 2.8 more planner calls per task (4.99M planner tokens in all); the shared stage (pre-repair and the first video) costs both arms 148 planner calls (1.00M tokens), 352 simulation checks and 13.0 GPU-hours.
This is a supplementary audit on task sets read before (\cref{tab:s-timeline}), and its intervals are not adjusted for simultaneous coverage.
\begin{table*}[t]
  \caption{\textbf{Equal-simulation audit} under the second measurer: both arms share the starting program and simulator pre-repair and use at most 8 simulation checks, pre-repair included, and 8 generator calls (Ours: reconciling agent; M\&S: measure-and-stop). Unmeas.: no measurement, as a share of planned tasks and of delivered videos; differences of the printed rates, task-paired intervals; Holm $p$ is corrected over the registered task sets.}
  \centering
  \footnotesize
  \resizebox{\linewidth}{!}{\begin{tabular}{@{}l c c c c c c c l@{}}
    \toprule
    & & \multicolumn{2}{c}{Pass (\%) $\uparrow$} & & & \multicolumn{2}{c}{Unmeas.\ (\%), ours / M\&S} & \\
    \cmidrule(lr){3-4}\cmidrule(lr){7-8}
    Task set & Tasks & Ours & M\&S & Difference [95\% CI] & Holm $p$ & of planned & of delivered & Status \\
    \midrule
    Clean test & 200 & 77.0 & 68.5 & 8.5 [3.0, 14.0] & 0.0091 & 13.0 / 23.0 & 13.1 / 23.2 & established \\
    Test split & 300 & 72.7 & 65.3 & 7.3 [3.3, 11.3] & 0.0014 & 23.3 / 30.7 & 23.7 / 31.2 & check insufficient (M\&S unmeas.\ $>$ 30\%) \\ 
    \bottomrule
  \end{tabular}}
  \label{tab:s-eqsim}
\end{table*}

\paragraph{Second generator}
With Cosmos-Transfer2.5~\cite{cosmos} as the renderer and everything else unchanged, the locked reconciliation agent and the simulation-only agent run on the 150 unseen tasks; the readout set before the run is the second measurer's, reported without a pass line (\cref{tab:s-cosmos}).
Our measurer, which the agent uses in the loop, cannot read 23.3\% of the simulation-only agent's deliveries against 7.3\% of the agent's, while the other two read both agents' videos at similar rates, and the agent's lead follows that gap.
The agent stops after its first call on 94 of the 150 tasks and spends 2.29 calls on average.
Replayed on the recorded renders and scored by the second measurer, it differs by $-0.7$ points [$-6.7$, 4.7] from the best of the simulation-only agent's eight renders picked by our measurement (7.99 calls) and by 0.0 [$-6.0$, 6.0] from rendering them in order until the measurement passes (2.85 calls).
Under each measurer, the difference between the two generators' leads has an interval including zero.
Under the second measurer, videos that are measured and miss the targets, which reconciliation repairs, are 1--2\% of deliveries; most other failures are unmeasurable.
On 100 collisions screened on Cosmos itself so that the outcome depends on how the program is written, the agent spends 1.41 calls against 2.02 for measure-and-stop. The ratio is 0.70 [0.58, 0.84] over the 87 tasks whose starting program meets the targets in simulation. 

Sec.~4.4 of the main paper reports a separate run on 600 new collisions from the same task distribution, selected by simulation and never by a video; its registered readout is the independent measurer's.
In this run, the agent's stop check also rejects a video in which two objects swap identity, and it uses a later version of our measurer. Its prompt and this check were set on 60 development tasks and on the 100 collisions above; the simulation-only agent does not use the check.
The simulation-only agent ran with one seed group and the agent with two, so the comparison uses the first group: 86.7\% against 81.5\%, at 1.29 calls against 7.88. The agent passes 84.8\% in its second group. 
\begin{table}[t]
  \caption{\textbf{Second generator} (Cosmos-Transfer2.5, 150 unseen tasks, $b = 8$). Lead: agent $-$ simulation-only; shares: agent / simulation-only; measured, missed: under the second measurer; Indep.: 120 single-event tasks.}
  \label{tab:s-cosmos}
  \centering
  \footnotesize
  \setlength{\tabcolsep}{2.6pt}
  \begin{tabular}{@{}F c c c@{}}
    \toprule
    & Ours & Indep. & Second \\
    \midrule
    Lead (points) & 25.3 {\scriptsize[18.0, 32.7]} & 7.5 {\scriptsize[$-$0.8, 15.8]} & 2.0 {\scriptsize[$-$4.0, 8.0]} \\
    Lead with Wan2.2 & 26.0 {\scriptsize[18.7, 33.3]} & 2.5 {\scriptsize[$-$7.5, 12.5]} & 7.3 {\scriptsize[$-$0.7, 15.3]} \\
    \grouprow Unmeasurable (\%) & 7.3 / 23.3 & 21.7 / 22.5 & 18.7 / 22.0 \\
    Measured, missed (\%) & & & 1.3 / 2.0 \\
    \bottomrule
  \end{tabular}
\end{table}


At $b = 8$ the reconciliation agent spends 10.5 GPU-minutes per test task in total (rendering, assets, measurement and gate; 7.6 at $b = 4$ and 11.3 at $b = 16$), against 22.3 for the simulation-only agent and 6.7 for the video-VLM agent.
For the zero-shot agents of the main paper's Fig.~5, most delivered videos that are measured but miss the targets come from a correct program whose render departed from it (simulation-only 51 of 60, video-VLM 42 of 60, reconciliation 26 of 30). With control edits, the counts are 51 of 68 for video-VLM and 20 of 24 for reconciliation.
\paragraph{Morpheus}
We judge Morpheus by its physical score and report its statistical score beside it, the names of the official code's outputs (\texttt{physical\_score}: the paper's physical invariance score; \texttt{statistical\_score}: its PINN-based dynamical score); the official statistical score changes when the same video is scored again, so we average three official scoring runs, while the physical score is identical across runs.
On the 75 Morpheus tasks, whose first frames are real photographs, the locked reconciliation agent's delivered videos at $b = 8$ score 0.051 [0.014, 0.088] below GPT\nobreakdash-6.1's picks from eight controlled renders on the physical score (0.023 to 0.069 with a bootstrap over scenes) and $+0.071$ [$-0.020$, 0.161] on the statistical score.
On these photographs most of the agent's measurement calls on pendulum and collision tasks return no value (33 of 36 and 152 of 164 calls), as do 282 of 326 calls on projectiles, 36 of 52 on bounces and 24 of 86 on free falls.
A post-hoc diagnosis links the pendulum failures to the benchmark's slow-motion format: each frame covers 1/208\,s, so 81 frames span 0.39\,s, and to fit a period into this window the agent writes very short pendulums (median length 0.014\,m, shorter than the ball's radius in 9 of 17 tasks, median simulated period 0.17\,s), which barely swing.
In real-time videos of the same photographs with requested periods of 0.8 to 1.6\,s (next paragraph), the agent's pendulums have a median length of 0.33\,m and are measured in the loop and offline alike; collisions remain unmeasurable there as well.
\paragraph{Requested constants on real photographs}
Each of 57 Morpheus photographs is paired with one event and a requested constant that is dimensionless or in seconds, since a photograph has no metric scale; the tolerance is that of the same event in \bench, and a video that cannot be measured fails.
The locked reconciliation agent uses the photograph as the first frame; the simulation-only agent renders once; eight image-to-video samples from Wan2.2-I2V-A14B with the constant in the prompt are picked by measurement, the Qwen3.5-397B judge or at random.
Two further baselines each render one program with eight seeds and no replanning: the simulation-only agent's program, or the program behind the agent's first render.
Our measurer then keeps the render that best matches the program's own simulation.
\begin{center}
\footnotesize
\begin{tabular}{@{}>{\raggedright\arraybackslash}p{0.50\columnwidth} c c c@{}}
\toprule
Pass rate (\%), 57 photographs & Ours & Indep. & Second \\
\midrule
Reconciliation agent (4.07 calls) & 42.1 & 21.1 & 24.6 \\
Simulation-only agent (1 call) & 24.6 & 15.8 & -- \\
Simulation-only program, best of 8 by measurement & 29.8 & 15.8 & -- \\
Agent's first program, best of 8 by measurement & 33.3 & 21.1 & -- \\
I2V, best of 8 by measurement & 12.3 & 8.8 & -- \\
I2V, best of 8 by VLM & 1.8 & 3.5 & -- \\
I2V, random of 8 (expected) & 1.8 & 2.0 & -- \\
I2V, single sample & 0.0 & 0.0 & -- \\
\bottomrule
\end{tabular}
\end{center}
Under our measurer the agent is 17.5 points [5.3, 29.8] above the simulation-only agent and 29.8 [15.8, 43.9] above the best of eight samples by measurement, the comparison at a budget of at most eight calls.
The agent is 10.5 points [1.8, 21.1] above the first render of its own first program. 
On 6 photographs the agent's video passes while none of the eight renders of its first program does, and the agent's 24 passes exceed the 22 photographs on which any of these eight renders passes.
The agent gains by making the event measurable.
Here our measurer both drives the agent's loop and scores the result, so these comparisons cover the quantities it measures; human ratings of these photographs are outside this study. 
Post hoc, the gain comes from measurability: our measurer can measure 30 of the agent's videos against 14 of the simulation-only agent's.

\section{Reproducibility}
\label{sec:s-repro}

\begin{table*}[t]
  \caption{\textbf{Design timeline.} When each design choice was fixed and each split first read; sections, figures and tables are those of the main paper unless marked.}
  \centering
  \footnotesize
  \begin{tabular}{@{}p{3.1cm} p{2.0cm} p{4.9cm} p{4.1cm}@{}}
    \toprule
    Design choice or split & Where & Fixed or first read (UTC, 2026) & Registered before reading \\
    \midrule
    \multicolumn{4}{@{}l}{\emph{Design choices}} \\
    Seed-only rendering & agents from Oct 18 & idea Oct 17 (post-hoc analysis of harder tasks and test split); adopted Oct 18 after the clean test & tested in the registered clean test \\
    Self-training, measurement filter & Sec.~4.6 & registered as the fallback to GRPO Oct 14; locked Oct 28 & yes, as the fallback \\
    Verified check & Tab.~3, Sec.~4 & defined Nov 4 after the in-loop results were read; applied offline to the stored videos of every arm alike & thresholds yes, fixed before any verified result was computed \\ 
    27B policy for the training claim & Sec.~4.6 & changed Oct 17--21; locked Oct 28 & no: after the selection split, the harder tasks and the held-out tasks; before any training result on the test split \\
    \midrule
    \multicolumn{4}{@{}l}{\emph{Splits and tests}} \\
    Harder tasks (200) & \cref{sec:s-train} & generated Oct 16; first read Oct 17 & as new tasks of an earlier run \\
    Clean test (200) & \cref{sec:s-agents}, audit & read Oct 17; tested seed-only rendering from a post-hoc test-split analysis, then adopted & yes \\
    Test split (300) & Tab.~3 (Test) & earlier agents before Oct 17; locked rerun Oct 18 & rerun yes; earlier episodes entered the post-hoc analysis \\
    Sealed split (150) & \cref{tab:s-main-full} & read Oct 21 & yes \\
    Sealed split (300) & Tab.~3 (Unseen) & read Oct 25 & yes, three Holm-corrected tests \\
    Program-sensitive tasks (200) & Sec.~4.4 & task list locked Oct 25; read Oct 26 & yes, independent measurer \\
    Held-out tasks, start passes $\le$ 4 of 8 (200) & \cref{sec:s-train} & registered Oct 21; read Oct 27 & yes; chosen by the 27B start's pass rate \\
    Equal-simulation audit & Sec.~4.4 & read Oct 30 & rule yes; tasks of the clean test, test split and sealed 150 \\
    Hard tier (76) & Tab.~3 (Hard), Sec.~4.4 & 36 tasks belong to the model-selection split and took part in model selection; 40 stayed sealed (from Oct 19) until the checkpoints were fixed & comparisons registered Oct 28; the 36 were read before \\ 
    New hard tasks, first test (120) & \cref{sec:s-train} & registered Nov 1; read Nov 3; second-measurer revision registered Nov 3 before it was run & yes; the revision post hoc \\ 
    New hard tasks, second test (120) & Sec.~4.6 & registered Nov 3 after the first test was read; tasks generated after registration; read Nov 3 & yes, with a rule different from the first test's \\ 
    \bottomrule
  \end{tabular}
  \label{tab:s-timeline}
\end{table*}

With default control, the video model reproduces a clip bit for bit for the same inputs, seed and GPU type; renders with a control strength other than 1 are not always bit-identical.
Blender reproduces the geometry channels (depth, segmentation, trajectories) bit for bit but not the path-traced RGB, and simulations on different CPUs differ by at most $3{\times}10^{-4}$ in relative terms.
Agent rollouts are not bit-reproducible, even with the same seeds and temperature 0. We ran the simulation-filtered 27B policy twice on the same 148 tasks of the sealed Unseen split: the pass outcome differs on 20 tasks, while the pass counts differ by only 2 (123 and 121).
Every measurement and gate record stores the hash of the clip it read, and all results use the measurement recorded when the clip was generated.
The measurer, the verifiers' prompts and all thresholds were fixed on the calibration and selection splits before any test video was scored, and the 240-task subset for independent re-scoring was fixed before any test video was re-scored.

\paragraph{Design timeline}
\Cref{tab:s-timeline} lists when each design choice was fixed and when each split was first read.
Seed-only rendering came from a post-hoc analysis of episodes on the harder tasks and the test split; the clean test (\cref{sec:s-agents}) is the registered test that led to it, and the two sealed splits and the program-sensitive tasks were read after it.
The 27B policy and self-training with the measurement filter were locked after the harder tasks, the selection split and the held-out tasks on which the start passes at most half of its attempts had been read; these tasks were chosen by the 27B start's own pass rate. The 27B policy preceded any training result on the test split.
The equal-simulation audit reuses tasks read before.
On Nov 6 we reran 21 episodes that an infrastructure failure had ended early, chosen by a mechanical rule that does not read the outcome: 14 of the variant with control edits on the sealed 150 tasks and 7 of measure-and-stop resampling on the program-sensitive tasks. 
\TODO{The read date and Where cell of the hard-tier row (EXP-061, approved Oct 28; not run as of Nov 1) (D-305)}

\paragraph{Registration record}
\Cref{tab:s-prereg} lists, for each result in the paper that has a readout rule written in advance, when the rule was fixed and when the result was first read.
The times come from the version history of the experiment specifications and from our decision log.
\begin{table*}[tp]
  \caption{\textbf{Registration record.} When each readout rule was fixed and when its result was first read; sections and tables are those of the main paper unless marked.}
  \label{tab:s-prereg}
  \centering
  \footnotesize
  \setlength{\tabcolsep}{4pt}
  \renewcommand{\arraystretch}{0.98}
  \resizebox{\linewidth}{!}{\begin{tabular}{@{}>{\raggedright\arraybackslash}p{4.9cm} >{\raggedright\arraybackslash}p{2.4cm} >{\raggedright\arraybackslash}p{2.9cm} >{\raggedright\arraybackslash}p{2.5cm} >{\raggedright\arraybackslash}p{3.6cm}@{}}
    \toprule
    Result & Where & Rule fixed (UTC, 2026) & First read (UTC) & Note \\
    \midrule
    Measurer within 5\% on held-out ground truth & Sec.~4.1 & Oct 10, 01:26 & Oct 10 & \\
    Controlled renders follow their simulation & Sec.~4.1 & Oct 10, 01:26 & Oct 10 & \\
    Score versus peak optical flow ($|\rho| < 0.5$) & \cref{sec:s-ind} & Oct 10, 02:47 & Oct 19 & bound exceeded; claims on the \bench metric \\
    Independent re-scoring of 240 single-event tasks & Tab.~3 (Indep.) & Oct 13, 03:35 & Oct 14 & subset fixed before any re-scoring \\
    Verifiers on one candidate pool & Sec.~4.5 & Oct 14, 07:47 & Oct 15 & \\
    Clean test of seed-only rendering (200) & \cref{sec:s-agents} & Oct 17, 04:11 & Oct 17, 20:57 & idea from a post-hoc analysis \\
    Test split (300), locked agents & Tab.~3 (Test) & Oct 18, 03:43 & Oct 18, 08:13 & test-informed (\cref{tab:s-timeline}) \\
    $2{\times}2$ of verifiers & \cref{tab:s-checks-ci} & Oct 19, 07:06 & Oct 20 & \\
    Sealed split (150): agent minus T2V with measurement selection & Sec.~4.2 & Oct 19, 03:41 & Oct 21, 05:07 & \\
    Sealed split (300): Holm-corrected tests &Sec.~4.2, Tab.~3 & Oct 23, 03:05 & Oct 25, 00:08 & \\
    Program-sensitive collisions (200) & Sec.~4.4, \cref{tab:s-hard-ci} & Oct 22, 09:32 & Oct 26, 05:52 & task list locked Oct 25, 08:40 \\
    Equal-simulation audit & Sec.~4.4 & Oct 26, 02:32 & Oct 30, 00:09 & tasks read before \\
    Strict column (every tolerance halved) & \cref{tab:s-main-full} & Oct 28, 07:05 & Oct 31 & \\
    Hard tier (76) & Tab.~3 (Hard) & Oct 28, 07:02 & Nov 3 (trained policy, 40 sealed); Nov 4 (agents) & 36 tasks from the model-selection split; agents re-run at the main table's precision under the same rule, read Nov 5 \\
    Further hard tasks (100) & Sec.~4.4 & Nov 4, 23:56 & Nov 5, 14:03 & tasks sealed Nov 5, 08:46, before any run; planner in FP8 \\ 
    Further hard tasks, cap lifted (100) & Sec.~4.4 & Nov 5, 15:03 & Nov 5, 19:23 & tasks read before; new clips \\ 
    Further hard tasks, second measurer (100) & \cref{fig:s-beyond-full} & Nov 6, 10:03 & Nov 6, 10:27 & tasks and clips read before \\ 
    Equal-budget comparison, test and Unseen splits & \cref{tab:s-text-ci-reg} & Nov 4, 23:54 & Nov 5, 14:19 & splits read before; re-rendered clips are new \\ 
    Equal-call comparison, test and Unseen splits & \cref{tab:s-text-ci-reg} & Nov 4, 23:53 & Nov 5, 01:08 & splits read before; no new renders \\ 
    Headline T2V pick (VLM, best of 8) & Sec.~4.2 & Nov 4, 07:54 & Nov 4, 08:09 & \\
    Verified check & Tab.~3, Sec.~4.1 & Nov 4, 07:29 & Nov 4, 11:20 & defined after the in-loop results were read \\
    T2V + VeriPhy (best of 8) & Tab.~3 & Nov 4, 22:34 & Nov 5, 04:31 & entry rule Nov 4, 05:23; ranking Nov 4, 16:44; first read on 256 tasks \\
    Measurement pick from a simulation-only agent's eight renders, four planners & Tab.~4, \cref{tab:s-text-ci-reg} & Nov 12, 05:04 & Nov 12, 21:08 & \\ 
    Same pick, Qwen3.5-397B planner & Tab.~4, \cref{tab:s-text-ci-reg} & Oct 21, 02:07 & Oct 21, 15:53 & \\ 
    \midrule
    Held-out tasks, start passes $\le$ 4 of 8 (200) & \cref{sec:s-train} & Oct 21, 05:21 & Oct 27, 18:26 & chosen by the start's pass rate \\
    Trained 27B policies, test split & \cref{tab:s-train-rows} & Oct 27, 18:41 & Nov 3 & 27B chosen after the selection split and harder tasks were read \\
    Verified cells of the trained policies & \cref{tab:s-train-rows} (Verified) & Nov 4, 12:01 & Nov 4, 12:55 & \\
    Hard tier, VLM filter, same candidates & \cref{tab:s-train-rows} (Hard) & Nov 5, 11:42 & Nov 5, 21:05 & tasks read before \\ 
    Sealed pendulum-ball collisions (40) & Sec.~4.6 & Oct 27, 00:00 & Nov 3, 08:36 & tasks sealed since Oct 19 \\
    New hard tasks, first test (120) & \cref{sec:s-train} & Nov 1 & Nov 3 & \\
    New hard tasks, second test (120) & Sec.~1, Fig.~8b & Nov 3, 07:45 & Nov 3, 20:19 & registered after the first test was read \\
    Second test, verified check & Sec.~1, Fig.~8b & Nov 4, 11:55 & Nov 4, 12:29 & \\
    \midrule
    Reference-consistency test & Sec.~4.5, \cref{sec:s-ind} & Nov 3, 09:23 & Nov 3, 23:35 & \\
    Measured score versus human verdict, peak flow controlled ($\rho > 0$) & Sec.~4.5, \cref{tab:s-human} & Nov 4, 08:02 & Nov 11 & holds (0.345) \\
    Second generator, 600 collisions & Sec.~4.4, Fig.~6c & Oct 30, 23:42 & Nov 5 & designed after the 100 collisions screened on Cosmos were read \\ 
    Second generator (150) & \cref{tab:s-cosmos} & Oct 22, 04:13 & Oct 23, 05:23 & registered readout under the second measurer \\
    Morpheus physical score & appendix, \emph{Morpheus} & Oct 14, 07:48 & Oct 19, 13:00 & reported only \\
    Requested constants on real photographs & \cref{tab:events}b & Oct 19, 03:35 & Oct 19, 23:46 & reported only \\
    Program baselines, same photographs &\cref{sec:s-results} & Oct 30, 11:59 & Nov 1, 10:42 & \\
    \bottomrule
  \end{tabular}}
\end{table*}

\paragraph{Models and release}
Open-weight models: Qwen3.5-397B-A17B (planner and judge), Qwen3.5-27B (policy), Qwen3-VL-8B (gate), Wan2.2-Fun-A14B-Control (renderer) and Cosmos-Transfer2.5-2B (second renderer).
The remaining open-weight models are Wan2.2-T2V-A14B and Wan2.2-I2V-A14B (baselines), Qwen3.8-27B (a VLM judge), V-JEPA~2 ViT-L (WMReward), and Grounding DINO, SAM~2.1, CoTracker3 and OWLv2 (measurers). 
Proprietary models were called through their official APIs.
The calls behind the reported results were made between 2026-10-13 and 2026-10-16 for GPT\nobreakdash-6.1 with low reasoning effort, on 2026-10-14 and 2026-10-15 for Gemini\nobreakdash-3.8-Flash, and on 2026-10-15 and 2026-10-16 for Gemini~4 Argon; all dates are in UTC.
The frontier agents are Codex CLI with GPT\nobreakdash-6 Astra and GPT\nobreakdash-6.1 Sol, Claude Code with Claude Opus~5.5, and Antigravity with Gemini~4 Argon.
The episodes behind their reported results ran between 2026-10-19 and 2026-11-09 for GPT\nobreakdash-6 Astra, between 2026-11-04 and 2026-11-09 for GPT\nobreakdash-6.1 Sol, between 2026-10-19 and 2026-11-10 for Claude Opus~5.5, and between 2026-11-04 and 2026-11-09 for Gemini~4 Argon.
The demonstrations were collected on 2026-10-12.
All dates are in UTC.
The task rules, measurer settings and thresholds needed to reproduce \bench are given in \cref{sec:s-bench,sec:s-measurer}.
We will release the tasks and references of \bench, the measurer and the code. 

\paragraph{Reasoning settings and output limits}
Qwen3.5-397B-A17B runs with thinking on, at temperature 0 and with an initial output limit of 16,384 tokens, as the agent, as the in-loop selector, as the offline judge and as the training filter.
The trained 27B policies run with thinking off and with up to 1,536 tokens per reply.
They run at temperature 0 in the main evaluations and at 1.0 in rollouts, in the pass@$k$ estimate and in the equal-temperature comparison.
An episode whose prompt exceeds 32,768 tokens ends without a delivered video and counts as a failure. 
The Qwen3-VL-8B gate is the Instruct model, which has no thinking mode, and runs at temperature 0 with up to 64 tokens.
If the gate's answer cannot be parsed, the call counts as a fail; this happens in 0.0--1.1\% of gate calls in the main experiments.
Codex CLI runs GPT\nobreakdash-6 Astra with the reasoning effort set to xhigh, and Claude Code runs Claude Opus~5.5 with the CLI's default thinking and effort settings.
As a video selector, Gemini~4 Argon uses the provider's default thinking level and temperature 0.
Gemini\nobreakdash-3.8-Flash runs without a thinking setting.
An episode has at most 40 turns.
An agent reply whose JSON cannot be read counts as an invalid turn and uses a turn. 
The trained policies also count a reply cut off at the token limit as invalid; for the 397B agent, such a reply goes to the JSON parser. 
No reply reached the limit in the locked agent's runs on the test split and the sealed 300 tasks.
In each complete evaluation run of a trained policy that we audited, 0.0 to 1.2\% of the replies reached their 1,536-token limit. At most 16.5\% of the episodes ended at the 32,768-token prompt limit, except on the 76 harder tasks. There the share is 51.3\% for the fine-tuned start, 2.6 to 7.9\% for the VLM-filtered policy and 0 to 5.3\% for the measurement-filtered policy. 
On the pools of controlled and text-to-video renders, the Qwen3.5-397B judge scores each video in one call, and an unreadable reply scores 0 (85 and 41 of 4,800 videos).
As a training-data filter, it resamples an unreadable score up to twice and records a persistent failure as missing.
When it filters data for the 27B policy, each resample has a limit of 32,768 tokens.
In the runs on the program-sensitive tasks and with Cosmos, the in-loop selector of the simulation-only agents resamples an unreadable score up to twice at 16,384 tokens.
A video whose score still cannot be read is left out of the comparison; if no score can be read, the first render is kept.
In the earlier runs on the test split and both sealed splits, the selector scored an unreadable reply 0; the simulation-only runs of Claude Code with Opus~5.5 used both rules. 
In the simulation-only arms, 1.6\% (sealed 300) and 8.0\% (program-sensitive tasks) of the 397B agent and selector calls reached the output limit.
The agent's reply could not be parsed in 0 of 522 and 12 of 662 turns.
No recorded episode in these arms ended at the turn limit or after three invalid turns. 

\section{Licenses and use of models}
\label{sec:s-licenses}

\begin{table}[h]
  \caption{Licenses of the models, tools and data we use.} 
  \label{tab:licenses}
  \centering
  \footnotesize
  \setlength{\tabcolsep}{3pt}
  \begin{tabular}{@{}>{\raggedright\arraybackslash}p{\dimexpr\columnwidth-2.1cm-2\tabcolsep\relax} >{\raggedright\arraybackslash}p{2.1cm}@{}}
    \toprule
    Asset & License \\
    \midrule
    Wan2.2 (Fun-A14B-Control rev.~297be6d, T2V-A14B rev.~c8c270b, I2V-A14B rev.~206a9ee) & Apache-2.0 \\
    \grouprow VideoX-Fun (commit 4b7b640) & Apache-2.0 \\
    Qwen3.5 (27B rev.~fc05dae, 397B-A17B bf16 rev.~8472618, FP8 rev.~ea5b4f8) & Apache-2.0 \\
    \grouprow Qwen3.8-27B (rev.\ 1d4bf0f) & Apache-2.0 \\
    verl (0.9.1, with our patches) & Apache-2.0 \\
    \grouprow Qwen3-VL-8B (rev.\ 0c351dd) & Apache-2.0 \\
    SAM~2.1 (weights rev.~665f8e2, code~commit~2b90b9f) & Apache-2.0 \\
    \grouprow Grounding DINO (rev.\ 12bdfa3) & Apache-2.0 \\
    CoTracker3 (weights rev.~bf55ea5, code~commit~82e02e8) & CC-BY-NC-4.0 \\
    \grouprow WMReward, V-JEPA~2 (ViT-L, rev.\ b3c1679) & MIT \\
    PyBullet (3.2.7) & zlib \\
    \grouprow Blender (bpy 4.5.14) & GPL-3.0-or-later \\
    Morpheus (commit ee3b6ae) & MIT \\
    \grouprow Wan2.2 4-step distilled LoRA (lightx2v, rev.~5700441) & Apache-2.0 \\
    OWLv2 (base, patch16 ensemble, rev.\ cfd3195) & Apache-2.0 \\
    \grouprow Cosmos-Transfer2.5-2B (depth, rev.\ ce84403) & NVIDIA Open Model License \\ 
    VeriPhy (commit 6d9938f) & no license file \\ 
    \grouprow VeriPhy default components & see text \\
    GEOPHYS (commit de81c33) & MIT (code) \\ 
    \grouprow VideoCoCo and HY-OmniWeaving & Tencent HY Community License \\
    PhysAgent (commit 39839c6) & CC BY-NC-SA 4.0 \\
    \grouprow PhysAgent components & see text \\
    NEWTON inference loop (commit 072bda2) & MIT \\
    \grouprow Genesis (0.3.1) & Apache-2.0 \\
    Qwen-Image-2512 (rev.\ 25468b9) & Apache-2.0 \\
    \grouprow Qwen-Image-Edit-2511 (rev.\ 6f3ccc0) & Apache-2.0 \\
    OneFormer (ADE20K, Swin-L, rev.\ 4a5bac8) & MIT \\
    \grouprow SDXL inpainting (1.0-inpainting-0.1, rev.\ 115134f) & CreativeML Open RAIL++-M \\
    MoGe (ViT-L, weights rev.~ad326bf, code~commit~a8c3734) & MIT \\
    \grouprow RepViT-SAM (commit 298f420) & Apache-2.0 \\
    RealWonder code (commit 51f5f80) & CC BY-NC-SA 4.0 \\
    \bottomrule
  \end{tabular}
\end{table}

We will release our code for measurement, simulation and evaluation; \cref{tab:licenses} gives the version of each component that we ran.
CoTracker3 is licensed for non-commercial use only; the independent measurer and the measurer's camera fallback inherit this restriction.
Cosmos-Transfer2.5-2B ran with its safety guardrails on throughout.
GEOPHYS uses DINOv2-L (Apache-2.0) and the torchvision ResNet-50 (BSD-3) as encoders; its CORnet and VOneNet code is GPL-3.0, and we run it for internal evaluation only and do not redistribute it.
We use HY-OmniWeaving for evaluation only, redistribute neither it nor any modified copy of it, and show none of its videos. 
The VeriPhy repository has no license file; we run its code for evaluation only and do not redistribute it. Its default components are each under their own license; SenseNova-Vision-7B-MoT is CC-BY-NC-4.0, and we use it for evaluation only.
We run PhysAgent's code for evaluation only and redistribute neither it nor our changes to it, and we show none of its videos.
Its components are each under their own license: Genesis and Wan2.1-Fun-V1.1-1.3B-InP are Apache-2.0, SAM 3D Objects is under the SAM License, and the RealWonder distilled weights and the CommonSource dependency carry no license, so we use them for evaluation only.
The generation entry point we take for it comes from the RealWonder repository (\url{https://github.com/liuwei283/RealWonder}, commit 51f5f80), whose code is under CC BY-NC-SA 4.0.
We credit it here and in \cref{sec:s-agents}, run it for non-commercial research only, and share neither it nor our changes to it, which is what the license's share-alike term covers.
Proprietary models (Codex with GPT\nobreakdash-6 Astra for the demonstrations, Codex with GPT\nobreakdash-6 Astra and GPT\nobreakdash-6.1 Sol, Claude Code with Claude Opus~5.5 and Antigravity with Gemini~4 Argon for the frontier-agent rows, and GPT\nobreakdash-6.1, Gemini\nobreakdash-3.8-Flash and Gemini~4 Argon) serve as described above; GPT Image 2 drafted the method schematic, and no pixels it generated appear in any figure.

\end{document}